%% file: main.tex
\documentclass[11pt]{article}
\usepackage[margin=1in]{geometry}
\usepackage[T1]{fontenc}
\usepackage{lmodern}
\usepackage{microtype}
\usepackage{amsmath,amssymb,amsthm}
\usepackage{booktabs}
\usepackage{graphicx}
\usepackage{xcolor}
\usepackage{algorithm}
\usepackage{algpseudocode}
\algrenewcommand\algorithmicrequire{\textbf{Input:}}
\algrenewcommand\algorithmicensure{\textbf{Output:}}
\usepackage[numbers,sort&compress]{natbib}
\usepackage[colorlinks=true,linkcolor=blue!50!black,citecolor=blue!50!black,urlcolor=blue!50!black]{hyperref}
\usepackage[capitalise,noabbrev]{cleveref}
\usepackage{enumitem}
\usepackage{float}
\usepackage{array}
\usepackage{multirow}
\usepackage{placeins}
\usepackage{pdflscape}

\setlist{itemsep=2pt,topsep=3pt}

\newtheorem{proposition}{Proposition}

\theoremstyle{remark}

\newcommand{\tbd}[1]{\textcolor{red}{[#1]}}
\newcommand{\R}{\mathbb{R}}
\newcommand{\E}{\mathbb{E}}
\newcommand{\N}{\mathcal{N}}
\newcommand{\B}{\mathcal{B}}
\newcommand{\diag}{\operatorname{diag}}
\newcommand{\KL}{\operatorname{KL}}
\newcommand{\Var}{\operatorname{Var}}

\DeclareMathOperator*{\argmax}{arg\,max}
\newcommand{\ours}{miniREM}
\newcommand{\Ours}{miniREM}
\newcommand{\netgain}{\textsc{net-gain}}

\input{numbers}

\title{miniREM: a few-pass EM algorithm for Gaussian mixtures}
\author{Eyal Weiss\\ Robotics Institute, Carnegie Mellon University\\ \texttt{eyalw@andrew.cmu.edu}}
\date{}

\begin{document}
\maketitle
\vspace{-1.5\baselineskip}%

\input{sections/abstract}
\input{sections/intro}
\input{sections/related}
\input{sections/background}
\input{sections/method}
\input{sections/properties}
\input{sections/protocol}
\input{sections/results}
\input{sections/discussion}
\input{sections/limitations}
\input{sections/conclusions}

\section*{AI Use Statement}
Claude Fable~5.2 (Anthropic), used through Claude Code, was used for coding,
experiments, and writing. The manuscript and the code were then reviewed by two further models, GPT-6.1 (OpenAI), used
through Codex, and Gemini~4 (Google), used through Antigravity. The author reviewed all AI-assisted text, figures, and code, and takes responsibility for
the final content of this paper, including all claims.

\bibliographystyle{plainnat}
\bibliography{refs_all}

\appendix
\crefalias{section}{appendix}
\input{sections/appendix}
\end{document}

%% file: numbers.tex
\newcommand{\res}[1]{\ifcsname res@#1\endcsname\csname res@#1\endcsname\else\tbd{#1}\fi}
\expandafter\def\csname res@all.sig.A.2.across\endcsname{15 of 15 datasets, signed-rank $p=6.1e-05$}
\expandafter\def\csname res@all.sig.A.5.across\endcsname{15 of 15 datasets, signed-rank $p=6.1e-05$}
\expandafter\def\csname res@all.sig.em.10.across\endcsname{14 of 15 datasets, signed-rank $p=0.000122$}
\expandafter\def\csname res@all.sig.em.2.across\endcsname{9 of 15 datasets, signed-rank $p=0.107$}
\expandafter\def\csname res@all.sig.em.5.across\endcsname{14 of 15 datasets, signed-rank $p=0.000305$}
\expandafter\def\csname res@all.sig.mass.10.across\endcsname{13 of 15 datasets, signed-rank $p=0.00836$}
\expandafter\def\csname res@all.sig.mass.2.across\endcsname{13 of 15 datasets, signed-rank $p=0.00336$}
\expandafter\def\csname res@all.sig.mass.5.across\endcsname{13 of 15 datasets, signed-rank $p=0.00836$}
\expandafter\def\csname res@all.sig.oem.10.across\endcsname{15 of 15 datasets, signed-rank $p=6.1e-05$}
\expandafter\def\csname res@all.sig.oem.2.across\endcsname{15 of 15 datasets, signed-rank $p=6.1e-05$}
\expandafter\def\csname res@all.sig.oem.5.across\endcsname{15 of 15 datasets, signed-rank $p=6.1e-05$}
\expandafter\def\csname res@all.vs.noclose.2.amaxneg\endcsname{0.33}
\expandafter\def\csname res@all.vs.noclose.2.amaxpos\endcsname{0.78}
\expandafter\def\csname res@all.vs.noclose.2.n\endcsname{20}
\expandafter\def\csname res@all.vs.noclose.2.neg\endcsname{9}
\expandafter\def\csname res@all.vs.noclose.2.pos\endcsname{2}
\expandafter\def\csname res@census_z-256.empass\endcsname{42}
\expandafter\def\csname res@census_z-256.empasspp\endcsname{49}
\expandafter\def\csname res@census_z-256.endpass\endcsname{60}
\expandafter\def\csname res@census_z-256.gap1\endcsname{-51.0 $\pm$ 0.5}
\expandafter\def\csname res@census_z-256.gap10\endcsname{+19.3 $\pm$ 0.4}
\expandafter\def\csname res@census_z-256.gap15\endcsname{+18.7 $\pm$ 0.3}
\expandafter\def\csname res@census_z-256.gap2\endcsname{+21.0 $\pm$ 0.4}
\expandafter\def\csname res@census_z-256.gap20\endcsname{+18.7 $\pm$ 0.4}
\expandafter\def\csname res@census_z-256.gap3\endcsname{+19.3 $\pm$ 0.3}
\expandafter\def\csname res@census_z-256.gap5\endcsname{+20.2 $\pm$ 0.3}
\expandafter\def\csname res@census_z-256.gappp10\endcsname{+19.2 $\pm$ 0.5}
\expandafter\def\csname res@census_z-256.gappp2\endcsname{+20.9 $\pm$ 0.2}
\expandafter\def\csname res@census_z-256.gappp5\endcsname{+20.1 $\pm$ 0.4}
\expandafter\def\csname res@census_z-256.ppgain\endcsname{+0.071 $\pm$ 0.465}
\expandafter\def\csname res@census_z-256.ppgain.a\endcsname{0.07}
\expandafter\def\csname res@census_z-256.reach\endcsname{2}
\expandafter\def\csname res@census_z-256.reachci\endcsname{2}
\expandafter\def\csname res@census_z-256.reachend\endcsname{2}
\expandafter\def\csname res@census_z-256.reachpp\endcsname{2}
\expandafter\def\csname res@census_z-256.reachppci\endcsname{2}
\expandafter\def\csname res@census_z-256.reachtrain\endcsname{2}
\expandafter\def\csname res@census_z-256.saving\endcsname{20}
\expandafter\def\csname res@census_z-256.seeds\endcsname{10}
\expandafter\def\csname res@census_z-256.te.gap10\endcsname{+19.5 $\pm$ 0.4}
\expandafter\def\csname res@census_z-256.te.gap2\endcsname{+21.2 $\pm$ 0.4}
\expandafter\def\csname res@census_z-256.te.gap5\endcsname{+5.06 $\pm$ 15.54}
\expandafter\def\csname res@census_z-256.te.reach\endcsname{2}
\expandafter\def\csname res@census_z-256.te.reachci\endcsname{2}
\expandafter\def\csname res@census_z-256.vs.A.2\endcsname{+110.4 $\pm$ 0.6}
\expandafter\def\csname res@census_z-256.vs.A.2.a\endcsname{110}
\expandafter\def\csname res@census_z-256.vs.A.5\endcsname{+34.8 $\pm$ 0.4}
\expandafter\def\csname res@census_z-256.vs.A.5.a\endcsname{35}
\expandafter\def\csname res@census_z-256.vs.control.10\endcsname{+4.28 $\pm$ 0.13}
\expandafter\def\csname res@census_z-256.vs.control.10.a\endcsname{4.3}
\expandafter\def\csname res@census_z-256.vs.control.2\endcsname{+11.5 $\pm$ 0.3}
\expandafter\def\csname res@census_z-256.vs.control.2.a\endcsname{12}
\expandafter\def\csname res@census_z-256.vs.control.5\endcsname{+5.99 $\pm$ 0.32}
\expandafter\def\csname res@census_z-256.vs.control.5.a\endcsname{6.0}
\expandafter\def\csname res@census_z-256.vs.iem.2\endcsname{+25.4 $\pm$ 0.5}
\expandafter\def\csname res@census_z-256.vs.iem.2.a\endcsname{25}
\expandafter\def\csname res@census_z-256.vs.iem.5\endcsname{+15.7 $\pm$ 0.7}
\expandafter\def\csname res@census_z-256.vs.iem.5.a\endcsname{16}
\expandafter\def\csname res@census_z-256.vs.mass.10\endcsname{+4.70 $\pm$ 0.20}
\expandafter\def\csname res@census_z-256.vs.mass.10.a\endcsname{4.7}
\expandafter\def\csname res@census_z-256.vs.mass.2\endcsname{+3.36 $\pm$ 0.23}
\expandafter\def\csname res@census_z-256.vs.mass.2.a\endcsname{3.4}
\expandafter\def\csname res@census_z-256.vs.mass.5\endcsname{+4.33 $\pm$ 0.20}
\expandafter\def\csname res@census_z-256.vs.mass.5.a\endcsname{4.3}
\expandafter\def\csname res@census_z-256.vs.noclose.10\endcsname{+0.031 $\pm$ 0.010}
\expandafter\def\csname res@census_z-256.vs.noclose.10.a\endcsname{0.03}
\expandafter\def\csname res@census_z-256.vs.noclose.2\endcsname{-0.157 $\pm$ 0.025}
\expandafter\def\csname res@census_z-256.vs.noclose.2.a\endcsname{0.16}
\expandafter\def\csname res@census_z-256.vs.noclose.5\endcsname{-0.022 $\pm$ 0.009}
\expandafter\def\csname res@census_z-256.vs.noclose.5.a\endcsname{0.02}
\expandafter\def\csname res@census_z-256.vs.norev.10\endcsname{+11.0 $\pm$ 0.3}
\expandafter\def\csname res@census_z-256.vs.norev.10.a\endcsname{11}
\expandafter\def\csname res@census_z-256.vs.norev.2\endcsname{+11.7 $\pm$ 0.4}
\expandafter\def\csname res@census_z-256.vs.norev.2.a\endcsname{12}
\expandafter\def\csname res@census_z-256.vs.norev.5\endcsname{+10.8 $\pm$ 0.9}
\expandafter\def\csname res@census_z-256.vs.norev.5.a\endcsname{11}
\expandafter\def\csname res@census_z-256.vs.oem.10\endcsname{+26.5 $\pm$ 0.6}
\expandafter\def\csname res@census_z-256.vs.oem.10.a\endcsname{27}
\expandafter\def\csname res@census_z-256.vs.oem.2\endcsname{+40.3 $\pm$ 0.5}
\expandafter\def\csname res@census_z-256.vs.oem.2.a\endcsname{40}
\expandafter\def\csname res@census_z-256.vs.oem.5\endcsname{+30.4 $\pm$ 0.5}
\expandafter\def\csname res@census_z-256.vs.oem.5.a\endcsname{30}
\expandafter\def\csname res@census_z-256.vs.oem_pub.10\endcsname{+31.2 $\pm$ 1.5}
\expandafter\def\csname res@census_z-256.vs.oem_pub.10.a\endcsname{31}
\expandafter\def\csname res@census_z-256.vs.oem_pub.2\endcsname{+66.3 $\pm$ 0.8}
\expandafter\def\csname res@census_z-256.vs.oem_pub.2.a\endcsname{66}
\expandafter\def\csname res@census_z-256.vs.oem_pub.5\endcsname{+42.1 $\pm$ 1.7}
\expandafter\def\csname res@census_z-256.vs.oem_pub.5.a\endcsname{42}
\expandafter\def\csname res@corel_z-64.empass\endcsname{61}
\expandafter\def\csname res@corel_z-64.empasspp\endcsname{68}
\expandafter\def\csname res@corel_z-64.endpass\endcsname{295}
\expandafter\def\csname res@corel_z-64.gap1\endcsname{-0.145 $\pm$ 0.013}
\expandafter\def\csname res@corel_z-64.gap10\endcsname{+0.016 $\pm$ 0.013}
\expandafter\def\csname res@corel_z-64.gap15\endcsname{+0.027 $\pm$ 0.011}
\expandafter\def\csname res@corel_z-64.gap2\endcsname{-0.031 $\pm$ 0.012}
\expandafter\def\csname res@corel_z-64.gap20\endcsname{+0.031 $\pm$ 0.011}
\expandafter\def\csname res@corel_z-64.gap3\endcsname{-0.021 $\pm$ 0.010}
\expandafter\def\csname res@corel_z-64.gap5\endcsname{+0.002 $\pm$ 0.010}
\expandafter\def\csname res@corel_z-64.gappp10\endcsname{+0.051 $\pm$ 0.016}
\expandafter\def\csname res@corel_z-64.gappp2\endcsname{+0.004 $\pm$ 0.015}
\expandafter\def\csname res@corel_z-64.gappp5\endcsname{+0.036 $\pm$ 0.014}
\expandafter\def\csname res@corel_z-64.ppgain\endcsname{-0.034 $\pm$ 0.010}
\expandafter\def\csname res@corel_z-64.ppgain.a\endcsname{0.03}
\expandafter\def\csname res@corel_z-64.reach\endcsname{5}
\expandafter\def\csname res@corel_z-64.reachci\endcsname{10}
\expandafter\def\csname res@corel_z-64.reachend\endcsname{10}
\expandafter\def\csname res@corel_z-64.reachpp\endcsname{5}
\expandafter\def\csname res@corel_z-64.reachppci\endcsname{5}
\expandafter\def\csname res@corel_z-64.reachtrain\endcsname{10}
\expandafter\def\csname res@corel_z-64.saving\endcsname{9}
\expandafter\def\csname res@corel_z-64.seeds\endcsname{10}
\expandafter\def\csname res@corel_z-64.vs.A.2\endcsname{+1.37 $\pm$ 0.02}
\expandafter\def\csname res@corel_z-64.vs.A.2.a\endcsname{1.4}
\expandafter\def\csname res@corel_z-64.vs.A.5\endcsname{+0.404 $\pm$ 0.016}
\expandafter\def\csname res@corel_z-64.vs.A.5.a\endcsname{0.40}
\expandafter\def\csname res@corel_z-64.vs.control.10\endcsname{+0.080 $\pm$ 0.011}
\expandafter\def\csname res@corel_z-64.vs.control.10.a\endcsname{0.08}
\expandafter\def\csname res@corel_z-64.vs.control.2\endcsname{+0.128 $\pm$ 0.017}
\expandafter\def\csname res@corel_z-64.vs.control.2.a\endcsname{0.13}
\expandafter\def\csname res@corel_z-64.vs.control.5\endcsname{+0.100 $\pm$ 0.012}
\expandafter\def\csname res@corel_z-64.vs.control.5.a\endcsname{0.10}
\expandafter\def\csname res@corel_z-64.vs.iem.2\endcsname{+0.353 $\pm$ 0.021}
\expandafter\def\csname res@corel_z-64.vs.iem.2.a\endcsname{0.35}
\expandafter\def\csname res@corel_z-64.vs.iem.5\endcsname{+0.188 $\pm$ 0.025}
\expandafter\def\csname res@corel_z-64.vs.iem.5.a\endcsname{0.19}
\expandafter\def\csname res@corel_z-64.vs.mass.10\endcsname{+0.024 $\pm$ 0.009}
\expandafter\def\csname res@corel_z-64.vs.mass.10.a\endcsname{0.02}
\expandafter\def\csname res@corel_z-64.vs.mass.2\endcsname{+0.047 $\pm$ 0.011}
\expandafter\def\csname res@corel_z-64.vs.mass.2.a\endcsname{0.05}
\expandafter\def\csname res@corel_z-64.vs.mass.5\endcsname{+0.024 $\pm$ 0.008}
\expandafter\def\csname res@corel_z-64.vs.mass.5.a\endcsname{0.02}
\expandafter\def\csname res@corel_z-64.vs.noclose.10\endcsname{+0.003 $\pm$ 0.000}
\expandafter\def\csname res@corel_z-64.vs.noclose.10.a\endcsname{0.00}
\expandafter\def\csname res@corel_z-64.vs.noclose.2\endcsname{+0.005 $\pm$ 0.001}
\expandafter\def\csname res@corel_z-64.vs.noclose.2.a\endcsname{0.00}
\expandafter\def\csname res@corel_z-64.vs.noclose.5\endcsname{+0.002 $\pm$ 0.001}
\expandafter\def\csname res@corel_z-64.vs.noclose.5.a\endcsname{0.00}
\expandafter\def\csname res@corel_z-64.vs.norev.10\endcsname{+0.025 $\pm$ 0.018}
\expandafter\def\csname res@corel_z-64.vs.norev.10.a\endcsname{0.03}
\expandafter\def\csname res@corel_z-64.vs.norev.2\endcsname{+0.107 $\pm$ 0.021}
\expandafter\def\csname res@corel_z-64.vs.norev.2.a\endcsname{0.11}
\expandafter\def\csname res@corel_z-64.vs.norev.5\endcsname{+0.059 $\pm$ 0.014}
\expandafter\def\csname res@corel_z-64.vs.norev.5.a\endcsname{0.06}
\expandafter\def\csname res@corel_z-64.vs.oem.10\endcsname{+0.107 $\pm$ 0.011}
\expandafter\def\csname res@corel_z-64.vs.oem.10.a\endcsname{0.11}
\expandafter\def\csname res@corel_z-64.vs.oem.2\endcsname{+0.174 $\pm$ 0.010}
\expandafter\def\csname res@corel_z-64.vs.oem.2.a\endcsname{0.17}
\expandafter\def\csname res@corel_z-64.vs.oem.5\endcsname{+0.127 $\pm$ 0.012}
\expandafter\def\csname res@corel_z-64.vs.oem.5.a\endcsname{0.13}
\expandafter\def\csname res@corel_z-64.vs.oem_pub.10\endcsname{+0.157 $\pm$ 0.013}
\expandafter\def\csname res@corel_z-64.vs.oem_pub.10.a\endcsname{0.16}
\expandafter\def\csname res@corel_z-64.vs.oem_pub.2\endcsname{+0.298 $\pm$ 0.020}
\expandafter\def\csname res@corel_z-64.vs.oem_pub.2.a\endcsname{0.30}
\expandafter\def\csname res@corel_z-64.vs.oem_pub.5\endcsname{+0.207 $\pm$ 0.019}
\expandafter\def\csname res@corel_z-64.vs.oem_pub.5.a\endcsname{0.21}
\expandafter\def\csname res@covtype_z-256.empass\endcsname{59}
\expandafter\def\csname res@covtype_z-256.empasspp\endcsname{60}
\expandafter\def\csname res@covtype_z-256.endpass\endcsname{201}
\expandafter\def\csname res@covtype_z-256.gap1\endcsname{-12.8 $\pm$ 0.6}
\expandafter\def\csname res@covtype_z-256.gap10\endcsname{+0.543 $\pm$ 0.057}
\expandafter\def\csname res@covtype_z-256.gap15\endcsname{+0.564 $\pm$ 0.058}
\expandafter\def\csname res@covtype_z-256.gap2\endcsname{+0.544 $\pm$ 0.064}
\expandafter\def\csname res@covtype_z-256.gap20\endcsname{+0.576 $\pm$ 0.060}
\expandafter\def\csname res@covtype_z-256.gap3\endcsname{+0.561 $\pm$ 0.054}
\expandafter\def\csname res@covtype_z-256.gap5\endcsname{+0.577 $\pm$ 0.059}
\expandafter\def\csname res@covtype_z-256.gappp10\endcsname{+0.091 $\pm$ 0.008}
\expandafter\def\csname res@covtype_z-256.gappp2\endcsname{+0.092 $\pm$ 0.022}
\expandafter\def\csname res@covtype_z-256.gappp5\endcsname{+0.125 $\pm$ 0.012}
\expandafter\def\csname res@covtype_z-256.ppgain\endcsname{+0.452 $\pm$ 0.057}
\expandafter\def\csname res@covtype_z-256.ppgain.a\endcsname{0.45}
\expandafter\def\csname res@covtype_z-256.reach\endcsname{2}
\expandafter\def\csname res@covtype_z-256.reachci\endcsname{2}
\expandafter\def\csname res@covtype_z-256.reachend\endcsname{2}
\expandafter\def\csname res@covtype_z-256.reachpp\endcsname{2}
\expandafter\def\csname res@covtype_z-256.reachppci\endcsname{2}
\expandafter\def\csname res@covtype_z-256.reachtrain\endcsname{2}
\expandafter\def\csname res@covtype_z-256.saving\endcsname{30}
\expandafter\def\csname res@covtype_z-256.seeds\endcsname{10}
\expandafter\def\csname res@covtype_z-256.te.gap10\endcsname{+0.559 $\pm$ 0.057}
\expandafter\def\csname res@covtype_z-256.te.gap2\endcsname{+0.548 $\pm$ 0.067}
\expandafter\def\csname res@covtype_z-256.te.gap5\endcsname{+0.588 $\pm$ 0.057}
\expandafter\def\csname res@covtype_z-256.te.reach\endcsname{2}
\expandafter\def\csname res@covtype_z-256.te.reachci\endcsname{2}
\expandafter\def\csname res@covtype_z-256.vs.A.2\endcsname{+2.63 $\pm$ 0.09}
\expandafter\def\csname res@covtype_z-256.vs.A.2.a\endcsname{2.6}
\expandafter\def\csname res@covtype_z-256.vs.A.5\endcsname{+1.11 $\pm$ 0.06}
\expandafter\def\csname res@covtype_z-256.vs.A.5.a\endcsname{1.1}
\expandafter\def\csname res@covtype_z-256.vs.control.10\endcsname{+0.549 $\pm$ 0.042}
\expandafter\def\csname res@covtype_z-256.vs.control.10.a\endcsname{0.55}
\expandafter\def\csname res@covtype_z-256.vs.control.2\endcsname{+1.08 $\pm$ 0.04}
\expandafter\def\csname res@covtype_z-256.vs.control.2.a\endcsname{1.1}
\expandafter\def\csname res@covtype_z-256.vs.control.5\endcsname{+0.672 $\pm$ 0.037}
\expandafter\def\csname res@covtype_z-256.vs.control.5.a\endcsname{0.67}
\expandafter\def\csname res@covtype_z-256.vs.iem.2\endcsname{+2.39 $\pm$ 0.06}
\expandafter\def\csname res@covtype_z-256.vs.iem.2.a\endcsname{2.4}
\expandafter\def\csname res@covtype_z-256.vs.iem.5\endcsname{+1.37 $\pm$ 0.05}
\expandafter\def\csname res@covtype_z-256.vs.iem.5.a\endcsname{1.4}
\expandafter\def\csname res@covtype_z-256.vs.mass.10\endcsname{+0.751 $\pm$ 0.054}
\expandafter\def\csname res@covtype_z-256.vs.mass.10.a\endcsname{0.75}
\expandafter\def\csname res@covtype_z-256.vs.mass.2\endcsname{+135.9 $\pm$ 135.0}
\expandafter\def\csname res@covtype_z-256.vs.mass.2.a\endcsname{136}
\expandafter\def\csname res@covtype_z-256.vs.mass.5\endcsname{+0.742 $\pm$ 0.072}
\expandafter\def\csname res@covtype_z-256.vs.mass.5.a\endcsname{0.74}
\expandafter\def\csname res@covtype_z-256.vs.noclose.10\endcsname{-0.002 $\pm$ 0.002}
\expandafter\def\csname res@covtype_z-256.vs.noclose.10.a\endcsname{0.00}
\expandafter\def\csname res@covtype_z-256.vs.noclose.2\endcsname{-0.027 $\pm$ 0.009}
\expandafter\def\csname res@covtype_z-256.vs.noclose.2.a\endcsname{0.03}
\expandafter\def\csname res@covtype_z-256.vs.noclose.5\endcsname{-0.006 $\pm$ 0.003}
\expandafter\def\csname res@covtype_z-256.vs.noclose.5.a\endcsname{0.01}
\expandafter\def\csname res@covtype_z-256.vs.norev.10\endcsname{+1.88 $\pm$ 0.13}
\expandafter\def\csname res@covtype_z-256.vs.norev.10.a\endcsname{1.9}
\expandafter\def\csname res@covtype_z-256.vs.norev.2\endcsname{+3.23 $\pm$ 0.25}
\expandafter\def\csname res@covtype_z-256.vs.norev.2.a\endcsname{3.2}
\expandafter\def\csname res@covtype_z-256.vs.norev.5\endcsname{+1.99 $\pm$ 0.11}
\expandafter\def\csname res@covtype_z-256.vs.norev.5.a\endcsname{2.0}
\expandafter\def\csname res@covtype_z-256.vs.oem.10\endcsname{+4.11 $\pm$ 0.24}
\expandafter\def\csname res@covtype_z-256.vs.oem.10.a\endcsname{4.1}
\expandafter\def\csname res@covtype_z-256.vs.oem.2\endcsname{+6.33 $\pm$ 0.36}
\expandafter\def\csname res@covtype_z-256.vs.oem.2.a\endcsname{6.3}
\expandafter\def\csname res@covtype_z-256.vs.oem.5\endcsname{+4.55 $\pm$ 0.29}
\expandafter\def\csname res@covtype_z-256.vs.oem.5.a\endcsname{4.6}
\expandafter\def\csname res@covtype_z-256.vs.oem_pub.10\endcsname{+5.68 $\pm$ 0.64}
\expandafter\def\csname res@covtype_z-256.vs.oem_pub.10.a\endcsname{5.7}
\expandafter\def\csname res@covtype_z-256.vs.oem_pub.2\endcsname{+12.7 $\pm$ 0.6}
\expandafter\def\csname res@covtype_z-256.vs.oem_pub.2.a\endcsname{13}
\expandafter\def\csname res@covtype_z-256.vs.oem_pub.5\endcsname{+7.73 $\pm$ 0.64}
\expandafter\def\csname res@covtype_z-256.vs.oem_pub.5.a\endcsname{7.7}
\expandafter\def\csname res@deep950k-1024.empass\endcsname{94}
\expandafter\def\csname res@deep950k-1024.empasspp\endcsname{93}
\expandafter\def\csname res@deep950k-1024.endpass\endcsname{310}
\expandafter\def\csname res@deep950k-1024.gap1\endcsname{-0.497 $\pm$ 0.011}
\expandafter\def\csname res@deep950k-1024.gap10\endcsname{+0.214 $\pm$ 0.010}
\expandafter\def\csname res@deep950k-1024.gap15\endcsname{+0.255 $\pm$ 0.010}
\expandafter\def\csname res@deep950k-1024.gap2\endcsname{+0.095 $\pm$ 0.011}
\expandafter\def\csname res@deep950k-1024.gap20\endcsname{+0.273 $\pm$ 0.010}
\expandafter\def\csname res@deep950k-1024.gap3\endcsname{+0.187 $\pm$ 0.009}
\expandafter\def\csname res@deep950k-1024.gap5\endcsname{+0.218 $\pm$ 0.012}
\expandafter\def\csname res@deep950k-1024.gappp10\endcsname{+0.191 $\pm$ 0.014}
\expandafter\def\csname res@deep950k-1024.gappp2\endcsname{+0.072 $\pm$ 0.012}
\expandafter\def\csname res@deep950k-1024.gappp5\endcsname{+0.195 $\pm$ 0.012}
\expandafter\def\csname res@deep950k-1024.ppgain\endcsname{+0.023 $\pm$ 0.011}
\expandafter\def\csname res@deep950k-1024.ppgain.a\endcsname{0.02}
\expandafter\def\csname res@deep950k-1024.reach\endcsname{2}
\expandafter\def\csname res@deep950k-1024.reachci\endcsname{2}
\expandafter\def\csname res@deep950k-1024.reachend\endcsname{2}
\expandafter\def\csname res@deep950k-1024.reachpp\endcsname{2}
\expandafter\def\csname res@deep950k-1024.reachppci\endcsname{2}
\expandafter\def\csname res@deep950k-1024.reachtrain\endcsname{2}
\expandafter\def\csname res@deep950k-1024.saving\endcsname{46}
\expandafter\def\csname res@deep950k-1024.seeds\endcsname{10}
\expandafter\def\csname res@deep950k-1024.vs.A.2\endcsname{+0.692 $\pm$ 0.010}
\expandafter\def\csname res@deep950k-1024.vs.A.2.a\endcsname{0.69}
\expandafter\def\csname res@deep950k-1024.vs.A.5\endcsname{+0.540 $\pm$ 0.012}
\expandafter\def\csname res@deep950k-1024.vs.A.5.a\endcsname{0.54}
\expandafter\def\csname res@deep950k-1024.vs.control.10\endcsname{+0.233 $\pm$ 0.023}
\expandafter\def\csname res@deep950k-1024.vs.control.10.a\endcsname{0.23}
\expandafter\def\csname res@deep950k-1024.vs.control.2\endcsname{+0.340 $\pm$ 0.026}
\expandafter\def\csname res@deep950k-1024.vs.control.2.a\endcsname{0.34}
\expandafter\def\csname res@deep950k-1024.vs.control.5\endcsname{+0.291 $\pm$ 0.021}
\expandafter\def\csname res@deep950k-1024.vs.control.5.a\endcsname{0.29}
\expandafter\def\csname res@deep950k-1024.vs.iem.2\endcsname{+1.11 $\pm$ 0.03}
\expandafter\def\csname res@deep950k-1024.vs.iem.2.a\endcsname{1.1}
\expandafter\def\csname res@deep950k-1024.vs.iem.5\endcsname{+0.753 $\pm$ 0.016}
\expandafter\def\csname res@deep950k-1024.vs.iem.5.a\endcsname{0.75}
\expandafter\def\csname res@deep950k-1024.vs.mass.10\endcsname{+0.264 $\pm$ 0.013}
\expandafter\def\csname res@deep950k-1024.vs.mass.10.a\endcsname{0.26}
\expandafter\def\csname res@deep950k-1024.vs.mass.2\endcsname{+0.296 $\pm$ 0.009}
\expandafter\def\csname res@deep950k-1024.vs.mass.2.a\endcsname{0.30}
\expandafter\def\csname res@deep950k-1024.vs.mass.5\endcsname{+0.263 $\pm$ 0.009}
\expandafter\def\csname res@deep950k-1024.vs.mass.5.a\endcsname{0.26}
\expandafter\def\csname res@deep950k-1024.vs.noclose.10\endcsname{+0.001 $\pm$ 0.001}
\expandafter\def\csname res@deep950k-1024.vs.noclose.10.a\endcsname{0.00}
\expandafter\def\csname res@deep950k-1024.vs.noclose.2\endcsname{-0.001 $\pm$ 0.002}
\expandafter\def\csname res@deep950k-1024.vs.noclose.2.a\endcsname{0.00}
\expandafter\def\csname res@deep950k-1024.vs.noclose.5\endcsname{+0.000 $\pm$ 0.002}
\expandafter\def\csname res@deep950k-1024.vs.noclose.5.a\endcsname{0.00}
\expandafter\def\csname res@deep950k-1024.vs.norev.10\endcsname{+0.303 $\pm$ 0.024}
\expandafter\def\csname res@deep950k-1024.vs.norev.10.a\endcsname{0.30}
\expandafter\def\csname res@deep950k-1024.vs.norev.2\endcsname{+0.874 $\pm$ 0.021}
\expandafter\def\csname res@deep950k-1024.vs.norev.2.a\endcsname{0.87}
\expandafter\def\csname res@deep950k-1024.vs.norev.5\endcsname{+0.595 $\pm$ 0.028}
\expandafter\def\csname res@deep950k-1024.vs.norev.5.a\endcsname{0.60}
\expandafter\def\csname res@deep950k-1024.vs.oem.10\endcsname{+0.593 $\pm$ 0.009}
\expandafter\def\csname res@deep950k-1024.vs.oem.10.a\endcsname{0.59}
\expandafter\def\csname res@deep950k-1024.vs.oem.2\endcsname{+0.767 $\pm$ 0.013}
\expandafter\def\csname res@deep950k-1024.vs.oem.2.a\endcsname{0.77}
\expandafter\def\csname res@deep950k-1024.vs.oem.5\endcsname{+0.693 $\pm$ 0.015}
\expandafter\def\csname res@deep950k-1024.vs.oem.5.a\endcsname{0.69}
\expandafter\def\csname res@deep950k-1024.vs.oem_pub.10\endcsname{+0.628 $\pm$ 0.013}
\expandafter\def\csname res@deep950k-1024.vs.oem_pub.10.a\endcsname{0.63}
\expandafter\def\csname res@deep950k-1024.vs.oem_pub.2\endcsname{+1.02 $\pm$ 0.04}
\expandafter\def\csname res@deep950k-1024.vs.oem_pub.2.a\endcsname{1.0}
\expandafter\def\csname res@deep950k-1024.vs.oem_pub.5\endcsname{+0.784 $\pm$ 0.022}
\expandafter\def\csname res@deep950k-1024.vs.oem_pub.5.a\endcsname{0.78}
\expandafter\def\csname res@deep950k-256.empass\endcsname{84}
\expandafter\def\csname res@deep950k-256.empasspp\endcsname{88}
\expandafter\def\csname res@deep950k-256.endpass\endcsname{310}
\expandafter\def\csname res@deep950k-256.gap1\endcsname{-0.359 $\pm$ 0.018}
\expandafter\def\csname res@deep950k-256.gap10\endcsname{+0.127 $\pm$ 0.009}
\expandafter\def\csname res@deep950k-256.gap15\endcsname{+0.119 $\pm$ 0.010}
\expandafter\def\csname res@deep950k-256.gap2\endcsname{+0.083 $\pm$ 0.007}
\expandafter\def\csname res@deep950k-256.gap20\endcsname{+0.136 $\pm$ 0.009}
\expandafter\def\csname res@deep950k-256.gap3\endcsname{+0.083 $\pm$ 0.012}
\expandafter\def\csname res@deep950k-256.gap5\endcsname{+0.075 $\pm$ 0.009}
\expandafter\def\csname res@deep950k-256.gappp10\endcsname{+0.081 $\pm$ 0.011}
\expandafter\def\csname res@deep950k-256.gappp2\endcsname{+0.038 $\pm$ 0.010}
\expandafter\def\csname res@deep950k-256.gappp5\endcsname{+0.029 $\pm$ 0.010}
\expandafter\def\csname res@deep950k-256.ppgain\endcsname{+0.045 $\pm$ 0.010}
\expandafter\def\csname res@deep950k-256.ppgain.a\endcsname{0.05}
\expandafter\def\csname res@deep950k-256.reach\endcsname{2}
\expandafter\def\csname res@deep950k-256.reachci\endcsname{2}
\expandafter\def\csname res@deep950k-256.reachend\endcsname{2}
\expandafter\def\csname res@deep950k-256.reachpp\endcsname{2}
\expandafter\def\csname res@deep950k-256.reachppci\endcsname{2}
\expandafter\def\csname res@deep950k-256.reachtrain\endcsname{2}
\expandafter\def\csname res@deep950k-256.saving\endcsname{42}
\expandafter\def\csname res@deep950k-256.seeds\endcsname{10}
\expandafter\def\csname res@deep950k-256.vs.A.2\endcsname{+0.609 $\pm$ 0.016}
\expandafter\def\csname res@deep950k-256.vs.A.2.a\endcsname{0.61}
\expandafter\def\csname res@deep950k-256.vs.A.5\endcsname{+0.319 $\pm$ 0.015}
\expandafter\def\csname res@deep950k-256.vs.A.5.a\endcsname{0.32}
\expandafter\def\csname res@deep950k-256.vs.control.10\endcsname{+0.206 $\pm$ 0.018}
\expandafter\def\csname res@deep950k-256.vs.control.10.a\endcsname{0.21}
\expandafter\def\csname res@deep950k-256.vs.control.2\endcsname{+0.398 $\pm$ 0.028}
\expandafter\def\csname res@deep950k-256.vs.control.2.a\endcsname{0.40}
\expandafter\def\csname res@deep950k-256.vs.control.5\endcsname{+0.230 $\pm$ 0.018}
\expandafter\def\csname res@deep950k-256.vs.control.5.a\endcsname{0.23}
\expandafter\def\csname res@deep950k-256.vs.iem.2\endcsname{+1.20 $\pm$ 0.05}
\expandafter\def\csname res@deep950k-256.vs.iem.2.a\endcsname{1.2}
\expandafter\def\csname res@deep950k-256.vs.iem.5\endcsname{+0.668 $\pm$ 0.055}
\expandafter\def\csname res@deep950k-256.vs.iem.5.a\endcsname{0.67}
\expandafter\def\csname res@deep950k-256.vs.mass.10\endcsname{+0.121 $\pm$ 0.011}
\expandafter\def\csname res@deep950k-256.vs.mass.10.a\endcsname{0.12}
\expandafter\def\csname res@deep950k-256.vs.mass.2\endcsname{+0.154 $\pm$ 0.010}
\expandafter\def\csname res@deep950k-256.vs.mass.2.a\endcsname{0.15}
\expandafter\def\csname res@deep950k-256.vs.mass.5\endcsname{+0.149 $\pm$ 0.009}
\expandafter\def\csname res@deep950k-256.vs.mass.5.a\endcsname{0.15}
\expandafter\def\csname res@deep950k-256.vs.noclose.10\endcsname{+0.002 $\pm$ 0.000}
\expandafter\def\csname res@deep950k-256.vs.noclose.10.a\endcsname{0.00}
\expandafter\def\csname res@deep950k-256.vs.noclose.2\endcsname{+0.004 $\pm$ 0.005}
\expandafter\def\csname res@deep950k-256.vs.noclose.2.a\endcsname{0.00}
\expandafter\def\csname res@deep950k-256.vs.noclose.5\endcsname{-0.001 $\pm$ 0.003}
\expandafter\def\csname res@deep950k-256.vs.noclose.5.a\endcsname{0.00}
\expandafter\def\csname res@deep950k-256.vs.norev.10\endcsname{+0.086 $\pm$ 0.007}
\expandafter\def\csname res@deep950k-256.vs.norev.10.a\endcsname{0.09}
\expandafter\def\csname res@deep950k-256.vs.norev.2\endcsname{+0.220 $\pm$ 0.032}
\expandafter\def\csname res@deep950k-256.vs.norev.2.a\endcsname{0.22}
\expandafter\def\csname res@deep950k-256.vs.norev.5\endcsname{+0.138 $\pm$ 0.017}
\expandafter\def\csname res@deep950k-256.vs.norev.5.a\endcsname{0.14}
\expandafter\def\csname res@deep950k-256.vs.oem.10\endcsname{+0.352 $\pm$ 0.015}
\expandafter\def\csname res@deep950k-256.vs.oem.10.a\endcsname{0.35}
\expandafter\def\csname res@deep950k-256.vs.oem.2\endcsname{+0.663 $\pm$ 0.043}
\expandafter\def\csname res@deep950k-256.vs.oem.2.a\endcsname{0.66}
\expandafter\def\csname res@deep950k-256.vs.oem.5\endcsname{+0.408 $\pm$ 0.020}
\expandafter\def\csname res@deep950k-256.vs.oem.5.a\endcsname{0.41}
\expandafter\def\csname res@deep950k-256.vs.oem_pub.10\endcsname{+0.600 $\pm$ 0.049}
\expandafter\def\csname res@deep950k-256.vs.oem_pub.10.a\endcsname{0.60}
\expandafter\def\csname res@deep950k-256.vs.oem_pub.2\endcsname{+1.18 $\pm$ 0.05}
\expandafter\def\csname res@deep950k-256.vs.oem_pub.2.a\endcsname{1.2}
\expandafter\def\csname res@deep950k-256.vs.oem_pub.5\endcsname{+0.766 $\pm$ 0.059}
\expandafter\def\csname res@deep950k-256.vs.oem_pub.5.a\endcsname{0.77}
\expandafter\def\csname res@deep950k-4096.empass\endcsname{110}
\expandafter\def\csname res@deep950k-4096.endpass\endcsname{110}
\expandafter\def\csname res@deep950k-4096.gap10\endcsname{+0.226 $\pm$ 0.011}
\expandafter\def\csname res@deep950k-4096.gap2\endcsname{-0.390 $\pm$ 0.031}
\expandafter\def\csname res@deep950k-4096.gap5\endcsname{+0.115 $\pm$ 0.014}
\expandafter\def\csname res@deep950k-4096.reach\endcsname{5}
\expandafter\def\csname res@deep950k-4096.reachci\endcsname{5}
\expandafter\def\csname res@deep950k-4096.reachend\endcsname{5}
\expandafter\def\csname res@deep950k-4096.reachtrain\endcsname{5}
\expandafter\def\csname res@deep950k-4096.saving\endcsname{22}
\expandafter\def\csname res@deep950k-4096.seeds\endcsname{3}
\expandafter\def\csname res@deep950k-4096.vs.A.2\endcsname{+0.257 $\pm$ 0.018}
\expandafter\def\csname res@deep950k-4096.vs.A.2.a\endcsname{0.26}
\expandafter\def\csname res@deep950k-4096.vs.A.5\endcsname{+0.441 $\pm$ 0.015}
\expandafter\def\csname res@deep950k-4096.vs.A.5.a\endcsname{0.44}
\expandafter\def\csname res@deep950k-4096.vs.mass.10\endcsname{+0.190 $\pm$ 0.014}
\expandafter\def\csname res@deep950k-4096.vs.mass.10.a\endcsname{0.19}
\expandafter\def\csname res@deep950k-4096.vs.mass.2\endcsname{-0.082 $\pm$ 0.029}
\expandafter\def\csname res@deep950k-4096.vs.mass.2.a\endcsname{0.08}
\expandafter\def\csname res@deep950k-4096.vs.mass.5\endcsname{+0.217 $\pm$ 0.005}
\expandafter\def\csname res@deep950k-4096.vs.mass.5.a\endcsname{0.22}
\expandafter\def\csname res@deep9950k-1024.empass\endcsname{87}
\expandafter\def\csname res@deep9950k-1024.empasspp\endcsname{87}
\expandafter\def\csname res@deep9950k-1024.endpass\endcsname{110}
\expandafter\def\csname res@deep9950k-1024.gap1\endcsname{-0.089 $\pm$ 0.021}
\expandafter\def\csname res@deep9950k-1024.gap10\endcsname{+0.226 $\pm$ 0.009}
\expandafter\def\csname res@deep9950k-1024.gap2\endcsname{+0.172 $\pm$ 0.011}
\expandafter\def\csname res@deep9950k-1024.gap3\endcsname{+0.227 $\pm$ 0.019}
\expandafter\def\csname res@deep9950k-1024.gap5\endcsname{+0.208 $\pm$ 0.011}
\expandafter\def\csname res@deep9950k-1024.gappp10\endcsname{+0.208 $\pm$ 0.013}
\expandafter\def\csname res@deep9950k-1024.gappp2\endcsname{+0.154 $\pm$ 0.010}
\expandafter\def\csname res@deep9950k-1024.gappp5\endcsname{+0.191 $\pm$ 0.009}
\expandafter\def\csname res@deep9950k-1024.ppgain\endcsname{+0.018 $\pm$ 0.020}
\expandafter\def\csname res@deep9950k-1024.ppgain.a\endcsname{0.02}
\expandafter\def\csname res@deep9950k-1024.reach\endcsname{2}
\expandafter\def\csname res@deep9950k-1024.reachci\endcsname{2}
\expandafter\def\csname res@deep9950k-1024.reachend\endcsname{2}
\expandafter\def\csname res@deep9950k-1024.reachpp\endcsname{2}
\expandafter\def\csname res@deep9950k-1024.reachppci\endcsname{2}
\expandafter\def\csname res@deep9950k-1024.reachtrain\endcsname{2}
\expandafter\def\csname res@deep9950k-1024.saving\endcsname{44}
\expandafter\def\csname res@deep9950k-1024.seeds\endcsname{3}
\expandafter\def\csname res@deep9950k-1024.vs.A.2\endcsname{+0.622 $\pm$ 0.011}
\expandafter\def\csname res@deep9950k-1024.vs.A.2.a\endcsname{0.62}
\expandafter\def\csname res@deep9950k-1024.vs.A.5\endcsname{+0.406 $\pm$ 0.006}
\expandafter\def\csname res@deep9950k-1024.vs.A.5.a\endcsname{0.41}
\expandafter\def\csname res@deep9950k-1024.vs.mass.10\endcsname{+0.268 $\pm$ 0.005}
\expandafter\def\csname res@deep9950k-1024.vs.mass.10.a\endcsname{0.27}
\expandafter\def\csname res@deep9950k-1024.vs.mass.2\endcsname{+0.241 $\pm$ 0.012}
\expandafter\def\csname res@deep9950k-1024.vs.mass.2.a\endcsname{0.24}
\expandafter\def\csname res@deep9950k-1024.vs.mass.5\endcsname{+0.252 $\pm$ 0.006}
\expandafter\def\csname res@deep9950k-1024.vs.mass.5.a\endcsname{0.25}
\expandafter\def\csname res@deep9950k-1024.vs.oem.10\endcsname{+0.428 $\pm$ 0.011}
\expandafter\def\csname res@deep9950k-1024.vs.oem.10.a\endcsname{0.43}
\expandafter\def\csname res@deep9950k-1024.vs.oem.2\endcsname{+0.690 $\pm$ 0.016}
\expandafter\def\csname res@deep9950k-1024.vs.oem.2.a\endcsname{0.69}
\expandafter\def\csname res@deep9950k-1024.vs.oem.5\endcsname{+0.510 $\pm$ 0.006}
\expandafter\def\csname res@deep9950k-1024.vs.oem.5.a\endcsname{0.51}
\expandafter\def\csname res@dev.crit.phrase\endcsname{10 of the 12}
\expandafter\def\csname res@dev.crit.same\endcsname{10}
\expandafter\def\csname res@dev.empass.max\endcsname{110}
\expandafter\def\csname res@dev.empass.min\endcsname{28}
\expandafter\def\csname res@dev.ncells\endcsname{12}
\expandafter\def\csname res@dev.ndatasets\endcsname{10}
\expandafter\def\csname res@dev.reach.max\endcsname{20}
\expandafter\def\csname res@dev.reach.min\endcsname{1}
\expandafter\def\csname res@dev.reach.nfail\endcsname{0}
\expandafter\def\csname res@dev.reachci.max\endcsname{20}
\expandafter\def\csname res@dev.reachci.min\endcsname{1}
\expandafter\def\csname res@dev.reachci.nfail\endcsname{1}
\expandafter\def\csname res@dev.reachend.n\endcsname{8}
\expandafter\def\csname res@dev.reachend.phrase\endcsname{8 of the 11}
\expandafter\def\csname res@dev.reachpp.max\endcsname{15}
\expandafter\def\csname res@dev.reachpp.n\endcsname{11}
\expandafter\def\csname res@dev.reachpp.n2\endcsname{4}
\expandafter\def\csname res@dev.reachpp.phrase\endcsname{4 of the 11}
\expandafter\def\csname res@dev.saving.max\endcsname{30}
\expandafter\def\csname res@dev.saving.min\endcsname{5}
\expandafter\def\csname res@dev.savingci.min\endcsname{5.5}
\expandafter\def\csname res@dev.vs.A.2.amax\endcsname{110}
\expandafter\def\csname res@dev.vs.A.2.amin\endcsname{0.22}
\expandafter\def\csname res@dev.vs.A.2.max\endcsname{+110.4}
\expandafter\def\csname res@dev.vs.A.2.min\endcsname{+0.222}
\expandafter\def\csname res@dev.vs.A.2.n\endcsname{12}
\expandafter\def\csname res@dev.vs.A.2.neg\endcsname{0}
\expandafter\def\csname res@dev.vs.A.2.negphrase\endcsname{none of the 12}
\expandafter\def\csname res@dev.vs.A.2.pos\endcsname{12}
\expandafter\def\csname res@dev.vs.A.2.posphrase\endcsname{all 12}
\expandafter\def\csname res@dev.vs.A.5.amax\endcsname{35}
\expandafter\def\csname res@dev.vs.A.5.amin\endcsname{0.10}
\expandafter\def\csname res@dev.vs.A.5.max\endcsname{+34.8}
\expandafter\def\csname res@dev.vs.A.5.min\endcsname{+0.104}
\expandafter\def\csname res@dev.vs.A.5.n\endcsname{12}
\expandafter\def\csname res@dev.vs.A.5.neg\endcsname{0}
\expandafter\def\csname res@dev.vs.A.5.negphrase\endcsname{none of the 12}
\expandafter\def\csname res@dev.vs.A.5.pos\endcsname{12}
\expandafter\def\csname res@dev.vs.A.5.posphrase\endcsname{all 12}
\expandafter\def\csname res@dev.vs.B.amax\endcsname{9.2}
\expandafter\def\csname res@dev.vs.B.amin\endcsname{0.08}
\expandafter\def\csname res@dev.vs.B.max\endcsname{+9.19}
\expandafter\def\csname res@dev.vs.B.min\endcsname{+0.075}
\expandafter\def\csname res@dev.vs.B.n\endcsname{11}
\expandafter\def\csname res@dev.vs.B.pos\endcsname{10}
\expandafter\def\csname res@dev.vs.B.posphrase\endcsname{10 of the 11}
\expandafter\def\csname res@dev.vs.control.10.amax\endcsname{4.9}
\expandafter\def\csname res@dev.vs.control.10.amin\endcsname{0.04}
\expandafter\def\csname res@dev.vs.control.10.max\endcsname{+4.93}
\expandafter\def\csname res@dev.vs.control.10.min\endcsname{+0.041}
\expandafter\def\csname res@dev.vs.control.10.n\endcsname{11}
\expandafter\def\csname res@dev.vs.control.10.neg\endcsname{0}
\expandafter\def\csname res@dev.vs.control.10.negphrase\endcsname{none of the 11}
\expandafter\def\csname res@dev.vs.control.10.pos\endcsname{11}
\expandafter\def\csname res@dev.vs.control.10.posphrase\endcsname{all 11}
\expandafter\def\csname res@dev.vs.control.2.amax\endcsname{12}
\expandafter\def\csname res@dev.vs.control.2.amin\endcsname{0.04}
\expandafter\def\csname res@dev.vs.control.2.max\endcsname{+11.5}
\expandafter\def\csname res@dev.vs.control.2.min\endcsname{+0.044}
\expandafter\def\csname res@dev.vs.control.2.n\endcsname{11}
\expandafter\def\csname res@dev.vs.control.2.neg\endcsname{0}
\expandafter\def\csname res@dev.vs.control.2.negphrase\endcsname{none of the 11}
\expandafter\def\csname res@dev.vs.control.2.pos\endcsname{11}
\expandafter\def\csname res@dev.vs.control.2.posphrase\endcsname{all 11}
\expandafter\def\csname res@dev.vs.control.5.amax\endcsname{1146}
\expandafter\def\csname res@dev.vs.control.5.amin\endcsname{0.04}
\expandafter\def\csname res@dev.vs.control.5.max\endcsname{+1146.5}
\expandafter\def\csname res@dev.vs.control.5.min\endcsname{+0.043}
\expandafter\def\csname res@dev.vs.control.5.n\endcsname{11}
\expandafter\def\csname res@dev.vs.control.5.neg\endcsname{0}
\expandafter\def\csname res@dev.vs.control.5.negphrase\endcsname{none of the 11}
\expandafter\def\csname res@dev.vs.control.5.pos\endcsname{10}
\expandafter\def\csname res@dev.vs.control.5.posphrase\endcsname{10 of the 11}
\expandafter\def\csname res@dev.vs.iem.2.amax\endcsname{25}
\expandafter\def\csname res@dev.vs.iem.2.amin\endcsname{0.20}
\expandafter\def\csname res@dev.vs.iem.2.max\endcsname{+25.4}
\expandafter\def\csname res@dev.vs.iem.2.min\endcsname{+0.204}
\expandafter\def\csname res@dev.vs.iem.2.n\endcsname{11}
\expandafter\def\csname res@dev.vs.iem.2.neg\endcsname{0}
\expandafter\def\csname res@dev.vs.iem.2.negphrase\endcsname{none of the 11}
\expandafter\def\csname res@dev.vs.iem.2.pos\endcsname{11}
\expandafter\def\csname res@dev.vs.iem.2.posphrase\endcsname{all 11}
\expandafter\def\csname res@dev.vs.iem.5.amax\endcsname{16}
\expandafter\def\csname res@dev.vs.iem.5.amin\endcsname{0.13}
\expandafter\def\csname res@dev.vs.iem.5.max\endcsname{+15.7}
\expandafter\def\csname res@dev.vs.iem.5.min\endcsname{+0.128}
\expandafter\def\csname res@dev.vs.iem.5.n\endcsname{11}
\expandafter\def\csname res@dev.vs.iem.5.neg\endcsname{0}
\expandafter\def\csname res@dev.vs.iem.5.negphrase\endcsname{none of the 11}
\expandafter\def\csname res@dev.vs.iem.5.pos\endcsname{11}
\expandafter\def\csname res@dev.vs.iem.5.posphrase\endcsname{all 11}
\expandafter\def\csname res@dev.vs.mass.10.amax\endcsname{4.7}
\expandafter\def\csname res@dev.vs.mass.10.amin\endcsname{0.07}
\expandafter\def\csname res@dev.vs.mass.10.max\endcsname{+4.70}
\expandafter\def\csname res@dev.vs.mass.10.min\endcsname{-0.068}
\expandafter\def\csname res@dev.vs.mass.10.n\endcsname{12}
\expandafter\def\csname res@dev.vs.mass.10.neg\endcsname{0}
\expandafter\def\csname res@dev.vs.mass.10.negphrase\endcsname{none of the 12}
\expandafter\def\csname res@dev.vs.mass.10.pos\endcsname{8}
\expandafter\def\csname res@dev.vs.mass.10.posphrase\endcsname{8 of the 12}
\expandafter\def\csname res@dev.vs.mass.2.amax\endcsname{136}
\expandafter\def\csname res@dev.vs.mass.2.amin\endcsname{0.00}
\expandafter\def\csname res@dev.vs.mass.2.max\endcsname{+135.9}
\expandafter\def\csname res@dev.vs.mass.2.min\endcsname{-0.004}
\expandafter\def\csname res@dev.vs.mass.2.n\endcsname{12}
\expandafter\def\csname res@dev.vs.mass.2.neg\endcsname{0}
\expandafter\def\csname res@dev.vs.mass.2.negphrase\endcsname{none of the 12}
\expandafter\def\csname res@dev.vs.mass.2.pos\endcsname{9}
\expandafter\def\csname res@dev.vs.mass.2.posphrase\endcsname{9 of the 12}
\expandafter\def\csname res@dev.vs.mass.5.amax\endcsname{4.3}
\expandafter\def\csname res@dev.vs.mass.5.amin\endcsname{0.05}
\expandafter\def\csname res@dev.vs.mass.5.max\endcsname{+4.33}
\expandafter\def\csname res@dev.vs.mass.5.min\endcsname{-0.051}
\expandafter\def\csname res@dev.vs.mass.5.n\endcsname{12}
\expandafter\def\csname res@dev.vs.mass.5.neg\endcsname{0}
\expandafter\def\csname res@dev.vs.mass.5.negphrase\endcsname{none of the 12}
\expandafter\def\csname res@dev.vs.mass.5.pos\endcsname{9}
\expandafter\def\csname res@dev.vs.mass.5.posphrase\endcsname{9 of the 12}
\expandafter\def\csname res@dev.vs.noclose.10.amax\endcsname{0.03}
\expandafter\def\csname res@dev.vs.noclose.10.amin\endcsname{0.00}
\expandafter\def\csname res@dev.vs.noclose.10.max\endcsname{+0.031}
\expandafter\def\csname res@dev.vs.noclose.10.min\endcsname{-0.002}
\expandafter\def\csname res@dev.vs.noclose.10.n\endcsname{11}
\expandafter\def\csname res@dev.vs.noclose.10.neg\endcsname{0}
\expandafter\def\csname res@dev.vs.noclose.10.negphrase\endcsname{none of the 11}
\expandafter\def\csname res@dev.vs.noclose.10.pos\endcsname{5}
\expandafter\def\csname res@dev.vs.noclose.10.posphrase\endcsname{5 of the 11}
\expandafter\def\csname res@dev.vs.noclose.2.amax\endcsname{0.78}
\expandafter\def\csname res@dev.vs.noclose.2.amin\endcsname{0.16}
\expandafter\def\csname res@dev.vs.noclose.2.max\endcsname{+0.777}
\expandafter\def\csname res@dev.vs.noclose.2.min\endcsname{-0.157}
\expandafter\def\csname res@dev.vs.noclose.2.n\endcsname{11}
\expandafter\def\csname res@dev.vs.noclose.2.neg\endcsname{7}
\expandafter\def\csname res@dev.vs.noclose.2.negphrase\endcsname{7 of the 11}
\expandafter\def\csname res@dev.vs.noclose.2.pos\endcsname{2}
\expandafter\def\csname res@dev.vs.noclose.2.posphrase\endcsname{2 of the 11}
\expandafter\def\csname res@dev.vs.noclose.5.amax\endcsname{0.02}
\expandafter\def\csname res@dev.vs.noclose.5.amin\endcsname{0.02}
\expandafter\def\csname res@dev.vs.noclose.5.max\endcsname{+0.017}
\expandafter\def\csname res@dev.vs.noclose.5.min\endcsname{-0.022}
\expandafter\def\csname res@dev.vs.noclose.5.n\endcsname{11}
\expandafter\def\csname res@dev.vs.noclose.5.neg\endcsname{0}
\expandafter\def\csname res@dev.vs.noclose.5.negphrase\endcsname{none of the 11}
\expandafter\def\csname res@dev.vs.noclose.5.pos\endcsname{2}
\expandafter\def\csname res@dev.vs.noclose.5.posphrase\endcsname{2 of the 11}
\expandafter\def\csname res@dev.vs.norev.10.amax\endcsname{11}
\expandafter\def\csname res@dev.vs.norev.10.amin\endcsname{0.01}
\expandafter\def\csname res@dev.vs.norev.10.max\endcsname{+11.0}
\expandafter\def\csname res@dev.vs.norev.10.min\endcsname{+0.008}
\expandafter\def\csname res@dev.vs.norev.10.n\endcsname{11}
\expandafter\def\csname res@dev.vs.norev.10.neg\endcsname{0}
\expandafter\def\csname res@dev.vs.norev.10.negphrase\endcsname{none of the 11}
\expandafter\def\csname res@dev.vs.norev.10.pos\endcsname{9}
\expandafter\def\csname res@dev.vs.norev.10.posphrase\endcsname{9 of the 11}
\expandafter\def\csname res@dev.vs.norev.2.amax\endcsname{12}
\expandafter\def\csname res@dev.vs.norev.2.amin\endcsname{0.01}
\expandafter\def\csname res@dev.vs.norev.2.max\endcsname{+11.7}
\expandafter\def\csname res@dev.vs.norev.2.min\endcsname{+0.009}
\expandafter\def\csname res@dev.vs.norev.2.n\endcsname{11}
\expandafter\def\csname res@dev.vs.norev.2.neg\endcsname{0}
\expandafter\def\csname res@dev.vs.norev.2.negphrase\endcsname{none of the 11}
\expandafter\def\csname res@dev.vs.norev.2.pos\endcsname{10}
\expandafter\def\csname res@dev.vs.norev.2.posphrase\endcsname{10 of the 11}
\expandafter\def\csname res@dev.vs.norev.5.amax\endcsname{11}
\expandafter\def\csname res@dev.vs.norev.5.amin\endcsname{0.01}
\expandafter\def\csname res@dev.vs.norev.5.max\endcsname{+11.0}
\expandafter\def\csname res@dev.vs.norev.5.min\endcsname{+0.005}
\expandafter\def\csname res@dev.vs.norev.5.n\endcsname{11}
\expandafter\def\csname res@dev.vs.norev.5.neg\endcsname{0}
\expandafter\def\csname res@dev.vs.norev.5.negphrase\endcsname{none of the 11}
\expandafter\def\csname res@dev.vs.norev.5.pos\endcsname{10}
\expandafter\def\csname res@dev.vs.norev.5.posphrase\endcsname{10 of the 11}
\expandafter\def\csname res@dev.vs.oem.10.amax\endcsname{27}
\expandafter\def\csname res@dev.vs.oem.10.amin\endcsname{0.07}
\expandafter\def\csname res@dev.vs.oem.10.max\endcsname{+26.5}
\expandafter\def\csname res@dev.vs.oem.10.min\endcsname{+0.074}
\expandafter\def\csname res@dev.vs.oem.10.n\endcsname{11}
\expandafter\def\csname res@dev.vs.oem.10.neg\endcsname{0}
\expandafter\def\csname res@dev.vs.oem.10.negphrase\endcsname{none of the 11}
\expandafter\def\csname res@dev.vs.oem.10.pos\endcsname{11}
\expandafter\def\csname res@dev.vs.oem.10.posphrase\endcsname{all 11}
\expandafter\def\csname res@dev.vs.oem.2.amax\endcsname{41}
\expandafter\def\csname res@dev.vs.oem.2.amin\endcsname{0.10}
\expandafter\def\csname res@dev.vs.oem.2.max\endcsname{+41.4}
\expandafter\def\csname res@dev.vs.oem.2.min\endcsname{+0.102}
\expandafter\def\csname res@dev.vs.oem.2.n\endcsname{11}
\expandafter\def\csname res@dev.vs.oem.2.neg\endcsname{0}
\expandafter\def\csname res@dev.vs.oem.2.negphrase\endcsname{none of the 11}
\expandafter\def\csname res@dev.vs.oem.2.pos\endcsname{11}
\expandafter\def\csname res@dev.vs.oem.2.posphrase\endcsname{all 11}
\expandafter\def\csname res@dev.vs.oem.5.amax\endcsname{30}
\expandafter\def\csname res@dev.vs.oem.5.amin\endcsname{0.09}
\expandafter\def\csname res@dev.vs.oem.5.max\endcsname{+30.4}
\expandafter\def\csname res@dev.vs.oem.5.min\endcsname{+0.087}
\expandafter\def\csname res@dev.vs.oem.5.n\endcsname{11}
\expandafter\def\csname res@dev.vs.oem.5.neg\endcsname{0}
\expandafter\def\csname res@dev.vs.oem.5.negphrase\endcsname{none of the 11}
\expandafter\def\csname res@dev.vs.oem.5.pos\endcsname{11}
\expandafter\def\csname res@dev.vs.oem.5.posphrase\endcsname{all 11}
\expandafter\def\csname res@dev.vs.oem_pub.10.amax\endcsname{31}
\expandafter\def\csname res@dev.vs.oem_pub.10.amin\endcsname{0.12}
\expandafter\def\csname res@dev.vs.oem_pub.10.max\endcsname{+31.2}
\expandafter\def\csname res@dev.vs.oem_pub.10.min\endcsname{+0.122}
\expandafter\def\csname res@dev.vs.oem_pub.10.n\endcsname{11}
\expandafter\def\csname res@dev.vs.oem_pub.10.neg\endcsname{0}
\expandafter\def\csname res@dev.vs.oem_pub.10.negphrase\endcsname{none of the 11}
\expandafter\def\csname res@dev.vs.oem_pub.10.pos\endcsname{11}
\expandafter\def\csname res@dev.vs.oem_pub.10.posphrase\endcsname{all 11}
\expandafter\def\csname res@dev.vs.oem_pub.2.amax\endcsname{66}
\expandafter\def\csname res@dev.vs.oem_pub.2.amin\endcsname{0.18}
\expandafter\def\csname res@dev.vs.oem_pub.2.max\endcsname{+66.3}
\expandafter\def\csname res@dev.vs.oem_pub.2.min\endcsname{+0.180}
\expandafter\def\csname res@dev.vs.oem_pub.2.n\endcsname{11}
\expandafter\def\csname res@dev.vs.oem_pub.2.neg\endcsname{0}
\expandafter\def\csname res@dev.vs.oem_pub.2.negphrase\endcsname{none of the 11}
\expandafter\def\csname res@dev.vs.oem_pub.2.pos\endcsname{11}
\expandafter\def\csname res@dev.vs.oem_pub.2.posphrase\endcsname{all 11}
\expandafter\def\csname res@dev.vs.oem_pub.5.amax\endcsname{42}
\expandafter\def\csname res@dev.vs.oem_pub.5.amin\endcsname{0.15}
\expandafter\def\csname res@dev.vs.oem_pub.5.max\endcsname{+42.1}
\expandafter\def\csname res@dev.vs.oem_pub.5.min\endcsname{+0.149}
\expandafter\def\csname res@dev.vs.oem_pub.5.n\endcsname{11}
\expandafter\def\csname res@dev.vs.oem_pub.5.neg\endcsname{0}
\expandafter\def\csname res@dev.vs.oem_pub.5.negphrase\endcsname{none of the 11}
\expandafter\def\csname res@dev.vs.oem_pub.5.pos\endcsname{11}
\expandafter\def\csname res@dev.vs.oem_pub.5.posphrase\endcsname{all 11}
\expandafter\def\csname res@dev.vs.running.10.amax\endcsname{0.01}
\expandafter\def\csname res@dev.vs.running.10.amin\endcsname{0.01}
\expandafter\def\csname res@dev.vs.running.10.max\endcsname{+0.015}
\expandafter\def\csname res@dev.vs.running.10.min\endcsname{-0.012}
\expandafter\def\csname res@dev.vs.running.10.n\endcsname{12}
\expandafter\def\csname res@dev.vs.running.10.neg\endcsname{1}
\expandafter\def\csname res@dev.vs.running.10.negphrase\endcsname{1 of the 12}
\expandafter\def\csname res@dev.vs.running.10.pos\endcsname{5}
\expandafter\def\csname res@dev.vs.running.10.posphrase\endcsname{5 of the 12}
\expandafter\def\csname res@dev.vs.running.2.amax\endcsname{0.37}
\expandafter\def\csname res@dev.vs.running.2.amin\endcsname{0.22}
\expandafter\def\csname res@dev.vs.running.2.max\endcsname{+0.366}
\expandafter\def\csname res@dev.vs.running.2.min\endcsname{-0.224}
\expandafter\def\csname res@dev.vs.running.2.n\endcsname{12}
\expandafter\def\csname res@dev.vs.running.2.neg\endcsname{9}
\expandafter\def\csname res@dev.vs.running.2.negphrase\endcsname{9 of the 12}
\expandafter\def\csname res@dev.vs.running.2.pos\endcsname{2}
\expandafter\def\csname res@dev.vs.running.2.posphrase\endcsname{2 of the 12}
\expandafter\def\csname res@dev.vs.running.5.amax\endcsname{0.02}
\expandafter\def\csname res@dev.vs.running.5.amin\endcsname{0.02}
\expandafter\def\csname res@dev.vs.running.5.max\endcsname{+0.022}
\expandafter\def\csname res@dev.vs.running.5.min\endcsname{-0.022}
\expandafter\def\csname res@dev.vs.running.5.n\endcsname{12}
\expandafter\def\csname res@dev.vs.running.5.neg\endcsname{2}
\expandafter\def\csname res@dev.vs.running.5.negphrase\endcsname{2 of the 12}
\expandafter\def\csname res@dev.vs.running.5.pos\endcsname{5}
\expandafter\def\csname res@dev.vs.running.5.posphrase\endcsname{5 of the 12}
\expandafter\def\csname res@fresh.crit.phrase\endcsname{9 of the 10}
\expandafter\def\csname res@fresh.crit.same\endcsname{9}
\expandafter\def\csname res@fresh.empass.max\endcsname{110}
\expandafter\def\csname res@fresh.empass.min\endcsname{58}
\expandafter\def\csname res@fresh.ncells\endcsname{10}
\expandafter\def\csname res@fresh.ndatasets\endcsname{6}
\expandafter\def\csname res@fresh.reach.max\endcsname{5}
\expandafter\def\csname res@fresh.reach.min\endcsname{2}
\expandafter\def\csname res@fresh.reach.nfail\endcsname{0}
\expandafter\def\csname res@fresh.reachci.max\endcsname{10}
\expandafter\def\csname res@fresh.reachci.min\endcsname{2}
\expandafter\def\csname res@fresh.reachci.nfail\endcsname{0}
\expandafter\def\csname res@fresh.reachend.n\endcsname{8}
\expandafter\def\csname res@fresh.reachend.phrase\endcsname{all 8}
\expandafter\def\csname res@fresh.reachpp.max\endcsname{15}
\expandafter\def\csname res@fresh.reachpp.n\endcsname{9}
\expandafter\def\csname res@fresh.reachpp.n2\endcsname{7}
\expandafter\def\csname res@fresh.reachpp.phrase\endcsname{7 of the 9}
\expandafter\def\csname res@fresh.saving.max\endcsname{55}
\expandafter\def\csname res@fresh.saving.min\endcsname{14}
\expandafter\def\csname res@fresh.savingci.min\endcsname{8.5}
\expandafter\def\csname res@fresh.vs.A.2.amax\endcsname{71}
\expandafter\def\csname res@fresh.vs.A.2.amin\endcsname{0.17}
\expandafter\def\csname res@fresh.vs.A.2.max\endcsname{+71.2}
\expandafter\def\csname res@fresh.vs.A.2.min\endcsname{+0.170}
\expandafter\def\csname res@fresh.vs.A.2.n\endcsname{10}
\expandafter\def\csname res@fresh.vs.A.2.neg\endcsname{0}
\expandafter\def\csname res@fresh.vs.A.2.negphrase\endcsname{none of the 10}
\expandafter\def\csname res@fresh.vs.A.2.pos\endcsname{10}
\expandafter\def\csname res@fresh.vs.A.2.posphrase\endcsname{all 10}
\expandafter\def\csname res@fresh.vs.A.5.amax\endcsname{21}
\expandafter\def\csname res@fresh.vs.A.5.amin\endcsname{0.20}
\expandafter\def\csname res@fresh.vs.A.5.max\endcsname{+20.5}
\expandafter\def\csname res@fresh.vs.A.5.min\endcsname{+0.195}
\expandafter\def\csname res@fresh.vs.A.5.n\endcsname{10}
\expandafter\def\csname res@fresh.vs.A.5.neg\endcsname{0}
\expandafter\def\csname res@fresh.vs.A.5.negphrase\endcsname{none of the 10}
\expandafter\def\csname res@fresh.vs.A.5.pos\endcsname{10}
\expandafter\def\csname res@fresh.vs.A.5.posphrase\endcsname{all 10}
\expandafter\def\csname res@fresh.vs.control.10.amax\endcsname{1.7}
\expandafter\def\csname res@fresh.vs.control.10.amin\endcsname{0.52}
\expandafter\def\csname res@fresh.vs.control.10.max\endcsname{+1.66}
\expandafter\def\csname res@fresh.vs.control.10.min\endcsname{-0.515}
\expandafter\def\csname res@fresh.vs.control.10.n\endcsname{8}
\expandafter\def\csname res@fresh.vs.control.10.neg\endcsname{0}
\expandafter\def\csname res@fresh.vs.control.10.negphrase\endcsname{none of the 8}
\expandafter\def\csname res@fresh.vs.control.10.pos\endcsname{7}
\expandafter\def\csname res@fresh.vs.control.10.posphrase\endcsname{7 of the 8}
\expandafter\def\csname res@fresh.vs.control.2.amax\endcsname{5.0}
\expandafter\def\csname res@fresh.vs.control.2.amin\endcsname{0.18}
\expandafter\def\csname res@fresh.vs.control.2.max\endcsname{+5.01}
\expandafter\def\csname res@fresh.vs.control.2.min\endcsname{-0.179}
\expandafter\def\csname res@fresh.vs.control.2.n\endcsname{8}
\expandafter\def\csname res@fresh.vs.control.2.neg\endcsname{0}
\expandafter\def\csname res@fresh.vs.control.2.negphrase\endcsname{none of the 8}
\expandafter\def\csname res@fresh.vs.control.2.pos\endcsname{7}
\expandafter\def\csname res@fresh.vs.control.2.posphrase\endcsname{7 of the 8}
\expandafter\def\csname res@fresh.vs.control.5.amax\endcsname{3.0}
\expandafter\def\csname res@fresh.vs.control.5.amin\endcsname{0.10}
\expandafter\def\csname res@fresh.vs.control.5.max\endcsname{+2.97}
\expandafter\def\csname res@fresh.vs.control.5.min\endcsname{-0.103}
\expandafter\def\csname res@fresh.vs.control.5.n\endcsname{8}
\expandafter\def\csname res@fresh.vs.control.5.neg\endcsname{0}
\expandafter\def\csname res@fresh.vs.control.5.negphrase\endcsname{none of the 8}
\expandafter\def\csname res@fresh.vs.control.5.pos\endcsname{7}
\expandafter\def\csname res@fresh.vs.control.5.posphrase\endcsname{7 of the 8}
\expandafter\def\csname res@fresh.vs.iem.2.amax\endcsname{14}
\expandafter\def\csname res@fresh.vs.iem.2.amin\endcsname{0.70}
\expandafter\def\csname res@fresh.vs.iem.2.max\endcsname{+14.4}
\expandafter\def\csname res@fresh.vs.iem.2.min\endcsname{+0.701}
\expandafter\def\csname res@fresh.vs.iem.2.n\endcsname{8}
\expandafter\def\csname res@fresh.vs.iem.2.neg\endcsname{0}
\expandafter\def\csname res@fresh.vs.iem.2.negphrase\endcsname{none of the 8}
\expandafter\def\csname res@fresh.vs.iem.2.pos\endcsname{8}
\expandafter\def\csname res@fresh.vs.iem.2.posphrase\endcsname{all 8}
\expandafter\def\csname res@fresh.vs.iem.5.amax\endcsname{9.2}
\expandafter\def\csname res@fresh.vs.iem.5.amin\endcsname{0.40}
\expandafter\def\csname res@fresh.vs.iem.5.max\endcsname{+9.21}
\expandafter\def\csname res@fresh.vs.iem.5.min\endcsname{+0.404}
\expandafter\def\csname res@fresh.vs.iem.5.n\endcsname{8}
\expandafter\def\csname res@fresh.vs.iem.5.neg\endcsname{0}
\expandafter\def\csname res@fresh.vs.iem.5.negphrase\endcsname{none of the 8}
\expandafter\def\csname res@fresh.vs.iem.5.pos\endcsname{8}
\expandafter\def\csname res@fresh.vs.iem.5.posphrase\endcsname{all 8}
\expandafter\def\csname res@fresh.vs.mass.10.amax\endcsname{0.59}
\expandafter\def\csname res@fresh.vs.mass.10.amin\endcsname{1.2}
\expandafter\def\csname res@fresh.vs.mass.10.max\endcsname{+0.586}
\expandafter\def\csname res@fresh.vs.mass.10.min\endcsname{-1.19}
\expandafter\def\csname res@fresh.vs.mass.10.n\endcsname{10}
\expandafter\def\csname res@fresh.vs.mass.10.neg\endcsname{1}
\expandafter\def\csname res@fresh.vs.mass.10.negphrase\endcsname{1 of the 10}
\expandafter\def\csname res@fresh.vs.mass.10.pos\endcsname{8}
\expandafter\def\csname res@fresh.vs.mass.10.posphrase\endcsname{8 of the 10}
\expandafter\def\csname res@fresh.vs.mass.2.amax\endcsname{1.3}
\expandafter\def\csname res@fresh.vs.mass.2.amin\endcsname{0.53}
\expandafter\def\csname res@fresh.vs.mass.2.max\endcsname{+1.30}
\expandafter\def\csname res@fresh.vs.mass.2.min\endcsname{-0.525}
\expandafter\def\csname res@fresh.vs.mass.2.n\endcsname{10}
\expandafter\def\csname res@fresh.vs.mass.2.neg\endcsname{1}
\expandafter\def\csname res@fresh.vs.mass.2.negphrase\endcsname{1 of the 10}
\expandafter\def\csname res@fresh.vs.mass.2.pos\endcsname{8}
\expandafter\def\csname res@fresh.vs.mass.2.posphrase\endcsname{8 of the 10}
\expandafter\def\csname res@fresh.vs.mass.5.amax\endcsname{0.70}
\expandafter\def\csname res@fresh.vs.mass.5.amin\endcsname{1.4}
\expandafter\def\csname res@fresh.vs.mass.5.max\endcsname{+0.704}
\expandafter\def\csname res@fresh.vs.mass.5.min\endcsname{-1.43}
\expandafter\def\csname res@fresh.vs.mass.5.n\endcsname{10}
\expandafter\def\csname res@fresh.vs.mass.5.neg\endcsname{1}
\expandafter\def\csname res@fresh.vs.mass.5.negphrase\endcsname{1 of the 10}
\expandafter\def\csname res@fresh.vs.mass.5.pos\endcsname{9}
\expandafter\def\csname res@fresh.vs.mass.5.posphrase\endcsname{9 of the 10}
\expandafter\def\csname res@fresh.vs.noclose.10.amax\endcsname{0.19}
\expandafter\def\csname res@fresh.vs.noclose.10.amin\endcsname{0.00}
\expandafter\def\csname res@fresh.vs.noclose.10.max\endcsname{+0.194}
\expandafter\def\csname res@fresh.vs.noclose.10.min\endcsname{+0.001}
\expandafter\def\csname res@fresh.vs.noclose.10.n\endcsname{8}
\expandafter\def\csname res@fresh.vs.noclose.10.neg\endcsname{0}
\expandafter\def\csname res@fresh.vs.noclose.10.negphrase\endcsname{none of the 8}
\expandafter\def\csname res@fresh.vs.noclose.10.pos\endcsname{6}
\expandafter\def\csname res@fresh.vs.noclose.10.posphrase\endcsname{6 of the 8}
\expandafter\def\csname res@fresh.vs.noclose.2.amax\endcsname{0.00}
\expandafter\def\csname res@fresh.vs.noclose.2.amin\endcsname{0.33}
\expandafter\def\csname res@fresh.vs.noclose.2.max\endcsname{+0.004}
\expandafter\def\csname res@fresh.vs.noclose.2.min\endcsname{-0.334}
\expandafter\def\csname res@fresh.vs.noclose.2.n\endcsname{8}
\expandafter\def\csname res@fresh.vs.noclose.2.neg\endcsname{2}
\expandafter\def\csname res@fresh.vs.noclose.2.negphrase\endcsname{2 of the 8}
\expandafter\def\csname res@fresh.vs.noclose.2.pos\endcsname{0}
\expandafter\def\csname res@fresh.vs.noclose.2.posphrase\endcsname{none of the 8}
\expandafter\def\csname res@fresh.vs.noclose.5.amax\endcsname{0.08}
\expandafter\def\csname res@fresh.vs.noclose.5.amin\endcsname{0.00}
\expandafter\def\csname res@fresh.vs.noclose.5.max\endcsname{+0.077}
\expandafter\def\csname res@fresh.vs.noclose.5.min\endcsname{-0.001}
\expandafter\def\csname res@fresh.vs.noclose.5.n\endcsname{8}
\expandafter\def\csname res@fresh.vs.noclose.5.neg\endcsname{0}
\expandafter\def\csname res@fresh.vs.noclose.5.negphrase\endcsname{none of the 8}
\expandafter\def\csname res@fresh.vs.noclose.5.pos\endcsname{5}
\expandafter\def\csname res@fresh.vs.noclose.5.posphrase\endcsname{5 of the 8}
\expandafter\def\csname res@fresh.vs.norev.10.amax\endcsname{5.5}
\expandafter\def\csname res@fresh.vs.norev.10.amin\endcsname{0.09}
\expandafter\def\csname res@fresh.vs.norev.10.max\endcsname{+5.50}
\expandafter\def\csname res@fresh.vs.norev.10.min\endcsname{+0.086}
\expandafter\def\csname res@fresh.vs.norev.10.n\endcsname{8}
\expandafter\def\csname res@fresh.vs.norev.10.neg\endcsname{0}
\expandafter\def\csname res@fresh.vs.norev.10.negphrase\endcsname{none of the 8}
\expandafter\def\csname res@fresh.vs.norev.10.pos\endcsname{8}
\expandafter\def\csname res@fresh.vs.norev.10.posphrase\endcsname{all 8}
\expandafter\def\csname res@fresh.vs.norev.2.amax\endcsname{7.5}
\expandafter\def\csname res@fresh.vs.norev.2.amin\endcsname{0.22}
\expandafter\def\csname res@fresh.vs.norev.2.max\endcsname{+7.47}
\expandafter\def\csname res@fresh.vs.norev.2.min\endcsname{+0.220}
\expandafter\def\csname res@fresh.vs.norev.2.n\endcsname{8}
\expandafter\def\csname res@fresh.vs.norev.2.neg\endcsname{0}
\expandafter\def\csname res@fresh.vs.norev.2.negphrase\endcsname{none of the 8}
\expandafter\def\csname res@fresh.vs.norev.2.pos\endcsname{8}
\expandafter\def\csname res@fresh.vs.norev.2.posphrase\endcsname{all 8}
\expandafter\def\csname res@fresh.vs.norev.5.amax\endcsname{7.4}
\expandafter\def\csname res@fresh.vs.norev.5.amin\endcsname{0.14}
\expandafter\def\csname res@fresh.vs.norev.5.max\endcsname{+7.44}
\expandafter\def\csname res@fresh.vs.norev.5.min\endcsname{+0.138}
\expandafter\def\csname res@fresh.vs.norev.5.n\endcsname{8}
\expandafter\def\csname res@fresh.vs.norev.5.neg\endcsname{0}
\expandafter\def\csname res@fresh.vs.norev.5.negphrase\endcsname{none of the 8}
\expandafter\def\csname res@fresh.vs.norev.5.pos\endcsname{8}
\expandafter\def\csname res@fresh.vs.norev.5.posphrase\endcsname{all 8}
\expandafter\def\csname res@fresh.vs.oem.10.amax\endcsname{7.4}
\expandafter\def\csname res@fresh.vs.oem.10.amin\endcsname{0.23}
\expandafter\def\csname res@fresh.vs.oem.10.max\endcsname{+7.38}
\expandafter\def\csname res@fresh.vs.oem.10.min\endcsname{+0.226}
\expandafter\def\csname res@fresh.vs.oem.10.n\endcsname{9}
\expandafter\def\csname res@fresh.vs.oem.10.neg\endcsname{0}
\expandafter\def\csname res@fresh.vs.oem.10.negphrase\endcsname{none of the 9}
\expandafter\def\csname res@fresh.vs.oem.10.pos\endcsname{9}
\expandafter\def\csname res@fresh.vs.oem.10.posphrase\endcsname{all 9}
\expandafter\def\csname res@fresh.vs.oem.2.amax\endcsname{10.0}
\expandafter\def\csname res@fresh.vs.oem.2.amin\endcsname{0.38}
\expandafter\def\csname res@fresh.vs.oem.2.max\endcsname{+9.98}
\expandafter\def\csname res@fresh.vs.oem.2.min\endcsname{+0.385}
\expandafter\def\csname res@fresh.vs.oem.2.n\endcsname{9}
\expandafter\def\csname res@fresh.vs.oem.2.neg\endcsname{0}
\expandafter\def\csname res@fresh.vs.oem.2.negphrase\endcsname{none of the 9}
\expandafter\def\csname res@fresh.vs.oem.2.pos\endcsname{9}
\expandafter\def\csname res@fresh.vs.oem.2.posphrase\endcsname{all 9}
\expandafter\def\csname res@fresh.vs.oem.5.amax\endcsname{8.1}
\expandafter\def\csname res@fresh.vs.oem.5.amin\endcsname{0.29}
\expandafter\def\csname res@fresh.vs.oem.5.max\endcsname{+8.13}
\expandafter\def\csname res@fresh.vs.oem.5.min\endcsname{+0.287}
\expandafter\def\csname res@fresh.vs.oem.5.n\endcsname{9}
\expandafter\def\csname res@fresh.vs.oem.5.neg\endcsname{0}
\expandafter\def\csname res@fresh.vs.oem.5.negphrase\endcsname{none of the 9}
\expandafter\def\csname res@fresh.vs.oem.5.pos\endcsname{9}
\expandafter\def\csname res@fresh.vs.oem.5.posphrase\endcsname{all 9}
\expandafter\def\csname res@fresh.vs.oem_pub.10.amax\endcsname{7.8}
\expandafter\def\csname res@fresh.vs.oem_pub.10.amin\endcsname{0.60}
\expandafter\def\csname res@fresh.vs.oem_pub.10.max\endcsname{+7.84}
\expandafter\def\csname res@fresh.vs.oem_pub.10.min\endcsname{+0.600}
\expandafter\def\csname res@fresh.vs.oem_pub.10.n\endcsname{8}
\expandafter\def\csname res@fresh.vs.oem_pub.10.neg\endcsname{0}
\expandafter\def\csname res@fresh.vs.oem_pub.10.negphrase\endcsname{none of the 8}
\expandafter\def\csname res@fresh.vs.oem_pub.10.pos\endcsname{8}
\expandafter\def\csname res@fresh.vs.oem_pub.10.posphrase\endcsname{all 8}
\expandafter\def\csname res@fresh.vs.oem_pub.2.amax\endcsname{15}
\expandafter\def\csname res@fresh.vs.oem_pub.2.amin\endcsname{0.82}
\expandafter\def\csname res@fresh.vs.oem_pub.2.max\endcsname{+15.1}
\expandafter\def\csname res@fresh.vs.oem_pub.2.min\endcsname{+0.821}
\expandafter\def\csname res@fresh.vs.oem_pub.2.n\endcsname{8}
\expandafter\def\csname res@fresh.vs.oem_pub.2.neg\endcsname{0}
\expandafter\def\csname res@fresh.vs.oem_pub.2.negphrase\endcsname{none of the 8}
\expandafter\def\csname res@fresh.vs.oem_pub.2.pos\endcsname{8}
\expandafter\def\csname res@fresh.vs.oem_pub.2.posphrase\endcsname{all 8}
\expandafter\def\csname res@fresh.vs.oem_pub.5.amax\endcsname{10}
\expandafter\def\csname res@fresh.vs.oem_pub.5.amin\endcsname{0.73}
\expandafter\def\csname res@fresh.vs.oem_pub.5.max\endcsname{+10.0}
\expandafter\def\csname res@fresh.vs.oem_pub.5.min\endcsname{+0.735}
\expandafter\def\csname res@fresh.vs.oem_pub.5.n\endcsname{8}
\expandafter\def\csname res@fresh.vs.oem_pub.5.neg\endcsname{0}
\expandafter\def\csname res@fresh.vs.oem_pub.5.negphrase\endcsname{none of the 8}
\expandafter\def\csname res@fresh.vs.oem_pub.5.pos\endcsname{8}
\expandafter\def\csname res@fresh.vs.oem_pub.5.posphrase\endcsname{all 8}
\expandafter\def\csname res@fresh.vs.running.10.amax\endcsname{0.17}
\expandafter\def\csname res@fresh.vs.running.10.amin\endcsname{0.00}
\expandafter\def\csname res@fresh.vs.running.10.max\endcsname{+0.166}
\expandafter\def\csname res@fresh.vs.running.10.min\endcsname{-0.003}
\expandafter\def\csname res@fresh.vs.running.10.n\endcsname{10}
\expandafter\def\csname res@fresh.vs.running.10.neg\endcsname{0}
\expandafter\def\csname res@fresh.vs.running.10.negphrase\endcsname{none of the 10}
\expandafter\def\csname res@fresh.vs.running.10.pos\endcsname{7}
\expandafter\def\csname res@fresh.vs.running.10.posphrase\endcsname{7 of the 10}
\expandafter\def\csname res@fresh.vs.running.2.amax\endcsname{0.01}
\expandafter\def\csname res@fresh.vs.running.2.amin\endcsname{0.32}
\expandafter\def\csname res@fresh.vs.running.2.max\endcsname{+0.007}
\expandafter\def\csname res@fresh.vs.running.2.min\endcsname{-0.322}
\expandafter\def\csname res@fresh.vs.running.2.n\endcsname{10}
\expandafter\def\csname res@fresh.vs.running.2.neg\endcsname{3}
\expandafter\def\csname res@fresh.vs.running.2.negphrase\endcsname{3 of the 10}
\expandafter\def\csname res@fresh.vs.running.2.pos\endcsname{1}
\expandafter\def\csname res@fresh.vs.running.2.posphrase\endcsname{1 of the 10}
\expandafter\def\csname res@fresh.vs.running.5.amax\endcsname{0.11}
\expandafter\def\csname res@fresh.vs.running.5.amin\endcsname{0.02}
\expandafter\def\csname res@fresh.vs.running.5.max\endcsname{+0.114}
\expandafter\def\csname res@fresh.vs.running.5.min\endcsname{-0.016}
\expandafter\def\csname res@fresh.vs.running.5.n\endcsname{10}
\expandafter\def\csname res@fresh.vs.running.5.neg\endcsname{1}
\expandafter\def\csname res@fresh.vs.running.5.negphrase\endcsname{1 of the 10}
\expandafter\def\csname res@fresh.vs.running.5.pos\endcsname{6}
\expandafter\def\csname res@fresh.vs.running.5.posphrase\endcsname{6 of the 10}
\expandafter\def\csname res@glove1m-1024.empass\endcsname{80}
\expandafter\def\csname res@glove1m-1024.empasspp\endcsname{72}
\expandafter\def\csname res@glove1m-1024.endpass\endcsname{310}
\expandafter\def\csname res@glove1m-1024.gap1\endcsname{-0.811 $\pm$ 0.014}
\expandafter\def\csname res@glove1m-1024.gap10\endcsname{+0.155 $\pm$ 0.002}
\expandafter\def\csname res@glove1m-1024.gap15\endcsname{+0.173 $\pm$ 0.004}
\expandafter\def\csname res@glove1m-1024.gap2\endcsname{-0.150 $\pm$ 0.007}
\expandafter\def\csname res@glove1m-1024.gap20\endcsname{+0.151 $\pm$ 0.004}
\expandafter\def\csname res@glove1m-1024.gap3\endcsname{+0.035 $\pm$ 0.007}
\expandafter\def\csname res@glove1m-1024.gap5\endcsname{+0.099 $\pm$ 0.005}
\expandafter\def\csname res@glove1m-1024.gappp10\endcsname{+0.077 $\pm$ 0.004}
\expandafter\def\csname res@glove1m-1024.gappp2\endcsname{-0.227 $\pm$ 0.006}
\expandafter\def\csname res@glove1m-1024.gappp5\endcsname{+0.021 $\pm$ 0.006}
\expandafter\def\csname res@glove1m-1024.ppgain\endcsname{+0.078 $\pm$ 0.004}
\expandafter\def\csname res@glove1m-1024.ppgain.a\endcsname{0.08}
\expandafter\def\csname res@glove1m-1024.reach\endcsname{3}
\expandafter\def\csname res@glove1m-1024.reachci\endcsname{3}
\expandafter\def\csname res@glove1m-1024.reachend\endcsname{5}
\expandafter\def\csname res@glove1m-1024.reachpp\endcsname{5}
\expandafter\def\csname res@glove1m-1024.reachppci\endcsname{5}
\expandafter\def\csname res@glove1m-1024.reachtrain\endcsname{3}
\expandafter\def\csname res@glove1m-1024.saving\endcsname{26}
\expandafter\def\csname res@glove1m-1024.seeds\endcsname{10}
\expandafter\def\csname res@glove1m-1024.vs.A.2\endcsname{+0.170 $\pm$ 0.007}
\expandafter\def\csname res@glove1m-1024.vs.A.2.a\endcsname{0.17}
\expandafter\def\csname res@glove1m-1024.vs.A.5\endcsname{+0.290 $\pm$ 0.008}
\expandafter\def\csname res@glove1m-1024.vs.A.5.a\endcsname{0.29}
\expandafter\def\csname res@glove1m-1024.vs.control.10\endcsname{+0.323 $\pm$ 0.006}
\expandafter\def\csname res@glove1m-1024.vs.control.10.a\endcsname{0.32}
\expandafter\def\csname res@glove1m-1024.vs.control.2\endcsname{+0.241 $\pm$ 0.009}
\expandafter\def\csname res@glove1m-1024.vs.control.2.a\endcsname{0.24}
\expandafter\def\csname res@glove1m-1024.vs.control.5\endcsname{+0.320 $\pm$ 0.006}
\expandafter\def\csname res@glove1m-1024.vs.control.5.a\endcsname{0.32}
\expandafter\def\csname res@glove1m-1024.vs.iem.2\endcsname{+0.701 $\pm$ 0.012}
\expandafter\def\csname res@glove1m-1024.vs.iem.2.a\endcsname{0.70}
\expandafter\def\csname res@glove1m-1024.vs.iem.5\endcsname{+0.579 $\pm$ 0.019}
\expandafter\def\csname res@glove1m-1024.vs.iem.5.a\endcsname{0.58}
\expandafter\def\csname res@glove1m-1024.vs.mass.10\endcsname{+0.165 $\pm$ 0.006}
\expandafter\def\csname res@glove1m-1024.vs.mass.10.a\endcsname{0.16}
\expandafter\def\csname res@glove1m-1024.vs.mass.2\endcsname{+0.111 $\pm$ 0.006}
\expandafter\def\csname res@glove1m-1024.vs.mass.2.a\endcsname{0.11}
\expandafter\def\csname res@glove1m-1024.vs.mass.5\endcsname{+0.208 $\pm$ 0.006}
\expandafter\def\csname res@glove1m-1024.vs.mass.5.a\endcsname{0.21}
\expandafter\def\csname res@glove1m-1024.vs.noclose.10\endcsname{+0.001 $\pm$ 0.000}
\expandafter\def\csname res@glove1m-1024.vs.noclose.10.a\endcsname{0.00}
\expandafter\def\csname res@glove1m-1024.vs.noclose.2\endcsname{-0.125 $\pm$ 0.005}
\expandafter\def\csname res@glove1m-1024.vs.noclose.2.a\endcsname{0.12}
\expandafter\def\csname res@glove1m-1024.vs.noclose.5\endcsname{+0.005 $\pm$ 0.001}
\expandafter\def\csname res@glove1m-1024.vs.noclose.5.a\endcsname{0.01}
\expandafter\def\csname res@glove1m-1024.vs.norev.10\endcsname{+0.444 $\pm$ 0.017}
\expandafter\def\csname res@glove1m-1024.vs.norev.10.a\endcsname{0.44}
\expandafter\def\csname res@glove1m-1024.vs.norev.2\endcsname{+0.826 $\pm$ 0.011}
\expandafter\def\csname res@glove1m-1024.vs.norev.2.a\endcsname{0.83}
\expandafter\def\csname res@glove1m-1024.vs.norev.5\endcsname{+1.07 $\pm$ 0.01}
\expandafter\def\csname res@glove1m-1024.vs.norev.5.a\endcsname{1.1}
\expandafter\def\csname res@glove1m-1024.vs.oem.10\endcsname{+0.501 $\pm$ 0.010}
\expandafter\def\csname res@glove1m-1024.vs.oem.10.a\endcsname{0.50}
\expandafter\def\csname res@glove1m-1024.vs.oem.2\endcsname{+0.426 $\pm$ 0.008}
\expandafter\def\csname res@glove1m-1024.vs.oem.2.a\endcsname{0.43}
\expandafter\def\csname res@glove1m-1024.vs.oem.5\endcsname{+0.522 $\pm$ 0.012}
\expandafter\def\csname res@glove1m-1024.vs.oem.5.a\endcsname{0.52}
\expandafter\def\csname res@glove1m-1024.vs.oem_pub.10\endcsname{+0.805 $\pm$ 0.013}
\expandafter\def\csname res@glove1m-1024.vs.oem_pub.10.a\endcsname{0.81}
\expandafter\def\csname res@glove1m-1024.vs.oem_pub.2\endcsname{+0.821 $\pm$ 0.010}
\expandafter\def\csname res@glove1m-1024.vs.oem_pub.2.a\endcsname{0.82}
\expandafter\def\csname res@glove1m-1024.vs.oem_pub.5\endcsname{+0.820 $\pm$ 0.016}
\expandafter\def\csname res@glove1m-1024.vs.oem_pub.5.a\endcsname{0.82}
\expandafter\def\csname res@glove1m-256.empass\endcsname{58}
\expandafter\def\csname res@glove1m-256.empasspp\endcsname{65}
\expandafter\def\csname res@glove1m-256.endpass\endcsname{303}
\expandafter\def\csname res@glove1m-256.gap1\endcsname{-0.187 $\pm$ 0.008}
\expandafter\def\csname res@glove1m-256.gap10\endcsname{+0.121 $\pm$ 0.007}
\expandafter\def\csname res@glove1m-256.gap15\endcsname{+0.132 $\pm$ 0.006}
\expandafter\def\csname res@glove1m-256.gap2\endcsname{+0.090 $\pm$ 0.007}
\expandafter\def\csname res@glove1m-256.gap20\endcsname{+0.135 $\pm$ 0.007}
\expandafter\def\csname res@glove1m-256.gap3\endcsname{+0.109 $\pm$ 0.008}
\expandafter\def\csname res@glove1m-256.gap5\endcsname{+0.121 $\pm$ 0.006}
\expandafter\def\csname res@glove1m-256.gappp10\endcsname{+0.061 $\pm$ 0.008}
\expandafter\def\csname res@glove1m-256.gappp2\endcsname{+0.030 $\pm$ 0.007}
\expandafter\def\csname res@glove1m-256.gappp5\endcsname{+0.062 $\pm$ 0.007}
\expandafter\def\csname res@glove1m-256.ppgain\endcsname{+0.060 $\pm$ 0.008}
\expandafter\def\csname res@glove1m-256.ppgain.a\endcsname{0.06}
\expandafter\def\csname res@glove1m-256.reach\endcsname{2}
\expandafter\def\csname res@glove1m-256.reachci\endcsname{2}
\expandafter\def\csname res@glove1m-256.reachend\endcsname{2}
\expandafter\def\csname res@glove1m-256.reachpp\endcsname{2}
\expandafter\def\csname res@glove1m-256.reachppci\endcsname{2}
\expandafter\def\csname res@glove1m-256.reachtrain\endcsname{2}
\expandafter\def\csname res@glove1m-256.saving\endcsname{29}
\expandafter\def\csname res@glove1m-256.seeds\endcsname{10}
\expandafter\def\csname res@glove1m-256.vs.A.2\endcsname{+0.263 $\pm$ 0.006}
\expandafter\def\csname res@glove1m-256.vs.A.2.a\endcsname{0.26}
\expandafter\def\csname res@glove1m-256.vs.A.5\endcsname{+0.195 $\pm$ 0.005}
\expandafter\def\csname res@glove1m-256.vs.A.5.a\endcsname{0.20}
\expandafter\def\csname res@glove1m-256.vs.control.10\endcsname{+0.256 $\pm$ 0.015}
\expandafter\def\csname res@glove1m-256.vs.control.10.a\endcsname{0.26}
\expandafter\def\csname res@glove1m-256.vs.control.2\endcsname{+0.505 $\pm$ 0.030}
\expandafter\def\csname res@glove1m-256.vs.control.2.a\endcsname{0.51}
\expandafter\def\csname res@glove1m-256.vs.control.5\endcsname{+0.371 $\pm$ 0.016}
\expandafter\def\csname res@glove1m-256.vs.control.5.a\endcsname{0.37}
\expandafter\def\csname res@glove1m-256.vs.iem.2\endcsname{+0.711 $\pm$ 0.019}
\expandafter\def\csname res@glove1m-256.vs.iem.2.a\endcsname{0.71}
\expandafter\def\csname res@glove1m-256.vs.iem.5\endcsname{+0.404 $\pm$ 0.016}
\expandafter\def\csname res@glove1m-256.vs.iem.5.a\endcsname{0.40}
\expandafter\def\csname res@glove1m-256.vs.mass.10\endcsname{+0.129 $\pm$ 0.006}
\expandafter\def\csname res@glove1m-256.vs.mass.10.a\endcsname{0.13}
\expandafter\def\csname res@glove1m-256.vs.mass.2\endcsname{+0.162 $\pm$ 0.010}
\expandafter\def\csname res@glove1m-256.vs.mass.2.a\endcsname{0.16}
\expandafter\def\csname res@glove1m-256.vs.mass.5\endcsname{+0.133 $\pm$ 0.006}
\expandafter\def\csname res@glove1m-256.vs.mass.5.a\endcsname{0.13}
\expandafter\def\csname res@glove1m-256.vs.noclose.10\endcsname{+0.001 $\pm$ 0.000}
\expandafter\def\csname res@glove1m-256.vs.noclose.10.a\endcsname{0.00}
\expandafter\def\csname res@glove1m-256.vs.noclose.2\endcsname{+0.002 $\pm$ 0.003}
\expandafter\def\csname res@glove1m-256.vs.noclose.2.a\endcsname{0.00}
\expandafter\def\csname res@glove1m-256.vs.noclose.5\endcsname{+0.002 $\pm$ 0.000}
\expandafter\def\csname res@glove1m-256.vs.noclose.5.a\endcsname{0.00}
\expandafter\def\csname res@glove1m-256.vs.norev.10\endcsname{+0.122 $\pm$ 0.009}
\expandafter\def\csname res@glove1m-256.vs.norev.10.a\endcsname{0.12}
\expandafter\def\csname res@glove1m-256.vs.norev.2\endcsname{+0.340 $\pm$ 0.027}
\expandafter\def\csname res@glove1m-256.vs.norev.2.a\endcsname{0.34}
\expandafter\def\csname res@glove1m-256.vs.norev.5\endcsname{+0.140 $\pm$ 0.012}
\expandafter\def\csname res@glove1m-256.vs.norev.5.a\endcsname{0.14}
\expandafter\def\csname res@glove1m-256.vs.oem.10\endcsname{+0.226 $\pm$ 0.006}
\expandafter\def\csname res@glove1m-256.vs.oem.10.a\endcsname{0.23}
\expandafter\def\csname res@glove1m-256.vs.oem.2\endcsname{+0.385 $\pm$ 0.006}
\expandafter\def\csname res@glove1m-256.vs.oem.2.a\endcsname{0.38}
\expandafter\def\csname res@glove1m-256.vs.oem.5\endcsname{+0.287 $\pm$ 0.003}
\expandafter\def\csname res@glove1m-256.vs.oem.5.a\endcsname{0.29}
\expandafter\def\csname res@glove1m-256.vs.oem_pub.10\endcsname{+1.13 $\pm$ 0.03}
\expandafter\def\csname res@glove1m-256.vs.oem_pub.10.a\endcsname{1.1}
\expandafter\def\csname res@glove1m-256.vs.oem_pub.2\endcsname{+1.11 $\pm$ 0.02}
\expandafter\def\csname res@glove1m-256.vs.oem_pub.2.a\endcsname{1.1}
\expandafter\def\csname res@glove1m-256.vs.oem_pub.5\endcsname{+1.00 $\pm$ 0.02}
\expandafter\def\csname res@glove1m-256.vs.oem_pub.5.a\endcsname{1.0}
\expandafter\def\csname res@held.crit.phrase\endcsname{10 of the 11}
\expandafter\def\csname res@held.crit.same\endcsname{10}
\expandafter\def\csname res@held.empass.max\endcsname{110}
\expandafter\def\csname res@held.empass.min\endcsname{50}
\expandafter\def\csname res@held.ncells\endcsname{11}
\expandafter\def\csname res@held.ndatasets\endcsname{7}
\expandafter\def\csname res@held.reach.max\endcsname{5}
\expandafter\def\csname res@held.reach.min\endcsname{2}
\expandafter\def\csname res@held.reach.nfail\endcsname{0}
\expandafter\def\csname res@held.reachci.max\endcsname{10}
\expandafter\def\csname res@held.reachci.min\endcsname{2}
\expandafter\def\csname res@held.reachci.nfail\endcsname{0}
\expandafter\def\csname res@held.reachend.n\endcsname{8}
\expandafter\def\csname res@held.reachend.phrase\endcsname{8 of the 9}
\expandafter\def\csname res@held.reachpp.max\endcsname{15}
\expandafter\def\csname res@held.reachpp.n\endcsname{10}
\expandafter\def\csname res@held.reachpp.n2\endcsname{8}
\expandafter\def\csname res@held.reachpp.phrase\endcsname{8 of the 10}
\expandafter\def\csname res@held.saving.max\endcsname{55}
\expandafter\def\csname res@held.saving.min\endcsname{14}
\expandafter\def\csname res@held.savingci.min\endcsname{8.5}
\expandafter\def\csname res@held.sig.A.2.across\endcsname{7 of 7 datasets, signed-rank $p=0.0156$}
\expandafter\def\csname res@held.sig.A.5.across\endcsname{7 of 7 datasets, signed-rank $p=0.0156$}
\expandafter\def\csname res@held.sig.em.10.across\endcsname{7 of 7 datasets, signed-rank $p=0.0156$}
\expandafter\def\csname res@held.sig.em.2.across\endcsname{4 of 7 datasets, signed-rank $p=0.688$}
\expandafter\def\csname res@held.sig.em.5.across\endcsname{7 of 7 datasets, signed-rank $p=0.0156$}
\expandafter\def\csname res@held.sig.mass.10.across\endcsname{5 of 7 datasets, signed-rank $p=0.375$}
\expandafter\def\csname res@held.sig.mass.2.across\endcsname{6 of 7 datasets, signed-rank $p=0.219$}
\expandafter\def\csname res@held.sig.mass.5.across\endcsname{6 of 7 datasets, signed-rank $p=0.297$}
\expandafter\def\csname res@held.sig.oem.10.across\endcsname{7 of 7 datasets, signed-rank $p=0.0156$}
\expandafter\def\csname res@held.sig.oem.2.across\endcsname{7 of 7 datasets, signed-rank $p=0.0156$}
\expandafter\def\csname res@held.sig.oem.5.across\endcsname{7 of 7 datasets, signed-rank $p=0.0156$}
\expandafter\def\csname res@held.vs.A.2.amax\endcsname{71}
\expandafter\def\csname res@held.vs.A.2.amin\endcsname{0.17}
\expandafter\def\csname res@held.vs.A.2.max\endcsname{+71.2}
\expandafter\def\csname res@held.vs.A.2.min\endcsname{+0.170}
\expandafter\def\csname res@held.vs.A.2.n\endcsname{11}
\expandafter\def\csname res@held.vs.A.2.neg\endcsname{0}
\expandafter\def\csname res@held.vs.A.2.negphrase\endcsname{none of the 11}
\expandafter\def\csname res@held.vs.A.2.pos\endcsname{11}
\expandafter\def\csname res@held.vs.A.2.posphrase\endcsname{all 11}
\expandafter\def\csname res@held.vs.A.5.amax\endcsname{21}
\expandafter\def\csname res@held.vs.A.5.amin\endcsname{0.19}
\expandafter\def\csname res@held.vs.A.5.max\endcsname{+20.5}
\expandafter\def\csname res@held.vs.A.5.min\endcsname{+0.193}
\expandafter\def\csname res@held.vs.A.5.n\endcsname{11}
\expandafter\def\csname res@held.vs.A.5.neg\endcsname{0}
\expandafter\def\csname res@held.vs.A.5.negphrase\endcsname{none of the 11}
\expandafter\def\csname res@held.vs.A.5.pos\endcsname{11}
\expandafter\def\csname res@held.vs.A.5.posphrase\endcsname{all 11}
\expandafter\def\csname res@held.vs.B.amax\endcsname{3.2}
\expandafter\def\csname res@held.vs.B.amin\endcsname{0.08}
\expandafter\def\csname res@held.vs.B.max\endcsname{+3.19}
\expandafter\def\csname res@held.vs.B.min\endcsname{+0.080}
\expandafter\def\csname res@held.vs.B.n\endcsname{9}
\expandafter\def\csname res@held.vs.B.pos\endcsname{9}
\expandafter\def\csname res@held.vs.B.posphrase\endcsname{all 9}
\expandafter\def\csname res@held.vs.control.10.amax\endcsname{1.7}
\expandafter\def\csname res@held.vs.control.10.amin\endcsname{0.52}
\expandafter\def\csname res@held.vs.control.10.max\endcsname{+1.66}
\expandafter\def\csname res@held.vs.control.10.min\endcsname{-0.515}
\expandafter\def\csname res@held.vs.control.10.n\endcsname{9}
\expandafter\def\csname res@held.vs.control.10.neg\endcsname{0}
\expandafter\def\csname res@held.vs.control.10.negphrase\endcsname{none of the 9}
\expandafter\def\csname res@held.vs.control.10.pos\endcsname{7}
\expandafter\def\csname res@held.vs.control.10.posphrase\endcsname{7 of the 9}
\expandafter\def\csname res@held.vs.control.2.amax\endcsname{5.0}
\expandafter\def\csname res@held.vs.control.2.amin\endcsname{0.18}
\expandafter\def\csname res@held.vs.control.2.max\endcsname{+5.01}
\expandafter\def\csname res@held.vs.control.2.min\endcsname{-0.179}
\expandafter\def\csname res@held.vs.control.2.n\endcsname{9}
\expandafter\def\csname res@held.vs.control.2.neg\endcsname{0}
\expandafter\def\csname res@held.vs.control.2.negphrase\endcsname{none of the 9}
\expandafter\def\csname res@held.vs.control.2.pos\endcsname{8}
\expandafter\def\csname res@held.vs.control.2.posphrase\endcsname{8 of the 9}
\expandafter\def\csname res@held.vs.control.5.amax\endcsname{3.0}
\expandafter\def\csname res@held.vs.control.5.amin\endcsname{0.10}
\expandafter\def\csname res@held.vs.control.5.max\endcsname{+2.97}
\expandafter\def\csname res@held.vs.control.5.min\endcsname{-0.103}
\expandafter\def\csname res@held.vs.control.5.n\endcsname{9}
\expandafter\def\csname res@held.vs.control.5.neg\endcsname{0}
\expandafter\def\csname res@held.vs.control.5.negphrase\endcsname{none of the 9}
\expandafter\def\csname res@held.vs.control.5.pos\endcsname{8}
\expandafter\def\csname res@held.vs.control.5.posphrase\endcsname{8 of the 9}
\expandafter\def\csname res@held.vs.iem.2.amax\endcsname{14}
\expandafter\def\csname res@held.vs.iem.2.amin\endcsname{0.32}
\expandafter\def\csname res@held.vs.iem.2.max\endcsname{+14.4}
\expandafter\def\csname res@held.vs.iem.2.min\endcsname{+0.320}
\expandafter\def\csname res@held.vs.iem.2.n\endcsname{9}
\expandafter\def\csname res@held.vs.iem.2.neg\endcsname{0}
\expandafter\def\csname res@held.vs.iem.2.negphrase\endcsname{none of the 9}
\expandafter\def\csname res@held.vs.iem.2.pos\endcsname{9}
\expandafter\def\csname res@held.vs.iem.2.posphrase\endcsname{all 9}
\expandafter\def\csname res@held.vs.iem.5.amax\endcsname{9.2}
\expandafter\def\csname res@held.vs.iem.5.amin\endcsname{0.16}
\expandafter\def\csname res@held.vs.iem.5.max\endcsname{+9.21}
\expandafter\def\csname res@held.vs.iem.5.min\endcsname{+0.160}
\expandafter\def\csname res@held.vs.iem.5.n\endcsname{9}
\expandafter\def\csname res@held.vs.iem.5.neg\endcsname{0}
\expandafter\def\csname res@held.vs.iem.5.negphrase\endcsname{none of the 9}
\expandafter\def\csname res@held.vs.iem.5.pos\endcsname{9}
\expandafter\def\csname res@held.vs.iem.5.posphrase\endcsname{all 9}
\expandafter\def\csname res@held.vs.mass.10.amax\endcsname{0.59}
\expandafter\def\csname res@held.vs.mass.10.amin\endcsname{1.2}
\expandafter\def\csname res@held.vs.mass.10.max\endcsname{+0.586}
\expandafter\def\csname res@held.vs.mass.10.min\endcsname{-1.19}
\expandafter\def\csname res@held.vs.mass.10.n\endcsname{11}
\expandafter\def\csname res@held.vs.mass.10.neg\endcsname{1}
\expandafter\def\csname res@held.vs.mass.10.negphrase\endcsname{1 of the 11}
\expandafter\def\csname res@held.vs.mass.10.pos\endcsname{8}
\expandafter\def\csname res@held.vs.mass.10.posphrase\endcsname{8 of the 11}
\expandafter\def\csname res@held.vs.mass.2.amax\endcsname{1.3}
\expandafter\def\csname res@held.vs.mass.2.amin\endcsname{0.53}
\expandafter\def\csname res@held.vs.mass.2.max\endcsname{+1.30}
\expandafter\def\csname res@held.vs.mass.2.min\endcsname{-0.525}
\expandafter\def\csname res@held.vs.mass.2.n\endcsname{11}
\expandafter\def\csname res@held.vs.mass.2.neg\endcsname{1}
\expandafter\def\csname res@held.vs.mass.2.negphrase\endcsname{1 of the 11}
\expandafter\def\csname res@held.vs.mass.2.pos\endcsname{8}
\expandafter\def\csname res@held.vs.mass.2.posphrase\endcsname{8 of the 11}
\expandafter\def\csname res@held.vs.mass.5.amax\endcsname{0.70}
\expandafter\def\csname res@held.vs.mass.5.amin\endcsname{1.4}
\expandafter\def\csname res@held.vs.mass.5.max\endcsname{+0.704}
\expandafter\def\csname res@held.vs.mass.5.min\endcsname{-1.43}
\expandafter\def\csname res@held.vs.mass.5.n\endcsname{11}
\expandafter\def\csname res@held.vs.mass.5.neg\endcsname{1}
\expandafter\def\csname res@held.vs.mass.5.negphrase\endcsname{1 of the 11}
\expandafter\def\csname res@held.vs.mass.5.pos\endcsname{9}
\expandafter\def\csname res@held.vs.mass.5.posphrase\endcsname{9 of the 11}
\expandafter\def\csname res@held.vs.noclose.10.amax\endcsname{0.19}
\expandafter\def\csname res@held.vs.noclose.10.amin\endcsname{0.00}
\expandafter\def\csname res@held.vs.noclose.10.max\endcsname{+0.194}
\expandafter\def\csname res@held.vs.noclose.10.min\endcsname{+0.000}
\expandafter\def\csname res@held.vs.noclose.10.n\endcsname{9}
\expandafter\def\csname res@held.vs.noclose.10.neg\endcsname{0}
\expandafter\def\csname res@held.vs.noclose.10.negphrase\endcsname{none of the 9}
\expandafter\def\csname res@held.vs.noclose.10.pos\endcsname{6}
\expandafter\def\csname res@held.vs.noclose.10.posphrase\endcsname{6 of the 9}
\expandafter\def\csname res@held.vs.noclose.2.amax\endcsname{0.00}
\expandafter\def\csname res@held.vs.noclose.2.amin\endcsname{0.33}
\expandafter\def\csname res@held.vs.noclose.2.max\endcsname{+0.004}
\expandafter\def\csname res@held.vs.noclose.2.min\endcsname{-0.334}
\expandafter\def\csname res@held.vs.noclose.2.n\endcsname{9}
\expandafter\def\csname res@held.vs.noclose.2.neg\endcsname{2}
\expandafter\def\csname res@held.vs.noclose.2.negphrase\endcsname{2 of the 9}
\expandafter\def\csname res@held.vs.noclose.2.pos\endcsname{0}
\expandafter\def\csname res@held.vs.noclose.2.posphrase\endcsname{none of the 9}
\expandafter\def\csname res@held.vs.noclose.5.amax\endcsname{0.08}
\expandafter\def\csname res@held.vs.noclose.5.amin\endcsname{0.00}
\expandafter\def\csname res@held.vs.noclose.5.max\endcsname{+0.077}
\expandafter\def\csname res@held.vs.noclose.5.min\endcsname{-0.001}
\expandafter\def\csname res@held.vs.noclose.5.n\endcsname{9}
\expandafter\def\csname res@held.vs.noclose.5.neg\endcsname{0}
\expandafter\def\csname res@held.vs.noclose.5.negphrase\endcsname{none of the 9}
\expandafter\def\csname res@held.vs.noclose.5.pos\endcsname{5}
\expandafter\def\csname res@held.vs.noclose.5.posphrase\endcsname{5 of the 9}
\expandafter\def\csname res@held.vs.norev.10.amax\endcsname{5.5}
\expandafter\def\csname res@held.vs.norev.10.amin\endcsname{0.00}
\expandafter\def\csname res@held.vs.norev.10.max\endcsname{+5.50}
\expandafter\def\csname res@held.vs.norev.10.min\endcsname{-0.004}
\expandafter\def\csname res@held.vs.norev.10.n\endcsname{9}
\expandafter\def\csname res@held.vs.norev.10.neg\endcsname{0}
\expandafter\def\csname res@held.vs.norev.10.negphrase\endcsname{none of the 9}
\expandafter\def\csname res@held.vs.norev.10.pos\endcsname{8}
\expandafter\def\csname res@held.vs.norev.10.posphrase\endcsname{8 of the 9}
\expandafter\def\csname res@held.vs.norev.2.amax\endcsname{7.5}
\expandafter\def\csname res@held.vs.norev.2.amin\endcsname{0.02}
\expandafter\def\csname res@held.vs.norev.2.max\endcsname{+7.47}
\expandafter\def\csname res@held.vs.norev.2.min\endcsname{+0.019}
\expandafter\def\csname res@held.vs.norev.2.n\endcsname{9}
\expandafter\def\csname res@held.vs.norev.2.neg\endcsname{0}
\expandafter\def\csname res@held.vs.norev.2.negphrase\endcsname{none of the 9}
\expandafter\def\csname res@held.vs.norev.2.pos\endcsname{9}
\expandafter\def\csname res@held.vs.norev.2.posphrase\endcsname{all 9}
\expandafter\def\csname res@held.vs.norev.5.amax\endcsname{7.4}
\expandafter\def\csname res@held.vs.norev.5.amin\endcsname{0.01}
\expandafter\def\csname res@held.vs.norev.5.max\endcsname{+7.44}
\expandafter\def\csname res@held.vs.norev.5.min\endcsname{+0.012}
\expandafter\def\csname res@held.vs.norev.5.n\endcsname{9}
\expandafter\def\csname res@held.vs.norev.5.neg\endcsname{0}
\expandafter\def\csname res@held.vs.norev.5.negphrase\endcsname{none of the 9}
\expandafter\def\csname res@held.vs.norev.5.pos\endcsname{8}
\expandafter\def\csname res@held.vs.norev.5.posphrase\endcsname{8 of the 9}
\expandafter\def\csname res@held.vs.oem.10.amax\endcsname{7.4}
\expandafter\def\csname res@held.vs.oem.10.amin\endcsname{0.12}
\expandafter\def\csname res@held.vs.oem.10.max\endcsname{+7.38}
\expandafter\def\csname res@held.vs.oem.10.min\endcsname{+0.122}
\expandafter\def\csname res@held.vs.oem.10.n\endcsname{10}
\expandafter\def\csname res@held.vs.oem.10.neg\endcsname{0}
\expandafter\def\csname res@held.vs.oem.10.negphrase\endcsname{none of the 10}
\expandafter\def\csname res@held.vs.oem.10.pos\endcsname{10}
\expandafter\def\csname res@held.vs.oem.10.posphrase\endcsname{all 10}
\expandafter\def\csname res@held.vs.oem.2.amax\endcsname{10.0}
\expandafter\def\csname res@held.vs.oem.2.amin\endcsname{0.30}
\expandafter\def\csname res@held.vs.oem.2.max\endcsname{+9.98}
\expandafter\def\csname res@held.vs.oem.2.min\endcsname{+0.305}
\expandafter\def\csname res@held.vs.oem.2.n\endcsname{10}
\expandafter\def\csname res@held.vs.oem.2.neg\endcsname{0}
\expandafter\def\csname res@held.vs.oem.2.negphrase\endcsname{none of the 10}
\expandafter\def\csname res@held.vs.oem.2.pos\endcsname{10}
\expandafter\def\csname res@held.vs.oem.2.posphrase\endcsname{all 10}
\expandafter\def\csname res@held.vs.oem.5.amax\endcsname{8.1}
\expandafter\def\csname res@held.vs.oem.5.amin\endcsname{0.19}
\expandafter\def\csname res@held.vs.oem.5.max\endcsname{+8.13}
\expandafter\def\csname res@held.vs.oem.5.min\endcsname{+0.186}
\expandafter\def\csname res@held.vs.oem.5.n\endcsname{10}
\expandafter\def\csname res@held.vs.oem.5.neg\endcsname{0}
\expandafter\def\csname res@held.vs.oem.5.negphrase\endcsname{none of the 10}
\expandafter\def\csname res@held.vs.oem.5.pos\endcsname{10}
\expandafter\def\csname res@held.vs.oem.5.posphrase\endcsname{all 10}
\expandafter\def\csname res@held.vs.oem_pub.10.amax\endcsname{7.8}
\expandafter\def\csname res@held.vs.oem_pub.10.amin\endcsname{0.14}
\expandafter\def\csname res@held.vs.oem_pub.10.max\endcsname{+7.84}
\expandafter\def\csname res@held.vs.oem_pub.10.min\endcsname{+0.137}
\expandafter\def\csname res@held.vs.oem_pub.10.n\endcsname{9}
\expandafter\def\csname res@held.vs.oem_pub.10.neg\endcsname{0}
\expandafter\def\csname res@held.vs.oem_pub.10.negphrase\endcsname{none of the 9}
\expandafter\def\csname res@held.vs.oem_pub.10.pos\endcsname{9}
\expandafter\def\csname res@held.vs.oem_pub.10.posphrase\endcsname{all 9}
\expandafter\def\csname res@held.vs.oem_pub.2.amax\endcsname{15}
\expandafter\def\csname res@held.vs.oem_pub.2.amin\endcsname{0.31}
\expandafter\def\csname res@held.vs.oem_pub.2.max\endcsname{+15.1}
\expandafter\def\csname res@held.vs.oem_pub.2.min\endcsname{+0.310}
\expandafter\def\csname res@held.vs.oem_pub.2.n\endcsname{9}
\expandafter\def\csname res@held.vs.oem_pub.2.neg\endcsname{0}
\expandafter\def\csname res@held.vs.oem_pub.2.negphrase\endcsname{none of the 9}
\expandafter\def\csname res@held.vs.oem_pub.2.pos\endcsname{9}
\expandafter\def\csname res@held.vs.oem_pub.2.posphrase\endcsname{all 9}
\expandafter\def\csname res@held.vs.oem_pub.5.amax\endcsname{10}
\expandafter\def\csname res@held.vs.oem_pub.5.amin\endcsname{0.20}
\expandafter\def\csname res@held.vs.oem_pub.5.max\endcsname{+10.0}
\expandafter\def\csname res@held.vs.oem_pub.5.min\endcsname{+0.198}
\expandafter\def\csname res@held.vs.oem_pub.5.n\endcsname{9}
\expandafter\def\csname res@held.vs.oem_pub.5.neg\endcsname{0}
\expandafter\def\csname res@held.vs.oem_pub.5.negphrase\endcsname{none of the 9}
\expandafter\def\csname res@held.vs.oem_pub.5.pos\endcsname{9}
\expandafter\def\csname res@held.vs.oem_pub.5.posphrase\endcsname{all 9}
\expandafter\def\csname res@held.vs.running.10.amax\endcsname{0.17}
\expandafter\def\csname res@held.vs.running.10.amin\endcsname{0.00}
\expandafter\def\csname res@held.vs.running.10.max\endcsname{+0.166}
\expandafter\def\csname res@held.vs.running.10.min\endcsname{-0.003}
\expandafter\def\csname res@held.vs.running.10.n\endcsname{11}
\expandafter\def\csname res@held.vs.running.10.neg\endcsname{0}
\expandafter\def\csname res@held.vs.running.10.negphrase\endcsname{none of the 11}
\expandafter\def\csname res@held.vs.running.10.pos\endcsname{7}
\expandafter\def\csname res@held.vs.running.10.posphrase\endcsname{7 of the 11}
\expandafter\def\csname res@held.vs.running.2.amax\endcsname{0.01}
\expandafter\def\csname res@held.vs.running.2.amin\endcsname{0.32}
\expandafter\def\csname res@held.vs.running.2.max\endcsname{+0.007}
\expandafter\def\csname res@held.vs.running.2.min\endcsname{-0.322}
\expandafter\def\csname res@held.vs.running.2.n\endcsname{11}
\expandafter\def\csname res@held.vs.running.2.neg\endcsname{3}
\expandafter\def\csname res@held.vs.running.2.negphrase\endcsname{3 of the 11}
\expandafter\def\csname res@held.vs.running.2.pos\endcsname{1}
\expandafter\def\csname res@held.vs.running.2.posphrase\endcsname{1 of the 11}
\expandafter\def\csname res@held.vs.running.5.amax\endcsname{0.11}
\expandafter\def\csname res@held.vs.running.5.amin\endcsname{0.02}
\expandafter\def\csname res@held.vs.running.5.max\endcsname{+0.114}
\expandafter\def\csname res@held.vs.running.5.min\endcsname{-0.016}
\expandafter\def\csname res@held.vs.running.5.n\endcsname{11}
\expandafter\def\csname res@held.vs.running.5.neg\endcsname{1}
\expandafter\def\csname res@held.vs.running.5.negphrase\endcsname{1 of the 11}
\expandafter\def\csname res@held.vs.running.5.pos\endcsname{6}
\expandafter\def\csname res@held.vs.running.5.posphrase\endcsname{6 of the 11}
\expandafter\def\csname res@higgs_z-150.empass\endcsname{85}
\expandafter\def\csname res@higgs_z-150.empasspp\endcsname{108}
\expandafter\def\csname res@higgs_z-150.endpass\endcsname{303}
\expandafter\def\csname res@higgs_z-150.gap1\endcsname{-12.3 $\pm$ 0.3}
\expandafter\def\csname res@higgs_z-150.gap10\endcsname{+0.662 $\pm$ 0.307}
\expandafter\def\csname res@higgs_z-150.gap15\endcsname{+0.632 $\pm$ 0.277}
\expandafter\def\csname res@higgs_z-150.gap2\endcsname{-2.12 $\pm$ 0.31}
\expandafter\def\csname res@higgs_z-150.gap20\endcsname{+1.56 $\pm$ 0.18}
\expandafter\def\csname res@higgs_z-150.gap3\endcsname{-1.28 $\pm$ 0.21}
\expandafter\def\csname res@higgs_z-150.gap5\endcsname{+0.064 $\pm$ 0.274}
\expandafter\def\csname res@higgs_z-150.gappp10\endcsname{+0.120 $\pm$ 0.217}
\expandafter\def\csname res@higgs_z-150.gappp2\endcsname{-2.66 $\pm$ 0.24}
\expandafter\def\csname res@higgs_z-150.gappp5\endcsname{-0.478 $\pm$ 0.267}
\expandafter\def\csname res@higgs_z-150.ppgain\endcsname{+0.542 $\pm$ 0.214}
\expandafter\def\csname res@higgs_z-150.ppgain.a\endcsname{0.54}
\expandafter\def\csname res@higgs_z-150.reach\endcsname{5}
\expandafter\def\csname res@higgs_z-150.reachci\endcsname{10}
\expandafter\def\csname res@higgs_z-150.reachend\endcsname{10}
\expandafter\def\csname res@higgs_z-150.reachpp\endcsname{15}
\expandafter\def\csname res@higgs_z-150.reachppci\endcsname{20}
\expandafter\def\csname res@higgs_z-150.reachtrain\endcsname{5}
\expandafter\def\csname res@higgs_z-150.saving\endcsname{14}
\expandafter\def\csname res@higgs_z-150.seeds\endcsname{10}
\expandafter\def\csname res@higgs_z-150.vs.A.2\endcsname{+16.7 $\pm$ 0.2}
\expandafter\def\csname res@higgs_z-150.vs.A.2.a\endcsname{17}
\expandafter\def\csname res@higgs_z-150.vs.A.5\endcsname{+9.51 $\pm$ 0.22}
\expandafter\def\csname res@higgs_z-150.vs.A.5.a\endcsname{9.5}
\expandafter\def\csname res@higgs_z-150.vs.control.10\endcsname{-0.515 $\pm$ 0.234}
\expandafter\def\csname res@higgs_z-150.vs.control.10.a\endcsname{0.52}
\expandafter\def\csname res@higgs_z-150.vs.control.2\endcsname{-0.179 $\pm$ 0.332}
\expandafter\def\csname res@higgs_z-150.vs.control.2.a\endcsname{0.18}
\expandafter\def\csname res@higgs_z-150.vs.control.5\endcsname{-0.103 $\pm$ 0.105}
\expandafter\def\csname res@higgs_z-150.vs.control.5.a\endcsname{0.10}
\expandafter\def\csname res@higgs_z-150.vs.iem.2\endcsname{+5.70 $\pm$ 0.29}
\expandafter\def\csname res@higgs_z-150.vs.iem.2.a\endcsname{5.7}
\expandafter\def\csname res@higgs_z-150.vs.iem.5\endcsname{+4.02 $\pm$ 0.24}
\expandafter\def\csname res@higgs_z-150.vs.iem.5.a\endcsname{4.0}
\expandafter\def\csname res@higgs_z-150.vs.mass.10\endcsname{-1.19 $\pm$ 0.27}
\expandafter\def\csname res@higgs_z-150.vs.mass.10.a\endcsname{1.2}
\expandafter\def\csname res@higgs_z-150.vs.mass.2\endcsname{-0.525 $\pm$ 0.137}
\expandafter\def\csname res@higgs_z-150.vs.mass.2.a\endcsname{0.53}
\expandafter\def\csname res@higgs_z-150.vs.mass.5\endcsname{-1.43 $\pm$ 0.20}
\expandafter\def\csname res@higgs_z-150.vs.mass.5.a\endcsname{1.4}
\expandafter\def\csname res@higgs_z-150.vs.noclose.10\endcsname{+0.194 $\pm$ 0.041}
\expandafter\def\csname res@higgs_z-150.vs.noclose.10.a\endcsname{0.19}
\expandafter\def\csname res@higgs_z-150.vs.noclose.2\endcsname{-0.334 $\pm$ 0.075}
\expandafter\def\csname res@higgs_z-150.vs.noclose.2.a\endcsname{0.33}
\expandafter\def\csname res@higgs_z-150.vs.noclose.5\endcsname{+0.077 $\pm$ 0.016}
\expandafter\def\csname res@higgs_z-150.vs.noclose.5.a\endcsname{0.08}
\expandafter\def\csname res@higgs_z-150.vs.norev.10\endcsname{+3.42 $\pm$ 0.26}
\expandafter\def\csname res@higgs_z-150.vs.norev.10.a\endcsname{3.4}
\expandafter\def\csname res@higgs_z-150.vs.norev.2\endcsname{+2.06 $\pm$ 0.31}
\expandafter\def\csname res@higgs_z-150.vs.norev.2.a\endcsname{2.1}
\expandafter\def\csname res@higgs_z-150.vs.norev.5\endcsname{+3.48 $\pm$ 0.35}
\expandafter\def\csname res@higgs_z-150.vs.norev.5.a\endcsname{3.5}
\expandafter\def\csname res@higgs_z-150.vs.oem.10\endcsname{+4.16 $\pm$ 0.33}
\expandafter\def\csname res@higgs_z-150.vs.oem.10.a\endcsname{4.2}
\expandafter\def\csname res@higgs_z-150.vs.oem.2\endcsname{+4.86 $\pm$ 0.16}
\expandafter\def\csname res@higgs_z-150.vs.oem.2.a\endcsname{4.9}
\expandafter\def\csname res@higgs_z-150.vs.oem.5\endcsname{+4.58 $\pm$ 0.18}
\expandafter\def\csname res@higgs_z-150.vs.oem.5.a\endcsname{4.6}
\expandafter\def\csname res@higgs_z-150.vs.oem_pub.10\endcsname{+6.45 $\pm$ 0.21}
\expandafter\def\csname res@higgs_z-150.vs.oem_pub.10.a\endcsname{6.4}
\expandafter\def\csname res@higgs_z-150.vs.oem_pub.2\endcsname{+11.4 $\pm$ 0.4}
\expandafter\def\csname res@higgs_z-150.vs.oem_pub.2.a\endcsname{11}
\expandafter\def\csname res@higgs_z-150.vs.oem_pub.5\endcsname{+8.83 $\pm$ 0.12}
\expandafter\def\csname res@higgs_z-150.vs.oem_pub.5.a\endcsname{8.8}
\expandafter\def\csname res@kdd_z-256.empass\endcsname{52}
\expandafter\def\csname res@kdd_z-256.empasspp\endcsname{52}
\expandafter\def\csname res@kdd_z-256.endpass\endcsname{130}
\expandafter\def\csname res@kdd_z-256.gap1\endcsname{-1787.1 $\pm$ 830.6}
\expandafter\def\csname res@kdd_z-256.gap10\endcsname{+7.51 $\pm$ 0.18}
\expandafter\def\csname res@kdd_z-256.gap15\endcsname{+7.35 $\pm$ 0.15}
\expandafter\def\csname res@kdd_z-256.gap2\endcsname{+5.88 $\pm$ 0.15}
\expandafter\def\csname res@kdd_z-256.gap20\endcsname{+7.38 $\pm$ 0.17}
\expandafter\def\csname res@kdd_z-256.gap3\endcsname{+6.57 $\pm$ 0.15}
\expandafter\def\csname res@kdd_z-256.gap5\endcsname{+6.96 $\pm$ 0.15}
\expandafter\def\csname res@kdd_z-256.gappp10\endcsname{+7.52 $\pm$ 0.12}
\expandafter\def\csname res@kdd_z-256.gappp2\endcsname{+5.90 $\pm$ 0.12}
\expandafter\def\csname res@kdd_z-256.gappp5\endcsname{+6.98 $\pm$ 0.17}
\expandafter\def\csname res@kdd_z-256.ppgain\endcsname{-0.017 $\pm$ 0.154}
\expandafter\def\csname res@kdd_z-256.ppgain.a\endcsname{0.02}
\expandafter\def\csname res@kdd_z-256.reach\endcsname{2}
\expandafter\def\csname res@kdd_z-256.reachci\endcsname{2}
\expandafter\def\csname res@kdd_z-256.reachend\endcsname{2}
\expandafter\def\csname res@kdd_z-256.reachpp\endcsname{2}
\expandafter\def\csname res@kdd_z-256.reachppci\endcsname{2}
\expandafter\def\csname res@kdd_z-256.reachtrain\endcsname{2}
\expandafter\def\csname res@kdd_z-256.saving\endcsname{26}
\expandafter\def\csname res@kdd_z-256.seeds\endcsname{10}
\expandafter\def\csname res@kdd_z-256.te.gap10\endcsname{+12424.6 $\pm$ 6273.2}
\expandafter\def\csname res@kdd_z-256.te.gap2\endcsname{+12422.9 $\pm$ 6273.3}
\expandafter\def\csname res@kdd_z-256.te.gap5\endcsname{+9530.1 $\pm$ 7189.9}
\expandafter\def\csname res@kdd_z-256.te.reach\endcsname{1}
\expandafter\def\csname res@kdd_z-256.te.reachci\endcsname{1}
\expandafter\def\csname res@kdd_z-256.vs.A.2\endcsname{+45.9 $\pm$ 0.5}
\expandafter\def\csname res@kdd_z-256.vs.A.2.a\endcsname{46}
\expandafter\def\csname res@kdd_z-256.vs.A.5\endcsname{+11.4 $\pm$ 0.1}
\expandafter\def\csname res@kdd_z-256.vs.A.5.a\endcsname{11}
\expandafter\def\csname res@kdd_z-256.vs.control.10\endcsname{+4.93 $\pm$ 0.36}
\expandafter\def\csname res@kdd_z-256.vs.control.10.a\endcsname{4.9}
\expandafter\def\csname res@kdd_z-256.vs.control.2\endcsname{+6.67 $\pm$ 0.32}
\expandafter\def\csname res@kdd_z-256.vs.control.2.a\endcsname{6.7}
\expandafter\def\csname res@kdd_z-256.vs.control.5\endcsname{+1146.5 $\pm$ 1141.5}
\expandafter\def\csname res@kdd_z-256.vs.control.5.a\endcsname{1146}
\expandafter\def\csname res@kdd_z-256.vs.iem.2\endcsname{+13.7 $\pm$ 1.2}
\expandafter\def\csname res@kdd_z-256.vs.iem.2.a\endcsname{14}
\expandafter\def\csname res@kdd_z-256.vs.iem.5\endcsname{+8.55 $\pm$ 0.60}
\expandafter\def\csname res@kdd_z-256.vs.iem.5.a\endcsname{8.6}
\expandafter\def\csname res@kdd_z-256.vs.mass.10\endcsname{+3.66 $\pm$ 0.09}
\expandafter\def\csname res@kdd_z-256.vs.mass.10.a\endcsname{3.7}
\expandafter\def\csname res@kdd_z-256.vs.mass.2\endcsname{+3.95 $\pm$ 0.27}
\expandafter\def\csname res@kdd_z-256.vs.mass.2.a\endcsname{4.0}
\expandafter\def\csname res@kdd_z-256.vs.mass.5\endcsname{+3.60 $\pm$ 0.21}
\expandafter\def\csname res@kdd_z-256.vs.mass.5.a\endcsname{3.6}
\expandafter\def\csname res@kdd_z-256.vs.noclose.10\endcsname{+0.005 $\pm$ 0.007}
\expandafter\def\csname res@kdd_z-256.vs.noclose.10.a\endcsname{0.00}
\expandafter\def\csname res@kdd_z-256.vs.noclose.2\endcsname{+0.777 $\pm$ 0.849}
\expandafter\def\csname res@kdd_z-256.vs.noclose.2.a\endcsname{0.78}
\expandafter\def\csname res@kdd_z-256.vs.noclose.5\endcsname{+0.017 $\pm$ 0.010}
\expandafter\def\csname res@kdd_z-256.vs.noclose.5.a\endcsname{0.02}
\expandafter\def\csname res@kdd_z-256.vs.norev.10\endcsname{+9.69 $\pm$ 0.66}
\expandafter\def\csname res@kdd_z-256.vs.norev.10.a\endcsname{9.7}
\expandafter\def\csname res@kdd_z-256.vs.norev.2\endcsname{+10.2 $\pm$ 0.4}
\expandafter\def\csname res@kdd_z-256.vs.norev.2.a\endcsname{10}
\expandafter\def\csname res@kdd_z-256.vs.norev.5\endcsname{+11.0 $\pm$ 0.7}
\expandafter\def\csname res@kdd_z-256.vs.norev.5.a\endcsname{11}
\expandafter\def\csname res@kdd_z-256.vs.oem.10\endcsname{+23.3 $\pm$ 2.8}
\expandafter\def\csname res@kdd_z-256.vs.oem.10.a\endcsname{23}
\expandafter\def\csname res@kdd_z-256.vs.oem.2\endcsname{+41.4 $\pm$ 2.3}
\expandafter\def\csname res@kdd_z-256.vs.oem.2.a\endcsname{41}
\expandafter\def\csname res@kdd_z-256.vs.oem.5\endcsname{+27.9 $\pm$ 2.7}
\expandafter\def\csname res@kdd_z-256.vs.oem.5.a\endcsname{28}
\expandafter\def\csname res@kdd_z-256.vs.oem_pub.10\endcsname{+27.9 $\pm$ 1.3}
\expandafter\def\csname res@kdd_z-256.vs.oem_pub.10.a\endcsname{28}
\expandafter\def\csname res@kdd_z-256.vs.oem_pub.2\endcsname{+65.4 $\pm$ 4.0}
\expandafter\def\csname res@kdd_z-256.vs.oem_pub.2.a\endcsname{65}
\expandafter\def\csname res@kdd_z-256.vs.oem_pub.5\endcsname{+42.1 $\pm$ 2.7}
\expandafter\def\csname res@kdd_z-256.vs.oem_pub.5.a\endcsname{42}
\expandafter\def\csname res@mnist_255-pca50-100.empass\endcsname{61}
\expandafter\def\csname res@mnist_255-pca50-100.empasspp\endcsname{72}
\expandafter\def\csname res@mnist_255-pca50-100.endpass\endcsname{198}
\expandafter\def\csname res@mnist_255-pca50-100.gap1\endcsname{-0.426 $\pm$ 0.024}
\expandafter\def\csname res@mnist_255-pca50-100.gap10\endcsname{+0.320 $\pm$ 0.024}
\expandafter\def\csname res@mnist_255-pca50-100.gap15\endcsname{+0.269 $\pm$ 0.028}
\expandafter\def\csname res@mnist_255-pca50-100.gap2\endcsname{+0.183 $\pm$ 0.029}
\expandafter\def\csname res@mnist_255-pca50-100.gap20\endcsname{+0.284 $\pm$ 0.027}
\expandafter\def\csname res@mnist_255-pca50-100.gap3\endcsname{+0.253 $\pm$ 0.030}
\expandafter\def\csname res@mnist_255-pca50-100.gap5\endcsname{+0.257 $\pm$ 0.025}
\expandafter\def\csname res@mnist_255-pca50-100.gappp10\endcsname{+0.431 $\pm$ 0.020}
\expandafter\def\csname res@mnist_255-pca50-100.gappp2\endcsname{+0.294 $\pm$ 0.028}
\expandafter\def\csname res@mnist_255-pca50-100.gappp5\endcsname{+0.368 $\pm$ 0.022}
\expandafter\def\csname res@mnist_255-pca50-100.ppgain\endcsname{-0.111 $\pm$ 0.026}
\expandafter\def\csname res@mnist_255-pca50-100.ppgain.a\endcsname{0.11}
\expandafter\def\csname res@mnist_255-pca50-100.reach\endcsname{2}
\expandafter\def\csname res@mnist_255-pca50-100.reachci\endcsname{2}
\expandafter\def\csname res@mnist_255-pca50-100.reachend\endcsname{2}
\expandafter\def\csname res@mnist_255-pca50-100.reachpp\endcsname{2}
\expandafter\def\csname res@mnist_255-pca50-100.reachppci\endcsname{2}
\expandafter\def\csname res@mnist_255-pca50-100.reachtrain\endcsname{2}
\expandafter\def\csname res@mnist_255-pca50-100.saving\endcsname{30}
\expandafter\def\csname res@mnist_255-pca50-100.seeds\endcsname{10}
\expandafter\def\csname res@mnist_255-pca50-100.vs.A.2\endcsname{+0.938 $\pm$ 0.036}
\expandafter\def\csname res@mnist_255-pca50-100.vs.A.2.a\endcsname{0.94}
\expandafter\def\csname res@mnist_255-pca50-100.vs.A.5\endcsname{+0.594 $\pm$ 0.036}
\expandafter\def\csname res@mnist_255-pca50-100.vs.A.5.a\endcsname{0.59}
\expandafter\def\csname res@mnist_255-pca50-100.vs.control.10\endcsname{+0.248 $\pm$ 0.046}
\expandafter\def\csname res@mnist_255-pca50-100.vs.control.10.a\endcsname{0.25}
\expandafter\def\csname res@mnist_255-pca50-100.vs.control.2\endcsname{+0.315 $\pm$ 0.029}
\expandafter\def\csname res@mnist_255-pca50-100.vs.control.2.a\endcsname{0.31}
\expandafter\def\csname res@mnist_255-pca50-100.vs.control.5\endcsname{+0.231 $\pm$ 0.042}
\expandafter\def\csname res@mnist_255-pca50-100.vs.control.5.a\endcsname{0.23}
\expandafter\def\csname res@mnist_255-pca50-100.vs.iem.2\endcsname{+1.18 $\pm$ 0.09}
\expandafter\def\csname res@mnist_255-pca50-100.vs.iem.2.a\endcsname{1.2}
\expandafter\def\csname res@mnist_255-pca50-100.vs.iem.5\endcsname{+0.863 $\pm$ 0.092}
\expandafter\def\csname res@mnist_255-pca50-100.vs.iem.5.a\endcsname{0.86}
\expandafter\def\csname res@mnist_255-pca50-100.vs.mass.10\endcsname{+0.202 $\pm$ 0.032}
\expandafter\def\csname res@mnist_255-pca50-100.vs.mass.10.a\endcsname{0.20}
\expandafter\def\csname res@mnist_255-pca50-100.vs.mass.2\endcsname{+0.356 $\pm$ 0.026}
\expandafter\def\csname res@mnist_255-pca50-100.vs.mass.2.a\endcsname{0.36}
\expandafter\def\csname res@mnist_255-pca50-100.vs.mass.5\endcsname{+0.291 $\pm$ 0.032}
\expandafter\def\csname res@mnist_255-pca50-100.vs.mass.5.a\endcsname{0.29}
\expandafter\def\csname res@mnist_255-pca50-100.vs.noclose.10\endcsname{+0.004 $\pm$ 0.002}
\expandafter\def\csname res@mnist_255-pca50-100.vs.noclose.10.a\endcsname{0.00}
\expandafter\def\csname res@mnist_255-pca50-100.vs.noclose.2\endcsname{+0.000 $\pm$ 0.004}
\expandafter\def\csname res@mnist_255-pca50-100.vs.noclose.2.a\endcsname{0.00}
\expandafter\def\csname res@mnist_255-pca50-100.vs.noclose.5\endcsname{+0.004 $\pm$ 0.001}
\expandafter\def\csname res@mnist_255-pca50-100.vs.noclose.5.a\endcsname{0.00}
\expandafter\def\csname res@mnist_255-pca50-100.vs.norev.10\endcsname{+1.02 $\pm$ 0.09}
\expandafter\def\csname res@mnist_255-pca50-100.vs.norev.10.a\endcsname{1.0}
\expandafter\def\csname res@mnist_255-pca50-100.vs.norev.2\endcsname{+0.906 $\pm$ 0.083}
\expandafter\def\csname res@mnist_255-pca50-100.vs.norev.2.a\endcsname{0.91}
\expandafter\def\csname res@mnist_255-pca50-100.vs.norev.5\endcsname{+0.824 $\pm$ 0.104}
\expandafter\def\csname res@mnist_255-pca50-100.vs.norev.5.a\endcsname{0.82}
\expandafter\def\csname res@mnist_255-pca50-100.vs.oem.10\endcsname{+0.799 $\pm$ 0.029}
\expandafter\def\csname res@mnist_255-pca50-100.vs.oem.10.a\endcsname{0.80}
\expandafter\def\csname res@mnist_255-pca50-100.vs.oem.2\endcsname{+0.912 $\pm$ 0.044}
\expandafter\def\csname res@mnist_255-pca50-100.vs.oem.2.a\endcsname{0.91}
\expandafter\def\csname res@mnist_255-pca50-100.vs.oem.5\endcsname{+0.812 $\pm$ 0.028}
\expandafter\def\csname res@mnist_255-pca50-100.vs.oem.5.a\endcsname{0.81}
\expandafter\def\csname res@mnist_255-pca50-100.vs.oem_pub.10\endcsname{+0.698 $\pm$ 0.060}
\expandafter\def\csname res@mnist_255-pca50-100.vs.oem_pub.10.a\endcsname{0.70}
\expandafter\def\csname res@mnist_255-pca50-100.vs.oem_pub.2\endcsname{+0.897 $\pm$ 0.061}
\expandafter\def\csname res@mnist_255-pca50-100.vs.oem_pub.2.a\endcsname{0.90}
\expandafter\def\csname res@mnist_255-pca50-100.vs.oem_pub.5\endcsname{+0.735 $\pm$ 0.067}
\expandafter\def\csname res@mnist_255-pca50-100.vs.oem_pub.5.a\endcsname{0.73}
\expandafter\def\csname res@msd_z-256.empass\endcsname{100}
\expandafter\def\csname res@msd_z-256.empasspp\endcsname{117}
\expandafter\def\csname res@msd_z-256.endpass\endcsname{310}
\expandafter\def\csname res@msd_z-256.gap1\endcsname{-0.442 $\pm$ 0.015}
\expandafter\def\csname res@msd_z-256.gap10\endcsname{-0.033 $\pm$ 0.017}
\expandafter\def\csname res@msd_z-256.gap15\endcsname{-0.012 $\pm$ 0.017}
\expandafter\def\csname res@msd_z-256.gap2\endcsname{-0.085 $\pm$ 0.015}
\expandafter\def\csname res@msd_z-256.gap20\endcsname{+0.008 $\pm$ 0.013}
\expandafter\def\csname res@msd_z-256.gap3\endcsname{-0.047 $\pm$ 0.014}
\expandafter\def\csname res@msd_z-256.gap5\endcsname{-0.017 $\pm$ 0.016}
\expandafter\def\csname res@msd_z-256.gappp10\endcsname{-0.023 $\pm$ 0.009}
\expandafter\def\csname res@msd_z-256.gappp2\endcsname{-0.075 $\pm$ 0.012}
\expandafter\def\csname res@msd_z-256.gappp5\endcsname{-0.007 $\pm$ 0.011}
\expandafter\def\csname res@msd_z-256.ppgain\endcsname{-0.010 $\pm$ 0.017}
\expandafter\def\csname res@msd_z-256.ppgain.a\endcsname{0.01}
\expandafter\def\csname res@msd_z-256.reach\endcsname{20}
\expandafter\def\csname res@msd_z-256.reachci\endcsname{$>$20}
\expandafter\def\csname res@msd_z-256.reachend\endcsname{$>$20}
\expandafter\def\csname res@msd_z-256.reachpp\endcsname{15}
\expandafter\def\csname res@msd_z-256.reachppci\endcsname{20}
\expandafter\def\csname res@msd_z-256.reachtrain\endcsname{15}
\expandafter\def\csname res@msd_z-256.saving\endcsname{5}
\expandafter\def\csname res@msd_z-256.seeds\endcsname{10}
\expandafter\def\csname res@msd_z-256.vs.A.2\endcsname{+2.47 $\pm$ 0.02}
\expandafter\def\csname res@msd_z-256.vs.A.2.a\endcsname{2.5}
\expandafter\def\csname res@msd_z-256.vs.A.5\endcsname{+0.766 $\pm$ 0.019}
\expandafter\def\csname res@msd_z-256.vs.A.5.a\endcsname{0.77}
\expandafter\def\csname res@msd_z-256.vs.control.10\endcsname{+0.083 $\pm$ 0.019}
\expandafter\def\csname res@msd_z-256.vs.control.10.a\endcsname{0.08}
\expandafter\def\csname res@msd_z-256.vs.control.2\endcsname{+0.319 $\pm$ 0.019}
\expandafter\def\csname res@msd_z-256.vs.control.2.a\endcsname{0.32}
\expandafter\def\csname res@msd_z-256.vs.control.5\endcsname{+0.202 $\pm$ 0.017}
\expandafter\def\csname res@msd_z-256.vs.control.5.a\endcsname{0.20}
\expandafter\def\csname res@msd_z-256.vs.iem.2\endcsname{+0.813 $\pm$ 0.016}
\expandafter\def\csname res@msd_z-256.vs.iem.2.a\endcsname{0.81}
\expandafter\def\csname res@msd_z-256.vs.iem.5\endcsname{+0.526 $\pm$ 0.006}
\expandafter\def\csname res@msd_z-256.vs.iem.5.a\endcsname{0.53}
\expandafter\def\csname res@msd_z-256.vs.mass.10\endcsname{+0.015 $\pm$ 0.014}
\expandafter\def\csname res@msd_z-256.vs.mass.10.a\endcsname{0.01}
\expandafter\def\csname res@msd_z-256.vs.mass.2\endcsname{-0.004 $\pm$ 0.013}
\expandafter\def\csname res@msd_z-256.vs.mass.2.a\endcsname{0.00}
\expandafter\def\csname res@msd_z-256.vs.mass.5\endcsname{+0.020 $\pm$ 0.012}
\expandafter\def\csname res@msd_z-256.vs.mass.5.a\endcsname{0.02}
\expandafter\def\csname res@msd_z-256.vs.noclose.10\endcsname{+0.000 $\pm$ 0.000}
\expandafter\def\csname res@msd_z-256.vs.noclose.10.a\endcsname{0.00}
\expandafter\def\csname res@msd_z-256.vs.noclose.2\endcsname{+0.008 $\pm$ 0.002}
\expandafter\def\csname res@msd_z-256.vs.noclose.2.a\endcsname{0.01}
\expandafter\def\csname res@msd_z-256.vs.noclose.5\endcsname{+0.001 $\pm$ 0.001}
\expandafter\def\csname res@msd_z-256.vs.noclose.5.a\endcsname{0.00}
\expandafter\def\csname res@msd_z-256.vs.norev.10\endcsname{+0.125 $\pm$ 0.022}
\expandafter\def\csname res@msd_z-256.vs.norev.10.a\endcsname{0.12}
\expandafter\def\csname res@msd_z-256.vs.norev.2\endcsname{+0.653 $\pm$ 0.022}
\expandafter\def\csname res@msd_z-256.vs.norev.2.a\endcsname{0.65}
\expandafter\def\csname res@msd_z-256.vs.norev.5\endcsname{+0.316 $\pm$ 0.018}
\expandafter\def\csname res@msd_z-256.vs.norev.5.a\endcsname{0.32}
\expandafter\def\csname res@msd_z-256.vs.oem.10\endcsname{+0.857 $\pm$ 0.025}
\expandafter\def\csname res@msd_z-256.vs.oem.10.a\endcsname{0.86}
\expandafter\def\csname res@msd_z-256.vs.oem.2\endcsname{+1.03 $\pm$ 0.02}
\expandafter\def\csname res@msd_z-256.vs.oem.2.a\endcsname{1.0}
\expandafter\def\csname res@msd_z-256.vs.oem.5\endcsname{+1.02 $\pm$ 0.02}
\expandafter\def\csname res@msd_z-256.vs.oem.5.a\endcsname{1.0}
\expandafter\def\csname res@msd_z-256.vs.oem_pub.10\endcsname{+0.408 $\pm$ 0.032}
\expandafter\def\csname res@msd_z-256.vs.oem_pub.10.a\endcsname{0.41}
\expandafter\def\csname res@msd_z-256.vs.oem_pub.2\endcsname{+0.757 $\pm$ 0.025}
\expandafter\def\csname res@msd_z-256.vs.oem_pub.2.a\endcsname{0.76}
\expandafter\def\csname res@msd_z-256.vs.oem_pub.5\endcsname{+0.560 $\pm$ 0.011}
\expandafter\def\csname res@msd_z-256.vs.oem_pub.5.a\endcsname{0.56}
\expandafter\def\csname res@msd_z-pca25-50.empass\endcsname{50}
\expandafter\def\csname res@msd_z-pca25-50.empasspp\endcsname{63}
\expandafter\def\csname res@msd_z-pca25-50.endpass\endcsname{259}
\expandafter\def\csname res@msd_z-pca25-50.gap1\endcsname{-0.076 $\pm$ 0.007}
\expandafter\def\csname res@msd_z-pca25-50.gap10\endcsname{+0.025 $\pm$ 0.006}
\expandafter\def\csname res@msd_z-pca25-50.gap15\endcsname{+0.019 $\pm$ 0.005}
\expandafter\def\csname res@msd_z-pca25-50.gap2\endcsname{+0.021 $\pm$ 0.006}
\expandafter\def\csname res@msd_z-pca25-50.gap20\endcsname{+0.027 $\pm$ 0.005}
\expandafter\def\csname res@msd_z-pca25-50.gap3\endcsname{+0.013 $\pm$ 0.007}
\expandafter\def\csname res@msd_z-pca25-50.gap5\endcsname{+0.029 $\pm$ 0.006}
\expandafter\def\csname res@msd_z-pca25-50.gappp10\endcsname{+0.027 $\pm$ 0.006}
\expandafter\def\csname res@msd_z-pca25-50.gappp2\endcsname{+0.023 $\pm$ 0.004}
\expandafter\def\csname res@msd_z-pca25-50.gappp5\endcsname{+0.031 $\pm$ 0.003}
\expandafter\def\csname res@msd_z-pca25-50.ppgain\endcsname{-0.002 $\pm$ 0.007}
\expandafter\def\csname res@msd_z-pca25-50.ppgain.a\endcsname{0.00}
\expandafter\def\csname res@msd_z-pca25-50.reach\endcsname{2}
\expandafter\def\csname res@msd_z-pca25-50.reachci\endcsname{2}
\expandafter\def\csname res@msd_z-pca25-50.reachend\endcsname{$>$20}
\expandafter\def\csname res@msd_z-pca25-50.reachpp\endcsname{2}
\expandafter\def\csname res@msd_z-pca25-50.reachppci\endcsname{2}
\expandafter\def\csname res@msd_z-pca25-50.reachtrain\endcsname{2}
\expandafter\def\csname res@msd_z-pca25-50.saving\endcsname{22}
\expandafter\def\csname res@msd_z-pca25-50.seeds\endcsname{10}
\expandafter\def\csname res@msd_z-pca25-50.vs.A.2\endcsname{+0.504 $\pm$ 0.013}
\expandafter\def\csname res@msd_z-pca25-50.vs.A.2.a\endcsname{0.50}
\expandafter\def\csname res@msd_z-pca25-50.vs.A.5\endcsname{+0.193 $\pm$ 0.007}
\expandafter\def\csname res@msd_z-pca25-50.vs.A.5.a\endcsname{0.19}
\expandafter\def\csname res@msd_z-pca25-50.vs.control.10\endcsname{+0.029 $\pm$ 0.011}
\expandafter\def\csname res@msd_z-pca25-50.vs.control.10.a\endcsname{0.03}
\expandafter\def\csname res@msd_z-pca25-50.vs.control.2\endcsname{+0.092 $\pm$ 0.006}
\expandafter\def\csname res@msd_z-pca25-50.vs.control.2.a\endcsname{0.09}
\expandafter\def\csname res@msd_z-pca25-50.vs.control.5\endcsname{+0.053 $\pm$ 0.004}
\expandafter\def\csname res@msd_z-pca25-50.vs.control.5.a\endcsname{0.05}
\expandafter\def\csname res@msd_z-pca25-50.vs.iem.2\endcsname{+0.320 $\pm$ 0.015}
\expandafter\def\csname res@msd_z-pca25-50.vs.iem.2.a\endcsname{0.32}
\expandafter\def\csname res@msd_z-pca25-50.vs.iem.5\endcsname{+0.160 $\pm$ 0.007}
\expandafter\def\csname res@msd_z-pca25-50.vs.iem.5.a\endcsname{0.16}
\expandafter\def\csname res@msd_z-pca25-50.vs.mass.10\endcsname{-0.004 $\pm$ 0.005}
\expandafter\def\csname res@msd_z-pca25-50.vs.mass.10.a\endcsname{0.00}
\expandafter\def\csname res@msd_z-pca25-50.vs.mass.2\endcsname{+0.001 $\pm$ 0.004}
\expandafter\def\csname res@msd_z-pca25-50.vs.mass.2.a\endcsname{0.00}
\expandafter\def\csname res@msd_z-pca25-50.vs.mass.5\endcsname{+0.002 $\pm$ 0.001}
\expandafter\def\csname res@msd_z-pca25-50.vs.mass.5.a\endcsname{0.00}
\expandafter\def\csname res@msd_z-pca25-50.vs.noclose.10\endcsname{+0.000 $\pm$ 0.000}
\expandafter\def\csname res@msd_z-pca25-50.vs.noclose.10.a\endcsname{0.00}
\expandafter\def\csname res@msd_z-pca25-50.vs.noclose.2\endcsname{-0.001 $\pm$ 0.001}
\expandafter\def\csname res@msd_z-pca25-50.vs.noclose.2.a\endcsname{0.00}
\expandafter\def\csname res@msd_z-pca25-50.vs.noclose.5\endcsname{+0.000 $\pm$ 0.000}
\expandafter\def\csname res@msd_z-pca25-50.vs.noclose.5.a\endcsname{0.00}
\expandafter\def\csname res@msd_z-pca25-50.vs.norev.10\endcsname{-0.004 $\pm$ 0.007}
\expandafter\def\csname res@msd_z-pca25-50.vs.norev.10.a\endcsname{0.00}
\expandafter\def\csname res@msd_z-pca25-50.vs.norev.2\endcsname{+0.019 $\pm$ 0.005}
\expandafter\def\csname res@msd_z-pca25-50.vs.norev.2.a\endcsname{0.02}
\expandafter\def\csname res@msd_z-pca25-50.vs.norev.5\endcsname{+0.012 $\pm$ 0.006}
\expandafter\def\csname res@msd_z-pca25-50.vs.norev.5.a\endcsname{0.01}
\expandafter\def\csname res@msd_z-pca25-50.vs.oem.10\endcsname{+0.122 $\pm$ 0.007}
\expandafter\def\csname res@msd_z-pca25-50.vs.oem.10.a\endcsname{0.12}
\expandafter\def\csname res@msd_z-pca25-50.vs.oem.2\endcsname{+0.305 $\pm$ 0.011}
\expandafter\def\csname res@msd_z-pca25-50.vs.oem.2.a\endcsname{0.30}
\expandafter\def\csname res@msd_z-pca25-50.vs.oem.5\endcsname{+0.186 $\pm$ 0.003}
\expandafter\def\csname res@msd_z-pca25-50.vs.oem.5.a\endcsname{0.19}
\expandafter\def\csname res@msd_z-pca25-50.vs.oem_pub.10\endcsname{+0.137 $\pm$ 0.010}
\expandafter\def\csname res@msd_z-pca25-50.vs.oem_pub.10.a\endcsname{0.14}
\expandafter\def\csname res@msd_z-pca25-50.vs.oem_pub.2\endcsname{+0.310 $\pm$ 0.017}
\expandafter\def\csname res@msd_z-pca25-50.vs.oem_pub.2.a\endcsname{0.31}
\expandafter\def\csname res@msd_z-pca25-50.vs.oem_pub.5\endcsname{+0.198 $\pm$ 0.009}
\expandafter\def\csname res@msd_z-pca25-50.vs.oem_pub.5.a\endcsname{0.20}
\expandafter\def\csname res@power_z-256.empass\endcsname{100}
\expandafter\def\csname res@power_z-256.empasspp\endcsname{100}
\expandafter\def\csname res@power_z-256.endpass\endcsname{224}
\expandafter\def\csname res@power_z-256.gap1\endcsname{-4.52 $\pm$ 0.12}
\expandafter\def\csname res@power_z-256.gap10\endcsname{+0.909 $\pm$ 0.082}
\expandafter\def\csname res@power_z-256.gap15\endcsname{+1.13 $\pm$ 0.07}
\expandafter\def\csname res@power_z-256.gap2\endcsname{+0.715 $\pm$ 0.094}
\expandafter\def\csname res@power_z-256.gap20\endcsname{+1.19 $\pm$ 0.11}
\expandafter\def\csname res@power_z-256.gap3\endcsname{+0.775 $\pm$ 0.109}
\expandafter\def\csname res@power_z-256.gap5\endcsname{+0.829 $\pm$ 0.127}
\expandafter\def\csname res@power_z-256.gappp10\endcsname{+1.95 $\pm$ 0.09}
\expandafter\def\csname res@power_z-256.gappp2\endcsname{+1.75 $\pm$ 0.08}
\expandafter\def\csname res@power_z-256.gappp5\endcsname{+1.87 $\pm$ 0.12}
\expandafter\def\csname res@power_z-256.ppgain\endcsname{-1.04 $\pm$ 0.08}
\expandafter\def\csname res@power_z-256.ppgain.a\endcsname{1.0}
\expandafter\def\csname res@power_z-256.reach\endcsname{2}
\expandafter\def\csname res@power_z-256.reachci\endcsname{2}
\expandafter\def\csname res@power_z-256.reachend\endcsname{2}
\expandafter\def\csname res@power_z-256.reachpp\endcsname{2}
\expandafter\def\csname res@power_z-256.reachppci\endcsname{2}
\expandafter\def\csname res@power_z-256.reachtrain\endcsname{2}
\expandafter\def\csname res@power_z-256.saving\endcsname{50}
\expandafter\def\csname res@power_z-256.seeds\endcsname{10}
\expandafter\def\csname res@power_z-256.vs.A.2\endcsname{+12.8 $\pm$ 0.1}
\expandafter\def\csname res@power_z-256.vs.A.2.a\endcsname{13}
\expandafter\def\csname res@power_z-256.vs.A.5\endcsname{+8.26 $\pm$ 0.08}
\expandafter\def\csname res@power_z-256.vs.A.5.a\endcsname{8.3}
\expandafter\def\csname res@power_z-256.vs.control.10\endcsname{+1.66 $\pm$ 0.19}
\expandafter\def\csname res@power_z-256.vs.control.10.a\endcsname{1.7}
\expandafter\def\csname res@power_z-256.vs.control.2\endcsname{+5.01 $\pm$ 0.24}
\expandafter\def\csname res@power_z-256.vs.control.2.a\endcsname{5.0}
\expandafter\def\csname res@power_z-256.vs.control.5\endcsname{+2.97 $\pm$ 0.24}
\expandafter\def\csname res@power_z-256.vs.control.5.a\endcsname{3.0}
\expandafter\def\csname res@power_z-256.vs.iem.2\endcsname{+7.80 $\pm$ 0.13}
\expandafter\def\csname res@power_z-256.vs.iem.2.a\endcsname{7.8}
\expandafter\def\csname res@power_z-256.vs.iem.5\endcsname{+5.62 $\pm$ 0.29}
\expandafter\def\csname res@power_z-256.vs.iem.5.a\endcsname{5.6}
\expandafter\def\csname res@power_z-256.vs.mass.10\endcsname{+0.200 $\pm$ 0.119}
\expandafter\def\csname res@power_z-256.vs.mass.10.a\endcsname{0.20}
\expandafter\def\csname res@power_z-256.vs.mass.2\endcsname{+0.358 $\pm$ 0.091}
\expandafter\def\csname res@power_z-256.vs.mass.2.a\endcsname{0.36}
\expandafter\def\csname res@power_z-256.vs.mass.5\endcsname{+0.299 $\pm$ 0.080}
\expandafter\def\csname res@power_z-256.vs.mass.5.a\endcsname{0.30}
\expandafter\def\csname res@power_z-256.vs.noclose.10\endcsname{+0.001 $\pm$ 0.000}
\expandafter\def\csname res@power_z-256.vs.noclose.10.a\endcsname{0.00}
\expandafter\def\csname res@power_z-256.vs.noclose.2\endcsname{-0.029 $\pm$ 0.020}
\expandafter\def\csname res@power_z-256.vs.noclose.2.a\endcsname{0.03}
\expandafter\def\csname res@power_z-256.vs.noclose.5\endcsname{-0.001 $\pm$ 0.002}
\expandafter\def\csname res@power_z-256.vs.noclose.5.a\endcsname{0.00}
\expandafter\def\csname res@power_z-256.vs.norev.10\endcsname{+2.86 $\pm$ 0.18}
\expandafter\def\csname res@power_z-256.vs.norev.10.a\endcsname{2.9}
\expandafter\def\csname res@power_z-256.vs.norev.2\endcsname{+3.46 $\pm$ 0.14}
\expandafter\def\csname res@power_z-256.vs.norev.2.a\endcsname{3.5}
\expandafter\def\csname res@power_z-256.vs.norev.5\endcsname{+3.73 $\pm$ 0.18}
\expandafter\def\csname res@power_z-256.vs.norev.5.a\endcsname{3.7}
\expandafter\def\csname res@power_z-256.vs.oem.10\endcsname{+4.79 $\pm$ 0.22}
\expandafter\def\csname res@power_z-256.vs.oem.10.a\endcsname{4.8}
\expandafter\def\csname res@power_z-256.vs.oem.2\endcsname{+6.86 $\pm$ 0.10}
\expandafter\def\csname res@power_z-256.vs.oem.2.a\endcsname{6.9}
\expandafter\def\csname res@power_z-256.vs.oem.5\endcsname{+5.47 $\pm$ 0.18}
\expandafter\def\csname res@power_z-256.vs.oem.5.a\endcsname{5.5}
\expandafter\def\csname res@power_z-256.vs.oem_pub.10\endcsname{+6.16 $\pm$ 0.29}
\expandafter\def\csname res@power_z-256.vs.oem_pub.10.a\endcsname{6.2}
\expandafter\def\csname res@power_z-256.vs.oem_pub.2\endcsname{+8.59 $\pm$ 0.13}
\expandafter\def\csname res@power_z-256.vs.oem_pub.2.a\endcsname{8.6}
\expandafter\def\csname res@power_z-256.vs.oem_pub.5\endcsname{+7.43 $\pm$ 0.16}
\expandafter\def\csname res@power_z-256.vs.oem_pub.5.a\endcsname{7.4}
\expandafter\def\csname res@sensit_z-100.empass\endcsname{110}
\expandafter\def\csname res@sensit_z-100.empasspp\endcsname{116}
\expandafter\def\csname res@sensit_z-100.endpass\endcsname{310}
\expandafter\def\csname res@sensit_z-100.gap1\endcsname{-5.75 $\pm$ 0.25}
\expandafter\def\csname res@sensit_z-100.gap10\endcsname{+1.80 $\pm$ 0.07}
\expandafter\def\csname res@sensit_z-100.gap15\endcsname{+2.02 $\pm$ 0.10}
\expandafter\def\csname res@sensit_z-100.gap2\endcsname{+1.13 $\pm$ 0.12}
\expandafter\def\csname res@sensit_z-100.gap20\endcsname{+1.80 $\pm$ 0.13}
\expandafter\def\csname res@sensit_z-100.gap3\endcsname{+1.39 $\pm$ 0.11}
\expandafter\def\csname res@sensit_z-100.gap5\endcsname{+1.63 $\pm$ 0.11}
\expandafter\def\csname res@sensit_z-100.gappp10\endcsname{+1.61 $\pm$ 0.12}
\expandafter\def\csname res@sensit_z-100.gappp2\endcsname{+0.936 $\pm$ 0.108}
\expandafter\def\csname res@sensit_z-100.gappp5\endcsname{+1.44 $\pm$ 0.15}
\expandafter\def\csname res@sensit_z-100.ppgain\endcsname{+0.189 $\pm$ 0.145}
\expandafter\def\csname res@sensit_z-100.ppgain.a\endcsname{0.19}
\expandafter\def\csname res@sensit_z-100.reach\endcsname{2}
\expandafter\def\csname res@sensit_z-100.reachci\endcsname{2}
\expandafter\def\csname res@sensit_z-100.reachend\endcsname{2}
\expandafter\def\csname res@sensit_z-100.reachpp\endcsname{2}
\expandafter\def\csname res@sensit_z-100.reachppci\endcsname{2}
\expandafter\def\csname res@sensit_z-100.reachtrain\endcsname{2}
\expandafter\def\csname res@sensit_z-100.saving\endcsname{55}
\expandafter\def\csname res@sensit_z-100.seeds\endcsname{10}
\expandafter\def\csname res@sensit_z-100.vs.A.2\endcsname{+71.2 $\pm$ 0.3}
\expandafter\def\csname res@sensit_z-100.vs.A.2.a\endcsname{71}
\expandafter\def\csname res@sensit_z-100.vs.A.5\endcsname{+20.5 $\pm$ 0.2}
\expandafter\def\csname res@sensit_z-100.vs.A.5.a\endcsname{21}
\expandafter\def\csname res@sensit_z-100.vs.control.10\endcsname{+1.37 $\pm$ 0.21}
\expandafter\def\csname res@sensit_z-100.vs.control.10.a\endcsname{1.4}
\expandafter\def\csname res@sensit_z-100.vs.control.2\endcsname{+1.81 $\pm$ 0.31}
\expandafter\def\csname res@sensit_z-100.vs.control.2.a\endcsname{1.8}
\expandafter\def\csname res@sensit_z-100.vs.control.5\endcsname{+1.55 $\pm$ 0.24}
\expandafter\def\csname res@sensit_z-100.vs.control.5.a\endcsname{1.6}
\expandafter\def\csname res@sensit_z-100.vs.iem.2\endcsname{+14.4 $\pm$ 0.5}
\expandafter\def\csname res@sensit_z-100.vs.iem.2.a\endcsname{14}
\expandafter\def\csname res@sensit_z-100.vs.iem.5\endcsname{+9.21 $\pm$ 0.46}
\expandafter\def\csname res@sensit_z-100.vs.iem.5.a\endcsname{9.2}
\expandafter\def\csname res@sensit_z-100.vs.mass.10\endcsname{+0.586 $\pm$ 0.064}
\expandafter\def\csname res@sensit_z-100.vs.mass.10.a\endcsname{0.59}
\expandafter\def\csname res@sensit_z-100.vs.mass.2\endcsname{+1.30 $\pm$ 0.10}
\expandafter\def\csname res@sensit_z-100.vs.mass.2.a\endcsname{1.3}
\expandafter\def\csname res@sensit_z-100.vs.mass.5\endcsname{+0.704 $\pm$ 0.127}
\expandafter\def\csname res@sensit_z-100.vs.mass.5.a\endcsname{0.70}
\expandafter\def\csname res@sensit_z-100.vs.noclose.10\endcsname{+0.006 $\pm$ 0.002}
\expandafter\def\csname res@sensit_z-100.vs.noclose.10.a\endcsname{0.01}
\expandafter\def\csname res@sensit_z-100.vs.noclose.2\endcsname{+0.001 $\pm$ 0.019}
\expandafter\def\csname res@sensit_z-100.vs.noclose.2.a\endcsname{0.00}
\expandafter\def\csname res@sensit_z-100.vs.noclose.5\endcsname{+0.031 $\pm$ 0.003}
\expandafter\def\csname res@sensit_z-100.vs.noclose.5.a\endcsname{0.03}
\expandafter\def\csname res@sensit_z-100.vs.norev.10\endcsname{+5.50 $\pm$ 0.57}
\expandafter\def\csname res@sensit_z-100.vs.norev.10.a\endcsname{5.5}
\expandafter\def\csname res@sensit_z-100.vs.norev.2\endcsname{+7.47 $\pm$ 0.53}
\expandafter\def\csname res@sensit_z-100.vs.norev.2.a\endcsname{7.5}
\expandafter\def\csname res@sensit_z-100.vs.norev.5\endcsname{+7.44 $\pm$ 0.62}
\expandafter\def\csname res@sensit_z-100.vs.norev.5.a\endcsname{7.4}
\expandafter\def\csname res@sensit_z-100.vs.oem.10\endcsname{+7.38 $\pm$ 0.43}
\expandafter\def\csname res@sensit_z-100.vs.oem.10.a\endcsname{7.4}
\expandafter\def\csname res@sensit_z-100.vs.oem.2\endcsname{+9.98 $\pm$ 0.44}
\expandafter\def\csname res@sensit_z-100.vs.oem.2.a\endcsname{10.0}
\expandafter\def\csname res@sensit_z-100.vs.oem.5\endcsname{+8.13 $\pm$ 0.43}
\expandafter\def\csname res@sensit_z-100.vs.oem.5.a\endcsname{8.1}
\expandafter\def\csname res@sensit_z-100.vs.oem_pub.10\endcsname{+7.84 $\pm$ 0.56}
\expandafter\def\csname res@sensit_z-100.vs.oem_pub.10.a\endcsname{7.8}
\expandafter\def\csname res@sensit_z-100.vs.oem_pub.2\endcsname{+15.1 $\pm$ 0.4}
\expandafter\def\csname res@sensit_z-100.vs.oem_pub.2.a\endcsname{15}
\expandafter\def\csname res@sensit_z-100.vs.oem_pub.5\endcsname{+10.0 $\pm$ 0.5}
\expandafter\def\csname res@sensit_z-100.vs.oem_pub.5.a\endcsname{10}
\expandafter\def\csname res@shuttle_z-64.empass\endcsname{58}
\expandafter\def\csname res@shuttle_z-64.empasspp\endcsname{64}
\expandafter\def\csname res@shuttle_z-64.endpass\endcsname{123}
\expandafter\def\csname res@shuttle_z-64.gap1\endcsname{-3.14 $\pm$ 0.12}
\expandafter\def\csname res@shuttle_z-64.gap10\endcsname{+0.910 $\pm$ 0.142}
\expandafter\def\csname res@shuttle_z-64.gap15\endcsname{+0.982 $\pm$ 0.154}
\expandafter\def\csname res@shuttle_z-64.gap2\endcsname{+0.321 $\pm$ 0.162}
\expandafter\def\csname res@shuttle_z-64.gap20\endcsname{+1.04 $\pm$ 0.12}
\expandafter\def\csname res@shuttle_z-64.gap3\endcsname{+0.553 $\pm$ 0.166}
\expandafter\def\csname res@shuttle_z-64.gap5\endcsname{+0.846 $\pm$ 0.179}
\expandafter\def\csname res@shuttle_z-64.gappp10\endcsname{+3.20 $\pm$ 0.15}
\expandafter\def\csname res@shuttle_z-64.gappp2\endcsname{+2.61 $\pm$ 0.11}
\expandafter\def\csname res@shuttle_z-64.gappp5\endcsname{+3.13 $\pm$ 0.21}
\expandafter\def\csname res@shuttle_z-64.ppgain\endcsname{-2.29 $\pm$ 0.18}
\expandafter\def\csname res@shuttle_z-64.ppgain.a\endcsname{2.3}
\expandafter\def\csname res@shuttle_z-64.reach\endcsname{2}
\expandafter\def\csname res@shuttle_z-64.reachci\endcsname{2}
\expandafter\def\csname res@shuttle_z-64.reachend\endcsname{2}
\expandafter\def\csname res@shuttle_z-64.reachpp\endcsname{2}
\expandafter\def\csname res@shuttle_z-64.reachppci\endcsname{2}
\expandafter\def\csname res@shuttle_z-64.reachtrain\endcsname{2}
\expandafter\def\csname res@shuttle_z-64.saving\endcsname{27}
\expandafter\def\csname res@shuttle_z-64.seeds\endcsname{10}
\expandafter\def\csname res@shuttle_z-64.vs.A.2\endcsname{+5.35 $\pm$ 0.09}
\expandafter\def\csname res@shuttle_z-64.vs.A.2.a\endcsname{5.4}
\expandafter\def\csname res@shuttle_z-64.vs.A.5\endcsname{+3.69 $\pm$ 0.16}
\expandafter\def\csname res@shuttle_z-64.vs.A.5.a\endcsname{3.7}
\expandafter\def\csname res@shuttle_z-64.vs.control.10\endcsname{+0.382 $\pm$ 0.101}
\expandafter\def\csname res@shuttle_z-64.vs.control.10.a\endcsname{0.38}
\expandafter\def\csname res@shuttle_z-64.vs.control.2\endcsname{+0.968 $\pm$ 0.211}
\expandafter\def\csname res@shuttle_z-64.vs.control.2.a\endcsname{0.97}
\expandafter\def\csname res@shuttle_z-64.vs.control.5\endcsname{+0.687 $\pm$ 0.080}
\expandafter\def\csname res@shuttle_z-64.vs.control.5.a\endcsname{0.69}
\expandafter\def\csname res@shuttle_z-64.vs.iem.2\endcsname{+4.40 $\pm$ 0.12}
\expandafter\def\csname res@shuttle_z-64.vs.iem.2.a\endcsname{4.4}
\expandafter\def\csname res@shuttle_z-64.vs.iem.5\endcsname{+2.27 $\pm$ 0.11}
\expandafter\def\csname res@shuttle_z-64.vs.iem.5.a\endcsname{2.3}
\expandafter\def\csname res@shuttle_z-64.vs.mass.10\endcsname{-0.068 $\pm$ 0.142}
\expandafter\def\csname res@shuttle_z-64.vs.mass.10.a\endcsname{0.07}
\expandafter\def\csname res@shuttle_z-64.vs.mass.2\endcsname{+0.062 $\pm$ 0.110}
\expandafter\def\csname res@shuttle_z-64.vs.mass.2.a\endcsname{0.06}
\expandafter\def\csname res@shuttle_z-64.vs.mass.5\endcsname{-0.051 $\pm$ 0.113}
\expandafter\def\csname res@shuttle_z-64.vs.mass.5.a\endcsname{0.05}
\expandafter\def\csname res@shuttle_z-64.vs.noclose.10\endcsname{-0.002 $\pm$ 0.009}
\expandafter\def\csname res@shuttle_z-64.vs.noclose.10.a\endcsname{0.00}
\expandafter\def\csname res@shuttle_z-64.vs.noclose.2\endcsname{-0.049 $\pm$ 0.004}
\expandafter\def\csname res@shuttle_z-64.vs.noclose.2.a\endcsname{0.05}
\expandafter\def\csname res@shuttle_z-64.vs.noclose.5\endcsname{+0.008 $\pm$ 0.001}
\expandafter\def\csname res@shuttle_z-64.vs.noclose.5.a\endcsname{0.01}
\expandafter\def\csname res@shuttle_z-64.vs.norev.10\endcsname{+0.217 $\pm$ 0.147}
\expandafter\def\csname res@shuttle_z-64.vs.norev.10.a\endcsname{0.22}
\expandafter\def\csname res@shuttle_z-64.vs.norev.2\endcsname{+0.698 $\pm$ 0.272}
\expandafter\def\csname res@shuttle_z-64.vs.norev.2.a\endcsname{0.70}
\expandafter\def\csname res@shuttle_z-64.vs.norev.5\endcsname{+0.216 $\pm$ 0.207}
\expandafter\def\csname res@shuttle_z-64.vs.norev.5.a\endcsname{0.22}
\expandafter\def\csname res@shuttle_z-64.vs.oem.10\endcsname{+1.54 $\pm$ 0.09}
\expandafter\def\csname res@shuttle_z-64.vs.oem.10.a\endcsname{1.5}
\expandafter\def\csname res@shuttle_z-64.vs.oem.2\endcsname{+3.08 $\pm$ 0.06}
\expandafter\def\csname res@shuttle_z-64.vs.oem.2.a\endcsname{3.1}
\expandafter\def\csname res@shuttle_z-64.vs.oem.5\endcsname{+2.09 $\pm$ 0.12}
\expandafter\def\csname res@shuttle_z-64.vs.oem.5.a\endcsname{2.1}
\expandafter\def\csname res@shuttle_z-64.vs.oem_pub.10\endcsname{+3.06 $\pm$ 0.16}
\expandafter\def\csname res@shuttle_z-64.vs.oem_pub.10.a\endcsname{3.1}
\expandafter\def\csname res@shuttle_z-64.vs.oem_pub.2\endcsname{+5.16 $\pm$ 0.12}
\expandafter\def\csname res@shuttle_z-64.vs.oem_pub.2.a\endcsname{5.2}
\expandafter\def\csname res@shuttle_z-64.vs.oem_pub.5\endcsname{+4.28 $\pm$ 0.21}
\expandafter\def\csname res@shuttle_z-64.vs.oem_pub.5.a\endcsname{4.3}
\expandafter\def\csname res@sift950k-dq-1024.empass\endcsname{110}
\expandafter\def\csname res@sift950k-dq-1024.empasspp\endcsname{118}
\expandafter\def\csname res@sift950k-dq-1024.endpass\endcsname{310}
\expandafter\def\csname res@sift950k-dq-1024.gap1\endcsname{-4.23 $\pm$ 0.04}
\expandafter\def\csname res@sift950k-dq-1024.gap10\endcsname{-0.076 $\pm$ 0.019}
\expandafter\def\csname res@sift950k-dq-1024.gap15\endcsname{-0.029 $\pm$ 0.022}
\expandafter\def\csname res@sift950k-dq-1024.gap2\endcsname{-0.795 $\pm$ 0.027}
\expandafter\def\csname res@sift950k-dq-1024.gap20\endcsname{+0.074 $\pm$ 0.022}
\expandafter\def\csname res@sift950k-dq-1024.gap3\endcsname{-0.464 $\pm$ 0.021}
\expandafter\def\csname res@sift950k-dq-1024.gap5\endcsname{-0.219 $\pm$ 0.019}
\expandafter\def\csname res@sift950k-dq-1024.gappp10\endcsname{-0.055 $\pm$ 0.021}
\expandafter\def\csname res@sift950k-dq-1024.gappp2\endcsname{-0.773 $\pm$ 0.025}
\expandafter\def\csname res@sift950k-dq-1024.gappp5\endcsname{-0.197 $\pm$ 0.025}
\expandafter\def\csname res@sift950k-dq-1024.ppgain\endcsname{-0.022 $\pm$ 0.025}
\expandafter\def\csname res@sift950k-dq-1024.ppgain.a\endcsname{0.02}
\expandafter\def\csname res@sift950k-dq-1024.reach\endcsname{20}
\expandafter\def\csname res@sift950k-dq-1024.reachci\endcsname{20}
\expandafter\def\csname res@sift950k-dq-1024.reachend\endcsname{$>$20}
\expandafter\def\csname res@sift950k-dq-1024.reachpp\endcsname{15}
\expandafter\def\csname res@sift950k-dq-1024.reachppci\endcsname{20}
\expandafter\def\csname res@sift950k-dq-1024.reachtrain\endcsname{15}
\expandafter\def\csname res@sift950k-dq-1024.saving\endcsname{6}
\expandafter\def\csname res@sift950k-dq-1024.seeds\endcsname{10}
\expandafter\def\csname res@sift950k-dq-1024.vs.A.2\endcsname{+17.8 $\pm$ 0.0}
\expandafter\def\csname res@sift950k-dq-1024.vs.A.2.a\endcsname{18}
\expandafter\def\csname res@sift950k-dq-1024.vs.A.5\endcsname{+6.50 $\pm$ 0.02}
\expandafter\def\csname res@sift950k-dq-1024.vs.A.5.a\endcsname{6.5}
\expandafter\def\csname res@sift950k-dq-1024.vs.control.10\endcsname{+0.134 $\pm$ 0.021}
\expandafter\def\csname res@sift950k-dq-1024.vs.control.10.a\endcsname{0.13}
\expandafter\def\csname res@sift950k-dq-1024.vs.control.2\endcsname{+0.159 $\pm$ 0.039}
\expandafter\def\csname res@sift950k-dq-1024.vs.control.2.a\endcsname{0.16}
\expandafter\def\csname res@sift950k-dq-1024.vs.control.5\endcsname{+0.201 $\pm$ 0.027}
\expandafter\def\csname res@sift950k-dq-1024.vs.control.5.a\endcsname{0.20}
\expandafter\def\csname res@sift950k-dq-1024.vs.iem.2\endcsname{+4.16 $\pm$ 0.09}
\expandafter\def\csname res@sift950k-dq-1024.vs.iem.2.a\endcsname{4.2}
\expandafter\def\csname res@sift950k-dq-1024.vs.iem.5\endcsname{+2.07 $\pm$ 0.06}
\expandafter\def\csname res@sift950k-dq-1024.vs.iem.5.a\endcsname{2.1}
\expandafter\def\csname res@sift950k-dq-1024.vs.mass.10\endcsname{+0.015 $\pm$ 0.013}
\expandafter\def\csname res@sift950k-dq-1024.vs.mass.10.a\endcsname{0.02}
\expandafter\def\csname res@sift950k-dq-1024.vs.mass.2\endcsname{+0.335 $\pm$ 0.022}
\expandafter\def\csname res@sift950k-dq-1024.vs.mass.2.a\endcsname{0.33}
\expandafter\def\csname res@sift950k-dq-1024.vs.mass.5\endcsname{+0.235 $\pm$ 0.023}
\expandafter\def\csname res@sift950k-dq-1024.vs.mass.5.a\endcsname{0.24}
\expandafter\def\csname res@sift950k-dq-1024.vs.noclose.10\endcsname{+0.007 $\pm$ 0.000}
\expandafter\def\csname res@sift950k-dq-1024.vs.noclose.10.a\endcsname{0.01}
\expandafter\def\csname res@sift950k-dq-1024.vs.noclose.2\endcsname{-0.097 $\pm$ 0.007}
\expandafter\def\csname res@sift950k-dq-1024.vs.noclose.2.a\endcsname{0.10}
\expandafter\def\csname res@sift950k-dq-1024.vs.noclose.5\endcsname{+0.005 $\pm$ 0.001}
\expandafter\def\csname res@sift950k-dq-1024.vs.noclose.5.a\endcsname{0.00}
\expandafter\def\csname res@sift950k-dq-1024.vs.norev.10\endcsname{+0.223 $\pm$ 0.030}
\expandafter\def\csname res@sift950k-dq-1024.vs.norev.10.a\endcsname{0.22}
\expandafter\def\csname res@sift950k-dq-1024.vs.norev.2\endcsname{+1.87 $\pm$ 0.04}
\expandafter\def\csname res@sift950k-dq-1024.vs.norev.2.a\endcsname{1.9}
\expandafter\def\csname res@sift950k-dq-1024.vs.norev.5\endcsname{+2.59 $\pm$ 0.04}
\expandafter\def\csname res@sift950k-dq-1024.vs.norev.5.a\endcsname{2.6}
\expandafter\def\csname res@sift950k-dq-1024.vs.oem.10\endcsname{+0.908 $\pm$ 0.036}
\expandafter\def\csname res@sift950k-dq-1024.vs.oem.10.a\endcsname{0.91}
\expandafter\def\csname res@sift950k-dq-1024.vs.oem.2\endcsname{+1.66 $\pm$ 0.03}
\expandafter\def\csname res@sift950k-dq-1024.vs.oem.2.a\endcsname{1.7}
\expandafter\def\csname res@sift950k-dq-1024.vs.oem.5\endcsname{+1.20 $\pm$ 0.04}
\expandafter\def\csname res@sift950k-dq-1024.vs.oem.5.a\endcsname{1.2}
\expandafter\def\csname res@sift950k-dq-1024.vs.oem_pub.10\endcsname{+1.91 $\pm$ 0.02}
\expandafter\def\csname res@sift950k-dq-1024.vs.oem_pub.10.a\endcsname{1.9}
\expandafter\def\csname res@sift950k-dq-1024.vs.oem_pub.2\endcsname{+4.37 $\pm$ 0.07}
\expandafter\def\csname res@sift950k-dq-1024.vs.oem_pub.2.a\endcsname{4.4}
\expandafter\def\csname res@sift950k-dq-1024.vs.oem_pub.5\endcsname{+2.82 $\pm$ 0.05}
\expandafter\def\csname res@sift950k-dq-1024.vs.oem_pub.5.a\endcsname{2.8}
\expandafter\def\csname res@sift950k-dq-256.empass\endcsname{110}
\expandafter\def\csname res@sift950k-dq-256.empasspp\endcsname{117}
\expandafter\def\csname res@sift950k-dq-256.endpass\endcsname{310}
\expandafter\def\csname res@sift950k-dq-256.gap1\endcsname{-5.13 $\pm$ 0.04}
\expandafter\def\csname res@sift950k-dq-256.gap10\endcsname{+0.046 $\pm$ 0.025}
\expandafter\def\csname res@sift950k-dq-256.gap15\endcsname{-0.017 $\pm$ 0.025}
\expandafter\def\csname res@sift950k-dq-256.gap2\endcsname{-0.472 $\pm$ 0.017}
\expandafter\def\csname res@sift950k-dq-256.gap20\endcsname{+0.052 $\pm$ 0.029}
\expandafter\def\csname res@sift950k-dq-256.gap3\endcsname{-0.308 $\pm$ 0.016}
\expandafter\def\csname res@sift950k-dq-256.gap5\endcsname{-0.161 $\pm$ 0.027}
\expandafter\def\csname res@sift950k-dq-256.gappp10\endcsname{+0.006 $\pm$ 0.034}
\expandafter\def\csname res@sift950k-dq-256.gappp2\endcsname{-0.513 $\pm$ 0.024}
\expandafter\def\csname res@sift950k-dq-256.gappp5\endcsname{-0.201 $\pm$ 0.037}
\expandafter\def\csname res@sift950k-dq-256.ppgain\endcsname{+0.041 $\pm$ 0.024}
\expandafter\def\csname res@sift950k-dq-256.ppgain.a\endcsname{0.04}
\expandafter\def\csname res@sift950k-dq-256.reach\endcsname{10}
\expandafter\def\csname res@sift950k-dq-256.reachci\endcsname{10}
\expandafter\def\csname res@sift950k-dq-256.reachend\endcsname{$>$20}
\expandafter\def\csname res@sift950k-dq-256.reachpp\endcsname{$>$20}
\expandafter\def\csname res@sift950k-dq-256.reachppci\endcsname{$>$20}
\expandafter\def\csname res@sift950k-dq-256.reachtrain\endcsname{20}
\expandafter\def\csname res@sift950k-dq-256.saving\endcsname{11}
\expandafter\def\csname res@sift950k-dq-256.seeds\endcsname{10}
\expandafter\def\csname res@sift950k-dq-256.vs.A.2\endcsname{+15.9 $\pm$ 0.0}
\expandafter\def\csname res@sift950k-dq-256.vs.A.2.a\endcsname{16}
\expandafter\def\csname res@sift950k-dq-256.vs.A.5\endcsname{+6.33 $\pm$ 0.04}
\expandafter\def\csname res@sift950k-dq-256.vs.A.5.a\endcsname{6.3}
\expandafter\def\csname res@sift950k-dq-256.vs.control.10\endcsname{+0.372 $\pm$ 0.047}
\expandafter\def\csname res@sift950k-dq-256.vs.control.10.a\endcsname{0.37}
\expandafter\def\csname res@sift950k-dq-256.vs.control.2\endcsname{+0.798 $\pm$ 0.027}
\expandafter\def\csname res@sift950k-dq-256.vs.control.2.a\endcsname{0.80}
\expandafter\def\csname res@sift950k-dq-256.vs.control.5\endcsname{+0.409 $\pm$ 0.047}
\expandafter\def\csname res@sift950k-dq-256.vs.control.5.a\endcsname{0.41}
\expandafter\def\csname res@sift950k-dq-256.vs.iem.2\endcsname{+5.27 $\pm$ 0.03}
\expandafter\def\csname res@sift950k-dq-256.vs.iem.2.a\endcsname{5.3}
\expandafter\def\csname res@sift950k-dq-256.vs.iem.5\endcsname{+2.43 $\pm$ 0.03}
\expandafter\def\csname res@sift950k-dq-256.vs.iem.5.a\endcsname{2.4}
\expandafter\def\csname res@sift950k-dq-256.vs.mass.10\endcsname{+0.038 $\pm$ 0.013}
\expandafter\def\csname res@sift950k-dq-256.vs.mass.10.a\endcsname{0.04}
\expandafter\def\csname res@sift950k-dq-256.vs.mass.2\endcsname{+0.170 $\pm$ 0.023}
\expandafter\def\csname res@sift950k-dq-256.vs.mass.2.a\endcsname{0.17}
\expandafter\def\csname res@sift950k-dq-256.vs.mass.5\endcsname{+0.067 $\pm$ 0.009}
\expandafter\def\csname res@sift950k-dq-256.vs.mass.5.a\endcsname{0.07}
\expandafter\def\csname res@sift950k-dq-256.vs.noclose.10\endcsname{+0.005 $\pm$ 0.001}
\expandafter\def\csname res@sift950k-dq-256.vs.noclose.10.a\endcsname{0.00}
\expandafter\def\csname res@sift950k-dq-256.vs.noclose.2\endcsname{-0.043 $\pm$ 0.008}
\expandafter\def\csname res@sift950k-dq-256.vs.noclose.2.a\endcsname{0.04}
\expandafter\def\csname res@sift950k-dq-256.vs.noclose.5\endcsname{+0.002 $\pm$ 0.001}
\expandafter\def\csname res@sift950k-dq-256.vs.noclose.5.a\endcsname{0.00}
\expandafter\def\csname res@sift950k-dq-256.vs.norev.10\endcsname{+0.067 $\pm$ 0.017}
\expandafter\def\csname res@sift950k-dq-256.vs.norev.10.a\endcsname{0.07}
\expandafter\def\csname res@sift950k-dq-256.vs.norev.2\endcsname{+1.03 $\pm$ 0.04}
\expandafter\def\csname res@sift950k-dq-256.vs.norev.2.a\endcsname{1.0}
\expandafter\def\csname res@sift950k-dq-256.vs.norev.5\endcsname{+0.073 $\pm$ 0.011}
\expandafter\def\csname res@sift950k-dq-256.vs.norev.5.a\endcsname{0.07}
\expandafter\def\csname res@sift950k-dq-256.vs.oem.10\endcsname{+1.12 $\pm$ 0.02}
\expandafter\def\csname res@sift950k-dq-256.vs.oem.10.a\endcsname{1.1}
\expandafter\def\csname res@sift950k-dq-256.vs.oem.2\endcsname{+2.56 $\pm$ 0.04}
\expandafter\def\csname res@sift950k-dq-256.vs.oem.2.a\endcsname{2.6}
\expandafter\def\csname res@sift950k-dq-256.vs.oem.5\endcsname{+1.55 $\pm$ 0.03}
\expandafter\def\csname res@sift950k-dq-256.vs.oem.5.a\endcsname{1.5}
\expandafter\def\csname res@sift950k-dq-256.vs.oem_pub.10\endcsname{+2.42 $\pm$ 0.03}
\expandafter\def\csname res@sift950k-dq-256.vs.oem_pub.10.a\endcsname{2.4}
\expandafter\def\csname res@sift950k-dq-256.vs.oem_pub.2\endcsname{+5.40 $\pm$ 0.04}
\expandafter\def\csname res@sift950k-dq-256.vs.oem_pub.2.a\endcsname{5.4}
\expandafter\def\csname res@sift950k-dq-256.vs.oem_pub.5\endcsname{+3.38 $\pm$ 0.02}
\expandafter\def\csname res@sift950k-dq-256.vs.oem_pub.5.a\endcsname{3.4}
\expandafter\def\csname res@sift950k-dq-4096.empass\endcsname{110}
\expandafter\def\csname res@sift950k-dq-4096.endpass\endcsname{110}
\expandafter\def\csname res@sift950k-dq-4096.gap10\endcsname{+0.570 $\pm$ 0.088}
\expandafter\def\csname res@sift950k-dq-4096.gap2\endcsname{-0.374 $\pm$ 0.037}
\expandafter\def\csname res@sift950k-dq-4096.gap5\endcsname{+0.303 $\pm$ 0.021}
\expandafter\def\csname res@sift950k-dq-4096.reach\endcsname{5}
\expandafter\def\csname res@sift950k-dq-4096.reachci\endcsname{5}
\expandafter\def\csname res@sift950k-dq-4096.reachend\endcsname{5}
\expandafter\def\csname res@sift950k-dq-4096.reachtrain\endcsname{10}
\expandafter\def\csname res@sift950k-dq-4096.saving\endcsname{22}
\expandafter\def\csname res@sift950k-dq-4096.seeds\endcsname{3}
\expandafter\def\csname res@sift950k-dq-4096.vs.A.2\endcsname{+18.3 $\pm$ 0.0}
\expandafter\def\csname res@sift950k-dq-4096.vs.A.2.a\endcsname{18}
\expandafter\def\csname res@sift950k-dq-4096.vs.A.5\endcsname{+6.14 $\pm$ 0.02}
\expandafter\def\csname res@sift950k-dq-4096.vs.A.5.a\endcsname{6.1}
\expandafter\def\csname res@sift950k-dq-4096.vs.mass.10\endcsname{+0.371 $\pm$ 0.034}
\expandafter\def\csname res@sift950k-dq-4096.vs.mass.10.a\endcsname{0.37}
\expandafter\def\csname res@sift950k-dq-4096.vs.mass.2\endcsname{+0.705 $\pm$ 0.060}
\expandafter\def\csname res@sift950k-dq-4096.vs.mass.2.a\endcsname{0.71}
\expandafter\def\csname res@sift950k-dq-4096.vs.mass.5\endcsname{+0.412 $\pm$ 0.014}
\expandafter\def\csname res@sift950k-dq-4096.vs.mass.5.a\endcsname{0.41}
\expandafter\def\csname res@sift950k-dq-pca16-1024.empass\endcsname{50}
\expandafter\def\csname res@sift950k-dq-pca16-1024.empasspp\endcsname{58}
\expandafter\def\csname res@sift950k-dq-pca16-1024.endpass\endcsname{310}
\expandafter\def\csname res@sift950k-dq-pca16-1024.gap1\endcsname{-0.109 $\pm$ 0.006}
\expandafter\def\csname res@sift950k-dq-pca16-1024.gap10\endcsname{+0.029 $\pm$ 0.001}
\expandafter\def\csname res@sift950k-dq-pca16-1024.gap15\endcsname{+0.035 $\pm$ 0.001}
\expandafter\def\csname res@sift950k-dq-pca16-1024.gap2\endcsname{-0.019 $\pm$ 0.002}
\expandafter\def\csname res@sift950k-dq-pca16-1024.gap20\endcsname{+0.038 $\pm$ 0.001}
\expandafter\def\csname res@sift950k-dq-pca16-1024.gap3\endcsname{+0.002 $\pm$ 0.002}
\expandafter\def\csname res@sift950k-dq-pca16-1024.gap5\endcsname{+0.016 $\pm$ 0.001}
\expandafter\def\csname res@sift950k-dq-pca16-1024.gappp10\endcsname{+0.026 $\pm$ 0.002}
\expandafter\def\csname res@sift950k-dq-pca16-1024.gappp2\endcsname{-0.022 $\pm$ 0.002}
\expandafter\def\csname res@sift950k-dq-pca16-1024.gappp5\endcsname{+0.013 $\pm$ 0.001}
\expandafter\def\csname res@sift950k-dq-pca16-1024.ppgain\endcsname{+0.003 $\pm$ 0.001}
\expandafter\def\csname res@sift950k-dq-pca16-1024.ppgain.a\endcsname{0.00}
\expandafter\def\csname res@sift950k-dq-pca16-1024.reach\endcsname{3}
\expandafter\def\csname res@sift950k-dq-pca16-1024.reachci\endcsname{3}
\expandafter\def\csname res@sift950k-dq-pca16-1024.reachend\endcsname{15}
\expandafter\def\csname res@sift950k-dq-pca16-1024.reachpp\endcsname{5}
\expandafter\def\csname res@sift950k-dq-pca16-1024.reachppci\endcsname{3}
\expandafter\def\csname res@sift950k-dq-pca16-1024.reachtrain\endcsname{5}
\expandafter\def\csname res@sift950k-dq-pca16-1024.saving\endcsname{16}
\expandafter\def\csname res@sift950k-dq-pca16-1024.seeds\endcsname{10}
\expandafter\def\csname res@sift950k-dq-pca16-1024.vs.A.2\endcsname{+0.222 $\pm$ 0.002}
\expandafter\def\csname res@sift950k-dq-pca16-1024.vs.A.2.a\endcsname{0.22}
\expandafter\def\csname res@sift950k-dq-pca16-1024.vs.A.5\endcsname{+0.104 $\pm$ 0.001}
\expandafter\def\csname res@sift950k-dq-pca16-1024.vs.A.5.a\endcsname{0.10}
\expandafter\def\csname res@sift950k-dq-pca16-1024.vs.control.10\endcsname{+0.041 $\pm$ 0.001}
\expandafter\def\csname res@sift950k-dq-pca16-1024.vs.control.10.a\endcsname{0.04}
\expandafter\def\csname res@sift950k-dq-pca16-1024.vs.control.2\endcsname{+0.044 $\pm$ 0.002}
\expandafter\def\csname res@sift950k-dq-pca16-1024.vs.control.2.a\endcsname{0.04}
\expandafter\def\csname res@sift950k-dq-pca16-1024.vs.control.5\endcsname{+0.043 $\pm$ 0.002}
\expandafter\def\csname res@sift950k-dq-pca16-1024.vs.control.5.a\endcsname{0.04}
\expandafter\def\csname res@sift950k-dq-pca16-1024.vs.iem.2\endcsname{+0.210 $\pm$ 0.003}
\expandafter\def\csname res@sift950k-dq-pca16-1024.vs.iem.2.a\endcsname{0.21}
\expandafter\def\csname res@sift950k-dq-pca16-1024.vs.iem.5\endcsname{+0.128 $\pm$ 0.004}
\expandafter\def\csname res@sift950k-dq-pca16-1024.vs.iem.5.a\endcsname{0.13}
\expandafter\def\csname res@sift950k-dq-pca16-1024.vs.mass.10\endcsname{+0.004 $\pm$ 0.001}
\expandafter\def\csname res@sift950k-dq-pca16-1024.vs.mass.10.a\endcsname{0.00}
\expandafter\def\csname res@sift950k-dq-pca16-1024.vs.mass.2\endcsname{+0.005 $\pm$ 0.001}
\expandafter\def\csname res@sift950k-dq-pca16-1024.vs.mass.2.a\endcsname{0.01}
\expandafter\def\csname res@sift950k-dq-pca16-1024.vs.mass.5\endcsname{+0.005 $\pm$ 0.001}
\expandafter\def\csname res@sift950k-dq-pca16-1024.vs.mass.5.a\endcsname{0.00}
\expandafter\def\csname res@sift950k-dq-pca16-1024.vs.noclose.10\endcsname{+0.001 $\pm$ 0.000}
\expandafter\def\csname res@sift950k-dq-pca16-1024.vs.noclose.10.a\endcsname{0.00}
\expandafter\def\csname res@sift950k-dq-pca16-1024.vs.noclose.2\endcsname{-0.006 $\pm$ 0.001}
\expandafter\def\csname res@sift950k-dq-pca16-1024.vs.noclose.2.a\endcsname{0.01}
\expandafter\def\csname res@sift950k-dq-pca16-1024.vs.noclose.5\endcsname{+0.000 $\pm$ 0.000}
\expandafter\def\csname res@sift950k-dq-pca16-1024.vs.noclose.5.a\endcsname{0.00}
\expandafter\def\csname res@sift950k-dq-pca16-1024.vs.norev.10\endcsname{+0.008 $\pm$ 0.000}
\expandafter\def\csname res@sift950k-dq-pca16-1024.vs.norev.10.a\endcsname{0.01}
\expandafter\def\csname res@sift950k-dq-pca16-1024.vs.norev.2\endcsname{+0.009 $\pm$ 0.002}
\expandafter\def\csname res@sift950k-dq-pca16-1024.vs.norev.2.a\endcsname{0.01}
\expandafter\def\csname res@sift950k-dq-pca16-1024.vs.norev.5\endcsname{+0.005 $\pm$ 0.001}
\expandafter\def\csname res@sift950k-dq-pca16-1024.vs.norev.5.a\endcsname{0.01}
\expandafter\def\csname res@sift950k-dq-pca16-1024.vs.oem.10\endcsname{+0.074 $\pm$ 0.001}
\expandafter\def\csname res@sift950k-dq-pca16-1024.vs.oem.10.a\endcsname{0.07}
\expandafter\def\csname res@sift950k-dq-pca16-1024.vs.oem.2\endcsname{+0.102 $\pm$ 0.002}
\expandafter\def\csname res@sift950k-dq-pca16-1024.vs.oem.2.a\endcsname{0.10}
\expandafter\def\csname res@sift950k-dq-pca16-1024.vs.oem.5\endcsname{+0.087 $\pm$ 0.002}
\expandafter\def\csname res@sift950k-dq-pca16-1024.vs.oem.5.a\endcsname{0.09}
\expandafter\def\csname res@sift950k-dq-pca16-1024.vs.oem_pub.10\endcsname{+0.122 $\pm$ 0.004}
\expandafter\def\csname res@sift950k-dq-pca16-1024.vs.oem_pub.10.a\endcsname{0.12}
\expandafter\def\csname res@sift950k-dq-pca16-1024.vs.oem_pub.2\endcsname{+0.200 $\pm$ 0.003}
\expandafter\def\csname res@sift950k-dq-pca16-1024.vs.oem_pub.2.a\endcsname{0.20}
\expandafter\def\csname res@sift950k-dq-pca16-1024.vs.oem_pub.5\endcsname{+0.149 $\pm$ 0.004}
\expandafter\def\csname res@sift950k-dq-pca16-1024.vs.oem_pub.5.a\endcsname{0.15}
\expandafter\def\csname res@zipf32-256.empass\endcsname{28}
\expandafter\def\csname res@zipf32-256.empasspp\endcsname{28}
\expandafter\def\csname res@zipf32-256.endpass\endcsname{262}
\expandafter\def\csname res@zipf32-256.gap1\endcsname{+0.758 $\pm$ 0.035}
\expandafter\def\csname res@zipf32-256.gap10\endcsname{+2.06 $\pm$ 0.04}
\expandafter\def\csname res@zipf32-256.gap15\endcsname{+2.06 $\pm$ 0.04}
\expandafter\def\csname res@zipf32-256.gap2\endcsname{+1.09 $\pm$ 0.08}
\expandafter\def\csname res@zipf32-256.gap20\endcsname{+2.06 $\pm$ 0.04}
\expandafter\def\csname res@zipf32-256.gap3\endcsname{+1.40 $\pm$ 0.12}
\expandafter\def\csname res@zipf32-256.gap5\endcsname{+2.03 $\pm$ 0.04}
\expandafter\def\csname res@zipf32-256.gappp10\endcsname{+0.687 $\pm$ 0.017}
\expandafter\def\csname res@zipf32-256.gappp2\endcsname{-0.279 $\pm$ 0.075}
\expandafter\def\csname res@zipf32-256.gappp5\endcsname{+0.664 $\pm$ 0.027}
\expandafter\def\csname res@zipf32-256.ppgain\endcsname{+1.37 $\pm$ 0.04}
\expandafter\def\csname res@zipf32-256.ppgain.a\endcsname{1.4}
\expandafter\def\csname res@zipf32-256.reach\endcsname{1}
\expandafter\def\csname res@zipf32-256.reachci\endcsname{1}
\expandafter\def\csname res@zipf32-256.reachend\endcsname{1}
\expandafter\def\csname res@zipf32-256.reachpp\endcsname{3}
\expandafter\def\csname res@zipf32-256.reachppci\endcsname{5}
\expandafter\def\csname res@zipf32-256.reachtrain\endcsname{1}
\expandafter\def\csname res@zipf32-256.saving\endcsname{28}
\expandafter\def\csname res@zipf32-256.seeds\endcsname{10}
\expandafter\def\csname res@zipf32-256.vs.A.2\endcsname{+1.38 $\pm$ 0.09}
\expandafter\def\csname res@zipf32-256.vs.A.2.a\endcsname{1.4}
\expandafter\def\csname res@zipf32-256.vs.A.5\endcsname{+2.10 $\pm$ 0.04}
\expandafter\def\csname res@zipf32-256.vs.A.5.a\endcsname{2.1}
\expandafter\def\csname res@zipf32-256.vs.control.10\endcsname{+2.31 $\pm$ 0.08}
\expandafter\def\csname res@zipf32-256.vs.control.10.a\endcsname{2.3}
\expandafter\def\csname res@zipf32-256.vs.control.2\endcsname{+1.31 $\pm$ 0.11}
\expandafter\def\csname res@zipf32-256.vs.control.2.a\endcsname{1.3}
\expandafter\def\csname res@zipf32-256.vs.control.5\endcsname{+2.28 $\pm$ 0.08}
\expandafter\def\csname res@zipf32-256.vs.control.5.a\endcsname{2.3}
\expandafter\def\csname res@zipf32-256.vs.iem.2\endcsname{+1.40 $\pm$ 0.13}
\expandafter\def\csname res@zipf32-256.vs.iem.2.a\endcsname{1.4}
\expandafter\def\csname res@zipf32-256.vs.iem.5\endcsname{+2.32 $\pm$ 0.10}
\expandafter\def\csname res@zipf32-256.vs.iem.5.a\endcsname{2.3}
\expandafter\def\csname res@zipf32-256.vs.mass.10\endcsname{+2.13 $\pm$ 0.05}
\expandafter\def\csname res@zipf32-256.vs.mass.10.a\endcsname{2.1}
\expandafter\def\csname res@zipf32-256.vs.mass.2\endcsname{+1.19 $\pm$ 0.10}
\expandafter\def\csname res@zipf32-256.vs.mass.2.a\endcsname{1.2}
\expandafter\def\csname res@zipf32-256.vs.mass.5\endcsname{+2.13 $\pm$ 0.05}
\expandafter\def\csname res@zipf32-256.vs.mass.5.a\endcsname{2.1}
\expandafter\def\csname res@zipf32-256.vs.noclose.10\endcsname{-0.001 $\pm$ 0.001}
\expandafter\def\csname res@zipf32-256.vs.noclose.10.a\endcsname{0.00}
\expandafter\def\csname res@zipf32-256.vs.noclose.2\endcsname{-0.145 $\pm$ 0.058}
\expandafter\def\csname res@zipf32-256.vs.noclose.2.a\endcsname{0.14}
\expandafter\def\csname res@zipf32-256.vs.noclose.5\endcsname{-0.019 $\pm$ 0.016}
\expandafter\def\csname res@zipf32-256.vs.noclose.5.a\endcsname{0.02}
\expandafter\def\csname res@zipf32-256.vs.norev.10\endcsname{+2.20 $\pm$ 0.11}
\expandafter\def\csname res@zipf32-256.vs.norev.10.a\endcsname{2.2}
\expandafter\def\csname res@zipf32-256.vs.norev.2\endcsname{+1.26 $\pm$ 0.13}
\expandafter\def\csname res@zipf32-256.vs.norev.2.a\endcsname{1.3}
\expandafter\def\csname res@zipf32-256.vs.norev.5\endcsname{+2.18 $\pm$ 0.08}
\expandafter\def\csname res@zipf32-256.vs.norev.5.a\endcsname{2.2}
\expandafter\def\csname res@zipf32-256.vs.oem.10\endcsname{+2.27 $\pm$ 0.05}
\expandafter\def\csname res@zipf32-256.vs.oem.10.a\endcsname{2.3}
\expandafter\def\csname res@zipf32-256.vs.oem.2\endcsname{+1.34 $\pm$ 0.09}
\expandafter\def\csname res@zipf32-256.vs.oem.2.a\endcsname{1.3}
\expandafter\def\csname res@zipf32-256.vs.oem.5\endcsname{+2.26 $\pm$ 0.05}
\expandafter\def\csname res@zipf32-256.vs.oem.5.a\endcsname{2.3}
\expandafter\def\csname res@zipf32-256.vs.oem_pub.10\endcsname{+2.27 $\pm$ 0.09}
\expandafter\def\csname res@zipf32-256.vs.oem_pub.10.a\endcsname{2.3}
\expandafter\def\csname res@zipf32-256.vs.oem_pub.2\endcsname{+1.32 $\pm$ 0.12}
\expandafter\def\csname res@zipf32-256.vs.oem_pub.2.a\endcsname{1.3}
\expandafter\def\csname res@zipf32-256.vs.oem_pub.5\endcsname{+2.26 $\pm$ 0.08}
\expandafter\def\csname res@zipf32-256.vs.oem_pub.5.a\endcsname{2.3}
\expandafter\def\csname res@zipf32b-256.empass\endcsname{28}
\expandafter\def\csname res@zipf32b-256.empasspp\endcsname{37}
\expandafter\def\csname res@zipf32b-256.endpass\endcsname{265}
\expandafter\def\csname res@zipf32b-256.gap1\endcsname{+0.005 $\pm$ 0.009}
\expandafter\def\csname res@zipf32b-256.gap10\endcsname{+0.420 $\pm$ 0.020}
\expandafter\def\csname res@zipf32b-256.gap15\endcsname{+0.399 $\pm$ 0.016}
\expandafter\def\csname res@zipf32b-256.gap2\endcsname{+0.067 $\pm$ 0.009}
\expandafter\def\csname res@zipf32b-256.gap20\endcsname{+0.397 $\pm$ 0.017}
\expandafter\def\csname res@zipf32b-256.gap3\endcsname{+0.098 $\pm$ 0.010}
\expandafter\def\csname res@zipf32b-256.gap5\endcsname{+0.260 $\pm$ 0.012}
\expandafter\def\csname res@zipf32b-256.gappp10\endcsname{+0.321 $\pm$ 0.020}
\expandafter\def\csname res@zipf32b-256.gappp2\endcsname{-0.032 $\pm$ 0.017}
\expandafter\def\csname res@zipf32b-256.gappp5\endcsname{+0.161 $\pm$ 0.016}
\expandafter\def\csname res@zipf32b-256.ppgain\endcsname{+0.099 $\pm$ 0.015}
\expandafter\def\csname res@zipf32b-256.ppgain.a\endcsname{0.10}
\expandafter\def\csname res@zipf32b-256.reach\endcsname{2}
\expandafter\def\csname res@zipf32b-256.reachci\endcsname{2}
\expandafter\def\csname res@zipf32b-256.reachend\endcsname{2}
\expandafter\def\csname res@zipf32b-256.reachpp\endcsname{5}
\expandafter\def\csname res@zipf32b-256.reachppci\endcsname{5}
\expandafter\def\csname res@zipf32b-256.reachtrain\endcsname{2}
\expandafter\def\csname res@zipf32b-256.saving\endcsname{16}
\expandafter\def\csname res@zipf32b-256.seeds\endcsname{10}
\expandafter\def\csname res@zipf32b-256.vs.A.2\endcsname{+0.229 $\pm$ 0.011}
\expandafter\def\csname res@zipf32b-256.vs.A.2.a\endcsname{0.23}
\expandafter\def\csname res@zipf32b-256.vs.A.5\endcsname{+0.261 $\pm$ 0.009}
\expandafter\def\csname res@zipf32b-256.vs.A.5.a\endcsname{0.26}
\expandafter\def\csname res@zipf32b-256.vs.control.10\endcsname{+0.533 $\pm$ 0.019}
\expandafter\def\csname res@zipf32b-256.vs.control.10.a\endcsname{0.53}
\expandafter\def\csname res@zipf32b-256.vs.control.2\endcsname{+0.185 $\pm$ 0.012}
\expandafter\def\csname res@zipf32b-256.vs.control.2.a\endcsname{0.18}
\expandafter\def\csname res@zipf32b-256.vs.control.5\endcsname{+0.366 $\pm$ 0.014}
\expandafter\def\csname res@zipf32b-256.vs.control.5.a\endcsname{0.37}
\expandafter\def\csname res@zipf32b-256.vs.iem.2\endcsname{+0.204 $\pm$ 0.014}
\expandafter\def\csname res@zipf32b-256.vs.iem.2.a\endcsname{0.20}
\expandafter\def\csname res@zipf32b-256.vs.iem.5\endcsname{+0.334 $\pm$ 0.027}
\expandafter\def\csname res@zipf32b-256.vs.iem.5.a\endcsname{0.33}
\expandafter\def\csname res@zipf32b-256.vs.mass.10\endcsname{+0.438 $\pm$ 0.021}
\expandafter\def\csname res@zipf32b-256.vs.mass.10.a\endcsname{0.44}
\expandafter\def\csname res@zipf32b-256.vs.mass.2\endcsname{+0.143 $\pm$ 0.006}
\expandafter\def\csname res@zipf32b-256.vs.mass.2.a\endcsname{0.14}
\expandafter\def\csname res@zipf32b-256.vs.mass.5\endcsname{+0.287 $\pm$ 0.009}
\expandafter\def\csname res@zipf32b-256.vs.mass.5.a\endcsname{0.29}
\expandafter\def\csname res@zipf32b-256.vs.noclose.10\endcsname{-0.001 $\pm$ 0.001}
\expandafter\def\csname res@zipf32b-256.vs.noclose.10.a\endcsname{0.00}
\expandafter\def\csname res@zipf32b-256.vs.noclose.2\endcsname{-0.029 $\pm$ 0.004}
\expandafter\def\csname res@zipf32b-256.vs.noclose.2.a\endcsname{0.03}
\expandafter\def\csname res@zipf32b-256.vs.noclose.5\endcsname{-0.006 $\pm$ 0.004}
\expandafter\def\csname res@zipf32b-256.vs.noclose.5.a\endcsname{0.01}
\expandafter\def\csname res@zipf32b-256.vs.norev.10\endcsname{+0.458 $\pm$ 0.027}
\expandafter\def\csname res@zipf32b-256.vs.norev.10.a\endcsname{0.46}
\expandafter\def\csname res@zipf32b-256.vs.norev.2\endcsname{+0.173 $\pm$ 0.010}
\expandafter\def\csname res@zipf32b-256.vs.norev.2.a\endcsname{0.17}
\expandafter\def\csname res@zipf32b-256.vs.norev.5\endcsname{+0.286 $\pm$ 0.014}
\expandafter\def\csname res@zipf32b-256.vs.norev.5.a\endcsname{0.29}
\expandafter\def\csname res@zipf32b-256.vs.oem.10\endcsname{+0.439 $\pm$ 0.015}
\expandafter\def\csname res@zipf32b-256.vs.oem.10.a\endcsname{0.44}
\expandafter\def\csname res@zipf32b-256.vs.oem.2\endcsname{+0.126 $\pm$ 0.010}
\expandafter\def\csname res@zipf32b-256.vs.oem.2.a\endcsname{0.13}
\expandafter\def\csname res@zipf32b-256.vs.oem.5\endcsname{+0.292 $\pm$ 0.010}
\expandafter\def\csname res@zipf32b-256.vs.oem.5.a\endcsname{0.29}
\expandafter\def\csname res@zipf32b-256.vs.oem_pub.10\endcsname{+0.487 $\pm$ 0.025}
\expandafter\def\csname res@zipf32b-256.vs.oem_pub.10.a\endcsname{0.49}
\expandafter\def\csname res@zipf32b-256.vs.oem_pub.2\endcsname{+0.180 $\pm$ 0.017}
\expandafter\def\csname res@zipf32b-256.vs.oem_pub.2.a\endcsname{0.18}
\expandafter\def\csname res@zipf32b-256.vs.oem_pub.5\endcsname{+0.326 $\pm$ 0.024}
\expandafter\def\csname res@zipf32b-256.vs.oem_pub.5.a\endcsname{0.33}
\expandafter\def\csname res@corel_z-64.time.T10\endcsname{0.34}
\expandafter\def\csname res@corel_z-64.time.T2\endcsname{0.15}
\expandafter\def\csname res@corel_z-64.time.T5\endcsname{0.22}
\expandafter\def\csname res@corel_z-64.time.em\endcsname{0.17}
\expandafter\def\csname res@corel_z-64.time.ratio\endcsname{9.45}
\expandafter\def\csname res@corel_z-64.time.saving\endcsname{0.8}
\expandafter\def\csname res@covtype_z-256.time.T10\endcsname{1.7}
\expandafter\def\csname res@covtype_z-256.time.T2\endcsname{0.49}
\expandafter\def\csname res@covtype_z-256.time.T5\endcsname{0.97}
\expandafter\def\csname res@covtype_z-256.time.em\endcsname{8.5}
\expandafter\def\csname res@covtype_z-256.time.ratio\endcsname{1.21}
\expandafter\def\csname res@covtype_z-256.time.saving\endcsname{17.3}
\expandafter\def\csname res@deep950k-1024.time.T10\endcsname{21}
\expandafter\def\csname res@deep950k-1024.time.T2\endcsname{4.8}
\expandafter\def\csname res@deep950k-1024.time.T5\endcsname{11}
\expandafter\def\csname res@deep950k-1024.time.em\endcsname{139}
\expandafter\def\csname res@deep950k-1024.time.ratio\endcsname{1.27}
\expandafter\def\csname res@deep950k-1024.time.saving\endcsname{29.1}
\expandafter\def\csname res@deep9950k-1024.time.T10\endcsname{256}
\expandafter\def\csname res@deep9950k-1024.time.T2\endcsname{46}
\expandafter\def\csname res@deep9950k-1024.time.T5\endcsname{117}
\expandafter\def\csname res@deep9950k-1024.time.em\endcsname{2050}
\expandafter\def\csname res@deep9950k-1024.time.ratio\endcsname{1.07}
\expandafter\def\csname res@deep9950k-1024.time.saving\endcsname{44.7}
\expandafter\def\csname res@glove1m-1024.time.T10\endcsname{33}
\expandafter\def\csname res@glove1m-1024.time.T2\endcsname{7.7}
\expandafter\def\csname res@glove1m-1024.time.T5\endcsname{18}
\expandafter\def\csname res@glove1m-1024.time.em\endcsname{195}
\expandafter\def\csname res@glove1m-1024.time.ratio\endcsname{1.30}
\expandafter\def\csname res@glove1m-1024.time.saving\endcsname{10.9}
\expandafter\def\csname res@msd_z-256.time.T10\endcsname{3.1}
\expandafter\def\csname res@msd_z-256.time.T2\endcsname{0.78}
\expandafter\def\csname res@msd_z-256.time.T5\endcsname{1.7}
\expandafter\def\csname res@msd_z-256.time.em\endcsname{25}
\expandafter\def\csname res@msd_z-256.time.ratio\endcsname{1.23}
\expandafter\def\csname res@msd_z-256.time.saving\endcsname{n/a}
\expandafter\def\csname res@sift950k-dq-1024.time.T10\endcsname{21}
\expandafter\def\csname res@sift950k-dq-1024.time.T2\endcsname{5.1}
\expandafter\def\csname res@sift950k-dq-1024.time.T5\endcsname{11}
\expandafter\def\csname res@sift950k-dq-1024.time.em\endcsname{174}
\expandafter\def\csname res@sift950k-dq-1024.time.ratio\endcsname{1.34}
\expandafter\def\csname res@sift950k-dq-1024.time.saving\endcsname{n/a}
\expandafter\def\csname res@sift950k-dq-pca16-1024.time.T10\endcsname{9.7}
\expandafter\def\csname res@sift950k-dq-pca16-1024.time.T2\endcsname{2.4}
\expandafter\def\csname res@sift950k-dq-pca16-1024.time.T5\endcsname{5.5}
\expandafter\def\csname res@sift950k-dq-pca16-1024.time.em\endcsname{31}
\expandafter\def\csname res@sift950k-dq-pca16-1024.time.ratio\endcsname{1.62}
\expandafter\def\csname res@sift950k-dq-pca16-1024.time.saving\endcsname{5.7}
\expandafter\def\csname res@time.perpass.A.max\endcsname{1.34}
\expandafter\def\csname res@time.perpass.A.min\endcsname{0.08}
\expandafter\def\csname res@time.perpass.mass.max\endcsname{1.00}
\expandafter\def\csname res@time.perpass.mass.min\endcsname{0.56}
\expandafter\def\csname res@time.perpass.oem.max\endcsname{1.31}
\expandafter\def\csname res@time.perpass.oem.min\endcsname{0.23}
\expandafter\def\csname res@time.saving.max\endcsname{45}
\expandafter\def\csname res@time.saving.min\endcsname{0.8}
\expandafter\def\csname res@fix.cells\endcsname{23}
\expandafter\def\csname res@fix.flipn\endcsname{438}
\expandafter\def\csname res@fix.flips\endcsname{0}
\expandafter\def\csname res@fix.identical\endcsname{404}
\expandafter\def\csname res@fix.maxabs\endcsname{0.047}
\expandafter\def\csname res@fix.maxabs.signed\endcsname{+0.047 $\pm$ 0.071}
\expandafter\def\csname res@fix.maxabs.where\endcsname{Household power at $K=256$, $T=2$}
\expandafter\def\csname res@fix.outside\endcsname{0}
\expandafter\def\csname res@fix.runs\endcsname{438}

%% file: sections/abstract.tex
\begin{abstract}
Expectation--maximization (EM) for Gaussian mixtures reads the whole dataset at every iteration, and standard
practice needs tens to hundreds of such passes. GPU implementations make each pass faster without reducing
their number. However, online EM, the mini-batch alternative, is in no widely used library after a quarter of a century, because its batch and step sizes must be tuned per problem. We propose \ours{} (mini-batch revival
EM), which fits a diagonal Gaussian mixture in a few passes, whose number is its only setting. \Ours{} takes
its batch and step sizes, unchanged, from the formulas of e-means, a few-pass replacement for k-means.
Where e-means removes small clusters and reuses them to split large ones, \ours{} removes a component and
reuses it to split another only if the estimated gain in log-likelihood of the split exceeds the estimated cost
of the removal. Both are computed from the responsibilities at no extra pass. We show that this cost approximates
the loss of likelihood when the other components are held fixed and is not determined by the size of the
component, so a rare component that alone explains some of the data is kept unless a split elsewhere gains more.
We evaluate on embeddings with up to ten million rows and on classical benchmarks, all run only after
method and protocol were fixed (one is a new setting of a dataset from the design). On them, \ours{}
reaches the held-out likelihood of exact EM at scikit-learn's stopping rule in two to five passes by the median
over seeds, over ten times fewer than EM takes (up to ten passes when a confidence bound is required). On them, every
existing method that we ran, including tuned online EM, is behind \ours{} at equal passes. On the datasets
used in the design, it needs up to twenty by the same median. \Ours{} supports diagonal covariances only and has no
convergence guarantee. Code, protocol, and run records are public.
\end{abstract}

%% file: sections/intro.tex
\begin{figure}[H]\centering
\includegraphics[width=\linewidth]{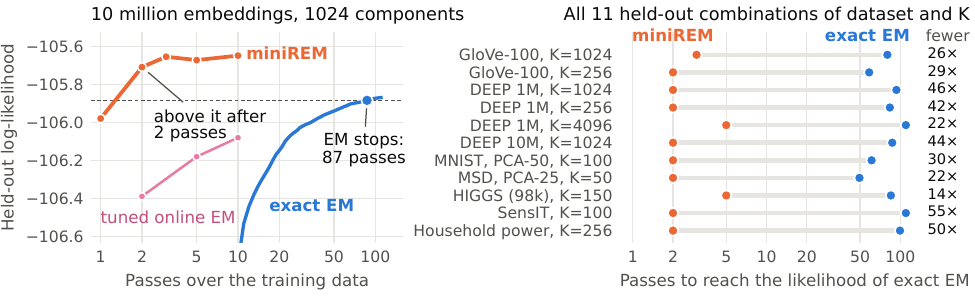}
\caption{Left: held-out log-likelihood against passes, on ten million embeddings with 1024 components. Exact EM
stops after \res{deep9950k-1024.empass} passes, at the dashed value. Each point of the other two curves is a
separate run with that many passes. \Ours{} is above the dashed value after \res{deep9950k-1024.reach} passes,
and tuned online EM is below it after 10. Right: the passes of exact EM and the fewest passes at which \ours{}
reaches its held-out likelihood, with their median ratio, on the \res{held.ncells} combinations of dataset and
number of components $K$ not used in the design.}\label{fig:teaser}
\end{figure}

\section{Introduction}\label{sec:intro}

Fitting a Gaussian mixture by expectation--maximization (EM) \citep{dempster1977em} is a standard tool of
unsupervised learning, and it is in demand again at scale, e.g., for soft assignment in vector-search indexes
\citep{flashgmm2026}, for density models on foundation-model embeddings, and in speech and vision
\citep{reynolds2000speaker,sanchez2013fisher}. Every EM iteration reads the whole dataset once, which we call a
\emph{pass}, and standard practice needs many passes, namely ten k-means iterations to initialize, followed by
EM until the likelihood stops improving. For example, on ten million 96-dimensional embeddings with 1024
components, standard practice takes \res{deep9950k-1024.empass} passes in our experiments, and
\res{deep9950k-1024.time.em} seconds on eight CPU threads in a separate timing run. The recent GPU
implementations \citep{flashgmm2026,turbogmm2026,cuvs2026} make each pass much faster and leave the number of
passes unchanged.

For k-means, this situation changed recently. e-means \citep{bessa2026emeans} reaches the error of Lloyd's
algorithm at 25 iterations in about two passes. It uses mini-batch moving-average updates over a number of
passes fixed in advance, with a step size that decreases along a fixed schedule. Its \emph{scaling laws} are
fitted formulas that give the batch size and the largest step from the problem size, so that there is nothing to
tune. It also \emph{revives} clusters, i.e., every few updates it removes a center whose cluster has become
small and reuses it to split a large cluster. The update itself is not new. What is new is the fixed procedure
around it, which is now distributed with the FAISS library \citep{faiss2026pr5854}.

This raises the following question: Can a Gaussian mixture be fitted in a few passes with nothing to tune? The
answer is not obvious. The moving-average update for mixtures is online EM, which is a quarter of a century old
\citep{sato2000online,cappe2009online}. However, no widely used library offers it. Its step size and batch size
must be tuned, its published demonstrations on mixtures are small, and several authors report it as fragile
\citep{liang2009online,hughes2013memoized,gepperth2021gradient}. A mixture also has more failure modes than a set
of centers, namely weights that vanish, variances that collapse, and components that are small either because
they are redundant or because they describe a rare group of data points, which we call \emph{rows}.

In this paper, we propose \emph{mini-batch revival EM} (\ours{}). \Ours{} runs the online EM update with the
schedule and the scaling laws of e-means, unchanged, on the sufficient statistics of a diagonal Gaussian
mixture. It replaces the revival rule of e-means, which looks only at the size of a cluster, by a rule that
compares, in log-likelihood, the cost of removing a component with the gain of splitting another component in
two. Both are estimated from the responsibilities that the E-step already
computes, and a component is removed and reused for the split only if the gain exceeds the cost. The only input
of \ours{} besides the data and the number of components $K$ is the number of passes, which we call the
\emph{budget}.

\paragraph{Contributions.} The contributions of this paper are (i) \ours{}, a few-pass algorithm for diagonal
Gaussian mixtures with no tuning parameter (\cref{sec:method}), with an open implementation in which exact EM,
online EM, incremental EM, and \ours{} share one implementation of the E-step, (ii) a revival rule for mixtures
that needs no threshold on component size, together with elementary results on what its quantities measure
(\cref{sec:netgain,sec:properties}), and (iii) an evaluation under a protocol that we fixed before running the
datasets that played no part in the design of \ours{} (\cref{sec:protocol,sec:results}). We call these datasets
\emph{held-out}, and those used in the design \emph{development} datasets. We now explain each contribution.

\paragraph{Algorithm and Revival Rule.} We use the scaling laws as they are distributed in FAISS, with $K$ in
place of the number of centers, for $d=7$ to $d=128$, $K=50$ to $4096$, and $n=4\times10^4$ to $10^7$ rows. The
revival rule has three parts. A closed-form estimate gives the cost of removing a component. A second estimate
gives the gain of splitting a component in two by a hyperplane whose direction is tracked during the run. A
correction for estimates that rest on only a few batches introduces no tuning constant. We show that the cost equals the loss of likelihood when the other
components are held fixed, up to an explicit term, which is of second order when the weight of the component
matches its share of the batch. We also show that the cost grows without bound for a component that alone
explains some rows, whereas the gain of every split is bounded, and its population value is negative for rows drawn from a single
diagonal Gaussian.

\paragraph{Evaluation.} We evaluate \ours{} on \res{held.ncells} held-out and \res{dev.ncells} development
combinations of dataset and $K$, with passes as the unit of cost and with significance tests fixed in advance.
\Cref{fig:teaser} summarizes the main result. On the held-out combinations, \ours{} reaches the likelihood that
exact EM has at scikit-learn's stopping rule \citep{pedregosa2011sklearn}, measured on rows set aside before
fitting, in \res{held.reach.min} to \res{held.reach.max} passes by the median over seeds, where EM takes
\res{held.empass.min} to \res{held.empass.max}. On the development datasets the range is wider,
\res{dev.reach.min} to \res{dev.reach.max} passes. Every existing method that we ran, including online EM in the setting that was best on development data (tuned
online EM), is behind \ours{} at equal passes in every held-out comparison (\cref{sec:equal}). \Ours{} does not help everywhere. In particular, a single pass is not enough on any held-out dataset, and the hardest embedding dataset takes 20 passes (\cref{sec:limitations}).

The remainder of this paper is organized as follows. \Cref{sec:related,sec:background} review related work and
the background. \Cref{sec:method,sec:properties} present \ours{} and its properties.
\Cref{sec:protocol,sec:results} describe the experimental setup and the results. \Cref{sec:discussion} describes
extensions that we have not run, \cref{sec:limitations} lists the limitations, and \cref{sec:conclusions}
concludes.

%% file: sections/related.tex
\section{Related Work}\label{sec:related}

We review five lines of work, of which the first two, online EM and methods that move components, are the
closest to \ours{}.

\paragraph{Online, Incremental, and Stochastic EM.} \citet{sato2000online} and \citet{cappe2009online} introduced
the blending of mini-batch sufficient statistics with a step size, and \citet{nguyen2020minibatch} gave the
mini-batch algorithm for exponential-family mixtures, with experiments on 3 to 14 components. Incremental EM
\citep{neal1998view,thiesson2001accelerating} keeps per-block statistics and needs no step size, at the price of
memory, and its variational form is the memoized algorithm of \citet{hughes2013memoized}. Variance-reduced
variants \citep{chen2018semvr,karimi2019fiem,fort2020spiderem} have the best known rates, but they recompute a
full-batch statistic every epoch, and their mixture experiments are small. \citet{kunstner2021homeomorphic}
showed that EM is mirror descent in the space of statistics, so that blending the statistics with a step below
one, as online EM does, is its stochastic form. In all these methods the step size, the batch size, or the
number of blocks is chosen per problem. In contrast, \ours{} fixes these choices by formulas and is evaluated
with $K$ in the thousands against a standard EM baseline.

\paragraph{Split, Merge, and Removal of Components.} Moving components during EM is not new. For mixtures,
split-and-merge EM \citep{ueda2000smem} merges two components and splits a third inside full-batch EM, and
accepts a move by running EM on the candidates. It keeps $K$ fixed, as our moves do. Other methods add
components one at a time \citep{vlassis2002greedy,verbeek2003efficient}, remove components whose weight is
driven to zero \citep{figueiredo2002unsupervised}, or add and merge components in memoized EM when the number of
components varies \citep{hughes2013memoized}. For k-means, e-means \citep{bessa2026emeans} removes a center when its cluster is small.
Counterexamples to this criterion \citep{assylbekov2026counterexamples} prompted rules that also consider how
far a small cluster is from the others \citep{weiss2026small} and rules that weigh the cost of removing a center
against the gain of the split \citep{weiss2026netgain}. Split-and-merge, greedy insertion, and birth moves
spend passes on proposing or accepting a change, and removal by a vanishing weight looks at the size of a
component alone. In contrast, our rule works inside mini-batch EM with $K$ fixed, decides from running
statistics at no extra pass, and measures a removal by the likelihood that the other components cannot recover.

\paragraph{Other Lines.} Three further lines reduce the cost of fitting a mixture without reducing the number of
passes of EM with nothing to tune. First, coresets \citep{lucic2018coresets}, compression into sufficient
statistics in one scan \citep{bradley1998scaling}, and truncated variational EM
\citep{hirschberger2022variational} change the cost of a pass, or accept an approximation error relative to EM
on the full data. They are complementary to our work, which changes the number of passes. Second, mixtures can
be trained by stochastic gradient methods
\citep{hosseini2020alternative,gepperth2021gradient,kingma2015adam,ritchie2019scalable}, in studies that use up to tens of epochs, at most a few hundred components, and learning rates set per problem. Third, Flash-GMM \citep{flashgmm2026}, Turbo-GMM
\citep{turbogmm2026}, and cuVS \citep{cuvs2026} are GPU implementations of exact EM, which reduce the time of a
pass and leave the number of passes unchanged. Thus, a few-pass method can be implemented inside them
(\cref{sec:gpu}).

All these lines of work either keep the number of passes of EM or leave the step size and the batch size to the
user, in contrast to the work reported here.

%% file: sections/background.tex
\section{Background}\label{sec:background}

This section fixes the notation and reviews EM, online EM, and e-means, on which \ours{} builds.

\paragraph{Model and EM.} The data are the rows $x_1,\dots,x_n\in\R^d$. A mixture of $K$
Gaussians with diagonal covariances has the density
\begin{equation}\label{eq:model}
  p(x\mid\theta)=\sum_{k=1}^{K}\pi_k\,f_k(x),\qquad f_k(x)=\N\!\big(x\mid\mu_k,\diag(\sigma_k^2)\big),\qquad
  \theta=\{\pi_k,\mu_k,\sigma_k^2\}_{k=1}^{K},
\end{equation}
with $\mu_k,\sigma_k^2\in\R^d$. The \emph{responsibility} of component $k$ for row $i$ is
$r_{ik}=\pi_kf_k(x_i)/p(x_i\mid\theta)$, i.e., the posterior probability that row $i$ was generated by
component $k$. Throughout this paper, operations on vectors are taken coordinate by coordinate, and
log-likelihoods are in nats per row. One iteration of EM \citep{dempster1977em} computes all responsibilities
(the E-step) and then maximizes the expected complete-data log-likelihood in closed form (the M-step). In terms
of the sufficient statistics
\begin{equation}\label{eq:stats}
  N_k=\sum_i r_{ik},\qquad S_k=\sum_i r_{ik}\,x_i,\qquad Q_k=\sum_i r_{ik}\,x_i^2 ,
\end{equation}
the M-step is
\begin{equation}\label{eq:mstep}
  \pi_k=\frac{N_k}{\sum_{j}N_j},\qquad
  \mu_k=\frac{S_k}{N_k},\qquad
  \sigma_k^2=\max\!\Big(\frac{Q_k}{N_k}-\mu_k^2,\;0\Big)+\varepsilon .
\end{equation}
The floor $\varepsilon$ keeps the variances away from zero. We use $\varepsilon=10^{-6}$ on data scaled to unit
average variance, as in scikit-learn \citep{pedregosa2011sklearn}. Note that with $\varepsilon>0$ the
log-likelihood is non-decreasing only up to the effect of the floor. Every EM iteration reads all $n$ rows and
costs $O(nKd)$, which is one pass. Standard practice starts EM from a k-means solution and stops when
the mean log-likelihood changes by less than a tolerance, e.g., $10^{-3}$ with at most 100 iterations in
scikit-learn and cuVS.

\paragraph{Online EM.} Online EM \citep{sato2000online,cappe2009online} replaces the full E-step by a mini-batch
$\B_t$ and blends the statistics of the batch into running statistics with a step $\alpha_t\in(0,1]$, i.e.,
\begin{equation}\label{eq:ema}
  (N_k,S_k,Q_k)\;\leftarrow\;(1-\alpha_t)\,(N_k,S_k,Q_k)+\alpha_t\,(n_k,s_k,q_k),
\end{equation}
where $(n_k,s_k,q_k)$ are the sums \eqref{eq:stats} over $\B_t$ under the current parameters, which are
recomputed by \eqref{eq:mstep} after every such \emph{update}. With $\B_t$ the whole dataset and $\alpha_t=1$ this is EM.
The classical choice is a step $\alpha_t\propto t^{-\kappa}$ with $\kappa\in(1/2,1]$, e.g., $\kappa=0.6$ and
batches of $n/10$ or $n/5$ rows \citep{nguyen2020minibatch}. The step and the batch size are free parameters,
and several authors name their tuning as the obstacle to using stochastic EM in practice
\citep{liang2009online,hughes2013memoized,gepperth2021gradient}.

\paragraph{e-means.} e-means \citep{bessa2026emeans} is the hard-assignment, means-only case of \eqref{eq:ema}.
Its contribution is the fixed procedure around the update, which we call the e-means \emph{recipe}. It has
four parts. The first is a number of passes $T$ fixed in advance, with a cosine schedule that lowers the step
from $\alpha_0$ to $0.1\,\alpha_0$ over the run. The second is the pair of scaling laws, fitted on embedding
datasets, that give the batch size $B$ and the peak step $\alpha_0$ as functions of $n$, the number of centers,
and $T$. The third is the revival of dead clusters, in which, every five updates, a center whose running count
has fallen below a tenth of the average is removed and reused to split a large cluster. We call this criterion
the \emph{size rule}. The fourth is a \emph{closing step}, in which the final centers are the plain means of the
points assigned to them during the last pass. Since the size rule looks only at cluster size, it removes centers
that cover small isolated groups \citep{assylbekov2026counterexamples}, which prompted the later rules reviewed
in \cref{sec:related} \citep{weiss2026small,weiss2026netgain}.

%% file: sections/method.tex
\section{The \Ours{} Algorithm}\label{sec:method}

\Ours{} is the online EM update \eqref{eq:ema} run for a fixed number of passes $T$ with the schedule and the
scaling laws of e-means, a revival rule that measures the cost and the gain of every move in log-likelihood, and
a closing M-step. Its only input besides the data and $K$ is the budget $T$. \Cref{alg:main} states it in full,
and we describe it by how it differs from online EM.

\paragraph{Terms.} An update processes one mini-batch, i.e., it consists of an E-step on the batch, the blending
\eqref{eq:ema}, and an M-step. A pass consists of $\lceil n/B\rceil$ updates. After every fifth update the
revival rule makes a \emph{check}, in which it may make one or more \emph{moves}. A move \emph{frees} one
component, i.e., removes it from the mixture, and reuses it to split another component, the \emph{donor}, into
two \emph{halves}. The rule decides by two estimates in nats per batch, namely the \emph{removal cost} of the
component to be freed and the \emph{split gain} of the donor. The running quantities from which they are
computed are the \emph{revival statistics}. The \emph{age} of a component is the number of updates since the
start of the run or since its last move. Finally, the \emph{closing sums} are the batch statistics summed over
the last pass, from which the final parameters are computed.

\begin{algorithm}[t]
\caption{\Ours{}: mini-batch EM with \netgain{} revival}\label{alg:main}
\begin{algorithmic}[1]
\Require data $x_1,\dots,x_n\in\R^d$, number of components $K$, number of passes $T$
\Ensure parameters $\theta=\{\pi_k,\mu_k,\sigma_k^2\}_{k=1}^{K}$ of a diagonal Gaussian mixture
\State $B,\alpha_0\gets$ scaling laws \eqref{eq:blaw}, \eqref{eq:alaw};\quad $M\gets T\lceil n/B\rceil$
\State initialize $\theta$ from $K$ random rows;\quad $N_k\gets2^{-16}$, with $S_k,Q_k$ to match;\quad all revival statistics $\gets0$
\For{each pass, with a fresh permutation, and each batch $\B_t$ of it ($t=0,\dots,M-1$)}
  \State E-step on $\B_t$: batch statistics $n_k,s_k,q_k$ and, in the same sweep, $c_j,n_{ah},s_{ah},q_{ah},g_a$
  \State \textbf{if} last pass \textbf{then} add $n_k,s_k,q_k$ to $\bar N_k,\bar S_k,\bar Q_k$
  \State blend all statistics with step $\alpha_t$ \eqref{eq:ema}; update $w_k,\omega_k$ \eqref{eq:warm}
  \If{$t+1$ is a multiple of 5}
    \State compute the corrected $C_j$ and $G_a$ \eqref{eq:corrected}, \eqref{eq:gain}; make the moves with $G_a>C_j$ (\cref{sec:netgain})
    \State \parbox[t]{\dimexpr\linewidth-\algorithmicindent-\algorithmicindent\relax}{\textbf{if} last pass \textbf{then} share the closing sums of each donor between its halves; drop those of each freed component\strut}
  \EndIf
  \State $\theta\gets$ M-step \eqref{eq:mstep} of $(N,S,Q)$
\EndFor
\State \Return M-step \eqref{eq:mstep} of $(\bar N,\bar S,\bar Q)$
\end{algorithmic}
\end{algorithm}

\subsection{Update, Schedule, and Scaling Laws}\label{sec:schedule}

\paragraph{Statistics and Initialization.} Each component keeps a mass $N_k\in\R$, a sum $S_k\in\R^d$, and a sum
of squares $Q_k\in\R^d$, and the parameters are always the M-step \eqref{eq:mstep} of these statistics
(Line~11). The means start at $K$ distinct training rows chosen at random, the variances at the per-dimension
variances of the data, the weights at $1/K$, and the masses at $N_k=2^{-16}$, as in e-means, with $S_k$ and
$Q_k$ set to match (Line~2). Computing the variances of the data costs $O(nd)$ operations and is not a pass. Since the initial masses are negligible, the first batch overwrites the initial
parameters almost entirely, and there is no initialization pass.

\paragraph{Order and Step.} Each pass draws a fresh random permutation of the rows and cuts it into consecutive
batches of $B$ rows, which gives $M=T\lceil n/B\rceil$ updates (Line~3). The step follows a cosine from $\alpha_0$
to $0.1\,\alpha_0$ \citep{loshchilov2017sgdr,bessa2026emeans}, i.e.,
\begin{equation}\label{eq:cosine}
  \alpha_t=\alpha_0\Big(0.1+0.9\cdot\tfrac12\big(1+\cos(\pi t/M)\big)\Big),\qquad t=0,\dots,M-1 .
\end{equation}

\paragraph{Batch Size and Peak Step.} We use the scaling laws that \citet{bessa2026emeans} fitted for k-means,
with the constants distributed in FAISS~1.16.0 \citep{faiss2026pr5854} and $K$ in place of the number of
centers, unchanged (Line~1):
\begin{align}
  B&=\operatorname{pow2}\!\big(0.03513\;K^{0.1347}\,n^{0.8765}\,T^{0.8133}\big), \label{eq:blaw}\\
  \alpha_0&=\min\!\big\{1,\;0.8244\;K^{-0.4617}\,B^{0.9003}\,n^{-0.4498}\,T^{-0.1057}\big\}, \label{eq:alaw}
\end{align}
where $\operatorname{pow2}$ rounds to the nearest power of two on the logarithmic scale. As in FAISS, the batch
is eight times smaller for $d\le16$, at most about $n/2$, and $\alpha_0\ge10^{-4}$. For about a million rows, $K=1024$, and $d>16$, a run of 2 to 10 passes consists of roughly 60 to 90 updates,
each on 3\% to 14\% of the data, and for $d\le16$ of several hundred to about a thousand smaller updates
(\cref{app:constants} gives examples). Whether laws fitted for k-means suit mixtures is an empirical question (\cref{sec:ablations}).

\paragraph{Effect on One Component.} With $m_k=s_k/n_k$ the batch mean of component $k$, the update
\eqref{eq:ema} followed by \eqref{eq:mstep} moves the mean by
\begin{equation}\label{eq:eta}
  \mu_k\;\leftarrow\;\mu_k+\eta_k\,(m_k-\mu_k),\qquad
  \eta_k=\frac{\alpha_t\,n_k}{(1-\alpha_t)\,N_k+\alpha_t\,n_k}\in[0,1].
\end{equation}
In other words, each component has its own effective step $\eta_k$, which is larger when the batch gives it more
mass than usual. Since $\eta_k$ depends on $n_k$ and $N_k$ only through their ratio, one global $\alpha_t$ serves components of
very different sizes.

\subsection{Revival Priced in Likelihood}\label{sec:netgain}

\begin{figure}[t]\centering
\includegraphics[width=\linewidth]{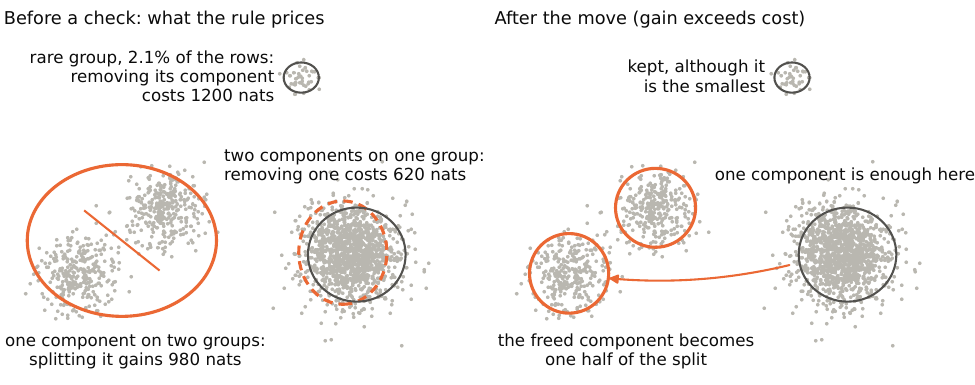}
\caption{What the \netgain{} rule compares, on a two-dimensional example with four components (ellipses at two
standard deviations; orange for the two components of the move, dashed for the one that is freed). Left: before
a check. One component covers two groups, and splitting it along the line, which is normal to its tracked
direction, has gain $G_a\approx980$ nats per batch. Two components share one group, and removing either costs
$C_j\approx620$ nats. A rare group with $2.1\%$ of the rows has its own component, and removing it would cost
$1200$ nats. Right: since $980>620$, one of the two overlapping components is freed and becomes one half of the
split. The rare component is kept, since its cost exceeds the gain, although its weight is below a tenth of the
average, which is the threshold of the size rule. The values are computed by our implementation with the whole
dataset ($3780$ rows) as the batch.}\label{fig:rule}
\end{figure}

A move frees one component $j$ and uses it to split a donor $a$ in two. e-means decides both sides by size. For
a mixture, size is misleading in both directions, since a small component may be the only one that explains a
rare group of rows, and a large one may be well described by a single Gaussian. We instead estimate, in the
same unit, what the likelihood loses if $j$ is removed and what it gains if $a$ is split, and move if the gain
exceeds the cost. Both estimates are computed from the responsibilities that the E-step produces anyway
(Line~4). Thus, the rule needs no extra pass, no trial of candidate moves by running EM on them, and no
threshold on the size of the component that is freed. We call it the \netgain{} rule (\cref{fig:rule} shows it
on a two-dimensional example). It is the mixture counterpart of the net-gain rule for mini-batch k-means
\citep{weiss2026netgain}.

\paragraph{Removal Cost.} Remove component $j$ and renormalize the remaining weights, with all other parameters
fixed. The log-likelihood of row $i$ drops by exactly $-\log(1-r_{ij})+\log(1-\pi_j)$ (\cref{prop:removal}).
Summed over a batch, with $B\log(1-\pi_j)\approx-B\pi_j\approx-\sum_ir_{ij}$, this gives the batch statistic
\begin{equation}\label{eq:cost}
  c_j=\sum_{i\in\B_t}\phi(r_{ij}),\qquad \phi(r)=-\log(1-r)-r .
\end{equation}
Each term is non-negative, equals $r^2/2$ to leading order for small $r$, and grows without bound as $r\to1$.
Intuitively, a component that only shares rows with others is cheap to remove, whereas a component that is the
sole explanation of some rows is expensive, however small it is. Note that $c_j$ is a function of the
responsibilities only.

\paragraph{Split Statistics.} Let $a_i=\argmax_kr_{ik}$ be the \emph{top} component of row $i$, and call the rows
with $a_i=a$ the \emph{top rows} of $a$. Each component $a$ keeps a direction $U_a\in\R^d$, which starts as a random vector of negligible length
(\cref{app:numerics}), and, for its top rows, statistics on each side of the hyperplane through $\mu_a$ normal to
$u_a=U_a/\lVert U_a\rVert$ in whitened coordinates. Restricting these statistics to the top rows keeps the
additional work at $O(d)$ per row. With $z_i=(x_i-\mu_a)/\sigma_a$ and $p_i=z_i^\top u_a$, for $h\in\{+,-\}$ we define
\begin{equation}\label{eq:halves}
  n_{ah}=\!\!\sum_{\substack{i\in\B_t:\ a_i=a\\ \operatorname{sign}p_i=h}}\!\! r_{ia},\qquad
  s_{ah}=\sum r_{ia}\,x_i,\qquad q_{ah}=\sum r_{ia}\,x_i^2,\qquad
  g_a=\sum_{i:\,a_i=a}r_{ia}\,p_i\,z_i ,
\end{equation}
with the sums for $s_{ah}$ and $q_{ah}$ over the same rows as $n_{ah}$. The two sides are the halves of $a$. The
vector $g_a$ is the update of Oja's rule \citep{oja1982simplified} for the principal axis of the whitened
residuals, without its normalizing term, since $U_a$ is normalized when it is used. Thus, $u_a$ tracks the
direction in which the top rows of $a$ are most spread relative to its own variances. These quantities are blended
over batches with the same step as \eqref{eq:ema}, giving the revival statistics
$C_j,N_{ah},S_{ah},Q_{ah},U_a$ (Line~6).

\paragraph{Warm-Up Correction.} At the start of a run, and again whenever a move resets a component, its blended
statistics start from zero.
After $m$ updates with step $\alpha$ they hold only the fraction $1-(1-\alpha)^m$ of their steady value, e.g.,
10\% after five updates at $\alpha=0.02$. A freshly created component then appears cheap to remove and is freed
at the next check, so that the rule repeatedly moves the same components. Each component therefore keeps the
running sum of the blending coefficients that its statistics have received since its last reset, and the
running sum of their squares,
\begin{equation}\label{eq:warm}
  w_k\leftarrow(1-\alpha_t)\,w_k+\alpha_t,\qquad
  \omega_k\leftarrow(1-\alpha_t)^2\,\omega_k+\alpha_t^2,\qquad w_k=\omega_k=0 \text{ at a reset,}
\end{equation}
and the rule uses the corrected statistics
\begin{equation}\label{eq:corrected}
  \hat C_j=\frac{C_j}{w_j},\qquad \hat N_{ah}=\frac{N_{ah}}{w_a},\qquad
  M_a=\frac{w_a^2}{\omega_a}.
\end{equation}
For a stationary stream of batches and a reset time that does not depend on the data, $\hat C_j$ and
$\hat N_{ah}$ are unbiased whatever the step sequence, and $M_a$ is the effective number of batches behind them,
i.e., Kish's effective sample size of the blending coefficients \citep{kish1965survey} (\cref{prop:warm}). Note that the resets of \ours{} are chosen by the rule itself, so in use the correction is a
normalization and not a guarantee of unbiasedness. The sums $S_{ah}$ and $Q_{ah}$ are divided by $w_a$ in the
same way. The correction introduces no tuning constant. In what follows, $N_{ah}$, $S_{ah}$, $Q_{ah}$, and $C_j$
stand for the corrected values, and we drop the hats.

\paragraph{Split Gain.} For component $a$ let $N_{at}=N_{a+}+N_{a-}$, and
\begin{equation}
  \mu_{ah}=\frac{S_{ah}}{N_{ah}},\quad
  v_{ah}=\max\!\Big(\frac{Q_{ah}}{N_{ah}}-\mu_{ah}^2,0\Big),\quad
  v_{at}=\max\!\Big(\frac{Q_{a+}+Q_{a-}}{N_{at}}-\Big(\frac{S_{a+}+S_{a-}}{N_{at}}\Big)^{\!2},0\Big).
\end{equation}
The variance of a half is shrunk toward the variance of all top rows of $a$ with $\lambda=16$ pseudo-points,
where $N_{ah}M_a$ is the effective number of rows behind the statistics of the half, i.e.,
\begin{equation}\label{eq:shrink}
  \tilde v_{ah}=\frac{N_{ah}M_a\;v_{ah}+\lambda\,v_{at}}{N_{ah}M_a+\lambda}.
\end{equation}
\Cref{sec:ablations} shows that the shrinkage is no longer needed once the warm-up correction is in place. The gain is built on the log-likelihood ratio, per batch, of describing
the top rows of $a$ by the Gaussians of its two halves (each row by its own half) instead of by one Gaussian. We
subtract an AIC penalty \citep{akaike1974new} for the $2d+1$ parameters that the second Gaussian adds to the
description of these rows, spread over the $M_a$ batches behind the estimate, i.e.,
\begin{equation}\label{eq:gain}
  G_a=\sum_{h\in\{+,-\}}N_{ah}\Big[\tfrac12\sum_{m=1}^{d}\big(\log(v_{at,m}+\varepsilon)-\log(\tilde v_{ah,m}+\varepsilon)\big)
     +\log\frac{N_{ah}}{N_{at}}\Big]-\frac{2d+1}{M_a}.
\end{equation}
Without shrinkage and with $\varepsilon=0$, the first term of \eqref{eq:gain} is exactly that likelihood ratio,
since $v_{ah}$ and $v_{at}$ are the maximum-likelihood variances. With the shrunk variances and the floor it is
a surrogate of the ratio. For rows drawn from a diagonal Gaussian, cutting through the mean gains at most $0.51$ nats per
unit of mass in the population, and sharing the weight costs $\log2=0.69$, so the population value of the bracket
is negative (\cref{prop:null}). In other
words, up to the shrinkage and the floor, $G_a>0$ requires that two Gaussians describe the top rows of $a$ better than one by more than the cost of
sharing the weight and the penalty.

\paragraph{Decision and Move.} A check has the following three steps (Lines~7--10).
\begin{enumerate}
\item The candidates for removal are the components that are at least 5 updates old, sorted by $C_j$, cheapest
  first.
\item The donors are the components that are at least 5 updates old with $G_a>0$ and $\min_hN_{ah}M_a\ge8$,
  sorted by $G_a$, largest first.
\item Candidates and donors are paired in order, i.e., the cheapest candidate with the best donor, the next
  cheapest with the next best, and so on, for as long as $G_a>C_j$. A component takes part in at most one move
  per check. If the candidate at hand is itself the best remaining donor, it is paired with the next donor
  instead. The pairing then ends if there is no next donor, or if the gain of that donor does not exceed the
  cost of the candidate (\cref{app:numerics} discusses this stopping rule).
\end{enumerate}
In a move, $a$ and $j$ become the two halves of $a$. That is, each takes the mass $N_aN_{ah}/N_{at}$, the mean
$\mu_{ah}$ and the variance $\tilde v_{ah}$ of its half. The mass of $j$ is discarded, which is the
renormalization that the removal cost assumes. The revival statistics of both components are set to zero, their
directions are drawn again as at the start of the run, and their age restarts.

\subsection{Closing Step and Cost}\label{sec:closing}

During the last pass the batch statistics are also summed without weights (Line~5), i.e.,
$\bar N_k=\sum_tn_k^{(t)}$, $\bar S_k=\sum_ts_k^{(t)}$, $\bar Q_k=\sum_tq_k^{(t)}$. These are the closing sums. The final parameters are the M-step \eqref{eq:mstep} of $(\bar N,\bar S,\bar Q)$
(Line~13), which costs no extra pass. The responsibilities are stale, since batch $t$ used the parameters
current at step $t$. However, as long as no move is made in the last pass, every row counts with total weight
one in the closing sums (\cref{prop:closing}), whereas the running statistics remember only about $2/\alpha_t$
batches. When a move frees $j$ and splits $a$ during the last pass, the sums of $j$ are dropped, and the sums of
$a$ so far are divided between its two halves in proportion to the masses $N_{a+}$ and $N_{a-}$ of the halves
(Line~9). Thus, everything that the donor covered earlier in the pass stays in the sums of its halves, whereas
the mass that $j$ had collected is lost. A component with $\bar N_k=0$ keeps its running mean and variance, with a negligible weight. The
technical report \citep{weiss2026miniremreport} compares this treatment with four alternatives, each of which
was worse on at least one development dataset. One of them, which forbids moves in the last pass, is among the
ablations of \cref{sec:ablations}.

\paragraph{Cost.}\label{sec:cost} \Ours{} uses $T$ passes, counted as evaluations of training rows against all
$K$ components, with no initialization pass and no closing pass. The work per row is $O(Kd)$ for the densities,
as in EM, plus one sweep over the $K$ responsibilities of the row and $O(d)$ work for its top component. The
memory is $K(2d+1)$ numbers for the model statistics and $K(5d+6)$ for the revival statistics, plus $K(2d+1)$ for the closing sums during the last pass. The revival rule
has four constants. The check period (5 updates) is that of e-means. The minimum effective size of a half (8 rows) and the shrinkage
$\lambda=16$ were chosen on development data, from two and three values, and the minimum age (5 updates) was set
equal to the check period. \Cref{app:constants} lists these and the other constants of \ours{}, i.e., those of the e-means
recipe and the numerical cut-offs, with their origin, and \cref{sec:ablations} varies them.

%% file: sections/properties.tex
\section{Properties}\label{sec:properties}

\Ours{} is a heuristic in the same sense as e-means, i.e., we have no convergence theorem for the finite-horizon
schedule. The results of this section are elementary, but they state precisely what each ingredient computes and
what it does not guarantee. All proofs are given in \cref{app:proofs}, and a numerical check of each statement is in
the repository.

\paragraph{Reductions.} With $\B_t$ the whole dataset, $\alpha_t=1$, and no move, one update is one EM iteration.
With the responsibilities replaced by the indicator of the nearest mean, the updates of $N_k$ and $S_k$ are those
of e-means. In that mode, with the size rule, our implementation reproduces the centroids of the FAISS
implementation to $8\times10^{-7}$ with identical numbers of revived centers. The technical report
\citep{weiss2026miniremreport} gives the conditions of this check.

The first result relates the batch statistic \eqref{eq:cost} to the exact loss of likelihood.

\begin{proposition}[Removal cost]\label{prop:removal}
Let $\pi_j<1$, and let $\theta^{-j}$ be $\theta$ with component $j$ removed and the remaining weights divided by
$1-\pi_j$. For every
row,
\begin{equation}\label{eq:removal-exact}
  \log p(x_i\mid\theta)-\log p(x_i\mid\theta^{-j})=-\log(1-r_{ij})+\log(1-\pi_j).
\end{equation}
Let $I$ be a set of rows, $\rho=\frac1{|I|}\sum_{i\in I}r_{ij}$, let $L_j(I)$ be the sum of \eqref{eq:removal-exact}
over $I$ and $c_j(I)=\sum_{i\in I}\phi(r_{ij})$ as in \eqref{eq:cost}. Then
\begin{equation}\label{eq:c-minus-L}
  c_j(I)-L_j(I)=|I|\,\big(-\log(1-\pi_j)-\rho\big),
\end{equation}
and $L_j(I)\ge0$ whenever $\rho\ge\pi_j$. In particular, if $\pi_j=\rho$, which holds at a stationary point of EM
on $I$,
\begin{equation}
  0\;\le\;L_j(I)\;\le\;c_j(I)\;\le\;L_j(I)+|I|\,\frac{\rho^2}{2(1-\rho)} .
\end{equation}
\end{proposition}

In other words, the statistic that the rule blends is the exact loss of likelihood when the other components are
held fixed, which we call the \emph{immediate} loss, up to the term \eqref{eq:c-minus-L}, which depends only on how the share of responsibility $\rho$ of the batch compares with the
weight $\pi_j$. When the two agree the excess is of second order, e.g., $0.03$ nats for a batch of $65{,}536$ rows
and a component of weight $1/1024$. On a single mini-batch, $\rho$ fluctuates around $\pi_j$, and the term \eqref{eq:c-minus-L} fluctuates with it
in both directions. The fluctuations average out in the blended value as long as the weight tracks the share of the component, so
the blended cost has a small bias although the cost of a single batch can be off by more. If the weight lags a
growing component ($\rho>\pi_j$), then $c_j$ understates the loss to first order.

The next result shows that the cost and the gain have different ranges.

\begin{proposition}[Cost and gain have different ranges]\label{prop:protect}
(i) If $m$ rows of a batch have $r_{ij}\ge1-\delta$ for some $\delta\in(0,1]$, then $c_j\ge m\,(\log(1/\delta)-1)$. (ii) If $\lambda>0$ and $\varepsilon>0$, then for every donor
$G_a\le N_{at}\,\frac d2\log\!\big(1+N_{at}M_a/\lambda\big)$.
\end{proposition}

Thus, the cost of removing a component is not a function of its mass. At fixed mass it grows without bound as
the rows that the component explains become harder for the others to explain, whereas the gain of every split is
finite. A rule that frees every component below a mass threshold ignores this cost altogether, which is the
failure exhibited for e-means by \citet{assylbekov2026counterexamples} and what we observe on data with uneven
component sizes (\cref{sec:uneven}). Note that the \netgain{} rule does free a rare component when some split
elsewhere gains more than the removal costs. The bound (ii) is loose. In practice, a rare component is kept because its cost exceeds the gains
available at the check, and not because of this bound.

We now turn to the split gain, and show that it is negative for rows drawn from a single diagonal Gaussian.

\begin{proposition}[A sample from a diagonal Gaussian is not split]\label{prop:null}
Suppose that the responsibility-weighted top rows of component $a$, in its whitened coordinates
$z=(x-\mu_a)/\sigma_a$, are distributed as $\N(0,I_d)$, and are cut by the hyperplane $u^\top z=0$ for a fixed
unit vector $u$. Then the population value of the bracket in \eqref{eq:gain}, without shrinkage and with
$\varepsilon=0$, is
\begin{equation}
  \frac12\sum_{m=1}^d\log\frac{1}{1-\frac2\pi u_m^2}-\log 2\;\le\;\frac12\log\frac{\pi}{\pi-2}-\log2\;\approx\;-0.187
\end{equation}
for both halves, with equality when $u$ is a coordinate axis.
\end{proposition}

Namely, under this assumption the gain is negative, by at least $0.187$ nats per unit of responsibility mass,
whatever the direction of the cut and before the penalty is subtracted. However, the assumption is strong. It requires independent coordinates in the frame of the component, and the
top rows of a component are a truncated sample, for which the bracket can move in either direction. For example,
when a component encloses a second one with the same mean that is narrower along a single coordinate, the bracket
of the broad component can be positive for a cut along that coordinate, although no split raises the likelihood
of data generated by the two components. The
gain is therefore a surrogate. In the population, it does not split a component whose top rows follow its own Gaussian, and it can
favor splitting a component that encloses another (\cref{sec:limitations}).

The next result justifies the warm-up correction \eqref{eq:corrected}.

\begin{proposition}[Warm-up correction]\label{prop:warm}
Let $C_t=(1-\alpha_t)C_{t-1}+\alpha_tc_t$ with $C_0=0$ and deterministic steps $\alpha_t\in(0,1]$, and let
$w_t,\omega_t$ follow \eqref{eq:warm} from $w_0=\omega_0=0$. Then, for $t\ge1$, $C_t=\sum_{s\le t}\beta_{s}c_s$ with
$\beta_{s}=\alpha_s\prod_{s<u\le t}(1-\alpha_u)\ge0$, $w_t=\sum_s\beta_s=1-\prod_{s\le t}(1-\alpha_s)$ and
$\omega_t=\sum_s\beta_s^2$. If $\E[c_s]=\bar c$ for all $s$, then $\E[C_t/w_t]=\bar c$, whereas
$\E[C_t]=w_t\,\bar c$. If in addition the $c_s$ are uncorrelated with common variance $\tau^2$, then
$\Var(C_t/w_t)=\tau^2/M_t$ with $M_t=w_t^2/\omega_t\in[1,t]$.
\end{proposition}

Note that the batch statistics are not uncorrelated in practice. Slowly drifting parameters correlate them
positively, and batches cut from one permutation of the data correlate them negatively. Hence, $\tau^2/M_t$ is an
approximation, and $M_a$ is a nominal number of batches.

The last result bounds what the closing step can lose.

\begin{proposition}[Closing step]\label{prop:closing}
Let $q_i$ be the responsibilities with which row $i$ was visited in the last pass, and let
$F(q,\theta)=\sum_i\sum_kq_{ik}\log\big(\pi_kf_k(x_i)/q_{ik}\big)$, which satisfies
$F(q,\theta)=L(\theta)-\sum_i\KL\big(q_i\,\Vert\,r_i(\theta)\big)\le L(\theta)$ for the log-likelihood $L$ of the
training data. Suppose that no move is made in the last pass, $\varepsilon=0$, and all closing masses and
variances are positive. Then the closing parameters $\bar\theta$ maximize $F(q,\cdot)$, the closing masses
satisfy $\sum_k\bar N_k=n$, and for every $\theta$
\begin{equation}\label{eq:closing-bound}
  L(\bar\theta)\;\ge\;L(\theta)-\sum_i\KL\big(q_i\,\Vert\,r_i(\theta)\big).
\end{equation}
\end{proposition}

Taking $\theta$ to be the last running parameters, the closing step can lose at most the staleness of the
responsibilities, measured by the Kullback--Leibler term. Note that this is a bound and not a guarantee of
improvement. Indeed, when the parameters are still moving during the last pass the term is large, and the closing
parameters can be worse than the running ones (\cref{sec:ablations} measures when).

%% file: sections/protocol.tex
\section{Experimental Setup}\label{sec:protocol}

The properties of \cref{sec:properties} do not say how many passes \ours{} needs to reach the likelihood of
exact EM, or whether cheaper alternatives would do as well. We therefore evaluate it empirically. We fixed the
protocol before any held-out dataset was run with any arm. It fixes the \emph{arms} (i.e., the algorithms and
settings that are compared), the datasets and their designation as development or held-out, the seeds, the
metric, the accounting of passes, the headline comparisons, and their tests. It is in the
repository,\footnote{\url{https://github.com/eyal-weiss/minirem}} and a technical report
\citep{weiss2026miniremreport} records what was chosen on development data and every change that was made after
the protocol was fixed.

\paragraph{Datasets.} A dataset is a development dataset if any choice in the method was made after looking at
it, and a held-out dataset otherwise. The held-out datasets were run once, after the method was fixed. Note that
\emph{held-out} has a second, standard sense in this paper. The \emph{held-out rows} of a dataset, development
or held-out, are rows that are set aside before fitting and used only to measure the likelihood. There
are \res{held.ncells} held-out combinations of dataset and $K$ on seven datasets, namely two sets of embeddings,
GloVe and DEEP (the latter with one and with ten million rows), and five classical benchmarks (MNIST and MSD
reduced by principal component analysis (PCA), a subsample of HIGGS, SensIT, and Household power). They span
$5\times10^4$ to $10^7$ training rows, 7 to 100 dimensions, and $K=50$ to $4096$. One held-out entry, MSD reduced
to 25 dimensions with 50 components, is a new setting of a development dataset. We count it as held-out because
this setting was not run before the method was fixed, and we also report the ranges without it. The
\res{dev.ncells} development combinations are on ten datasets when SIFT descriptors in 128 dimensions and
their reduction to 16 are counted separately. The others are MSD, Corel, and six datasets with groups of very
uneven size (Covertype, KDD Cup 99, US Census 1990, Shuttle, and two synthetic mixtures with Zipf weights). Every dataset is centered and divided by one global scalar, so that the
mean per-dimension variance is 1, and 10{,}000 to 50{,}000 rows are held out at random. \Cref{app:data} gives
the sources, the sizes, and the preprocessing.

\paragraph{Implementation and Hardware.} Every arm runs through the same E-step code, a C++ routine with OpenMP
that is called from Python~3.12 with NumPy~2.5. The routine keeps its statistics in double precision, and its
results do not depend on the number of threads. Our EM reproduces the \texttt{GaussianMixture} class of
scikit-learn~1.9 from identical initial parameters and is 17 to 25 times faster per iteration. e-means is the implementation
of FAISS~1.16.0. The experiments ran on two workstations, one with an AMD Ryzen Threadripper 7980X processor (64
cores), 256\,GB of memory and Ubuntu~20.04 (host~A), and one with an AMD Ryzen Threadripper 3990X processor (64
cores), 192\,GB of memory and Ubuntu~24.04 (host~B). No GPU was used, and every run used eight threads. All arms of a seed ran on the same host (\cref{app:setup} says which). In the main experiments four processes shared a host, so
their seconds are not used, whereas the timing experiment (\cref{sec:seconds}) ran one process at a time.

\paragraph{Passes as the Unit of Cost.} The contribution claimed is fewer passes, so the primary cost is the
number of passes, i.e., the training rows evaluated against all $K$ components, divided by $n$, as counted by the
E-step routine itself. Initialization passes are counted for every arm, and evaluations made only for reporting are not.

\paragraph{Reference.} The reference is exact EM started from ten Lloyd iterations of k-means, itself started
from the random rows of the seed, so that the reference and \ours{} start from the same rows. We record two
points of each run, namely where the default rule of scikit-learn
stops (a change in mean log-likelihood below $10^{-3}$, or 100 iterations), called \emph{EM at the conventional
stop}, and the end of the run (a tolerance of $10^{-5}$, or 300 iterations), called \emph{EM at its end}. The latter is available for the five seeds (six on SIFT at $K=1024$) that ran to 300 iterations, and not at
$K=4096$ or on DEEP 10M. A
second reference starts k-means from k-means++ seeding \citep{arthur2007kmeanspp}, as the default initialization
of scikit-learn does. Note that scikit-learn then runs k-means to convergence, whereas both our references run
ten Lloyd iterations.

\paragraph{Alternatives at Equal Passes.} We compare \ours{} with the following alternatives (\cref{app:setup} says how
their settings were chosen). Each is given the
same number of passes as \ours{}, except baseline~B and variance-reduced stochastic EM, whose numbers of passes
are not among the budgets of \ours{}. \emph{Baseline~A} runs e-means for 2 passes (FAISS implementation, library
defaults), builds a mixture from its final assignment, and then runs up to five EM iterations, so it has no
result at 10 passes. \emph{Baseline~B} runs k-means and EM on a uniform subsample of 256 rows per component,
followed by one full EM iteration. \emph{Online EM} \citep{cappe2009online,nguyen2020minibatch} is run in the
published setting (batch $n/10$, step $t^{-0.6}$) and in the setting that was best on development data (batch
$n/30$, step $t^{-0.6}$), which we call \emph{tuned online EM}. Note that the latter is one setting for
all datasets, the best of twelve on one development dataset and one seed, and is not tuned per dataset. \emph{Incremental EM}
\citep{neal1998view} is run with 30 blocks, at 2 and 5 passes.
\emph{Variance-reduced stochastic EM} \citep{chen2018semvr} is run for 4 passes with batches of $n/100$ and a
step of $0.1$, and is charged two passes per outer epoch. We also run \emph{\ours{} with other revival rules},
namely the size rule of e-means and no revival, and a \emph{control} arm that adds the size rule to online EM
(batch $n/100$, step $t^{-0.6}$), to separate the schedule from revival.
The GPU implementations of exact EM \citep{flashgmm2026,turbogmm2026,cuvs2026} change the seconds per pass and
not the algorithm. For the same model, initialization, and stopping rule, their pass counts are those of the EM reference,
up to the effect of their single-precision arithmetic, which we have not measured. We read their code and did
not run them.

\paragraph{Metric and Statistics.} The metric is the mean log-likelihood per held-out row, and the same on a
fixed subsample of 100{,}000 training rows (all of them where there are fewer). On the three datasets with one-hot columns we use the training subsample, because a few held-out rows can
dominate the mean there (\cref{app:onehot}). The budgets of \ours{} are $T\in\{1,2,3,5,10,15,20\}$. The
\emph{headline comparisons} are those of \ours{} at 2, 5, and 10 passes with EM at the conventional stop,
baseline~A, tuned online EM, and \ours{} with the size rule. We used ten seeds for the main arms (\ours{} at the
seven budgets, both EM references, baseline~A, tuned online EM, and the size rule), five for the others, and
three at $K=4096$ and on DEEP 10M, where a reduced set of arms was run. With ten seeds the exact signed-rank
test can reach $p=0.002$, whereas with five it cannot go below $0.0625$. A seed fixes the initial rows,
shared by every arm, and the order of the data, and all comparisons are paired within a seed. We report mean
paired differences with standard errors, and two-sided $p$-values from the paired $t$-test and the exact Wilcoxon
signed-rank test \citep{wilcoxon1945}, Holm-adjusted \citep{holm1979} within the headline comparisons of each
combination of dataset and $K$.

We say that \ours{} \emph{reaches} a reference at $T$ passes if the one-sided 95\% lower bound of the paired
difference, from the $t$ distribution, is above $-0.01$ nats per row. We call this the \emph{interval
criterion}. The margin of $0.01$ nats was set in the protocol as the size of a difference that is of no
practical importance (\cref{app:setup}). The bound is pointwise for each budget, with no correction for the search over budgets. Next to it we report
the \emph{per-seed median}, i.e., the median over seeds of the smallest budget at which the value of the seed is
at least that of the reference (the larger of the two middle values when their number is even). Across datasets
we use the signed-rank test on per-dataset means \citep{demsar2006statistical}. Here, combinations that share
rows (several values of $K$, a PCA projection, or DEEP with one and with ten million rows) are averaged into one
dataset. These choices were fixed before the held-out runs, except the convention for the median, the averaging of combinations, and the use of the training subsample in
the tables (\cref{app:onehot}) \citep{weiss2026miniremreport}. The intervals and both $p$-values of every headline
comparison are in the file \texttt{results/headline\_tests.csv} of the repository.

%% file: sections/results.tex
\section{Results}\label{sec:results}

Unless stated otherwise, values are mean log-likelihoods per held-out row, and differences are paired by seed. We
call a difference in the headline family (\cref{sec:protocol}) \emph{significant} if the Holm-adjusted paired
$t$-test has $p<0.05$. For the other comparisons the test is unadjusted and descriptive. A
difference is \emph{within noise} if it is smaller in absolute value than twice its standard error. The figures
of this section summarize the tables of \cref{app:full}, which give the values with their standard errors. The
repository has every arm at every budget.

\subsection{Passes to Reach Exact EM}\label{sec:passes}

\begin{figure}[t]\centering
\includegraphics[width=\linewidth]{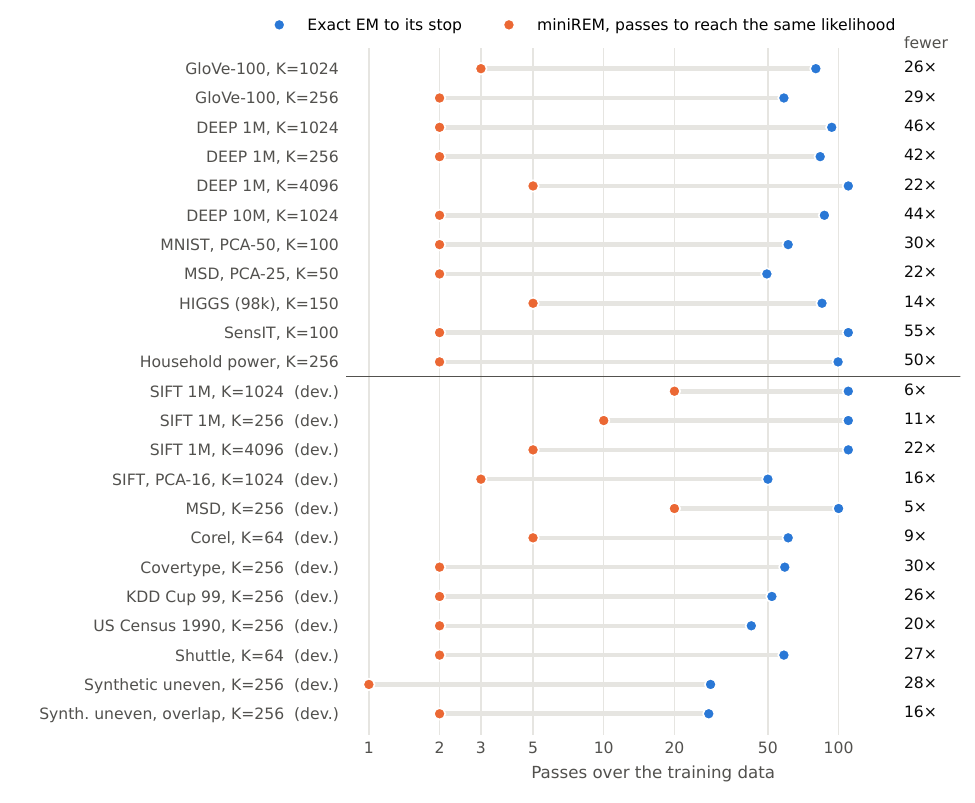}
\caption{Passes over the training data needed by exact EM to meet scikit-learn's stopping rule, initialization
included (blue), and by \ours{} to reach the same held-out log-likelihood (orange). The orange value is the
smallest budget in $\{1,2,3,5,10,15,20\}$ that reaches it, by the median over seeds (at $K=4096$ only 2, 5, and 10 passes were run). Each row is a combination of
dataset and $K$, with held-out datasets above the line and development datasets below. Ten seeds were used, and
three at $K=4096$ and for DEEP 10M. The factor on the right is the median over seeds of the ratio of the two pass counts. The axis is logarithmic. Held-out rows are used, except for the three datasets with one-hot columns, which use the fixed training subsample (\cref{app:onehot}). \Cref{tab:main} gives the values.}\label{fig:passes}
\end{figure}

\Cref{fig:passes} gives the main result. On the \res{held.ncells} held-out
combinations of dataset and $K$, exact EM needs \res{held.empass.min} to \res{held.empass.max} passes to meet
the stopping rule of scikit-learn, its ten k-means passes included. \Ours{} reaches the same held-out
log-likelihood in \res{held.reach.min} to \res{held.reach.max} passes by the median over seeds, i.e.,
\res{held.saving.min} to \res{held.saving.max} times fewer. The stricter interval criterion gives
\res{held.reachci.min} to \res{held.reachci.max} passes, and agrees with the per-seed median in
\res{held.crit.phrase} combinations. Leaving out MSD reduced to 25 dimensions (\cref{sec:protocol}) changes none of these ranges except the lower end of the range of EM
(\res{fresh.empass.min} passes). Across the held-out datasets, \ours{} is above the value of EM at five passes
in \res{held.sig.em.5.across}.

\begin{figure}[t]\centering
\includegraphics[width=\linewidth]{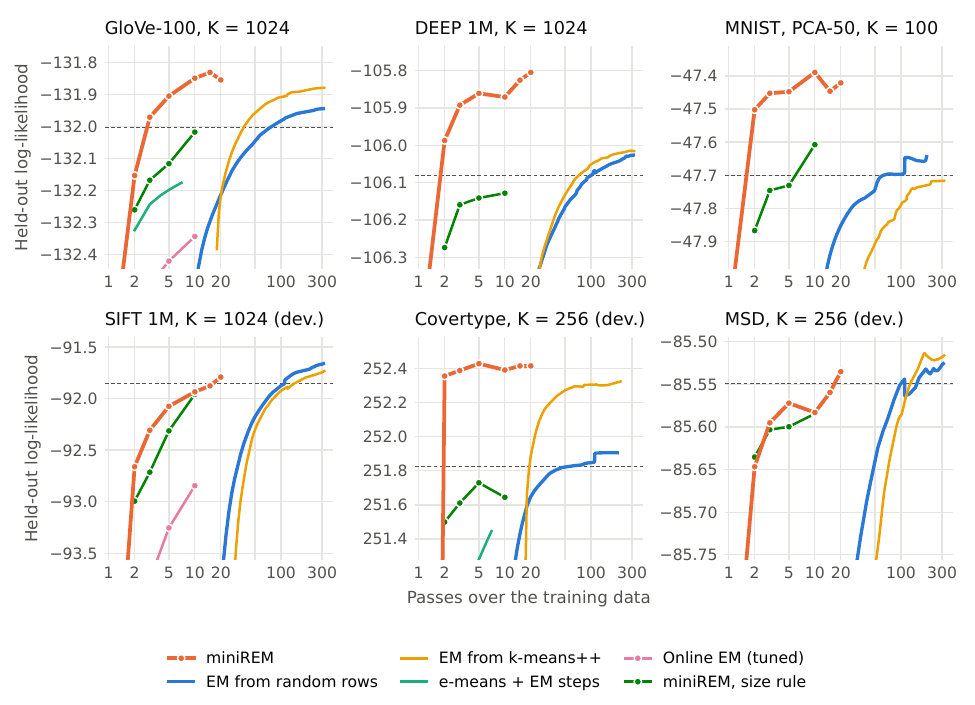}
\caption{Held-out log-likelihood against passes (median over seeds) on three held-out and three development
combinations of dataset and $K$. The curves of EM and of e-means followed by EM steps follow the iterations of
a run. Five of the ten seeds (six on SIFT) ran EM for 300 iterations and the others for at most 100. Hence, the curve of EM is
the median over all seeds up to the last iteration that every seed reached and over the 300-iteration seeds
beyond it, which can cause a jump at that point. The points for the other arms are separate runs with that
budget. The dashed line is EM at the conventional stop. Arms below the frame are off scale. All panels use
held-out rows, including Covertype, for which the tables use the training subsample
(\cref{app:onehot}).}\label{fig:curves}
\end{figure}

Two passes are enough in most held-out combinations. The exceptions are GloVe at $K=1024$
(\res{glove1m-1024.reach} passes), DEEP at $K=4096$ (\res{deep950k-4096.reach}), and HIGGS
(\res{higgs_z-150.reach} by the per-seed median and \res{higgs_z-150.reachci} by the interval criterion). One pass is not enough on any of the ten held-out combinations where it was run, since \ours{} is then behind EM by $0.08$ to $12$ nats. Beyond
the point where EM is reached, more passes raise the likelihood of \ours{} slowly on most combinations, and not
on all (\cref{fig:curves,tab:main}). EM at its end is available for nine held-out combinations, i.e., all but
DEEP at $K=4096$ and DEEP 10M, which ran a reduced set of arms. In \res{held.reachend.n} of these nine,
\ours{} reaches that value too within 20 passes by the per-seed median. The exception is MSD reduced to 25
dimensions, and on HIGGS the interval criterion is not met within 20. Thus, on the other combinations \ours{}
does not lose likelihood in exchange for the passes that it saves.

\paragraph{Development Datasets.} The datasets on which \ours{} was designed give the same qualitative picture
with one difference of degree (\cref{fig:passes}, lower block). SIFT, on which most design decisions were taken,
is the hardest embedding dataset in our study. At $K=1024$, \ours{} needs \res{sift950k-dq-1024.reach} passes to
reach the \res{sift950k-dq-1024.empass} passes of EM, a saving of \res{sift950k-dq-1024.saving} times, and at
$K=256$ it needs \res{sift950k-dq-256.reach}. MSD at $K=256$ and Corel are reached in \res{msd_z-256.reach} and
\res{corel_z-64.reach} passes by the per-seed median. However, some seeds are above the reference and some
below, so the interval criterion is met later or not at all. On the six datasets with uneven component sizes, \ours{} reaches EM in one or two
passes (\cref{sec:uneven}). The held-out datasets were not chosen to be easier, but they turned out to be.
Hence, the range across both blocks, 1 to 20 passes, is the appropriate summary.

\subsection{Alternatives at Equal Passes}\label{sec:equal}

\begin{figure}[t]\centering
\includegraphics[width=\linewidth]{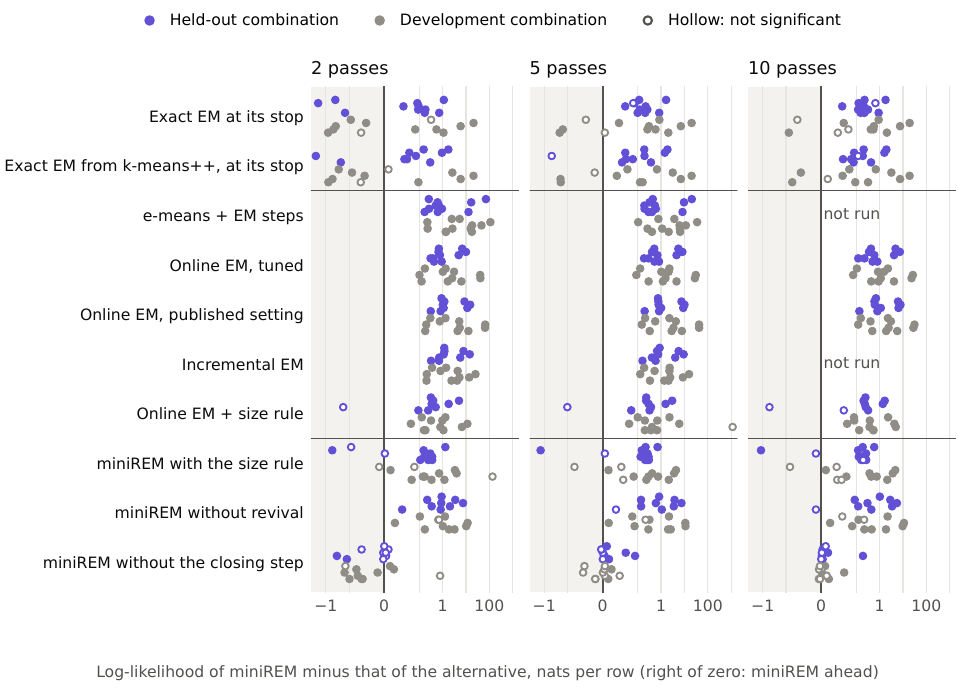}
\caption{Log-likelihood of \ours{} at 2, 5, and 10 passes minus that of each alternative, in nats per row. Each
dot is a combination of dataset and $K$. Held-out combinations are in the upper lane of each row (violet) and
development combinations in the lower lane (gray). Right of zero, \ours{} is ahead. The top block is exact EM run
to its conventional stop, which takes tens of passes, from either initialization. The middle block contains the
existing methods and the control arm, given the same number of passes as \ours{}. The bottom block is \ours{} with the size rule of e-means,
without revival, and without the closing step. A filled dot marks a paired $t$-test over seeds with $p<0.05$,
Holm-adjusted for the comparisons with EM from random rows, e-means followed by EM steps, tuned online EM, and the
size rule, and unadjusted for the others. The axis is linear within $\pm0.01$ and logarithmic outside. Held-out
rows are used, except for the three datasets with one-hot columns, which use the fixed training subsample
(\cref{app:onehot}). e-means followed by EM steps has no point at 10 passes, and incremental EM was not run at
10. \Cref{tab:main,tab:kpp,tab:equal,tab:equalmore,tab:size,tab:parts} give the values.}\label{fig:equal}
\end{figure}

\Cref{fig:equal} compares \ours{} with exact EM at its conventional stop and with every alternative at equal
passes.

\paragraph{Cheap Baselines and Existing Few-Pass Methods.} First, two passes of e-means followed by EM
iterations (baseline~A) are significantly behind \ours{} in \res{held.vs.A.2.posphrase} held-out combinations at
two passes, by \res{held.vs.A.2.amin} to \res{held.vs.A.2.amax} nats, and in \res{held.vs.A.5.posphrase} at five,
by \res{held.vs.A.5.amin} to \res{held.vs.A.5.amax}. Second, EM on a subsample followed by one full EM iteration
(baseline~B) is behind in \res{held.vs.B.posphrase} combinations when \ours{} is given no more passes than B
used in the same seed, by \res{held.vs.B.amin} to \res{held.vs.B.amax} nats (\cref{tab:baseb}). Third, tuned
online EM is significantly behind \ours{} in \res{held.vs.oem.5.posphrase} held-out combinations at five passes,
by \res{held.vs.oem.5.amin} to \res{held.vs.oem.5.amax} nats, and across the held-out datasets \ours{} is ahead
of it in \res{held.sig.oem.5.across}. Online EM in its published setting and incremental EM are further behind on most combinations (\cref{tab:equalmore}).
Fourth, variance-reduced stochastic EM is unstable at this scale in our implementation, in every setting that we
tried. On the held-out combinations it ends $0.3$ to $82$ nats below \ours{} and drives tens to thousands of component masses to zero or
below per run (\cref{tab:baseb}). This result is evidence about our implementation at these sizes and not about
the method in general, whose published mixture experiment has two components.

\paragraph{Contribution of the Revival Rule.} Against \ours{} with the size rule of e-means, the \netgain{} rule
is significantly ahead in \res{held.vs.mass.5.posphrase} held-out combinations at five passes and significantly
behind in \res{held.vs.mass.5.neg}. Counting datasets instead of combinations, it is ahead in
\res{held.sig.mass.5.across} on held-out data, and in \res{all.sig.mass.5.across} when the development datasets
are included. The combination where it loses is HIGGS, by \res{higgs_z-150.vs.mass.5.a} nats at five passes and
\res{higgs_z-150.vs.mass.10.a} at ten. HIGGS is small (78{,}000 rows), but so are MNIST and SensIT, where the
\netgain{} rule is ahead, so size alone does not explain the loss. The control arm, i.e., online EM with the
size rule added, is significantly behind \ours{} in \res{held.vs.control.5.posphrase} combinations at five
passes and never significantly ahead. Note that this arm differs from \ours{} in the schedule, in the revival
rule, and in the closing step, so the comparison shows that revival added to online EM does not close the gap,
and it does not separate the three.

\subsection{The Role of the Initialization}\label{sec:uneven}

The reference so far starts k-means from random rows, as \ours{} does. The default of scikit-learn seeds k-means
with a greedy form of k-means++, which compares $2+\lfloor\ln K\rfloor$ candidates with every row for each of
the $K$ centers. We charge it that many additional passes. The second row of \cref{fig:equal} uses that
reference (\cref{tab:kpp}), which was not run at $K=4096$. On the held-out datasets this initialization changes
the result of EM by less than $0.08$ nats in six of ten combinations. On the other four it helps or hurts EM by $0.1$ to one nat. \Ours{} reaches k-means++-started EM in two passes in \res{held.reachpp.phrase} combinations. On GloVe
at $K=1024$ it needs \res{glove1m-1024.reachpp} passes, and on HIGGS \res{higgs_z-150.reachpp} by the per-seed
median and \res{higgs_z-150.reachppci} by the interval criterion.

\paragraph{Uneven Component Sizes.} On the development datasets whose natural groups are of very uneven size
(Covertype, KDD, Census, Shuttle, and two synthetic mixtures with Zipf weights), \ours{} ends above EM, whether
EM is stopped conventionally or run to 300 iterations. At five passes the margin is \res{covtype_z-256.gap5}
nats on Covertype, \res{census_z-256.gap5} on Census, and \res{zipf32-256.gap5} on the synthetic mixture, where
the generating model is known. EM has no mechanism to move a component from one group to another, whereas \ours{} moves a component whenever a split elsewhere is worth more than the
component is. The size rule of e-means does part of this. It is behind the \netgain{} rule on these datasets except Shuttle,
where the two rules are within noise of each other, and it also frees components that are small but needed.

Part of that gap is due to the initialization and not to the algorithm. Indeed, k-means++ seeding improves EM
where the sizes are uneven and the groups are separated, by \res{covtype_z-256.ppgain} on Covertype and
\res{zipf32-256.ppgain} on the synthetic mixture. It is not a uniform improvement, since on Shuttle it lowers
the result of EM by $2.3$ nats (\cref{tab:kpp}). Against k-means++-started EM, the margin of \ours{} at five
passes shrinks to \res{covtype_z-256.gappp5} and \res{zipf32-256.gappp5}, and at two passes it is
\res{covtype_z-256.gappp2} on Covertype and negative on the synthetic mixture. On KDD and Census, k-means++ does
not change the result of EM. Therefore, what remains against the stronger baseline is the pass saving, and a likelihood
gain over EM on the datasets with rare, one-hot-coded groups. On SIFT, k-means++-started EM is reached in 15
passes at $K=1024$. At $K=256$ it is not reached within 20 passes by the per-seed median, although the mean
difference at ten passes is within noise (\cref{tab:kpp}).

\subsection{Scale: $K=4096$ and Ten Million Rows}\label{sec:scale}

At $K=4096$ we ran a reduced set of arms with three seeds, namely EM with at most 100 iterations, baseline~A, and
\ours{} with either revival rule at 2, 5, and 10 passes. EM reaches the cap of 100 iterations in five of the six runs, so its reference is the value after 110 passes
by the median. \Ours{} is above it at five passes
on both datasets, by \res{deep950k-4096.gap5} nats on DEEP and \res{sift950k-dq-4096.gap5} on SIFT. The
advantage over the size rule grows with $K$ on SIFT, from \res{sift950k-dq-256.vs.mass.5} at $K=256$ to
\res{sift950k-dq-4096.vs.mass.5} at $K=4096$ at five passes. On DEEP it does not grow steadily, being largest at
$K=1024$ (\cref{tab:size}). With ten million rows (DEEP 10M, $K=1024$, three
seeds), EM meets its stopping rule after \res{deep9950k-1024.empass} passes. \Ours{} reaches that value in
\res{deep9950k-1024.reach} passes, and is above it by \res{deep9950k-1024.gap2} nats at two passes and by
\res{deep9950k-1024.gap5} at five. The scaling laws were applied as they are, and at this size they give batches
of 131{,}072 to 1{,}048{,}576 rows and 76 to 114 updates per run.

\subsection{Ablations}\label{sec:ablations}

\paragraph{Removing an Ingredient.} The last two rows of \cref{fig:equal} remove revival or the closing step
(\cref{tab:parts}). Without revival, \ours{} loses up to \res{held.vs.norev.5.amax} nats at five passes on
held-out data and is significantly worse in \res{held.vs.norev.5.posphrase} held-out combinations. The closing
step behaves differently. At five and ten passes it helps slightly, by at most
\res{held.vs.noclose.10.amax} nats on held-out data. At two passes it \emph{costs} likelihood significantly in
\res{all.vs.noclose.2.neg} of the \res{all.vs.noclose.2.n} combinations where it was tested, by up to
\res{all.vs.noclose.2.amaxneg} nats, and where it helps significantly the gain is below $0.01$ nats. This is the
situation that \cref{prop:closing} describes. Namely, at two passes the last pass is half the run, the parameters
are still moving through it, and the closing statistics are stale. On this evidence a variant that skips the
closing step at two passes would be better. The results reported here are those of \ours{} with the closing
step at every budget.

\begin{figure}[tp]\centering
\includegraphics[width=\linewidth]{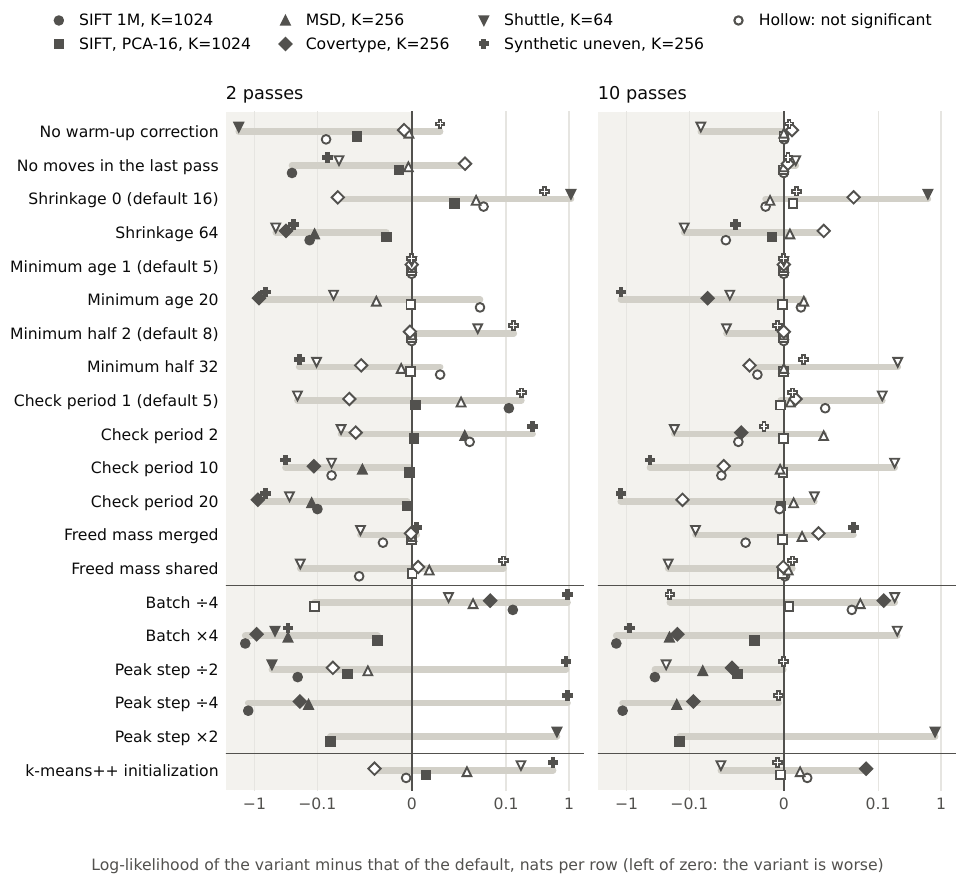}
\caption{Sensitivity to the constants of the revival rule, to the scaling laws, and to the initialization. The value shown
is the log-likelihood of each variant minus that of the default at 2 and 10 passes, in nats per row, on six
development combinations of dataset and $K$ (marker shapes, five seeds each). The bar spans the values of the datasets on which the variant was run (four for a peak step divided by four, two for a doubled one, and six otherwise). Left
of zero, the variant is worse.
A filled marker marks a paired $t$-test over seeds with $p<0.05$, unadjusted. The axis is linear within
$\pm0.01$ and logarithmic outside. Held-out rows are used, except for Covertype, which uses the fixed training
subsample. The k-means++ initialization costs $2+\lfloor\ln K\rfloor$ additional passes, which are not charged.
\Cref{tab:abl2,tab:abl10} give the values.}\label{fig:ablations}
\end{figure}

\paragraph{Constants of the Revival Rule.} \Cref{fig:ablations} moves each constant both ways on six development
datasets. Its variants \emph{freed mass merged} and \emph{freed mass shared} pass the statistics of a freed
component to other components, where the default discards them (\cref{app:setup}). Neither gains more than $0.1$
nats on any of the six datasets. At ten passes the constants matter in four cases only, in which the difference is significant and larger than
$0.1$ nats. They are a minimum age of 20 and check periods of 10 and 20 on the synthetic mixture, and no shrinkage
on Shuttle. At two passes they matter. Without the
warm-up correction the smallest dataset loses $1.8$ nats, forbidding moves in the last pass costs $0.25$ nats on
SIFT, and a check period of 20 costs up to $0.9$ nats. Three constants are not at their best value. First, the
minimum age of five updates never binds at a check period of five and could be removed. Second, the shrinkage
of the split variances has no measurable benefit. It was chosen before the warm-up correction existed, when the
number of moves grew without limit on one dataset without it (\cref{app:constants}). With the correction in
place, the result without shrinkage at two passes is within $0.05$ nats on four datasets and better by $0.4$ and $1.1$
nats on the other two, significantly on one. Third,
a check period of two is better than five at two passes on four of the six datasets, significantly on three.

\paragraph{Scaling Laws and Initialization.} The second block of \cref{fig:ablations} perturbs what the laws give. A
batch four times larger is worse on every dataset at two passes, by up to $1.4$ nats, and a peak step two or
four times smaller gives a lower mean on every dataset except the synthetic one, where it is better by $0.9$
nats. In the
other direction the laws can be improved. A batch four times smaller is significantly better at two passes on three of the
six datasets, by $0.06$ to $0.95$ nats. We conclude that the laws fitted
for k-means are a good default for mixtures and not the optimum. We did not refit them, so that the held-out
results are those of the unchanged recipe. Starting \ours{} itself from k-means++ seeds helps on two of the six
datasets at two passes and on a third at ten, and makes no measurable difference elsewhere, so the random initialization is not what limits
\ours{}.

\subsection{Wall-Clock Time}\label{sec:seconds}

\begin{figure}[t]\centering
\includegraphics[width=0.9\linewidth]{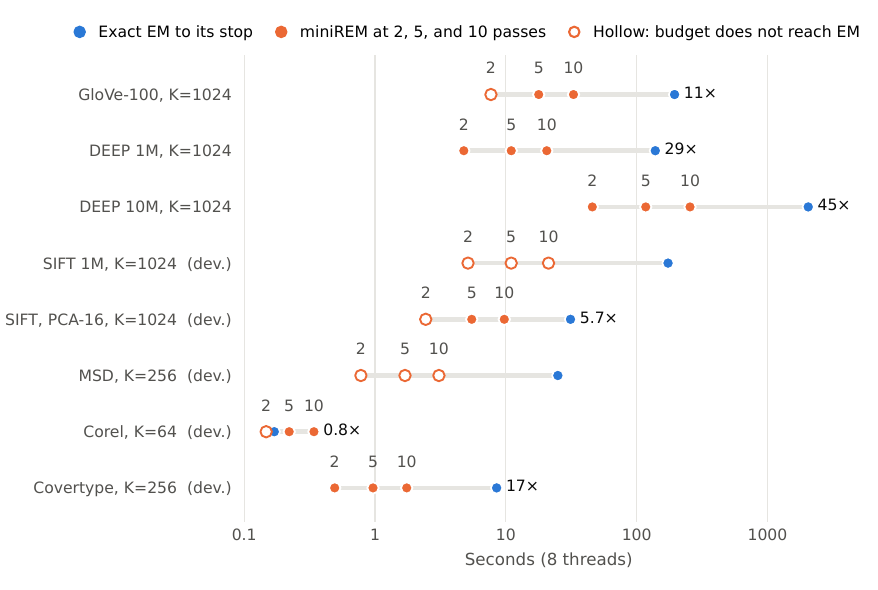}
\caption{Wall-clock seconds of exact EM to its conventional stop (blue) and of \ours{} at 2,
5, and 10 passes
(orange, with the budget above each marker), on eight threads with one process at a time. Values are medians
over three seeds (one for DEEP 10M). An orange marker is filled if its budget is at least the number of passes
that \ours{} needs to reach the likelihood of EM in \cref{fig:passes}. The factor on the right is the seconds of
EM divided by those of the smallest filled budget. The axis is logarithmic. \Cref{tab:time} gives the values and
the load of the shared hosts.}\label{fig:seconds}
\end{figure}

\Cref{fig:seconds} reports wall-clock time from a separate experiment in which one process at a time had eight
threads. A pass of \ours{} costs \res{deep9950k-1024.time.ratio} times a pass of EM with ten million rows,
\res{deep950k-1024.time.ratio} to \res{sift950k-dq-1024.time.ratio} times on the embedding sets with a million
rows, and \res{sift950k-dq-pca16-1024.time.ratio} times on SIFT reduced to 16 dimensions, where the batches are small. The overhead
consists of the revival statistics, the reading of rows in random order, and fixed work per update. The timed
budgets are 2, 5, and 10 passes. The time saving at the smallest timed budget that reaches EM is
\res{glove1m-1024.time.saving} times on GloVe,
\res{deep950k-1024.time.saving} times on DEEP with a million rows, and \res{deep9950k-1024.time.saving} times
with ten million, where EM takes \res{deep9950k-1024.time.em} seconds and \ours{} takes
\res{deep9950k-1024.time.T2}. On SIFT and MSD, \ours{} needs more than ten passes and the timed budgets do not
reach EM, and on Corel, with 48{,}000 rows, exact EM takes a fifth of a second and there is nothing to save.
Recall that our EM implementation is 17 to 25 times faster per iteration than scikit-learn (\cref{sec:protocol}),
so the reference is not a slow one.

The alternatives are not faster in a way that changes the comparison at equal passes (\cref{tab:timealt}).
Tuned online EM at five passes and two passes of e-means followed by five EM iterations take from about half to
about twice the time of \ours{} at five passes (\cref{app:setup}), and both end below the value of EM on all
eight timed datasets, by $0.07$ to $4.3$ nats. Thus, among the methods timed, only \ours{} reaches the likelihood of EM in most
combinations, so a time to reach EM exists for it alone.

%% file: sections/discussion.tex
\section{Extensions}\label{sec:discussion}

We describe three extensions that we have not run. \Cref{app:extensions} gives the details of each.

\paragraph{GPU Implementation.} An update of \ours{} is an E-step on a block of rows followed by $O(Kd)$
arithmetic, and the E-step is the one that exact EM uses. Hence, the GPU routines of Flash-GMM and Turbo-GMM
\citep{flashgmm2026,turbogmm2026}, which compute the E-step and its sums in one sweep, can be reused. Three accumulations must be added in the sweep in which the
responsibilities of a row are available, namely the removal cost, the top component of the row, and the half
statistics of that component, at $O(K+d)$ work per row against $O(Kd)$ for the densities. Two numerical points
need care. Variances formed from blended single-precision sums lose digits by cancellation, and the removal cost
of the top component of a row should be computed in logarithms. Our assessment, from reading these implementations and without having built one, is that a GPU
implementation of \ours{} is engineering work with no conceptual obstacle (\cref{sec:gpu}). The pass savings of \cref{sec:passes} carry over under the conditions stated in \cref{sec:protocol}, and the
seconds do not.

\paragraph{Other Covariance Structures.} Diagonal covariances are the common setting where the number of
components and the dimension are large
\citep{turbogmm2026,sanchez2013fisher,reynolds2000speaker,hirschberger2022variational}. Nothing in \ours{} is
specific to them except the form of the second-moment statistic and of the split gain. The spherical case is a
special case, for which the scaling laws were fitted. Full covariances need a Cholesky factorization per
component after every update, and a batch law that depends on the dimension, since the effective number of rows
behind the statistics of a component should be well above $d$ for the covariance to be well conditioned. The removal cost, the warm-up correction, the schedule, and
the closing step do not involve the covariance structure (\cref{sec:cov}).

\paragraph{Other Mixture Models.} For components of any exponential family, the update, the schedule, the
closing step, the warm-up correction, and the removal cost (with \cref{prop:removal} and
\cref{prop:protect}(i)) hold as they are, and the split gain takes the form \eqref{eq:gaingeneral} of
\cref{sec:other}. What has to
be derived for each family is the rule that cuts the rows of a component in two and the behavior of the gain
for rows drawn from a single component, since \cref{prop:null} is a computation for the Gaussian. Whether the
scaling laws work for other families has to be measured. Models that are not finite mixtures of independent
rows, e.g., hidden Markov models and topic models, are outside the scope of this paper (\cref{sec:other}).

%% file: sections/limitations.tex
\section{Limitations}\label{sec:limitations}

We group the limitations of \ours{} and of its evaluation into four.

\paragraph{Scope of the Evidence.} All experiments use Gaussian mixtures with diagonal covariances on a CPU.
The likelihoods reported here are not comparable to published full-covariance values on the same data, and the
GPU implementations of exact EM were read, not run. \Cref{sec:discussion} states what would change for other
covariance structures, other models, and a GPU, none of which has been run. There is also no convergence theory.
The cosine schedule over a finite horizon, with steps of up to one at the start, is outside the Robbins--Monro
setting, and \cref{sec:properties} states what the ingredients compute, not that the procedure converges.

\paragraph{Budgets and Datasets on Which \Ours{} Is Weak.} The budget must be chosen before the run, since the
batch size and the schedule depend on it, and a run cannot be extended. The budget that reaches EM ranges from
1 to 20 passes over our datasets, and \ours{} has no rule for choosing it. A single pass is behind EM on every
held-out dataset, by $0.08$ to $12$ nats, and is not a usable budget. At two passes the closing step costs
likelihood (\cref{sec:ablations}). On HIGGS (78{,}000 rows, held out) the size rule of e-means is better than the \netgain{}
rule, by \res{higgs_z-150.vs.mass.5.a} nats at five passes, and \ours{} needs \res{higgs_z-150.reachci} passes
by the interval criterion. On Shuttle (38{,}000 rows) the two rules are within noise of each other, and size alone is not the explanation (\cref{sec:equal}). On datasets of this size there
is also little wall-clock time to gain. On SIFT at $K=1024$, \ours{} needs \res{sift950k-dq-1024.reach} passes,
which is seven to ten times more than on the other embedding sets at this $K$, and it does not reach EM at its
end within 20 passes. The causes of the results on HIGGS and on SIFT remain unknown.

\paragraph{Constants and Surrogates.} The constants of the revival rule were set on development data, from two or three values each, or taken from
e-means with the scaling laws (\cref{sec:closing}).
The ablations show that the minimum age is inactive, that the shrinkage is unnecessary and on one dataset significantly harmful, and that smaller batches than the law gives are better at two passes on some datasets. We changed none
of them after the held-out runs. The cost and the gain are surrogates. The removal cost holds the other
components fixed, so a move that would pay after they re-adapt can be refused, and the gain can be positive for
a component that encloses one that is narrower along a single coordinate, where no split helps.

\paragraph{Implementation.} A pass of \ours{} costs \res{deep9950k-1024.time.ratio} to
\res{sift950k-dq-pca16-1024.time.ratio} times a pass of EM in our CPU implementation on datasets of half a
million rows or more, and about nine times on Corel, with 48{,}000 rows. In the implementation
that produced the results, the removal cost is overstated for rows shared almost evenly by more than twenty
components, and the pairing of candidates and donors can stop early (\cref{app:numerics}). With both corrected,
\res{fix.identical} of \res{fix.runs} reruns are identical to the reported runs, and the largest mean
difference is \res{fix.maxabs} nats.

%% file: sections/conclusions.tex
\section{Conclusions}\label{sec:conclusions}

We considered the problem of fitting a Gaussian mixture in a few passes over the data with nothing to tune. We
proposed \ours{}, which runs online EM over a finite horizon with the schedule and the scaling laws of e-means,
and which moves a component only if the estimated likelihood gain of splitting another exceeds the estimated
cost of its removal. We showed that the removal cost equals the loss of likelihood when the other components are
held fixed, up to an explicit term, and that it grows without bound for a component that alone explains some
rows. On \res{held.ncells}
held-out combinations of dataset and number of components, \ours{} reached the held-out likelihood of exact EM
at the stopping rule of scikit-learn in \res{held.reach.min} to \res{held.reach.max} passes by the median over
seeds, where EM took \res{held.empass.min} to \res{held.empass.max}. Every existing method that we ran was behind it at
equal passes.

The evidence is limited to diagonal covariances and to a CPU implementation, and \ours{} has no convergence
guarantee. We believe that the most useful next steps are a GPU implementation inside one of the existing
GPU implementations of exact EM, a refit of the scaling laws and of the constants of the revival rule for mixtures on fresh
data, and an extension to full covariances. It would also be interesting to test the revival rule on mixtures
of other exponential families, for which the removal cost holds unchanged.

%% file: sections/appendix.tex
\input{sections/appendix_proofs}

\section{Constants}\label{app:constants}

\Cref{tab:constants} lists every constant of \ours{} with its value and origin, and \cref{tab:recipe} shows what
the scaling laws give for three problem sizes.

\begin{table}[H]\centering\small\setlength{\tabcolsep}{4pt}
\begin{tabular}{@{}lll@{}}\toprule
Constant & Value & Origin\\\midrule
Variance floor $\varepsilon$ & $10^{-6}$ & scikit-learn default; all arms\\
Initial mass & $2^{-16}$ & e-means\\
Batch law, step law & \eqref{eq:blaw}, \eqref{eq:alaw} & e-means; unchanged\\
Batch-law constants$^{a}$ & $0.035134$, $0.134749$, $0.876473$, $0.813344$ & FAISS 1.16.0\\
Step-law constants & $0.8244$, $-0.4617$, $0.9003$, $-0.4498$, $-0.1057$ & FAISS 1.16.0\\
Batch cap$^{b}$ & $B\le n/2$ & e-means\\
Step bounds & $10^{-4}\le\alpha_0\le1$ & e-means\\
Cosine floor & $0.1\,\alpha_0$ & e-means\\
Check period & 5 updates & e-means; ablated\\
Minimum age & 5 updates & equal to the check period; ablated\\
Minimum half size & 8 effective rows & development data (8, 32); ablated\\
Shrinkage $\lambda$$^{c}$ & 16 pseudo-points & development data (0, 16, 64); ablated\\
Penalty & $(2d+1)/M_a$ & AIC; not tuned\\
Warm-up correction & no constant & \\
Dropped terms in $c_j$$^{d}$ & $r<10^{-6}$ & numerical\\
Zero responsibilities$^{e}$ & below $e^{-50}$ of the row's largest & numerical\\
M-step mass offset & 10 machine epsilons & numerical; as scikit-learn\\
Size rule & threshold 0.1, offset $10^{-4}$ & e-means (alternative arm only)\\\bottomrule
\end{tabular}
\caption{Constants of \ours{} and of the alternative revival rule, with their origin. \emph{Ablated} refers to
\cref{sec:ablations}. The values in brackets were tried on development data. No minimum age other than 5 was tried before the ablation.
$^{a}$The first constant is $0.00439175$ for $d\le16$. $^{b}$For $d>16$ the cap is rounded to a power of two.
$^{c}$Without shrinkage, and before the warm-up correction, the number of moves grew without limit on one
development dataset. $^{d}$The error is below $5\times10^{-13}$ per term. $^{e}$The statistics agree with the
untruncated ones to $10^{-16}$.}\label{tab:constants}
\end{table}

\begin{table}[H]\centering\small
\begin{tabular}{lrrrrr}\toprule
Data & $T$ & Batch $B$ & $\alpha_0$ & Updates $M$ & Revival checks\\\midrule
$n=10^6$, $K=1024$, $d>16$ & 2 & 32{,}768 & 0.73 & 62 & 12\\
 & 5 & 65{,}536 & 1.00 & 80 & 16\\
 & 10 & 131{,}072 & 1.00 & 80 & 16\\
$n=10^6$, $K=1024$, $d=16$ & 5 & 8{,}192 & 0.19 & 615 & 123\\
$n=38{,}000$, $K=64$, $d=9$ & 2 & 128 & 0.08 & 594 & 118\\
 & 10 & 512 & 0.23 & 750 & 150\\\bottomrule
\end{tabular}
\caption{Batch size, peak step, number of updates, and number of revival checks given by the scaling laws
\eqref{eq:blaw}--\eqref{eq:alaw} for three problem sizes.}\label{tab:recipe}
\end{table}

\section{Numerical Details}\label{app:numerics}

This appendix describes how the removal cost and the E-step are computed, and two points at which the
implementation that produced the results is not what was intended.

\paragraph{Removal Cost.} Terms with $r_{ij}<10^{-6}$ are dropped, and for $10^{-6}<r_{ij}<0.05$ the function $\phi$ is evaluated by its
Taylor polynomial of degree 7, whose error is below $5\times10^{-12}$. For the largest responsibility of a row,
$1-r_{ij}$ is computed as the sum of the densities of the other components divided by the sum of all, and not as
a difference, which would lose the remainder to rounding once $r_{ij}$ is within $10^{-16}$ of one. If the other
densities underflow, the term is evaluated in logarithms, i.e., $\ell_{ij}-\log\sum_{k\ne j}e^{\ell_{ik}}$ with
$\ell_{ik}=\log\pi_kf_k(x_i)$. There is no cap. Thus, a row that only component $j$ explains can contribute
thousands of nats.

\paragraph{E-Step Routine.} One C++ routine computes the E-step for every arm. It forms the log-densities of a block of
512 rows with one matrix product, sets responsibilities below $e^{-50}$ of the largest of the row to exactly
zero, and accumulates statistics entry by entry when fewer than a sixth of the entries of a block survive. Rows
are accumulated in 16 fixed slots that are added in a fixed order, so the results are bitwise identical for any
number of threads. Statistics and likelihoods are in double precision. Log-densities are computed in expanded
form, from $x^2$, $x\mu$, and $\mu^2$, which loses digits when a mean is far from the origin relative to the
standard deviation of the component. On data centered and scaled as here the loss is negligible for rows with coordinates of order one, and it grows
with the distance of a row from the origin relative to the standard deviation of the component. We did not
measure it on the datasets. The accumulators are shared within a process, so
two fits must not run concurrently in one process (threads within a fit are safe).

\paragraph{The Size-Rule Arm.} The arm that runs \ours{} with the size rule of e-means differs from e-means in one
respect besides the soft assignments. When a component is revived during the last pass, the closing sums of the
donor are shared between the two copies (\cref{sec:closing}), whereas e-means keeps them.

\paragraph{Split Direction.} A direction starts as a random sign vector with entries $\pm10^{-12}$, so that the first
batches set it. A direction that becomes zero is drawn again in the same way. When $\alpha_t=1$, the statistics of a component are replaced only if the batch gave it mass, as
in the FAISS implementation of e-means, whereas the revival statistics are replaced for every component.

\paragraph{Two Deviations From the Intended Rule.} A review of the code after the experiments found two points
at which the implementation that produced the results is not what was intended. The first departs from the
description of \cref{sec:netgain}, and the second is described there as it was implemented. First, the E-step
routine accumulates statistics entry by entry when fewer than a sixth of the responsibilities of a block are non-zero,
and with vector operations otherwise. In the second path, the cost term of the largest responsibility of a row
is added twice when that responsibility is between $10^{-6}$ and $0.05$, i.e., when more than twenty components
share the row almost evenly. The cost of that component is then overstated by $\phi(r)$, which is at most
$0.0013$ nats for such a row. Second, when the cheapest candidate for removal is itself the best remaining donor
and no other donor pays for it, the pairing ends, although a later candidate could still have been paired with
the best donor, as was intended. In the same situation, the candidate is passed over if the next donor has
already taken part in a move at this check.

To measure the effect, we reran \ours{} at 2, 5, and 10 passes with both points corrected, on every combination of dataset and $K$ and on a subset of the seeds, each on the machine of the original run. Of
these \res{fix.runs} runs (of the 627 at these budgets), \res{fix.identical} are identical to
the reported ones to the last digit, in likelihood and in the number of moves, including every run on the
embedding datasets. The others, on Household power, KDD, and Shuttle, differ in the mean by at most
\res{fix.maxabs} nats (\res{fix.maxabs.where}), which is within noise, and the comparison with the value of EM
changes in \res{fix.flips} of \res{fix.flipn} runs. All results in this paper are those of the implementation as
it was run. The repository holds the corrected variant and the reruns, and the technical report
\citep{weiss2026miniremreport} gives the comparison per dataset.

\section{Datasets}\label{app:data}

\Cref{tab:data} lists sources and sizes. The file \texttt{docs/DATA.md} of the repository gives, for each
dataset, the download source, the preparation script, the split, and the options with which it is loaded. No
dataset is redistributed.

\paragraph{Preprocessing.} Tabular datasets are prepared as in \citet{weiss2026small}. That is, exact duplicate
rows are removed, categorical columns are one-hot encoded (KDD only), rows are held out at random, and each
feature is standardized with training statistics. MNIST pixels are divided by 255. Embedding datasets are used as
distributed, with two exceptions. GloVe rows are scaled to unit length \citep{flashgmm2026}, and integer-valued
SIFT descriptors get uniform noise in $[0,1)$ added, because without it a diagonal mixture gains likelihood
without bound by collapsing a variance onto a repeated integer. Where a dataset is reduced by PCA, the projection
is fitted on the training rows. Finally, every dataset is centered and divided by one global scalar, so that the
mean per-dimension variance is 1 and the variance floor means the same everywhere. The held-out rows are a
random split of 50{,}000 rows for the embedding sets and the synthetic mixtures, and of 10{,}000 rows for the
others. For the tabular datasets, 20{,}000 rows are set aside, of which 10{,}000 are the held-out rows and the
other 10{,}000 are not used (hence the name HIGGS (98k) of a dataset with 78{,}024 training rows). Each synthetic mixture has 256 diagonal Gaussian components in 32 dimensions, with means drawn from a
standard Gaussian and weights proportional to $k^{-1.3}$ for the $k$-th component. The standard deviations are
drawn uniformly from $[0.25,0.6]$ per dimension, and from $[0.6,1.1]$ for the overlapping mixture.

\input{tables/datasets}

\section{Further Details of the Setup}\label{app:setup}

This appendix says how the settings of the alternatives were chosen and which host ran which runs, and gives
details of the margin of \cref{sec:protocol} and of \cref{sec:ablations,sec:seconds}.

\paragraph{Settings of the Alternatives.} Tuned online EM is the best of twelve settings, namely batches of
$n/10$, $n/30$, $n/100$, and $n/300$ with step exponents $0.6$, $0.8$, and $1$, on SIFT with $K=1024$ and one
seed. For incremental EM, of 10, 30, 100, and 300 blocks, 30 was the best at five passes on the same dataset and
seed, and 100 was better at two. Variance-reduced stochastic EM is run with batches of $n/100$ and a step of $0.1$
after three other settings had ended more than ten nats behind on that dataset. Its two passes per outer epoch
are one full pass and one epoch of mini-batches. Its second E-step per batch, at the stored parameters, could be
cached and is not charged.

\paragraph{Hosts.} Host~B ran the dataset with ten million rows, seeds 5 to 9 of seven development combinations,
and seeds 5 and 6 of an eighth, and host~A ran all other runs.

\paragraph{Margin.} The margin of $0.01$ nats of the interval criterion is a 1\% change in the likelihood ratio
per row, and it is below the standard deviation over seeds of the held-out value of EM on every development
combination except SIFT reduced to 16 dimensions.

\paragraph{Freed Mass.} The ablation variants freed mass merged and freed mass shared give the statistics of a
freed component to the component that explains its rows best, or to the other components in proportion to their
responsibilities for points drawn from it, where the default discards them.

\paragraph{Seconds of the Alternatives.} Tuned online EM at five passes takes roughly 10\% to 45\% less time than
\ours{} at five passes on the six timed datasets with half a million to 1.1 million rows, and 30\% more on the one
with ten million rows. On the same seven datasets, two passes of e-means followed by five EM iterations, i.e.,
seven passes, take between 25\% less and 90\% more time than \ours{} at five passes (\cref{tab:timealt}).

\section{Datasets With One-Hot Columns}\label{app:onehot}

Covertype, KDD Cup 99, and US Census 1990 have one-hot or few-valued integer columns. A component that sees only
one value of such a column gets a variance at the floor in that dimension, and a held-out row with another value
then scores thousands of nats or more below the rest. \Cref{tab:onehot} shows the effect on seeds 0 to 4. The three
datasets differ. On KDD the mean is decided by how many of the 10{,}000 held-out rows fall on
such a dimension, between zero and three. Exact EM leaves one or two such rows in every seed and \ours{} fewer in
total (0, 4, and 1 over the five seeds at 2, 5, and 10 passes, against 8), whereas the median row
moves by less than one percent across arms. On Census such rows are rarer, one in one or two seeds of an arm,
and the median row is not stable across arms. Indeed, \ours{} is 15 to 20 nats above EM in the median as well, so
the difference between the arms is not an artifact of single rows there. On Covertype no such row occurs for EM
or for \ours{} in these seeds, and one occurs in one seed of the size-rule arm.

The protocol prescribes that, where held-out means are decided by one or two rows, the tests are run on the fixed
subsample of 100{,}000 training rows. We apply this to all three datasets, and to the tables and figures as well
as the tests, so that one rule covers the datasets with one-hot columns. The extension from the tests to the
tables was decided after the held-out runs \citep{weiss2026miniremreport}. For the comparison with EM on
Covertype it was not needed. On held-out rows \ours{} reaches EM in \res{covtype_z-256.te.reach} passes by both
criteria and is above it by \res{covtype_z-256.te.gap2}, \res{covtype_z-256.te.gap5}, and
\res{covtype_z-256.te.gap10} nats at 2, 5, and 10 passes, where the training subsample gives
\res{covtype_z-256.gap2}, \res{covtype_z-256.gap5}, and \res{covtype_z-256.gap10} (\cref{tab:main}). The
likelihood values of these datasets reflect in part how many variances are at the floor, which is the same floor
for every arm.

\input{tables/onehot}

\section{Extensions in Detail}\label{app:extensions}

This appendix gives the details behind \cref{sec:discussion}. For each of the three extensions, we separate what
carries over by construction from what would have to be built, derived, or measured.

\subsection{Requirements of a GPU Implementation}\label{sec:gpu}

We have not built a GPU implementation. This subsection states what one requires, based on reading the three GPU
implementations of exact EM \citep{flashgmm2026,turbogmm2026,cuvs2026} and on the GPU implementation of the
analogous rule for k-means \citep{weiss2026netgain}. Our assessment is that a GPU implementation is engineering
work with two numerical points that need care, and no conceptual obstacle.

\paragraph{Reused Unchanged.} An update of \ours{} is an E-step on a block of rows followed by $O(Kd)$
arithmetic. The E-step is the one that exact EM uses, i.e., log-densities of a block against all components,
normalization, and accumulation of $(n_k,s_k,q_k)$ without storing the $B\times K$ responsibilities. The GPU
\emph{kernels} of Flash-GMM and Turbo-GMM, i.e., the routines that run on the device, compute exactly this for a
chunk of rows in one sweep. Flash-GMM exposes it as a function
that returns the statistics of a chunk. Turbo-GMM forms the same statistics internally and would need a few
lines changed to return them instead of the M-step. For a million rows, $K=1024$, and $d>16$, the batches of the
scaling law are 33{,}000 to 131{,}000 rows, which is large enough to fill a GPU, and a run has only 60 to 90
updates. Hence, the overhead per update (the blend, the M-step, a kernel launch) is negligible. At $d\le16$ a run has several hundred to about a thousand updates of about a hundred to 16{,}000 rows, where launch overhead matters more but the total work is small.

\paragraph{Added to the Kernel.} Three accumulations are needed, all in the sweep in which the responsibilities
of a row are available. The first is the removal cost, i.e., one more accumulator of length $K$, fed by an
elementwise function of the responsibilities. The second is the top component of the row, which is a running
arg-max over the components. The third, for the top component only, is the projection of the row on the
direction of that component ($O(d)$ work on gathered parameters) and a scatter-add of $r\,(1,x,x^2)$ and
$r\,p\,z$ into the buffers of one of its two halves, which hold $K(5d+2)$ numbers in all. The arithmetic is
$O(K+d)$ per row against $O(Kd)$ for the densities. Kernels that tile over components need the normalizer, and
hence the top component, before they can accumulate. Flash-GMM already makes two launches per E-step (the first
computes the log-normalizer, the second accumulates), which is the structure that this needs, and a single-sweep
kernel such as that of Turbo-GMM sees all components of a row at once. The scatter-adds are of the same kind as
the atomic additions that these kernels use for $(n_k,s_k,q_k)$. The revival check itself runs every five updates
on arrays of size $O(Kd)$ and can stay on the CPU. For k-means, the same decision code ran unchanged inside two
GPU drivers \citep{weiss2026netgain}.

\paragraph{Two Numerical Points.} The first point is single precision in the statistics. Our implementation
keeps statistics in double precision, whereas GPU kernels accumulate in single precision and compute the matrix
products at reduced precision. A variance formed as $Q/N-\mu^2$ from blended single-precision sums loses digits
by cancellation, a problem reported for moving-average covariance updates by \citet{ritchie2019scalable}. The
remedy is known. Namely, accumulate second moments about the current mean, as the kernels of Flash-GMM do, and
keep the $O(Kd)$ running statistics in double precision on the device, which costs nothing at this size. The
second point is the removal cost of the top component of a row. The term $-\log(1-r)$ is dominated by rows with
$r$ within rounding of one. In double precision we compute $1-r$ as the sum of the densities of the other
components over the total, and fall back to logarithms when the others underflow (\cref{app:numerics}). In single
precision the logarithmic form should be the default, i.e., the first sweep keeps two log-sum-exp accumulators,
with and without the top component, and the cost is their difference. How much the reduced-precision products
perturb the comparison of gains and costs is the one thing that we cannot assess without running it.

\paragraph{Data Order.} Each pass visits the rows in a fresh random order. With the data on the device this is an
indexed gather per batch or one shuffle per pass. For data that do not fit, the order can be random over chunks
and within them. In our CPU implementation, reading rows in random order is one of the reasons why a pass of
\ours{} costs more than a pass of EM. On a GPU the same effect should be expected for out-of-core data.

\paragraph{What Carries Over.} The number of passes is a property of the algorithm and not of the kernel. Thus,
the pass savings of \cref{sec:passes} apply to an implementation that fits the same model from the same initial
parameters with the same stopping rule. Arithmetic is the caveat. Single precision can move the point at which the stopping
rule of EM fires and the trajectory of \ours{} (our own runs differ in the last digits between processors), and
we have not measured by how much. The seconds do not carry over, i.e., the ratio between a pass of \ours{} and a
pass of EM has to be measured again on the device.

\subsection{Other Covariance Structures}\label{sec:cov}

All our experiments use diagonal covariances. This is the common setting where the number of components and the
dimension are large. The two recent GPU kernel papers report experiments with isotropic covariances only
\citep{flashgmm2026} and with diagonal covariances only \citep{turbogmm2026}. Fisher vectors use diagonal
covariances as ``a standard assumption'' \citep{sanchez2013fisher}, with up to 4096 components
\citep{jegou2012aggregating}, and the universal background models of speaker verification are diagonal
\citep{reynolds2000speaker}. \citet{gepperth2021gradient} assume diagonal precisions because of the input
dimension, and \citet{hirschberger2022variational} treat isotropic and diagonal covariances only, on the grounds
that full covariances belong to another complexity class, quadratic in the dimension. Full covariances are the
setting of the statistical and optimization literature on stochastic EM and its alternatives
\citep{nguyen2020minibatch,hosseini2020alternative,lucic2018coresets,hughes2013memoized,ritchie2019scalable},
whose experiments have at most a few hundred components in 2 to 100 dimensions.

Nothing in \ours{} is specific to diagonal covariances except the form of the second-moment statistic and of the
split gain. We have run none of the following variants. We state what would change in each.

\paragraph{Spherical.} This is a special case. $Q_k$ and the half statistics become scalars (sums of squared
norms), the M-step divides by $d$, and the bracket of the gain \eqref{eq:gain} becomes
$\frac d2(\log v_{at}-\log\tilde v_{ah})+\log(N_{ah}/N_{at})$, with $2d+1$ replaced by $d+2$ in the penalty. The
scaling laws were fitted for exactly this geometry, since k-means is its hard-assignment limit.

\paragraph{Full.} Three things change. First, $Q_k$ becomes a $d\times d$ matrix, the M-step needs a Cholesky
factorization per component after every update ($O(Kd^3)$, against $O(Kd^2)$ per row for the E-step), and the
memory grows to $O(Kd^2)$. With 60 to 90 updates per run this is comparable to the cost of the M-steps of exact
EM. In the small-batch regime it is not, and the parameters would be refreshed every few updates instead.
Second, a component has $d(d+1)/2$ covariance parameters, so the effective number of rows behind its running
statistics should be well beyond $d$ for the covariance to be well conditioned. The batch law, which depends on $n$, $K$, and $T$ and on $d$ only through a threshold, does not
account for this. It would need a term in $d$, or the covariance would need shrinkage toward its diagonal, with
the same pseudo-count device as \eqref{eq:shrink}. Third, whitening uses the Cholesky factor, and the direction
is tracked as now. Keeping a full second moment for each half doubles the memory. The cheaper alternative, which
is standard in split-and-merge EM \citep{ueda2000smem}, is to give both children the covariance of the parent
deflated along the split direction, for which the gain has a closed form in the variance along that direction
alone. Note that the removal cost \eqref{eq:cost} is a function of the responsibilities only. Hence, it,
\cref{prop:removal} and \cref{prop:protect}(i) hold for any component family. The warm-up correction, the
schedule, and the closing step do not involve the covariance structure either.

\paragraph{Tied and Low-Rank.} A tied covariance pools $Q$ over components and removes the per-component
conditioning problem. A split then changes only means and weights, and the gain reduces to the reduction in
pooled variance along the direction. Low-rank-plus-diagonal models (mixtures of factor analyzers) have no
closed-form M-step from these statistics and are outside the scope of this recipe.

\subsection{Other Mixture Models and Other Uses of EM}\label{sec:other}

All our evidence is for Gaussian mixtures with diagonal covariances. Nevertheless, \ours{} is a change to EM, and
only part of it is Gaussian. This subsection separates what carries over by construction from what would have to
be derived or measured again. We have run none of it.

\paragraph{By Construction, for Any Finite Mixture.} Let the components belong to an exponential family, with
density $h(x)\exp\!\big(\eta^\top t(x)-A(\eta)\big)$, so that the M-step of each component is a function of its
own summed statistics $\sum_ir_{ik}\,t(x_i)$. Examples include multinomial, Bernoulli, and Poisson components, as
well as Gaussians with spherical, diagonal, or full covariances. (A tied covariance couples the components and is
not covered by the last statement below.) Then four statements hold. First, the update \eqref{eq:ema}, the cosine
schedule and the closing step are defined as they are, with $t(x)$ in place of $(x,x^2)$. This is online EM
\citep{cappe2009online} with a particular schedule. Second, the removal cost \eqref{eq:cost} is a function of the
responsibilities only, so it, \cref{prop:removal} and \cref{prop:protect}(i) hold unchanged, as long as the
remaining components give every row a positive density. Third, the warm-up correction (\cref{prop:warm}) concerns
the blending coefficients and not the model. Fourth, the gain keeps its form. The maximized log-likelihood of weighted
rows with mass $N$ and mean statistic $\bar t$ is $N\,A^*(\bar t)$ plus a term that does not depend on the fit,
where $A^*(\bar t)=\sup_\eta\{\eta^\top\bar t-A(\eta)\}$ is the convex conjugate of $A$, provided that the
supremum is attained. At the boundary of a family it is not attained (e.g., a Bernoulli half that is all zeros,
or a Poisson half without counts), and a floor is needed there, as for the Gaussian variances. The likelihood
ratio of two halves against one is therefore
\begin{equation}\label{eq:gaingeneral}
  \sum_{h\in\{+,-\}}N_{ah}\Big[A^*(\bar t_{ah})-A^*(\bar t_{at})+\log\frac{N_{ah}}{N_{at}}\Big],
\end{equation}
computed from the same half statistics, and the penalty counts the parameters of one component plus one. Without
shrinkage and with $\varepsilon=0$, the bracket of \eqref{eq:gain} is the diagonal Gaussian case, where
$A^*(\bar t)=-\tfrac12\sum_m\log v_m$ up to a constant.

\paragraph{To Be Derived for Each Family.} Two things have to be derived. The first is the rule that cuts the
rows of a component in two. For Gaussians it is a hyperplane through the mean, normal to the leading axis of the
whitened residuals. The natural counterpart is a hyperplane in the space of the statistics $t(x)$, which we have
not tried. The second is the behavior under the null. \Cref{prop:null}, which states that a sample from one
Gaussian is not split, is a computation for the Gaussian, and its margin ($0.51$ against $\log2$) is specific to
it. The shrinkage \eqref{eq:shrink} and the variance floor are also Gaussian devices.

\paragraph{To Be Measured.} The scaling laws were fitted for k-means and take only $n$, $K$, and $T$ as input.
That they work unchanged for diagonal Gaussian mixtures is an empirical finding of this paper, and a Gaussian
mixture is the nearest step from k-means, which is the hard-assignment limit of its spherical case. For count
data or other component families we have no evidence in either direction.

\paragraph{Outside the Scope.} EM is also used for models that are not finite mixtures of independent rows, e.g.,
hidden Markov models, topic models, factor analyzers, and data with missing entries. The removal cost is derived
for rows that are each generated by one component, independently of the other rows, and the scaling laws take
the number of such components as input. Nothing in this paper bears on those models.

\FloatBarrier
\newgeometry{left=0.8in,right=0.8in,top=1in,bottom=1in}%
\section{Full Results}\label{app:full}

This appendix gives the values behind the figures of \cref{sec:results}. \Cref{tab:main,tab:kpp} give the passes
and the differences to exact EM. \Cref{tab:equal,tab:equalmore,tab:size,tab:baseb} give the alternatives at equal passes,
and \cref{tab:sig} their significance. \Cref{tab:parts,tab:abl2,tab:abl10} give the ablations, and
\cref{tab:time,tab:timealt} the timing experiment. The tables refer to \ours{} as the method. The repository holds one record per run, with the full
likelihood curve. Its file \texttt{results/tables.md}, generated from the records, has \ours{} at every
budget, the alternatives at 2, 5, and 10 passes, and the per-seed pass counts.

\input{tables/main}
\input{tables/kpp}
\input{tables/equal}
\input{tables/equal_more}
\input{tables/equal_size}
\input{tables/baseb}
\input{tables/significance}
\input{tables/ablate_parts}
\input{tables/ablations_T2}
\input{tables/ablations_T10}
\input{tables/timing}
\input{tables/timing_alt}
\FloatBarrier
\restoregeometry

%% file: sections/appendix_proofs.tex
\section{Proofs}\label{app:proofs}

This appendix proves the five propositions of \cref{sec:properties}, in the order in which they are stated.

\begin{proof}[Proof of \cref{prop:removal}]
Write $p(x)=p(x\mid\theta)$. Removing $j$ and renormalizing gives
$p(x\mid\theta^{-j})=\sum_{k\ne j}\pi_kf_k(x)/(1-\pi_j)=\big(p(x)-\pi_jf_j(x)\big)/(1-\pi_j)
=p(x)\,(1-r_j(x))/(1-\pi_j)$, where $r_j(x)=\pi_jf_j(x)/p(x)$. Taking logarithms gives \eqref{eq:removal-exact}.
Summing over $I$,
$L_j(I)=\sum_{i\in I}-\log(1-r_{ij})+|I|\log(1-\pi_j)$ and
$c_j(I)=\sum_{i\in I}-\log(1-r_{ij})-|I|\rho$, so $c_j(I)-L_j(I)=|I|(-\log(1-\pi_j)-\rho)$.
Let $\pi_j=\rho$. Since $-\log(1-\rho)-\rho=\sum_{m\ge2}\rho^m/m$ lies between $0$ and
$\frac{\rho^2}2\sum_{m\ge0}\rho^m=\rho^2/(2(1-\rho))$, we get $0\le c_j(I)-L_j(I)\le|I|\rho^2/(2(1-\rho))$. Finally, $r\mapsto\log(1-r)$ is concave, so $\frac1{|I|}\sum_i\log(1-r_{ij})\le\log(1-\rho)$, and
$\log(1-\rho)\le\log(1-\pi_j)$ when $\rho\ge\pi_j$. Hence, $L_j(I)\ge0$ in that case. This completes the proof.
\end{proof}

\begin{proof}[Proof of \cref{prop:protect}]
(i) The function $\phi(r)=-\log(1-r)-r$ is non-negative and increasing on $[0,1)$, so the $m$ rows contribute at
least $m\,\phi(1-\delta)=m(\log(1/\delta)-(1-\delta))\ge m(\log(1/\delta)-1)$ and the other rows contribute at least
zero. (ii) By \eqref{eq:shrink}, coordinate by coordinate,
$\tilde v_{ah}\ge\lambda v_{at}/(N_{ah}M_a+\lambda)$, hence
$\tilde v_{ah}+\varepsilon\ge\lambda\,(v_{at}+\varepsilon)/(N_{ah}M_a+\lambda)$ and
$\log(v_{at,m}+\varepsilon)-\log(\tilde v_{ah,m}+\varepsilon)\le\log(1+N_{ah}M_a/\lambda)$. With
$\log(N_{ah}/N_{at})\le0$ and the penalty non-negative,
$G_a\le\sum_hN_{ah}\frac d2\log(1+N_{ah}M_a/\lambda)\le N_{at}\frac d2\log(1+N_{at}M_a/\lambda)$.
\end{proof}

\begin{proof}[Proof of \cref{prop:null}]
Let $z\sim\N(0,I_d)$ and condition on $u^\top z>0$. Write $z=(u^\top z)u+z_\perp$ with $z_\perp$ independent of
$u^\top z$. Given $u^\top z>0$, $u^\top z$ is half-normal with mean $\sqrt{2/\pi}$ and second moment $1$, so
$\E[z_m]=\sqrt{2/\pi}\,u_m$. The second moment of each coordinate is unchanged, $\E[z_m^2]=1$, because $z_m^2$
is even and $z\mapsto-z$ exchanges the two half-spaces, which have equal probability. Hence
$\Var(z_m\mid u^\top z>0)=1-\frac2\pi u_m^2$, and the same holds on the other side. The two halves have equal
mass, so $\log(N_{ah}/N_{at})=\log\frac12$, and the variance of all top rows about their mean is $1$ in every
coordinate. In the original coordinates every variance is multiplied by $\sigma_{a,m}^2$, which cancels in the
ratio. The bracket in \eqref{eq:gain} is therefore
$\frac12\sum_m-\log(1-\frac2\pi u_m^2)-\log2$. The function $s\mapsto-\log(1-\frac2\pi s)$ is convex on $[0,1]$,
and $(u_1^2,\dots,u_d^2)$ lies in the unit simplex, so the sum is maximized at a vertex, where it equals
$-\log(1-\frac2\pi)=\log\frac{\pi}{\pi-2}$. Numerically $\frac12\log\frac{\pi}{\pi-2}=0.5062$ and
$\log2=0.6931$.
\end{proof}

\begin{proof}[Proof of \cref{prop:warm}]
Unrolling the recursion gives $C_t=\sum_{s\le t}\beta_sc_s$ with the stated $\beta_s$. The same recursion with
$c_s=1$ gives $w_t=\sum_s\beta_s$, and $1-w_t=(1-\alpha_t)(1-w_{t-1})$ gives $w_t=1-\prod_{s\le t}(1-\alpha_s)$.
Squaring the recursion of the weights gives $\omega_t=\sum_s\beta_s^2$, and $1\le M_t\le t$ follows from
$\sum_s\beta_s^2\le(\sum_s\beta_s)^2\le t\sum_s\beta_s^2$. Linearity of expectation gives
$\E[C_t]=w_t\bar c$, and for uncorrelated $c_s$, $\Var(C_t)=\tau^2\sum_s\beta_s^2=\tau^2\omega_t$, so
$\Var(C_t/w_t)=\tau^2\omega_t/w_t^2$.
\end{proof}

\begin{proof}[Proof of \cref{prop:closing}]
The identity $F(q,\theta)=L(\theta)-\sum_i\KL(q_i\Vert r_i(\theta))$ is the standard decomposition of the EM lower
bound \citep{neal1998view}. For fixed $q$, $F(q,\theta)$ equals, up to a term that does not depend on $\theta$,
the weighted complete-data log-likelihood $\sum_i\sum_kq_{ik}\log(\pi_kf_k(x_i))$, whose maximizer, when every component has positive mass and positive weighted variance in every coordinate,
is the M-step \eqref{eq:mstep} with $\varepsilon=0$ applied to the statistics $\sum_iq_{ik}(1,x_i,x_i^2)$. When no move is made
in the last pass these statistics are $(\bar N_k,\bar S_k,\bar Q_k)$, because each row is visited exactly once.
Since $\sum_kq_{ik}=1$ for every row, $\sum_k\bar N_k=n$. Finally, for every $\theta$,
$L(\bar\theta)\ge F(q,\bar\theta)\ge F(q,\theta)=L(\theta)-\sum_i\KL(q_i\Vert r_i(\theta))$.
\end{proof}

%% file: tables/datasets.tex
\begin{table}[t]\centering\small
\resizebox{\linewidth}{!}{\begin{tabular}{llrrrl}\toprule
Dataset & Source & $n$ train & $n$ held-out & $d$ & $K$\\\midrule
\multicolumn{6}{l}{\emph{Held-out datasets}}\\
GloVe-100 & \citet{pennington2014glove}, rows scaled to unit length & 1{,}133{,}514 & 50{,}000 & 100 & 256, 1024\\
DEEP 1M & \citet{babenko2016deep} & 950{,}000 & 50{,}000 & 96 & 256, 1024, 4096\\
DEEP 10M & \citet{babenko2016deep} & 9{,}950{,}000 & 50{,}000 & 96 & 1024\\
MNIST, PCA-50 & \citet{lecun1998mnist} & 50{,}000 & 10{,}000 & 50 & 100\\
MSD, PCA-25 & \citet{bertin2011msd} & 495{,}129 & 10{,}000 & 25 & 50\\
HIGGS (98k) & \citet{baldi2014higgs}, 98k subsample & 78{,}024 & 10{,}000 & 28 & 150\\
SensIT & \citet{duarte2004sensit} & 78{,}500 & 10{,}000 & 100 & 100\\
Household power & \citet{uci_power} & 1{,}886{,}698 & 10{,}000 & 7 & 256\\
\midrule
\multicolumn{6}{l}{\emph{Development datasets}}\\
SIFT 1M & \citet{jegou2011bigann}, dequantized & 950{,}000 & 50{,}000 & 128 & 256, 1024, 4096\\
SIFT, PCA-16 & \citet{jegou2011bigann} & 950{,}000 & 50{,}000 & 16 & 1024\\
MSD & \citet{bertin2011msd} & 495{,}129 & 10{,}000 & 90 & 256\\
Corel & \citet{uci_corel} & 47{,}836 & 10{,}000 & 16 & 64\\
Covertype & \citet{blackard1999covertype} & 561{,}012 & 10{,}000 & 54 & 256\\
KDD Cup 99 & \citet{kddcup99} & 1{,}054{,}974 & 10{,}000 & 122 & 256\\
US Census 1990 & \citet{census1990} & 1{,}978{,}492 & 10{,}000 & 68 & 256\\
Shuttle & \citet{uci_shuttle} & 38{,}000 & 10{,}000 & 9 & 64\\
Synthetic uneven & synthetic, Zipf weights & 500{,}000 & 50{,}000 & 32 & 256\\
Synthetic uneven, overlapping & synthetic, Zipf weights, overlapping & 500{,}000 & 50{,}000 & 32 & 256\\
\bottomrule\end{tabular}}
\caption{Datasets. Development datasets were used while the method was designed; held-out datasets were run once, after the method was fixed. All are centered and scaled by one global scalar to unit average variance.}\label{tab:data}
\end{table}

%% file: tables/onehot.tex
\begin{table}[t]\centering\small\setlength{\tabcolsep}{4pt}
\begin{tabular}{llrrr}\toprule
Dataset & Arm & Median row & Mean & Rows below $-1000$, per seed\\\midrule
KDD Cup 99 & EM, conventional stop & 693.03 & 579.57 & 1/2/2/2/1\\
 & EM from k-means++, stop & 689.22 & $-3.9\times10^{4}$ & 2/3/3/3/2\\
 & \ours{}, $T=2$ & 694.17 & 686.08 & 0/0/0/0/0\\
 & \ours{}, $T=5$ & 693.75 & 686.89 & 0/1/0/1/2\\
 & \ours{}, $T=10$ & 694.15 & 687.84 & 0/1/0/0/0\\
 & Size rule, $T=2$ & 693.53 & 681.73 & 0/0/0/0/0\\
 & Size rule, $T=10$ & 694.36 & 684.37 & 0/0/0/0/0\\
\addlinespace
US Census 1990 & EM, conventional stop & 213.31 & 200.93 & 0/0/0/0/1\\
 & EM from k-means++, stop & 209.85 & 202.03 & 1/0/0/1/0\\
 & \ours{}, $T=2$ & 232.82 & 222.31 & 0/0/0/0/1\\
 & \ours{}, $T=5$ & 230.72 & 221.09 & 0/0/0/0/0\\
 & \ours{}, $T=10$ & 228.37 & 219.93 & 0/0/0/0/0\\
 & Size rule, $T=2$ & 231.29 & 217.99 & 0/0/0/0/0\\
 & Size rule, $T=10$ & 224.73 & 215.46 & 0/0/0/0/0\\
\addlinespace
Covertype & EM, conventional stop & 252.71 & 251.86 & 0/0/0/0/0\\
 & EM from k-means++, stop & 252.77 & 252.27 & 0/0/0/0/0\\
 & \ours{}, $T=2$ & 252.86 & 252.36 & 0/0/0/0/0\\
 & \ours{}, $T=5$ & 252.86 & 252.44 & 0/0/0/0/0\\
 & \ours{}, $T=10$ & 252.87 & 252.37 & 0/0/0/0/0\\
 & Size rule, $T=2$ & 252.43 & 251.40 & 0/0/0/1/0\\
 & Size rule, $T=10$ & 252.63 & 251.64 & 0/0/0/0/0\\
\addlinespace
\bottomrule\end{tabular}
\caption{Held-out rows of the three datasets with one-hot columns, seeds 0 to 4: the median over seeds of the median row and of the mean, and the number of the 10{,}000 held-out rows below $-1000$ nats in each seed. On KDD and Covertype, a single such row moves the mean by more than the differences between arms.}\label{tab:onehot}
\end{table}

%% file: tables/main.tex
\begin{table}[H]\centering\footnotesize\setlength{\tabcolsep}{2.5pt}
\begin{tabular}{lrrrrrrrr}\toprule
 & & EM & \multicolumn{2}{c}{\ours{}: passes to reach EM} & Pass & \multicolumn{3}{c}{\ours{} minus EM, held-out rows}\\\cmidrule(lr){4-5}\cmidrule(lr){7-9}
Dataset & $K$ & passes & per-seed median & criterion & saving & $T=2$ & $T=5$ & $T=10$\\\midrule
\multicolumn{9}{l}{\emph{Held-out datasets}}\\
GloVe-100 & 1024 & 80 & 3 (3--5) & 3 & 26$\times$ & \textbf{$-$0.150}\,{\fontsize{6}{7}\selectfont(0.007)} & \textbf{$+$0.099}\,{\fontsize{6}{7}\selectfont(0.005)} & \textbf{$+$0.155}\,{\fontsize{6}{7}\selectfont(0.002)}\\
GloVe-100 & 256 & 58 & 2 (2--2) & 2 & 29$\times$ & \textbf{$+$0.090}\,{\fontsize{6}{7}\selectfont(0.007)} & \textbf{$+$0.121}\,{\fontsize{6}{7}\selectfont(0.006)} & \textbf{$+$0.121}\,{\fontsize{6}{7}\selectfont(0.007)}\\
DEEP 1M & 1024 & 94 & 2 (2--2) & 2 & 46$\times$ & \textbf{$+$0.095}\,{\fontsize{6}{7}\selectfont(0.011)} & \textbf{$+$0.218}\,{\fontsize{6}{7}\selectfont(0.012)} & \textbf{$+$0.214}\,{\fontsize{6}{7}\selectfont(0.010)}\\
DEEP 1M & 256 & 84 & 2 (2--2) & 2 & 42$\times$ & \textbf{$+$0.083}\,{\fontsize{6}{7}\selectfont(0.007)} & \textbf{$+$0.075}\,{\fontsize{6}{7}\selectfont(0.009)} & \textbf{$+$0.127}\,{\fontsize{6}{7}\selectfont(0.009)}\\
DEEP 1M & 4096 & 110 & 5 (5--5) & 5 & 22$\times$ & \textbf{$-$0.390}\,{\fontsize{6}{7}\selectfont(0.031)} & \textbf{$+$0.115}\,{\fontsize{6}{7}\selectfont(0.014)} & \textbf{$+$0.226}\,{\fontsize{6}{7}\selectfont(0.011)}\\
DEEP 10M & 1024 & 87 & 2 (2--2) & 2 & 44$\times$ & \textbf{$+$0.172}\,{\fontsize{6}{7}\selectfont(0.011)} & \textbf{$+$0.208}\,{\fontsize{6}{7}\selectfont(0.011)} & \textbf{$+$0.226}\,{\fontsize{6}{7}\selectfont(0.009)}\\
MNIST, PCA-50 & 100 & 61 & 2 (2--2) & 2 & 30$\times$ & \textbf{$+$0.183}\,{\fontsize{6}{7}\selectfont(0.029)} & \textbf{$+$0.257}\,{\fontsize{6}{7}\selectfont(0.025)} & \textbf{$+$0.320}\,{\fontsize{6}{7}\selectfont(0.024)}\\
MSD, PCA-25 & 50 & 50 & 2 (2--5) & 2 & 22$\times$ & \textbf{$+$0.021}\,{\fontsize{6}{7}\selectfont(0.006)} & \textbf{$+$0.029}\,{\fontsize{6}{7}\selectfont(0.006)} & \textbf{$+$0.025}\,{\fontsize{6}{7}\selectfont(0.006)}\\
HIGGS (98k) & 150 & 85 & 5 (5--15) & 10 & 14$\times$ & \textbf{$-$2.12}\,{\fontsize{6}{7}\selectfont(0.31)} & $+$0.064\,{\fontsize{6}{7}\selectfont(0.274)} & $+$0.662\,{\fontsize{6}{7}\selectfont(0.307)}\\
SensIT & 100 & 110 & 2 (2--2) & 2 & 55$\times$ & \textbf{$+$1.13}\,{\fontsize{6}{7}\selectfont(0.12)} & \textbf{$+$1.63}\,{\fontsize{6}{7}\selectfont(0.11)} & \textbf{$+$1.80}\,{\fontsize{6}{7}\selectfont(0.07)}\\
Household power & 256 & 100 & 2 (2--2) & 2 & 50$\times$ & \textbf{$+$0.715}\,{\fontsize{6}{7}\selectfont(0.094)} & \textbf{$+$0.829}\,{\fontsize{6}{7}\selectfont(0.127)} & \textbf{$+$0.909}\,{\fontsize{6}{7}\selectfont(0.082)}\\
\midrule
\multicolumn{9}{l}{\emph{Development datasets}}\\
SIFT 1M & 1024 & 110 & 20 (10--$>$20) & 20 & 6$\times$ & \textbf{$-$0.795}\,{\fontsize{6}{7}\selectfont(0.027)} & \textbf{$-$0.219}\,{\fontsize{6}{7}\selectfont(0.019)} & \textbf{$-$0.076}\,{\fontsize{6}{7}\selectfont(0.019)}\\
SIFT 1M & 256 & 110 & 10 (10--$>$20) & 10 & 11$\times$ & \textbf{$-$0.472}\,{\fontsize{6}{7}\selectfont(0.017)} & \textbf{$-$0.161}\,{\fontsize{6}{7}\selectfont(0.027)} & $+$0.046\,{\fontsize{6}{7}\selectfont(0.025)}\\
SIFT 1M & 4096 & 110 & 5 (5--5) & 5 & 22$\times$ & \textbf{$-$0.374}\,{\fontsize{6}{7}\selectfont(0.037)} & \textbf{$+$0.303}\,{\fontsize{6}{7}\selectfont(0.021)} & \textbf{$+$0.570}\,{\fontsize{6}{7}\selectfont(0.088)}\\
SIFT, PCA-16 & 1024 & 50 & 3 (3--5) & 3 & 16$\times$ & \textbf{$-$0.019}\,{\fontsize{6}{7}\selectfont(0.002)} & \textbf{$+$0.016}\,{\fontsize{6}{7}\selectfont(0.001)} & \textbf{$+$0.029}\,{\fontsize{6}{7}\selectfont(0.001)}\\
MSD & 256 & 100 & 20 (3--$>$20) & $>$20 & 5$\times$ & \textbf{$-$0.085}\,{\fontsize{6}{7}\selectfont(0.015)} & $-$0.017\,{\fontsize{6}{7}\selectfont(0.016)} & $-$0.033\,{\fontsize{6}{7}\selectfont(0.017)}\\
Corel & 64 & 61 & 5 (2--$>$20) & 10 & 9$\times$ & $-$0.031\,{\fontsize{6}{7}\selectfont(0.012)} & $+$0.002\,{\fontsize{6}{7}\selectfont(0.010)} & $+$0.016\,{\fontsize{6}{7}\selectfont(0.013)}\\
Covertype$^\dagger$ & 256 & 59 & 2 (2--2) & 2 & 30$\times$ & \textbf{$+$0.544}\,{\fontsize{6}{7}\selectfont(0.064)} & \textbf{$+$0.577}\,{\fontsize{6}{7}\selectfont(0.059)} & \textbf{$+$0.543}\,{\fontsize{6}{7}\selectfont(0.057)}\\
KDD Cup 99$^\dagger$ & 256 & 52 & 2 (2--2) & 2 & 26$\times$ & \textbf{$+$5.88}\,{\fontsize{6}{7}\selectfont(0.15)} & \textbf{$+$6.96}\,{\fontsize{6}{7}\selectfont(0.15)} & \textbf{$+$7.51}\,{\fontsize{6}{7}\selectfont(0.18)}\\
US Census 1990$^\dagger$ & 256 & 42 & 2 (2--2) & 2 & 20$\times$ & \textbf{$+$21.0}\,{\fontsize{6}{7}\selectfont(0.4)} & \textbf{$+$20.2}\,{\fontsize{6}{7}\selectfont(0.3)} & \textbf{$+$19.3}\,{\fontsize{6}{7}\selectfont(0.4)}\\
Shuttle & 64 & 58 & 2 (2--20) & 2 & 27$\times$ & $+$0.321\,{\fontsize{6}{7}\selectfont(0.162)} & \textbf{$+$0.846}\,{\fontsize{6}{7}\selectfont(0.179)} & \textbf{$+$0.910}\,{\fontsize{6}{7}\selectfont(0.142)}\\
Synthetic uneven & 256 & 28 & 1 (1--1) & 1 & 28$\times$ & \textbf{$+$1.09}\,{\fontsize{6}{7}\selectfont(0.08)} & \textbf{$+$2.03}\,{\fontsize{6}{7}\selectfont(0.04)} & \textbf{$+$2.06}\,{\fontsize{6}{7}\selectfont(0.04)}\\
Synth. uneven, overlap & 256 & 28 & 2 (1--2) & 2 & 16$\times$ & \textbf{$+$0.067}\,{\fontsize{6}{7}\selectfont(0.009)} & \textbf{$+$0.260}\,{\fontsize{6}{7}\selectfont(0.012)} & \textbf{$+$0.420}\,{\fontsize{6}{7}\selectfont(0.020)}\\
\bottomrule\end{tabular}
\caption{Passes to reach exact EM. \emph{EM passes}: ten k-means iterations plus EM iterations until scikit-learn's stopping rule (median over seeds). \emph{Per-seed median}: the smallest budget $T\in\{1,2,3,5,10,15,20\}$ at which the method's held-out log-likelihood is at least EM's, median over seeds, the larger of the two middle values when their number is even (range in brackets); at $K=4096$ only $T\in\{2,5,10\}$ were run. \emph{Criterion}: the smallest $T$ at which the one-sided 95\% lower bound of the paired difference is above $-0.01$ nats. \emph{Pass saving}: the median over seeds of EM's passes divided by the method's passes to reach it in the same seed (the smaller of the two middle values when their number is even). Differences are means over seeds with standard errors in brackets; bold: paired $t$-test, Holm-adjusted $p<0.05$. Datasets marked $\dagger$ have one-hot columns, and their held-out means can be decided by a few rows (\cref{app:onehot}); their entries are computed on the fixed training subsample.}\label{tab:main}
\end{table}

%% file: tables/kpp.tex
\begin{table}[tp]\centering\footnotesize\setlength{\tabcolsep}{2.5pt}
\begin{tabular}{lrrrrrrr}\toprule
 & & \multicolumn{2}{c}{EM passes} & k-means++ minus & \multicolumn{3}{c}{\ours{} minus EM from k-means++}\\\cmidrule(lr){3-4}\cmidrule(lr){6-8}
Dataset & $K$ & random & k-means++ & random rows & $T=2$ & $T=5$ & $T=10$\\\midrule
\multicolumn{8}{l}{\emph{Held-out datasets}}\\
GloVe-100 & 1024 & 80 & 72 & \textbf{$+$0.078}\,{\fontsize{6}{7}\selectfont(0.004)} & \textbf{$-$0.227}\,{\fontsize{6}{7}\selectfont(0.006)} & \textbf{$+$0.021}\,{\fontsize{6}{7}\selectfont(0.006)} & \textbf{$+$0.077}\,{\fontsize{6}{7}\selectfont(0.004)}\\
GloVe-100 & 256 & 58 & 65 & \textbf{$+$0.060}\,{\fontsize{6}{7}\selectfont(0.008)} & \textbf{$+$0.030}\,{\fontsize{6}{7}\selectfont(0.007)} & \textbf{$+$0.062}\,{\fontsize{6}{7}\selectfont(0.007)} & \textbf{$+$0.061}\,{\fontsize{6}{7}\selectfont(0.008)}\\
DEEP 1M & 1024 & 94 & 93 & $+$0.023\,{\fontsize{6}{7}\selectfont(0.011)} & \textbf{$+$0.072}\,{\fontsize{6}{7}\selectfont(0.012)} & \textbf{$+$0.195}\,{\fontsize{6}{7}\selectfont(0.012)} & \textbf{$+$0.191}\,{\fontsize{6}{7}\selectfont(0.014)}\\
DEEP 1M & 256 & 84 & 88 & \textbf{$+$0.045}\,{\fontsize{6}{7}\selectfont(0.010)} & \textbf{$+$0.038}\,{\fontsize{6}{7}\selectfont(0.010)} & \textbf{$+$0.029}\,{\fontsize{6}{7}\selectfont(0.010)} & \textbf{$+$0.081}\,{\fontsize{6}{7}\selectfont(0.011)}\\
DEEP 10M & 1024 & 87 & 87 & $+$0.018\,{\fontsize{6}{7}\selectfont(0.020)} & \textbf{$+$0.154}\,{\fontsize{6}{7}\selectfont(0.010)} & \textbf{$+$0.191}\,{\fontsize{6}{7}\selectfont(0.009)} & \textbf{$+$0.208}\,{\fontsize{6}{7}\selectfont(0.013)}\\
MNIST, PCA-50 & 100 & 61 & 72 & \textbf{$-$0.111}\,{\fontsize{6}{7}\selectfont(0.026)} & \textbf{$+$0.294}\,{\fontsize{6}{7}\selectfont(0.028)} & \textbf{$+$0.368}\,{\fontsize{6}{7}\selectfont(0.022)} & \textbf{$+$0.431}\,{\fontsize{6}{7}\selectfont(0.020)}\\
MSD, PCA-25 & 50 & 50 & 63 & $-$0.002\,{\fontsize{6}{7}\selectfont(0.007)} & \textbf{$+$0.023}\,{\fontsize{6}{7}\selectfont(0.004)} & \textbf{$+$0.031}\,{\fontsize{6}{7}\selectfont(0.003)} & \textbf{$+$0.027}\,{\fontsize{6}{7}\selectfont(0.006)}\\
HIGGS (98k) & 150 & 85 & 108 & \textbf{$+$0.542}\,{\fontsize{6}{7}\selectfont(0.214)} & \textbf{$-$2.66}\,{\fontsize{6}{7}\selectfont(0.24)} & $-$0.478\,{\fontsize{6}{7}\selectfont(0.267)} & $+$0.120\,{\fontsize{6}{7}\selectfont(0.217)}\\
SensIT & 100 & 110 & 116 & $+$0.189\,{\fontsize{6}{7}\selectfont(0.145)} & \textbf{$+$0.936}\,{\fontsize{6}{7}\selectfont(0.108)} & \textbf{$+$1.44}\,{\fontsize{6}{7}\selectfont(0.15)} & \textbf{$+$1.61}\,{\fontsize{6}{7}\selectfont(0.12)}\\
Household power & 256 & 100 & 100 & \textbf{$-$1.04}\,{\fontsize{6}{7}\selectfont(0.08)} & \textbf{$+$1.75}\,{\fontsize{6}{7}\selectfont(0.08)} & \textbf{$+$1.87}\,{\fontsize{6}{7}\selectfont(0.12)} & \textbf{$+$1.95}\,{\fontsize{6}{7}\selectfont(0.09)}\\
\midrule
\multicolumn{8}{l}{\emph{Development datasets}}\\
SIFT 1M & 1024 & 110 & 118 & $-$0.022\,{\fontsize{6}{7}\selectfont(0.025)} & \textbf{$-$0.773}\,{\fontsize{6}{7}\selectfont(0.025)} & \textbf{$-$0.197}\,{\fontsize{6}{7}\selectfont(0.025)} & \textbf{$-$0.055}\,{\fontsize{6}{7}\selectfont(0.021)}\\
SIFT 1M & 256 & 110 & 117 & $+$0.041\,{\fontsize{6}{7}\selectfont(0.024)} & \textbf{$-$0.513}\,{\fontsize{6}{7}\selectfont(0.024)} & \textbf{$-$0.201}\,{\fontsize{6}{7}\selectfont(0.037)} & $+$0.006\,{\fontsize{6}{7}\selectfont(0.034)}\\
SIFT, PCA-16 & 1024 & 50 & 58 & \textbf{$+$0.003}\,{\fontsize{6}{7}\selectfont(0.001)} & \textbf{$-$0.022}\,{\fontsize{6}{7}\selectfont(0.002)} & \textbf{$+$0.013}\,{\fontsize{6}{7}\selectfont(0.001)} & \textbf{$+$0.026}\,{\fontsize{6}{7}\selectfont(0.002)}\\
MSD & 256 & 100 & 117 & $-$0.010\,{\fontsize{6}{7}\selectfont(0.017)} & \textbf{$-$0.075}\,{\fontsize{6}{7}\selectfont(0.012)} & $-$0.007\,{\fontsize{6}{7}\selectfont(0.011)} & \textbf{$-$0.023}\,{\fontsize{6}{7}\selectfont(0.009)}\\
Corel & 64 & 61 & 68 & \textbf{$-$0.034}\,{\fontsize{6}{7}\selectfont(0.010)} & $+$0.004\,{\fontsize{6}{7}\selectfont(0.015)} & \textbf{$+$0.036}\,{\fontsize{6}{7}\selectfont(0.014)} & \textbf{$+$0.051}\,{\fontsize{6}{7}\selectfont(0.016)}\\
Covertype$^\dagger$ & 256 & 59 & 60 & \textbf{$+$0.452}\,{\fontsize{6}{7}\selectfont(0.057)} & \textbf{$+$0.092}\,{\fontsize{6}{7}\selectfont(0.022)} & \textbf{$+$0.125}\,{\fontsize{6}{7}\selectfont(0.012)} & \textbf{$+$0.091}\,{\fontsize{6}{7}\selectfont(0.008)}\\
KDD Cup 99$^\dagger$ & 256 & 52 & 52 & $-$0.017\,{\fontsize{6}{7}\selectfont(0.154)} & \textbf{$+$5.90}\,{\fontsize{6}{7}\selectfont(0.12)} & \textbf{$+$6.98}\,{\fontsize{6}{7}\selectfont(0.17)} & \textbf{$+$7.52}\,{\fontsize{6}{7}\selectfont(0.12)}\\
US Census 1990$^\dagger$ & 256 & 42 & 49 & $+$0.071\,{\fontsize{6}{7}\selectfont(0.465)} & \textbf{$+$20.9}\,{\fontsize{6}{7}\selectfont(0.2)} & \textbf{$+$20.1}\,{\fontsize{6}{7}\selectfont(0.4)} & \textbf{$+$19.2}\,{\fontsize{6}{7}\selectfont(0.5)}\\
Shuttle & 64 & 58 & 64 & \textbf{$-$2.29}\,{\fontsize{6}{7}\selectfont(0.18)} & \textbf{$+$2.61}\,{\fontsize{6}{7}\selectfont(0.11)} & \textbf{$+$3.13}\,{\fontsize{6}{7}\selectfont(0.21)} & \textbf{$+$3.20}\,{\fontsize{6}{7}\selectfont(0.15)}\\
Synthetic uneven & 256 & 28 & 28 & \textbf{$+$1.37}\,{\fontsize{6}{7}\selectfont(0.04)} & \textbf{$-$0.279}\,{\fontsize{6}{7}\selectfont(0.075)} & \textbf{$+$0.664}\,{\fontsize{6}{7}\selectfont(0.027)} & \textbf{$+$0.687}\,{\fontsize{6}{7}\selectfont(0.017)}\\
Synth. uneven, overlap & 256 & 28 & 37 & \textbf{$+$0.099}\,{\fontsize{6}{7}\selectfont(0.015)} & $-$0.032\,{\fontsize{6}{7}\selectfont(0.017)} & \textbf{$+$0.161}\,{\fontsize{6}{7}\selectfont(0.016)} & \textbf{$+$0.321}\,{\fontsize{6}{7}\selectfont(0.020)}\\
\bottomrule\end{tabular}
\caption{EM started from k-means++ seeding (the seeding of scikit-learn's default initialization) against EM started from random rows, both followed by ten k-means iterations, and the method against the former. Values at the conventional stop, held-out rows; passes include the seeding. Bold: paired $t$-test, $p<0.05$, unadjusted. Datasets marked $\dagger$ have one-hot columns, and their held-out means can be decided by a few rows (\cref{app:onehot}); their entries are computed on the fixed training subsample.}\label{tab:kpp}
\end{table}

%% file: tables/equal.tex
\begin{table}[tp]\centering\footnotesize\setlength{\tabcolsep}{2.5pt}
\begin{tabular}{lrrrrrr}\toprule
 &  & \multicolumn{2}{c}{e-means + EM steps} & \multicolumn{3}{c}{Online EM (tuned)}\\\cmidrule(lr){3-4}\cmidrule(lr){5-7}
Dataset & $K$ & $T=2$ & $T=5$ & $T=2$ & $T=5$ & $T=10$\\\midrule
\multicolumn{7}{l}{\emph{Held-out datasets}}\\
GloVe-100 & 1024 & \textbf{$+$0.170}\,{\fontsize{6}{7}\selectfont(0.007)} & \textbf{$+$0.290}\,{\fontsize{6}{7}\selectfont(0.008)} & \textbf{$+$0.426}\,{\fontsize{6}{7}\selectfont(0.008)} & \textbf{$+$0.522}\,{\fontsize{6}{7}\selectfont(0.012)} & \textbf{$+$0.501}\,{\fontsize{6}{7}\selectfont(0.010)}\\
GloVe-100 & 256 & \textbf{$+$0.263}\,{\fontsize{6}{7}\selectfont(0.006)} & \textbf{$+$0.195}\,{\fontsize{6}{7}\selectfont(0.005)} & \textbf{$+$0.385}\,{\fontsize{6}{7}\selectfont(0.006)} & \textbf{$+$0.287}\,{\fontsize{6}{7}\selectfont(0.003)} & \textbf{$+$0.226}\,{\fontsize{6}{7}\selectfont(0.006)}\\
DEEP 1M & 1024 & \textbf{$+$0.692}\,{\fontsize{6}{7}\selectfont(0.010)} & \textbf{$+$0.540}\,{\fontsize{6}{7}\selectfont(0.012)} & \textbf{$+$0.767}\,{\fontsize{6}{7}\selectfont(0.013)} & \textbf{$+$0.693}\,{\fontsize{6}{7}\selectfont(0.015)} & \textbf{$+$0.593}\,{\fontsize{6}{7}\selectfont(0.009)}\\
DEEP 1M & 256 & \textbf{$+$0.609}\,{\fontsize{6}{7}\selectfont(0.016)} & \textbf{$+$0.319}\,{\fontsize{6}{7}\selectfont(0.015)} & \textbf{$+$0.663}\,{\fontsize{6}{7}\selectfont(0.043)} & \textbf{$+$0.408}\,{\fontsize{6}{7}\selectfont(0.020)} & \textbf{$+$0.352}\,{\fontsize{6}{7}\selectfont(0.015)}\\
DEEP 1M & 4096 & \textbf{$+$0.257}\,{\fontsize{6}{7}\selectfont(0.018)} & \textbf{$+$0.441}\,{\fontsize{6}{7}\selectfont(0.015)} & -- & -- & --\\
DEEP 10M & 1024 & \textbf{$+$0.622}\,{\fontsize{6}{7}\selectfont(0.011)} & \textbf{$+$0.406}\,{\fontsize{6}{7}\selectfont(0.006)} & \textbf{$+$0.690}\,{\fontsize{6}{7}\selectfont(0.016)} & \textbf{$+$0.510}\,{\fontsize{6}{7}\selectfont(0.006)} & \textbf{$+$0.428}\,{\fontsize{6}{7}\selectfont(0.011)}\\
MNIST, PCA-50 & 100 & \textbf{$+$0.938}\,{\fontsize{6}{7}\selectfont(0.036)} & \textbf{$+$0.594}\,{\fontsize{6}{7}\selectfont(0.036)} & \textbf{$+$0.912}\,{\fontsize{6}{7}\selectfont(0.044)} & \textbf{$+$0.812}\,{\fontsize{6}{7}\selectfont(0.028)} & \textbf{$+$0.799}\,{\fontsize{6}{7}\selectfont(0.029)}\\
MSD, PCA-25 & 50 & \textbf{$+$0.504}\,{\fontsize{6}{7}\selectfont(0.013)} & \textbf{$+$0.193}\,{\fontsize{6}{7}\selectfont(0.007)} & \textbf{$+$0.305}\,{\fontsize{6}{7}\selectfont(0.011)} & \textbf{$+$0.186}\,{\fontsize{6}{7}\selectfont(0.003)} & \textbf{$+$0.122}\,{\fontsize{6}{7}\selectfont(0.007)}\\
HIGGS (98k) & 150 & \textbf{$+$16.7}\,{\fontsize{6}{7}\selectfont(0.2)} & \textbf{$+$9.51}\,{\fontsize{6}{7}\selectfont(0.22)} & \textbf{$+$4.86}\,{\fontsize{6}{7}\selectfont(0.16)} & \textbf{$+$4.58}\,{\fontsize{6}{7}\selectfont(0.18)} & \textbf{$+$4.16}\,{\fontsize{6}{7}\selectfont(0.33)}\\
SensIT & 100 & \textbf{$+$71.2}\,{\fontsize{6}{7}\selectfont(0.3)} & \textbf{$+$20.5}\,{\fontsize{6}{7}\selectfont(0.2)} & \textbf{$+$9.98}\,{\fontsize{6}{7}\selectfont(0.44)} & \textbf{$+$8.13}\,{\fontsize{6}{7}\selectfont(0.43)} & \textbf{$+$7.38}\,{\fontsize{6}{7}\selectfont(0.43)}\\
Household power & 256 & \textbf{$+$12.8}\,{\fontsize{6}{7}\selectfont(0.1)} & \textbf{$+$8.26}\,{\fontsize{6}{7}\selectfont(0.08)} & \textbf{$+$6.86}\,{\fontsize{6}{7}\selectfont(0.10)} & \textbf{$+$5.47}\,{\fontsize{6}{7}\selectfont(0.18)} & \textbf{$+$4.79}\,{\fontsize{6}{7}\selectfont(0.22)}\\
\midrule
\multicolumn{7}{l}{\emph{Development datasets}}\\
SIFT 1M & 1024 & \textbf{$+$17.8}\,{\fontsize{6}{7}\selectfont(0.0)} & \textbf{$+$6.50}\,{\fontsize{6}{7}\selectfont(0.02)} & \textbf{$+$1.66}\,{\fontsize{6}{7}\selectfont(0.03)} & \textbf{$+$1.20}\,{\fontsize{6}{7}\selectfont(0.04)} & \textbf{$+$0.908}\,{\fontsize{6}{7}\selectfont(0.036)}\\
SIFT 1M & 256 & \textbf{$+$15.9}\,{\fontsize{6}{7}\selectfont(0.0)} & \textbf{$+$6.33}\,{\fontsize{6}{7}\selectfont(0.04)} & \textbf{$+$2.56}\,{\fontsize{6}{7}\selectfont(0.04)} & \textbf{$+$1.55}\,{\fontsize{6}{7}\selectfont(0.03)} & \textbf{$+$1.12}\,{\fontsize{6}{7}\selectfont(0.02)}\\
SIFT 1M & 4096 & \textbf{$+$18.3}\,{\fontsize{6}{7}\selectfont(0.0)} & \textbf{$+$6.14}\,{\fontsize{6}{7}\selectfont(0.02)} & -- & -- & --\\
SIFT, PCA-16 & 1024 & \textbf{$+$0.222}\,{\fontsize{6}{7}\selectfont(0.002)} & \textbf{$+$0.104}\,{\fontsize{6}{7}\selectfont(0.001)} & \textbf{$+$0.102}\,{\fontsize{6}{7}\selectfont(0.002)} & \textbf{$+$0.087}\,{\fontsize{6}{7}\selectfont(0.002)} & \textbf{$+$0.074}\,{\fontsize{6}{7}\selectfont(0.001)}\\
MSD & 256 & \textbf{$+$2.47}\,{\fontsize{6}{7}\selectfont(0.02)} & \textbf{$+$0.766}\,{\fontsize{6}{7}\selectfont(0.019)} & \textbf{$+$1.03}\,{\fontsize{6}{7}\selectfont(0.02)} & \textbf{$+$1.02}\,{\fontsize{6}{7}\selectfont(0.02)} & \textbf{$+$0.857}\,{\fontsize{6}{7}\selectfont(0.025)}\\
Corel & 64 & \textbf{$+$1.37}\,{\fontsize{6}{7}\selectfont(0.02)} & \textbf{$+$0.404}\,{\fontsize{6}{7}\selectfont(0.016)} & \textbf{$+$0.174}\,{\fontsize{6}{7}\selectfont(0.010)} & \textbf{$+$0.127}\,{\fontsize{6}{7}\selectfont(0.012)} & \textbf{$+$0.107}\,{\fontsize{6}{7}\selectfont(0.011)}\\
Covertype$^\dagger$ & 256 & \textbf{$+$2.63}\,{\fontsize{6}{7}\selectfont(0.09)} & \textbf{$+$1.11}\,{\fontsize{6}{7}\selectfont(0.06)} & \textbf{$+$6.33}\,{\fontsize{6}{7}\selectfont(0.36)} & \textbf{$+$4.55}\,{\fontsize{6}{7}\selectfont(0.29)} & \textbf{$+$4.11}\,{\fontsize{6}{7}\selectfont(0.24)}\\
KDD Cup 99$^\dagger$ & 256 & \textbf{$+$45.9}\,{\fontsize{6}{7}\selectfont(0.5)} & \textbf{$+$11.4}\,{\fontsize{6}{7}\selectfont(0.1)} & \textbf{$+$41.4}\,{\fontsize{6}{7}\selectfont(2.3)} & \textbf{$+$27.9}\,{\fontsize{6}{7}\selectfont(2.7)} & \textbf{$+$23.3}\,{\fontsize{6}{7}\selectfont(2.8)}\\
US Census 1990$^\dagger$ & 256 & \textbf{$+$110.4}\,{\fontsize{6}{7}\selectfont(0.6)} & \textbf{$+$34.8}\,{\fontsize{6}{7}\selectfont(0.4)} & \textbf{$+$40.3}\,{\fontsize{6}{7}\selectfont(0.5)} & \textbf{$+$30.4}\,{\fontsize{6}{7}\selectfont(0.5)} & \textbf{$+$26.5}\,{\fontsize{6}{7}\selectfont(0.6)}\\
Shuttle & 64 & \textbf{$+$5.35}\,{\fontsize{6}{7}\selectfont(0.09)} & \textbf{$+$3.69}\,{\fontsize{6}{7}\selectfont(0.16)} & \textbf{$+$3.08}\,{\fontsize{6}{7}\selectfont(0.06)} & \textbf{$+$2.09}\,{\fontsize{6}{7}\selectfont(0.12)} & \textbf{$+$1.54}\,{\fontsize{6}{7}\selectfont(0.09)}\\
Synthetic uneven & 256 & \textbf{$+$1.38}\,{\fontsize{6}{7}\selectfont(0.09)} & \textbf{$+$2.10}\,{\fontsize{6}{7}\selectfont(0.04)} & \textbf{$+$1.34}\,{\fontsize{6}{7}\selectfont(0.09)} & \textbf{$+$2.26}\,{\fontsize{6}{7}\selectfont(0.05)} & \textbf{$+$2.27}\,{\fontsize{6}{7}\selectfont(0.05)}\\
Synth. uneven, overlap & 256 & \textbf{$+$0.229}\,{\fontsize{6}{7}\selectfont(0.011)} & \textbf{$+$0.261}\,{\fontsize{6}{7}\selectfont(0.009)} & \textbf{$+$0.126}\,{\fontsize{6}{7}\selectfont(0.010)} & \textbf{$+$0.292}\,{\fontsize{6}{7}\selectfont(0.010)} & \textbf{$+$0.439}\,{\fontsize{6}{7}\selectfont(0.015)}\\
\bottomrule\end{tabular}
\caption{\ours{} minus the two existing methods of the headline comparisons at equal passes $T$, held-out rows, nats per row: mean over seeds, standard error in brackets; bold: paired $t$-test, Holm-adjusted $p<0.05$. e-means followed by EM steps (baseline~A) has no result at 10 passes. A combination in which neither arm was run is left out. Datasets marked $\dagger$ have one-hot columns, and their held-out means can be decided by a few rows (\cref{app:onehot}); their entries are computed on the fixed training subsample.}\label{tab:equal}
\end{table}

%% file: tables/equal_more.tex
\begin{table}[tp]\centering\footnotesize\setlength{\tabcolsep}{2.5pt}
\begin{tabular}{lrrrrrr}\toprule
 &  & \multicolumn{3}{c}{Online EM (published)} & \multicolumn{2}{c}{Incremental EM}\\\cmidrule(lr){3-5}\cmidrule(lr){6-7}
Dataset & $K$ & $T=2$ & $T=5$ & $T=10$ & $T=2$ & $T=5$\\\midrule
\multicolumn{7}{l}{\emph{Held-out datasets}}\\
GloVe-100 & 1024 & \textbf{$+$0.821}\,{\fontsize{6}{7}\selectfont(0.010)} & \textbf{$+$0.820}\,{\fontsize{6}{7}\selectfont(0.016)} & \textbf{$+$0.805}\,{\fontsize{6}{7}\selectfont(0.013)} & \textbf{$+$0.701}\,{\fontsize{6}{7}\selectfont(0.012)} & \textbf{$+$0.579}\,{\fontsize{6}{7}\selectfont(0.019)}\\
GloVe-100 & 256 & \textbf{$+$1.11}\,{\fontsize{6}{7}\selectfont(0.02)} & \textbf{$+$1.00}\,{\fontsize{6}{7}\selectfont(0.02)} & \textbf{$+$1.13}\,{\fontsize{6}{7}\selectfont(0.03)} & \textbf{$+$0.711}\,{\fontsize{6}{7}\selectfont(0.019)} & \textbf{$+$0.404}\,{\fontsize{6}{7}\selectfont(0.016)}\\
DEEP 1M & 1024 & \textbf{$+$1.02}\,{\fontsize{6}{7}\selectfont(0.04)} & \textbf{$+$0.784}\,{\fontsize{6}{7}\selectfont(0.022)} & \textbf{$+$0.628}\,{\fontsize{6}{7}\selectfont(0.013)} & \textbf{$+$1.11}\,{\fontsize{6}{7}\selectfont(0.03)} & \textbf{$+$0.753}\,{\fontsize{6}{7}\selectfont(0.016)}\\
DEEP 1M & 256 & \textbf{$+$1.18}\,{\fontsize{6}{7}\selectfont(0.05)} & \textbf{$+$0.766}\,{\fontsize{6}{7}\selectfont(0.059)} & \textbf{$+$0.600}\,{\fontsize{6}{7}\selectfont(0.049)} & \textbf{$+$1.20}\,{\fontsize{6}{7}\selectfont(0.05)} & \textbf{$+$0.668}\,{\fontsize{6}{7}\selectfont(0.055)}\\
MNIST, PCA-50 & 100 & \textbf{$+$0.897}\,{\fontsize{6}{7}\selectfont(0.061)} & \textbf{$+$0.735}\,{\fontsize{6}{7}\selectfont(0.067)} & \textbf{$+$0.698}\,{\fontsize{6}{7}\selectfont(0.060)} & \textbf{$+$1.18}\,{\fontsize{6}{7}\selectfont(0.09)} & \textbf{$+$0.863}\,{\fontsize{6}{7}\selectfont(0.092)}\\
MSD, PCA-25 & 50 & \textbf{$+$0.310}\,{\fontsize{6}{7}\selectfont(0.017)} & \textbf{$+$0.198}\,{\fontsize{6}{7}\selectfont(0.009)} & \textbf{$+$0.137}\,{\fontsize{6}{7}\selectfont(0.010)} & \textbf{$+$0.320}\,{\fontsize{6}{7}\selectfont(0.015)} & \textbf{$+$0.160}\,{\fontsize{6}{7}\selectfont(0.007)}\\
HIGGS (98k) & 150 & \textbf{$+$11.4}\,{\fontsize{6}{7}\selectfont(0.4)} & \textbf{$+$8.83}\,{\fontsize{6}{7}\selectfont(0.12)} & \textbf{$+$6.45}\,{\fontsize{6}{7}\selectfont(0.21)} & \textbf{$+$5.70}\,{\fontsize{6}{7}\selectfont(0.29)} & \textbf{$+$4.02}\,{\fontsize{6}{7}\selectfont(0.24)}\\
SensIT & 100 & \textbf{$+$15.1}\,{\fontsize{6}{7}\selectfont(0.4)} & \textbf{$+$10.0}\,{\fontsize{6}{7}\selectfont(0.5)} & \textbf{$+$7.84}\,{\fontsize{6}{7}\selectfont(0.56)} & \textbf{$+$14.4}\,{\fontsize{6}{7}\selectfont(0.5)} & \textbf{$+$9.21}\,{\fontsize{6}{7}\selectfont(0.46)}\\
Household power & 256 & \textbf{$+$8.59}\,{\fontsize{6}{7}\selectfont(0.13)} & \textbf{$+$7.43}\,{\fontsize{6}{7}\selectfont(0.16)} & \textbf{$+$6.16}\,{\fontsize{6}{7}\selectfont(0.29)} & \textbf{$+$7.80}\,{\fontsize{6}{7}\selectfont(0.13)} & \textbf{$+$5.62}\,{\fontsize{6}{7}\selectfont(0.29)}\\
\midrule
\multicolumn{7}{l}{\emph{Development datasets}}\\
SIFT 1M & 1024 & \textbf{$+$4.37}\,{\fontsize{6}{7}\selectfont(0.07)} & \textbf{$+$2.82}\,{\fontsize{6}{7}\selectfont(0.05)} & \textbf{$+$1.91}\,{\fontsize{6}{7}\selectfont(0.02)} & \textbf{$+$4.16}\,{\fontsize{6}{7}\selectfont(0.09)} & \textbf{$+$2.07}\,{\fontsize{6}{7}\selectfont(0.06)}\\
SIFT 1M & 256 & \textbf{$+$5.40}\,{\fontsize{6}{7}\selectfont(0.04)} & \textbf{$+$3.38}\,{\fontsize{6}{7}\selectfont(0.02)} & \textbf{$+$2.42}\,{\fontsize{6}{7}\selectfont(0.03)} & \textbf{$+$5.27}\,{\fontsize{6}{7}\selectfont(0.03)} & \textbf{$+$2.43}\,{\fontsize{6}{7}\selectfont(0.03)}\\
SIFT, PCA-16 & 1024 & \textbf{$+$0.200}\,{\fontsize{6}{7}\selectfont(0.003)} & \textbf{$+$0.149}\,{\fontsize{6}{7}\selectfont(0.004)} & \textbf{$+$0.122}\,{\fontsize{6}{7}\selectfont(0.004)} & \textbf{$+$0.210}\,{\fontsize{6}{7}\selectfont(0.003)} & \textbf{$+$0.128}\,{\fontsize{6}{7}\selectfont(0.004)}\\
MSD & 256 & \textbf{$+$0.757}\,{\fontsize{6}{7}\selectfont(0.025)} & \textbf{$+$0.560}\,{\fontsize{6}{7}\selectfont(0.011)} & \textbf{$+$0.408}\,{\fontsize{6}{7}\selectfont(0.032)} & \textbf{$+$0.813}\,{\fontsize{6}{7}\selectfont(0.016)} & \textbf{$+$0.526}\,{\fontsize{6}{7}\selectfont(0.006)}\\
Corel & 64 & \textbf{$+$0.298}\,{\fontsize{6}{7}\selectfont(0.020)} & \textbf{$+$0.207}\,{\fontsize{6}{7}\selectfont(0.019)} & \textbf{$+$0.157}\,{\fontsize{6}{7}\selectfont(0.013)} & \textbf{$+$0.353}\,{\fontsize{6}{7}\selectfont(0.021)} & \textbf{$+$0.188}\,{\fontsize{6}{7}\selectfont(0.025)}\\
Covertype$^\dagger$ & 256 & \textbf{$+$12.7}\,{\fontsize{6}{7}\selectfont(0.6)} & \textbf{$+$7.73}\,{\fontsize{6}{7}\selectfont(0.64)} & \textbf{$+$5.68}\,{\fontsize{6}{7}\selectfont(0.64)} & \textbf{$+$2.39}\,{\fontsize{6}{7}\selectfont(0.06)} & \textbf{$+$1.37}\,{\fontsize{6}{7}\selectfont(0.05)}\\
KDD Cup 99$^\dagger$ & 256 & \textbf{$+$65.4}\,{\fontsize{6}{7}\selectfont(4.0)} & \textbf{$+$42.1}\,{\fontsize{6}{7}\selectfont(2.7)} & \textbf{$+$27.9}\,{\fontsize{6}{7}\selectfont(1.3)} & \textbf{$+$13.7}\,{\fontsize{6}{7}\selectfont(1.2)} & \textbf{$+$8.55}\,{\fontsize{6}{7}\selectfont(0.60)}\\
US Census 1990$^\dagger$ & 256 & \textbf{$+$66.3}\,{\fontsize{6}{7}\selectfont(0.8)} & \textbf{$+$42.1}\,{\fontsize{6}{7}\selectfont(1.7)} & \textbf{$+$31.2}\,{\fontsize{6}{7}\selectfont(1.5)} & \textbf{$+$25.4}\,{\fontsize{6}{7}\selectfont(0.5)} & \textbf{$+$15.7}\,{\fontsize{6}{7}\selectfont(0.7)}\\
Shuttle & 64 & \textbf{$+$5.16}\,{\fontsize{6}{7}\selectfont(0.12)} & \textbf{$+$4.28}\,{\fontsize{6}{7}\selectfont(0.21)} & \textbf{$+$3.06}\,{\fontsize{6}{7}\selectfont(0.16)} & \textbf{$+$4.40}\,{\fontsize{6}{7}\selectfont(0.12)} & \textbf{$+$2.27}\,{\fontsize{6}{7}\selectfont(0.11)}\\
Synthetic uneven & 256 & \textbf{$+$1.32}\,{\fontsize{6}{7}\selectfont(0.12)} & \textbf{$+$2.26}\,{\fontsize{6}{7}\selectfont(0.08)} & \textbf{$+$2.27}\,{\fontsize{6}{7}\selectfont(0.09)} & \textbf{$+$1.40}\,{\fontsize{6}{7}\selectfont(0.13)} & \textbf{$+$2.32}\,{\fontsize{6}{7}\selectfont(0.10)}\\
Synth. uneven, overlap & 256 & \textbf{$+$0.180}\,{\fontsize{6}{7}\selectfont(0.017)} & \textbf{$+$0.326}\,{\fontsize{6}{7}\selectfont(0.024)} & \textbf{$+$0.487}\,{\fontsize{6}{7}\selectfont(0.025)} & \textbf{$+$0.204}\,{\fontsize{6}{7}\selectfont(0.014)} & \textbf{$+$0.334}\,{\fontsize{6}{7}\selectfont(0.027)}\\
\bottomrule\end{tabular}
\caption{\ours{} minus further existing methods at equal passes, held-out rows; as \cref{tab:equal}, with five seeds and unadjusted tests. Incremental EM was not run at 10 passes. Datasets marked $\dagger$ have one-hot columns, and their held-out means can be decided by a few rows (\cref{app:onehot}); their entries are computed on the fixed training subsample.}\label{tab:equalmore}
\end{table}

%% file: tables/equal_size.tex
\begin{table}[tp]\centering\footnotesize\setlength{\tabcolsep}{2.5pt}
\begin{tabular}{lrrrrrrr}\toprule
 &  & \multicolumn{3}{c}{Size rule} & \multicolumn{3}{c}{Online EM + size rule}\\\cmidrule(lr){3-5}\cmidrule(lr){6-8}
Dataset & $K$ & $T=2$ & $T=5$ & $T=10$ & $T=2$ & $T=5$ & $T=10$\\\midrule
\multicolumn{8}{l}{\emph{Held-out datasets}}\\
GloVe-100 & 1024 & \textbf{$+$0.111}\,{\fontsize{6}{7}\selectfont(0.006)} & \textbf{$+$0.208}\,{\fontsize{6}{7}\selectfont(0.006)} & \textbf{$+$0.165}\,{\fontsize{6}{7}\selectfont(0.006)} & \textbf{$+$0.241}\,{\fontsize{6}{7}\selectfont(0.009)} & \textbf{$+$0.320}\,{\fontsize{6}{7}\selectfont(0.006)} & \textbf{$+$0.323}\,{\fontsize{6}{7}\selectfont(0.006)}\\
GloVe-100 & 256 & \textbf{$+$0.162}\,{\fontsize{6}{7}\selectfont(0.010)} & \textbf{$+$0.133}\,{\fontsize{6}{7}\selectfont(0.006)} & \textbf{$+$0.129}\,{\fontsize{6}{7}\selectfont(0.006)} & \textbf{$+$0.505}\,{\fontsize{6}{7}\selectfont(0.030)} & \textbf{$+$0.371}\,{\fontsize{6}{7}\selectfont(0.016)} & \textbf{$+$0.256}\,{\fontsize{6}{7}\selectfont(0.015)}\\
DEEP 1M & 1024 & \textbf{$+$0.296}\,{\fontsize{6}{7}\selectfont(0.009)} & \textbf{$+$0.263}\,{\fontsize{6}{7}\selectfont(0.009)} & \textbf{$+$0.264}\,{\fontsize{6}{7}\selectfont(0.013)} & \textbf{$+$0.340}\,{\fontsize{6}{7}\selectfont(0.026)} & \textbf{$+$0.291}\,{\fontsize{6}{7}\selectfont(0.021)} & \textbf{$+$0.233}\,{\fontsize{6}{7}\selectfont(0.023)}\\
DEEP 1M & 256 & \textbf{$+$0.154}\,{\fontsize{6}{7}\selectfont(0.010)} & \textbf{$+$0.149}\,{\fontsize{6}{7}\selectfont(0.009)} & \textbf{$+$0.121}\,{\fontsize{6}{7}\selectfont(0.011)} & \textbf{$+$0.398}\,{\fontsize{6}{7}\selectfont(0.028)} & \textbf{$+$0.230}\,{\fontsize{6}{7}\selectfont(0.018)} & \textbf{$+$0.206}\,{\fontsize{6}{7}\selectfont(0.018)}\\
DEEP 1M & 4096 & $-$0.082\,{\fontsize{6}{7}\selectfont(0.029)} & \textbf{$+$0.217}\,{\fontsize{6}{7}\selectfont(0.005)} & \textbf{$+$0.190}\,{\fontsize{6}{7}\selectfont(0.014)} & -- & -- & --\\
DEEP 10M & 1024 & \textbf{$+$0.241}\,{\fontsize{6}{7}\selectfont(0.012)} & \textbf{$+$0.252}\,{\fontsize{6}{7}\selectfont(0.006)} & \textbf{$+$0.268}\,{\fontsize{6}{7}\selectfont(0.005)} & -- & -- & --\\
MNIST, PCA-50 & 100 & \textbf{$+$0.356}\,{\fontsize{6}{7}\selectfont(0.026)} & \textbf{$+$0.291}\,{\fontsize{6}{7}\selectfont(0.032)} & \textbf{$+$0.202}\,{\fontsize{6}{7}\selectfont(0.032)} & \textbf{$+$0.315}\,{\fontsize{6}{7}\selectfont(0.029)} & \textbf{$+$0.231}\,{\fontsize{6}{7}\selectfont(0.042)} & \textbf{$+$0.248}\,{\fontsize{6}{7}\selectfont(0.046)}\\
MSD, PCA-25 & 50 & $+$0.001\,{\fontsize{6}{7}\selectfont(0.004)} & $+$0.002\,{\fontsize{6}{7}\selectfont(0.001)} & $-$0.004\,{\fontsize{6}{7}\selectfont(0.005)} & \textbf{$+$0.092}\,{\fontsize{6}{7}\selectfont(0.006)} & \textbf{$+$0.053}\,{\fontsize{6}{7}\selectfont(0.004)} & $+$0.029\,{\fontsize{6}{7}\selectfont(0.011)}\\
HIGGS (98k) & 150 & \textbf{$-$0.525}\,{\fontsize{6}{7}\selectfont(0.137)} & \textbf{$-$1.43}\,{\fontsize{6}{7}\selectfont(0.20)} & \textbf{$-$1.19}\,{\fontsize{6}{7}\selectfont(0.27)} & $-$0.179\,{\fontsize{6}{7}\selectfont(0.332)} & $-$0.103\,{\fontsize{6}{7}\selectfont(0.105)} & $-$0.515\,{\fontsize{6}{7}\selectfont(0.234)}\\
SensIT & 100 & \textbf{$+$1.30}\,{\fontsize{6}{7}\selectfont(0.10)} & \textbf{$+$0.704}\,{\fontsize{6}{7}\selectfont(0.127)} & \textbf{$+$0.586}\,{\fontsize{6}{7}\selectfont(0.064)} & \textbf{$+$1.81}\,{\fontsize{6}{7}\selectfont(0.31)} & \textbf{$+$1.55}\,{\fontsize{6}{7}\selectfont(0.24)} & \textbf{$+$1.37}\,{\fontsize{6}{7}\selectfont(0.21)}\\
Household power & 256 & \textbf{$+$0.358}\,{\fontsize{6}{7}\selectfont(0.091)} & \textbf{$+$0.299}\,{\fontsize{6}{7}\selectfont(0.080)} & $+$0.200\,{\fontsize{6}{7}\selectfont(0.119)} & \textbf{$+$5.01}\,{\fontsize{6}{7}\selectfont(0.24)} & \textbf{$+$2.97}\,{\fontsize{6}{7}\selectfont(0.24)} & \textbf{$+$1.66}\,{\fontsize{6}{7}\selectfont(0.19)}\\
\midrule
\multicolumn{8}{l}{\emph{Development datasets}}\\
SIFT 1M & 1024 & \textbf{$+$0.335}\,{\fontsize{6}{7}\selectfont(0.022)} & \textbf{$+$0.235}\,{\fontsize{6}{7}\selectfont(0.023)} & $+$0.015\,{\fontsize{6}{7}\selectfont(0.013)} & \textbf{$+$0.159}\,{\fontsize{6}{7}\selectfont(0.039)} & \textbf{$+$0.201}\,{\fontsize{6}{7}\selectfont(0.027)} & \textbf{$+$0.134}\,{\fontsize{6}{7}\selectfont(0.021)}\\
SIFT 1M & 256 & \textbf{$+$0.170}\,{\fontsize{6}{7}\selectfont(0.023)} & \textbf{$+$0.067}\,{\fontsize{6}{7}\selectfont(0.009)} & \textbf{$+$0.038}\,{\fontsize{6}{7}\selectfont(0.013)} & \textbf{$+$0.798}\,{\fontsize{6}{7}\selectfont(0.027)} & \textbf{$+$0.409}\,{\fontsize{6}{7}\selectfont(0.047)} & \textbf{$+$0.372}\,{\fontsize{6}{7}\selectfont(0.047)}\\
SIFT 1M & 4096 & \textbf{$+$0.705}\,{\fontsize{6}{7}\selectfont(0.060)} & \textbf{$+$0.412}\,{\fontsize{6}{7}\selectfont(0.014)} & \textbf{$+$0.371}\,{\fontsize{6}{7}\selectfont(0.034)} & -- & -- & --\\
SIFT, PCA-16 & 1024 & \textbf{$+$0.005}\,{\fontsize{6}{7}\selectfont(0.001)} & \textbf{$+$0.005}\,{\fontsize{6}{7}\selectfont(0.001)} & \textbf{$+$0.004}\,{\fontsize{6}{7}\selectfont(0.001)} & \textbf{$+$0.044}\,{\fontsize{6}{7}\selectfont(0.002)} & \textbf{$+$0.043}\,{\fontsize{6}{7}\selectfont(0.002)} & \textbf{$+$0.041}\,{\fontsize{6}{7}\selectfont(0.001)}\\
MSD & 256 & $-$0.004\,{\fontsize{6}{7}\selectfont(0.013)} & $+$0.020\,{\fontsize{6}{7}\selectfont(0.012)} & $+$0.015\,{\fontsize{6}{7}\selectfont(0.014)} & \textbf{$+$0.319}\,{\fontsize{6}{7}\selectfont(0.019)} & \textbf{$+$0.202}\,{\fontsize{6}{7}\selectfont(0.017)} & \textbf{$+$0.083}\,{\fontsize{6}{7}\selectfont(0.019)}\\
Corel & 64 & \textbf{$+$0.047}\,{\fontsize{6}{7}\selectfont(0.011)} & $+$0.024\,{\fontsize{6}{7}\selectfont(0.008)} & $+$0.024\,{\fontsize{6}{7}\selectfont(0.009)} & \textbf{$+$0.128}\,{\fontsize{6}{7}\selectfont(0.017)} & \textbf{$+$0.100}\,{\fontsize{6}{7}\selectfont(0.012)} & \textbf{$+$0.080}\,{\fontsize{6}{7}\selectfont(0.011)}\\
Covertype$^\dagger$ & 256 & $+$135.9\,{\fontsize{6}{7}\selectfont(135.0)} & \textbf{$+$0.742}\,{\fontsize{6}{7}\selectfont(0.072)} & \textbf{$+$0.751}\,{\fontsize{6}{7}\selectfont(0.054)} & \textbf{$+$1.08}\,{\fontsize{6}{7}\selectfont(0.04)} & \textbf{$+$0.672}\,{\fontsize{6}{7}\selectfont(0.037)} & \textbf{$+$0.549}\,{\fontsize{6}{7}\selectfont(0.042)}\\
KDD Cup 99$^\dagger$ & 256 & \textbf{$+$3.95}\,{\fontsize{6}{7}\selectfont(0.27)} & \textbf{$+$3.60}\,{\fontsize{6}{7}\selectfont(0.21)} & \textbf{$+$3.66}\,{\fontsize{6}{7}\selectfont(0.09)} & \textbf{$+$6.67}\,{\fontsize{6}{7}\selectfont(0.32)} & $+$1146\,{\fontsize{6}{7}\selectfont(1141)} & \textbf{$+$4.93}\,{\fontsize{6}{7}\selectfont(0.36)}\\
US Census 1990$^\dagger$ & 256 & \textbf{$+$3.36}\,{\fontsize{6}{7}\selectfont(0.23)} & \textbf{$+$4.33}\,{\fontsize{6}{7}\selectfont(0.20)} & \textbf{$+$4.70}\,{\fontsize{6}{7}\selectfont(0.20)} & \textbf{$+$11.5}\,{\fontsize{6}{7}\selectfont(0.3)} & \textbf{$+$5.99}\,{\fontsize{6}{7}\selectfont(0.32)} & \textbf{$+$4.28}\,{\fontsize{6}{7}\selectfont(0.13)}\\
Shuttle & 64 & $+$0.062\,{\fontsize{6}{7}\selectfont(0.110)} & $-$0.051\,{\fontsize{6}{7}\selectfont(0.113)} & $-$0.068\,{\fontsize{6}{7}\selectfont(0.142)} & \textbf{$+$0.968}\,{\fontsize{6}{7}\selectfont(0.211)} & \textbf{$+$0.687}\,{\fontsize{6}{7}\selectfont(0.080)} & \textbf{$+$0.382}\,{\fontsize{6}{7}\selectfont(0.101)}\\
Synthetic uneven & 256 & \textbf{$+$1.19}\,{\fontsize{6}{7}\selectfont(0.10)} & \textbf{$+$2.13}\,{\fontsize{6}{7}\selectfont(0.05)} & \textbf{$+$2.13}\,{\fontsize{6}{7}\selectfont(0.05)} & \textbf{$+$1.31}\,{\fontsize{6}{7}\selectfont(0.11)} & \textbf{$+$2.28}\,{\fontsize{6}{7}\selectfont(0.08)} & \textbf{$+$2.31}\,{\fontsize{6}{7}\selectfont(0.08)}\\
Synth. uneven, overlap & 256 & \textbf{$+$0.143}\,{\fontsize{6}{7}\selectfont(0.006)} & \textbf{$+$0.287}\,{\fontsize{6}{7}\selectfont(0.009)} & \textbf{$+$0.438}\,{\fontsize{6}{7}\selectfont(0.021)} & \textbf{$+$0.185}\,{\fontsize{6}{7}\selectfont(0.012)} & \textbf{$+$0.366}\,{\fontsize{6}{7}\selectfont(0.014)} & \textbf{$+$0.533}\,{\fontsize{6}{7}\selectfont(0.019)}\\
\bottomrule\end{tabular}
\caption{\ours{} minus the two arms that use the size rule of e-means, at equal passes, held-out rows; as \cref{tab:equal}. \emph{Size rule}: \ours{} with the size rule in place of its revival rule (ten seeds, Holm-adjusted tests). \emph{Online EM + size rule}: the control arm (five seeds, unadjusted tests). Datasets marked $\dagger$ have one-hot columns, and their held-out means can be decided by a few rows (\cref{app:onehot}); their entries are computed on the fixed training subsample.}\label{tab:size}
\end{table}

%% file: tables/baseb.tex
\begin{table}[tp]\centering\footnotesize\setlength{\tabcolsep}{2.5pt}
\begin{tabular}{lrrrrrr}\toprule
 & & \multicolumn{3}{c}{Baseline B (subsample EM + one full step)} & \multicolumn{2}{c}{sEM-vr (4 passes)}\\\cmidrule(lr){3-5}\cmidrule(lr){6-7}
Dataset & $K$ & passes & ours at $T$ & ours minus B & ours ($T=3$) minus it & clipped\\\midrule
\multicolumn{7}{l}{\emph{Held-out datasets}}\\
GloVe-100 & 1024 & 20.2 & 15--20 & \textbf{$+$0.361}\,{\fontsize{6}{7}\selectfont(0.008)} & \textbf{$+$1.33}\,{\fontsize{6}{7}\selectfont(0.01)} & 2842\\
GloVe-100 & 256 & 5.3 & 3--5 & \textbf{$+$0.268}\,{\fontsize{6}{7}\selectfont(0.011)} & \textbf{$+$0.841}\,{\fontsize{6}{7}\selectfont(0.034)} & 102\\
DEEP 1M & 1024 & 29.7 & 20 & \textbf{$+$0.489}\,{\fontsize{6}{7}\selectfont(0.009)} & \textbf{$+$2.09}\,{\fontsize{6}{7}\selectfont(0.05)} & 913\\
DEEP 1M & 256 & 7.8 & 5 & \textbf{$+$0.284}\,{\fontsize{6}{7}\selectfont(0.006)} & \textbf{$+$1.02}\,{\fontsize{6}{7}\selectfont(0.03)} & 38\\
MNIST, PCA-50 & 100 & 32.2 & 20 & \textbf{$+$0.335}\,{\fontsize{6}{7}\selectfont(0.042)} & \textbf{$+$3.98}\,{\fontsize{6}{7}\selectfont(0.12)} & 296\\
MSD, PCA-25 & 50 & 2.4 & 2 & \textbf{$+$0.080}\,{\fontsize{6}{7}\selectfont(0.011)} & \textbf{$+$0.260}\,{\fontsize{6}{7}\selectfont(0.011)} & 19\\
HIGGS (98k) & 150 & 36.9 & 20 & \textbf{$+$1.18}\,{\fontsize{6}{7}\selectfont(0.29)} & \textbf{$+$11.3}\,{\fontsize{6}{7}\selectfont(0.3)} & 1279\\
SensIT & 100 & 36.9 & 20 & \textbf{$+$3.19}\,{\fontsize{6}{7}\selectfont(0.13)} & \textbf{$+$82.1}\,{\fontsize{6}{7}\selectfont(5.6)} & 1070\\
Household power & 256 & 4.3 & 3 & \textbf{$+$1.10}\,{\fontsize{6}{7}\selectfont(0.08)} & \textbf{$+$7.23}\,{\fontsize{6}{7}\selectfont(0.14)} & 647\\
\midrule
\multicolumn{7}{l}{\emph{Development datasets}}\\
SIFT 1M & 1024 & 31.4 & 20 & \textbf{$+$1.40}\,{\fontsize{6}{7}\selectfont(0.04)} & \textbf{$+$38.4}\,{\fontsize{6}{7}\selectfont(0.4)} & 10346\\
SIFT 1M & 256 & 8.6 & 5 & \textbf{$+$1.66}\,{\fontsize{6}{7}\selectfont(0.03)} & \textbf{$+$29.3}\,{\fontsize{6}{7}\selectfont(0.2)} & 1430\\
SIFT, PCA-16 & 1024 & 15.1 & 15 & \textbf{$+$0.075}\,{\fontsize{6}{7}\selectfont(0.004)} & \textbf{$+$0.067}\,{\fontsize{6}{7}\selectfont(0.002)} & 33\\
MSD & 256 & 15.6 & 10--15 & \textbf{$+$0.329}\,{\fontsize{6}{7}\selectfont(0.033)} & \textbf{$+$2.69}\,{\fontsize{6}{7}\selectfont(0.11)} & 896\\
Corel & 64 & 21.9 & 20 & \textbf{$+$0.097}\,{\fontsize{6}{7}\selectfont(0.009)} & \textbf{$+$1.33}\,{\fontsize{6}{7}\selectfont(0.27)} & 44\\
Covertype$^\dagger$ & 256 & 7.4 & 5 & \textbf{$+$0.729}\,{\fontsize{6}{7}\selectfont(0.065)} & \textbf{$+$8.42}\,{\fontsize{6}{7}\selectfont(0.76)} & 2090\\
KDD Cup 99$^\dagger$ & 256 & 4.4 & 3 & \textbf{$+$8.48}\,{\fontsize{6}{7}\selectfont(0.33)} & \textbf{$+$3469}\,{\fontsize{6}{7}\selectfont(1247)} & 2238\\
US Census 1990$^\dagger$ & 256 & 2.3 & 1--2 & $+$9.19\,{\fontsize{6}{7}\selectfont(14.72)} & \textbf{$+$65.2}\,{\fontsize{6}{7}\selectfont(2.7)} & 2348\\
Shuttle & 64 & 24.3 & 15--20 & \textbf{$+$1.24}\,{\fontsize{6}{7}\selectfont(0.25)} & \textbf{$+$8.51}\,{\fontsize{6}{7}\selectfont(0.39)} & 333\\
Synthetic uneven & 256 & 6.2 & 5 & \textbf{$+$2.08}\,{\fontsize{6}{7}\selectfont(0.09)} & \textbf{$+$3.44}\,{\fontsize{6}{7}\selectfont(0.20)} & 593\\
Synth. uneven, overlap & 256 & 6.6 & 5 & \textbf{$+$0.318}\,{\fontsize{6}{7}\selectfont(0.016)} & \textbf{$+$0.369}\,{\fontsize{6}{7}\selectfont(0.017)} & 308\\
\bottomrule\end{tabular}
\caption{Two arms whose budgets are not on the method's grid, held-out rows. Baseline B: its passes (median over seeds), the largest budget $T$ of the method not exceeding B's passes in the same seed (a range where seeds differ), and the paired difference. Variance-reduced stochastic EM uses 4 passes and is compared with the method at 3; \emph{clipped} is the median number of component masses that became non-positive and had to be reset (negative variances, which the M-step clamps, are not counted). Bold: paired $t$-test, $p<0.05$, unadjusted. Neither arm was run at $K=4096$ or with ten million rows (reduced arm sets), and B is skipped where its subsample would be the whole training set. Datasets marked $\dagger$ have one-hot columns, and their held-out means can be decided by a few rows (\cref{app:onehot}); their entries are computed on the fixed training subsample.}\label{tab:baseb}
\end{table}

%% file: tables/significance.tex
\begin{table}[tp]\centering\footnotesize\setlength{\tabcolsep}{2.5pt}
\begin{tabular}{llrrrr}\toprule
\ours{} against & $T$ & ahead ($t$) & behind ($t$) & ahead / behind (signed-rank) & across datasets\\\midrule
\multicolumn{6}{l}{\emph{Held-out combinations}}\\
EM at the conventional stop & 2 & 8 of 11 & 3 & 7 / 2 of 9 & $4/7$, $p=0.688$\\
 & 5 & 10 of 11 & 0 & 8 / 0 of 9 & $7/7$, $p=0.0156$\\
 & 10 & 10 of 11 & 0 & 8 / 0 of 9 & $7/7$, $p=0.0156$\\
\addlinespace
e-means + EM steps & 2 & 11 of 11 & 0 & 9 / 0 of 9 & $7/7$, $p=0.0156$\\
 & 5 & 11 of 11 & 0 & 9 / 0 of 9 & $7/7$, $p=0.0156$\\
\addlinespace
Online EM (tuned) & 2 & 10 of 10 & 0 & 9 / 0 of 9 & $7/7$, $p=0.0156$\\
 & 5 & 10 of 10 & 0 & 9 / 0 of 9 & $7/7$, $p=0.0156$\\
 & 10 & 10 of 10 & 0 & 9 / 0 of 9 & $7/7$, $p=0.0156$\\
\addlinespace
Size rule & 2 & 8 of 11 & 1 & 7 / 1 of 9 & $6/7$, $p=0.219$\\
 & 5 & 9 of 11 & 1 & 7 / 1 of 9 & $6/7$, $p=0.297$\\
 & 10 & 8 of 11 & 1 & 6 / 1 of 9 & $5/7$, $p=0.375$\\
\midrule
\multicolumn{6}{l}{\emph{Held-out and development combinations}}\\
EM at the conventional stop & 2 & 13 of 23 & 8 & 12 / 6 of 20 & $9/15$, $p=0.107$\\
 & 5 & 18 of 23 & 2 & 15 / 2 of 20 & $14/15$, $p=0.000305$\\
 & 10 & 18 of 23 & 1 & 15 / 1 of 20 & $14/15$, $p=0.000122$\\
\addlinespace
e-means + EM steps & 2 & 23 of 23 & 0 & 20 / 0 of 20 & $15/15$, $p=6.1e-05$\\
 & 5 & 23 of 23 & 0 & 20 / 0 of 20 & $15/15$, $p=6.1e-05$\\
\addlinespace
Online EM (tuned) & 2 & 21 of 21 & 0 & 20 / 0 of 20 & $15/15$, $p=6.1e-05$\\
 & 5 & 21 of 21 & 0 & 20 / 0 of 20 & $15/15$, $p=6.1e-05$\\
 & 10 & 21 of 21 & 0 & 20 / 0 of 20 & $15/15$, $p=6.1e-05$\\
\addlinespace
Size rule & 2 & 17 of 23 & 1 & 16 / 1 of 20 & $13/15$, $p=0.00336$\\
 & 5 & 18 of 23 & 1 & 15 / 1 of 20 & $13/15$, $p=0.00836$\\
 & 10 & 16 of 23 & 1 & 13 / 1 of 20 & $13/15$, $p=0.00836$\\
\addlinespace
\bottomrule\end{tabular}
\caption{Significance of the headline comparisons. \emph{Ahead} and \emph{behind}: number of combinations of dataset and $K$ in which the method is significantly above or below the alternative, at equal passes $T$ or, for exact EM, at its conventional stop (two-sided, $p<0.05$ after Holm adjustment within the family of the combination of up to eleven comparisons), by the paired $t$-test and by the exact Wilcoxon signed-rank test over seeds; the signed-rank test is run only in combinations with at least six seeds. \emph{Across datasets}: one value per dataset, the mean over its combinations of the per-combination mean difference (combinations that share rows are one dataset: several $K$, a PCA projection of the same rows, DEEP with one and with ten million rows); the entry is the number of datasets in which that value is positive and the exact signed-rank test of the values.}\label{tab:sig}
\end{table}

%% file: tables/ablate_parts.tex
\begin{table}[tp]\centering\footnotesize\setlength{\tabcolsep}{2.5pt}
\begin{tabular}{lrrrrrrr}\toprule
 &  & \multicolumn{3}{c}{No revival} & \multicolumn{3}{c}{No closing step}\\\cmidrule(lr){3-5}\cmidrule(lr){6-8}
Dataset & $K$ & $T=2$ & $T=5$ & $T=10$ & $T=2$ & $T=5$ & $T=10$\\\midrule
\multicolumn{8}{l}{\emph{Held-out datasets}}\\
GloVe-100 & 1024 & \textbf{$+$0.826}\,{\fontsize{6}{7}\selectfont(0.011)} & \textbf{$+$1.07}\,{\fontsize{6}{7}\selectfont(0.01)} & \textbf{$+$0.444}\,{\fontsize{6}{7}\selectfont(0.017)} & \textbf{$-$0.125}\,{\fontsize{6}{7}\selectfont(0.005)} & \textbf{$+$0.005}\,{\fontsize{6}{7}\selectfont(0.001)} & \textbf{$+$0.001}\,{\fontsize{6}{7}\selectfont(0.000)}\\
GloVe-100 & 256 & \textbf{$+$0.340}\,{\fontsize{6}{7}\selectfont(0.027)} & \textbf{$+$0.140}\,{\fontsize{6}{7}\selectfont(0.012)} & \textbf{$+$0.122}\,{\fontsize{6}{7}\selectfont(0.009)} & $+$0.002\,{\fontsize{6}{7}\selectfont(0.003)} & \textbf{$+$0.002}\,{\fontsize{6}{7}\selectfont(0.000)} & \textbf{$+$0.001}\,{\fontsize{6}{7}\selectfont(0.000)}\\
DEEP 1M & 1024 & \textbf{$+$0.874}\,{\fontsize{6}{7}\selectfont(0.021)} & \textbf{$+$0.595}\,{\fontsize{6}{7}\selectfont(0.028)} & \textbf{$+$0.303}\,{\fontsize{6}{7}\selectfont(0.024)} & $-$0.001\,{\fontsize{6}{7}\selectfont(0.002)} & $+$0.000\,{\fontsize{6}{7}\selectfont(0.002)} & $+$0.001\,{\fontsize{6}{7}\selectfont(0.001)}\\
DEEP 1M & 256 & \textbf{$+$0.220}\,{\fontsize{6}{7}\selectfont(0.032)} & \textbf{$+$0.138}\,{\fontsize{6}{7}\selectfont(0.017)} & \textbf{$+$0.086}\,{\fontsize{6}{7}\selectfont(0.007)} & $+$0.004\,{\fontsize{6}{7}\selectfont(0.005)} & $-$0.001\,{\fontsize{6}{7}\selectfont(0.003)} & \textbf{$+$0.002}\,{\fontsize{6}{7}\selectfont(0.000)}\\
MNIST, PCA-50 & 100 & \textbf{$+$0.906}\,{\fontsize{6}{7}\selectfont(0.083)} & \textbf{$+$0.824}\,{\fontsize{6}{7}\selectfont(0.104)} & \textbf{$+$1.02}\,{\fontsize{6}{7}\selectfont(0.09)} & $+$0.000\,{\fontsize{6}{7}\selectfont(0.004)} & \textbf{$+$0.004}\,{\fontsize{6}{7}\selectfont(0.001)} & $+$0.004\,{\fontsize{6}{7}\selectfont(0.002)}\\
MSD, PCA-25 & 50 & \textbf{$+$0.019}\,{\fontsize{6}{7}\selectfont(0.005)} & $+$0.012\,{\fontsize{6}{7}\selectfont(0.006)} & $-$0.004\,{\fontsize{6}{7}\selectfont(0.007)} & $-$0.001\,{\fontsize{6}{7}\selectfont(0.001)} & $+$0.000\,{\fontsize{6}{7}\selectfont(0.000)} & $+$0.000\,{\fontsize{6}{7}\selectfont(0.000)}\\
HIGGS (98k) & 150 & \textbf{$+$2.06}\,{\fontsize{6}{7}\selectfont(0.31)} & \textbf{$+$3.48}\,{\fontsize{6}{7}\selectfont(0.35)} & \textbf{$+$3.42}\,{\fontsize{6}{7}\selectfont(0.26)} & \textbf{$-$0.334}\,{\fontsize{6}{7}\selectfont(0.075)} & \textbf{$+$0.077}\,{\fontsize{6}{7}\selectfont(0.016)} & \textbf{$+$0.194}\,{\fontsize{6}{7}\selectfont(0.041)}\\
SensIT & 100 & \textbf{$+$7.47}\,{\fontsize{6}{7}\selectfont(0.53)} & \textbf{$+$7.44}\,{\fontsize{6}{7}\selectfont(0.62)} & \textbf{$+$5.50}\,{\fontsize{6}{7}\selectfont(0.57)} & $+$0.001\,{\fontsize{6}{7}\selectfont(0.019)} & \textbf{$+$0.031}\,{\fontsize{6}{7}\selectfont(0.003)} & \textbf{$+$0.006}\,{\fontsize{6}{7}\selectfont(0.002)}\\
Household power & 256 & \textbf{$+$3.46}\,{\fontsize{6}{7}\selectfont(0.14)} & \textbf{$+$3.73}\,{\fontsize{6}{7}\selectfont(0.18)} & \textbf{$+$2.86}\,{\fontsize{6}{7}\selectfont(0.18)} & $-$0.029\,{\fontsize{6}{7}\selectfont(0.020)} & $-$0.001\,{\fontsize{6}{7}\selectfont(0.002)} & \textbf{$+$0.001}\,{\fontsize{6}{7}\selectfont(0.000)}\\
\midrule
\multicolumn{8}{l}{\emph{Development datasets}}\\
SIFT 1M & 1024 & \textbf{$+$1.87}\,{\fontsize{6}{7}\selectfont(0.04)} & \textbf{$+$2.59}\,{\fontsize{6}{7}\selectfont(0.04)} & \textbf{$+$0.223}\,{\fontsize{6}{7}\selectfont(0.030)} & \textbf{$-$0.097}\,{\fontsize{6}{7}\selectfont(0.007)} & \textbf{$+$0.005}\,{\fontsize{6}{7}\selectfont(0.001)} & \textbf{$+$0.007}\,{\fontsize{6}{7}\selectfont(0.000)}\\
SIFT 1M & 256 & \textbf{$+$1.03}\,{\fontsize{6}{7}\selectfont(0.04)} & \textbf{$+$0.073}\,{\fontsize{6}{7}\selectfont(0.011)} & \textbf{$+$0.067}\,{\fontsize{6}{7}\selectfont(0.017)} & \textbf{$-$0.043}\,{\fontsize{6}{7}\selectfont(0.008)} & $+$0.002\,{\fontsize{6}{7}\selectfont(0.001)} & \textbf{$+$0.005}\,{\fontsize{6}{7}\selectfont(0.001)}\\
SIFT, PCA-16 & 1024 & \textbf{$+$0.009}\,{\fontsize{6}{7}\selectfont(0.002)} & \textbf{$+$0.005}\,{\fontsize{6}{7}\selectfont(0.001)} & \textbf{$+$0.008}\,{\fontsize{6}{7}\selectfont(0.000)} & \textbf{$-$0.006}\,{\fontsize{6}{7}\selectfont(0.001)} & $+$0.000\,{\fontsize{6}{7}\selectfont(0.000)} & \textbf{$+$0.001}\,{\fontsize{6}{7}\selectfont(0.000)}\\
MSD & 256 & \textbf{$+$0.653}\,{\fontsize{6}{7}\selectfont(0.022)} & \textbf{$+$0.316}\,{\fontsize{6}{7}\selectfont(0.018)} & \textbf{$+$0.125}\,{\fontsize{6}{7}\selectfont(0.022)} & \textbf{$+$0.008}\,{\fontsize{6}{7}\selectfont(0.002)} & $+$0.001\,{\fontsize{6}{7}\selectfont(0.001)} & $+$0.000\,{\fontsize{6}{7}\selectfont(0.000)}\\
Corel & 64 & \textbf{$+$0.107}\,{\fontsize{6}{7}\selectfont(0.021)} & \textbf{$+$0.059}\,{\fontsize{6}{7}\selectfont(0.014)} & $+$0.025\,{\fontsize{6}{7}\selectfont(0.018)} & \textbf{$+$0.005}\,{\fontsize{6}{7}\selectfont(0.001)} & $+$0.002\,{\fontsize{6}{7}\selectfont(0.001)} & \textbf{$+$0.003}\,{\fontsize{6}{7}\selectfont(0.000)}\\
Covertype$^\dagger$ & 256 & \textbf{$+$3.23}\,{\fontsize{6}{7}\selectfont(0.25)} & \textbf{$+$1.99}\,{\fontsize{6}{7}\selectfont(0.11)} & \textbf{$+$1.88}\,{\fontsize{6}{7}\selectfont(0.13)} & \textbf{$-$0.027}\,{\fontsize{6}{7}\selectfont(0.009)} & $-$0.006\,{\fontsize{6}{7}\selectfont(0.003)} & $-$0.002\,{\fontsize{6}{7}\selectfont(0.002)}\\
KDD Cup 99$^\dagger$ & 256 & \textbf{$+$10.2}\,{\fontsize{6}{7}\selectfont(0.4)} & \textbf{$+$11.0}\,{\fontsize{6}{7}\selectfont(0.7)} & \textbf{$+$9.69}\,{\fontsize{6}{7}\selectfont(0.66)} & $+$0.777\,{\fontsize{6}{7}\selectfont(0.849)} & $+$0.017\,{\fontsize{6}{7}\selectfont(0.010)} & $+$0.005\,{\fontsize{6}{7}\selectfont(0.007)}\\
US Census 1990$^\dagger$ & 256 & \textbf{$+$11.7}\,{\fontsize{6}{7}\selectfont(0.4)} & \textbf{$+$10.8}\,{\fontsize{6}{7}\selectfont(0.9)} & \textbf{$+$11.0}\,{\fontsize{6}{7}\selectfont(0.3)} & \textbf{$-$0.157}\,{\fontsize{6}{7}\selectfont(0.025)} & $-$0.022\,{\fontsize{6}{7}\selectfont(0.009)} & \textbf{$+$0.031}\,{\fontsize{6}{7}\selectfont(0.010)}\\
Shuttle & 64 & $+$0.698\,{\fontsize{6}{7}\selectfont(0.272)} & $+$0.216\,{\fontsize{6}{7}\selectfont(0.207)} & $+$0.217\,{\fontsize{6}{7}\selectfont(0.147)} & \textbf{$-$0.049}\,{\fontsize{6}{7}\selectfont(0.004)} & \textbf{$+$0.008}\,{\fontsize{6}{7}\selectfont(0.001)} & $-$0.002\,{\fontsize{6}{7}\selectfont(0.009)}\\
Synthetic uneven & 256 & \textbf{$+$1.26}\,{\fontsize{6}{7}\selectfont(0.13)} & \textbf{$+$2.18}\,{\fontsize{6}{7}\selectfont(0.08)} & \textbf{$+$2.20}\,{\fontsize{6}{7}\selectfont(0.11)} & $-$0.145\,{\fontsize{6}{7}\selectfont(0.058)} & $-$0.019\,{\fontsize{6}{7}\selectfont(0.016)} & $-$0.001\,{\fontsize{6}{7}\selectfont(0.001)}\\
Synth. uneven, overlap & 256 & \textbf{$+$0.173}\,{\fontsize{6}{7}\selectfont(0.010)} & \textbf{$+$0.286}\,{\fontsize{6}{7}\selectfont(0.014)} & \textbf{$+$0.458}\,{\fontsize{6}{7}\selectfont(0.027)} & \textbf{$-$0.029}\,{\fontsize{6}{7}\selectfont(0.004)} & $-$0.006\,{\fontsize{6}{7}\selectfont(0.004)} & $-$0.001\,{\fontsize{6}{7}\selectfont(0.001)}\\
\bottomrule\end{tabular}
\caption{\ours{} minus \ours{} with one ingredient removed, at equal passes, held-out rows; as \cref{tab:equal}, five seeds, unadjusted tests. Datasets marked $\dagger$ have one-hot columns, and their held-out means can be decided by a few rows (\cref{app:onehot}); their entries are computed on the fixed training subsample.}\label{tab:parts}
\end{table}

%% file: tables/ablations_T2.tex
\begin{table}[tp]\centering\footnotesize\setlength{\tabcolsep}{7pt}
\begin{tabular}{lrrr}\toprule
Variant & SIFT 1M, 1024 & SIFT, PCA-16, 1024 & MSD, 256\\\midrule
No warm-up correction & $-$0.073\,{\fontsize{6}{7}\selectfont(0.031)} & \textbf{$-$0.023}\,{\fontsize{6}{7}\selectfont(0.003)} & $-$0.001\,{\fontsize{6}{7}\selectfont(0.001)}\\
No moves in the last pass & \textbf{$-$0.253}\,{\fontsize{6}{7}\selectfont(0.025)} & \textbf{$-$0.004}\,{\fontsize{6}{7}\selectfont(0.001)} & $-$0.001\,{\fontsize{6}{7}\selectfont(0.001)}\\
Shrinkage 0 (default 16) & $+$0.044\,{\fontsize{6}{7}\selectfont(0.026)} & \textbf{$+$0.015}\,{\fontsize{6}{7}\selectfont(0.001)} & $+$0.033\,{\fontsize{6}{7}\selectfont(0.020)}\\
Shrinkage 64 & \textbf{$-$0.133}\,{\fontsize{6}{7}\selectfont(0.009)} & \textbf{$-$0.008}\,{\fontsize{6}{7}\selectfont(0.002)} & \textbf{$-$0.111}\,{\fontsize{6}{7}\selectfont(0.005)}\\
Minimum age 1 (default 5) & $+$0.000\,{\fontsize{6}{7}\selectfont(0.000)} & $+$0.000\,{\fontsize{6}{7}\selectfont(0.000)} & $+$0.000\,{\fontsize{6}{7}\selectfont(0.000)}\\
Minimum age 20 & $+$0.038\,{\fontsize{6}{7}\selectfont(0.020)} & $-$0.000\,{\fontsize{6}{7}\selectfont(0.000)} & $-$0.012\,{\fontsize{6}{7}\selectfont(0.008)}\\
Minimum half 2 (default 8) & $+$0.000\,{\fontsize{6}{7}\selectfont(0.000)} & $+$0.000\,{\fontsize{6}{7}\selectfont(0.000)} & $+$0.000\,{\fontsize{6}{7}\selectfont(0.000)}\\
Minimum half 32 & $+$0.009\,{\fontsize{6}{7}\selectfont(0.038)} & $-$0.000\,{\fontsize{6}{7}\selectfont(0.000)} & $-$0.003\,{\fontsize{6}{7}\selectfont(0.005)}\\
Check period 1 (default 5) & \textbf{$+$0.111}\,{\fontsize{6}{7}\selectfont(0.026)} & \textbf{$+$0.001}\,{\fontsize{6}{7}\selectfont(0.000)} & $+$0.019\,{\fontsize{6}{7}\selectfont(0.009)}\\
Check period 2 & $+$0.026\,{\fontsize{6}{7}\selectfont(0.034)} & \textbf{$+$0.001}\,{\fontsize{6}{7}\selectfont(0.000)} & \textbf{$+$0.022}\,{\fontsize{6}{7}\selectfont(0.008)}\\
Check period 10 & $-$0.059\,{\fontsize{6}{7}\selectfont(0.034)} & \textbf{$-$0.001}\,{\fontsize{6}{7}\selectfont(0.000)} & \textbf{$-$0.019}\,{\fontsize{6}{7}\selectfont(0.005)}\\
Check period 20 & \textbf{$-$0.100}\,{\fontsize{6}{7}\selectfont(0.024)} & \textbf{$-$0.001}\,{\fontsize{6}{7}\selectfont(0.000)} & \textbf{$-$0.123}\,{\fontsize{6}{7}\selectfont(0.008)}\\
Freed mass merged & $-$0.009\,{\fontsize{6}{7}\selectfont(0.048)} & $+$0.000\,{\fontsize{6}{7}\selectfont(0.000)} & $+$0.000\,{\fontsize{6}{7}\selectfont(0.000)}\\
Freed mass shared & $-$0.022\,{\fontsize{6}{7}\selectfont(0.030)} & $+$0.000\,{\fontsize{6}{7}\selectfont(0.000)} & $+$0.006\,{\fontsize{6}{7}\selectfont(0.004)}\\
Batch $\div4$ & \textbf{$+$0.128}\,{\fontsize{6}{7}\selectfont(0.027)} & $-$0.110\,{\fontsize{6}{7}\selectfont(0.094)} & $+$0.030\,{\fontsize{6}{7}\selectfont(0.014)}\\
Batch $\times4$ & \textbf{$-$1.40}\,{\fontsize{6}{7}\selectfont(0.04)} & \textbf{$-$0.011}\,{\fontsize{6}{7}\selectfont(0.001)} & \textbf{$-$0.293}\,{\fontsize{6}{7}\selectfont(0.013)}\\
Peak step $\div2$ & \textbf{$-$0.206}\,{\fontsize{6}{7}\selectfont(0.031)} & \textbf{$-$0.033}\,{\fontsize{6}{7}\selectfont(0.002)} & $-$0.016\,{\fontsize{6}{7}\selectfont(0.028)}\\
Peak step $\div4$ & \textbf{$-$1.26}\,{\fontsize{6}{7}\selectfont(0.04)} & -- & \textbf{$-$0.138}\,{\fontsize{6}{7}\selectfont(0.025)}\\
Peak step $\times2$ & -- & \textbf{$-$0.062}\,{\fontsize{6}{7}\selectfont(0.005)} & --\\
No closing step & \textbf{$+$0.097}\,{\fontsize{6}{7}\selectfont(0.007)} & \textbf{$+$0.006}\,{\fontsize{6}{7}\selectfont(0.001)} & \textbf{$-$0.008}\,{\fontsize{6}{7}\selectfont(0.002)}\\
Size rule & \textbf{$-$0.340}\,{\fontsize{6}{7}\selectfont(0.042)} & \textbf{$-$0.005}\,{\fontsize{6}{7}\selectfont(0.002)} & $+$0.016\,{\fontsize{6}{7}\selectfont(0.019)}\\
No revival & \textbf{$-$1.87}\,{\fontsize{6}{7}\selectfont(0.04)} & \textbf{$-$0.009}\,{\fontsize{6}{7}\selectfont(0.002)} & \textbf{$-$0.653}\,{\fontsize{6}{7}\selectfont(0.022)}\\
k-means++ initialization & $-$0.002\,{\fontsize{6}{7}\selectfont(0.059)} & \textbf{$+$0.005}\,{\fontsize{6}{7}\selectfont(0.001)} & $+$0.024\,{\fontsize{6}{7}\selectfont(0.013)}\\
\bottomrule\addlinespace[8pt]\toprule
Variant & Covertype$^\dagger$, 256 & Shuttle, 64 & Synthetic uneven, 256\\\midrule
No warm-up correction & $-$0.002\,{\fontsize{6}{7}\selectfont(0.005)} & \textbf{$-$1.78}\,{\fontsize{6}{7}\selectfont(0.57)} & $+$0.009\,{\fontsize{6}{7}\selectfont(0.008)}\\
No moves in the last pass & $+$0.022\,{\fontsize{6}{7}\selectfont(0.021)} & $-$0.045\,{\fontsize{6}{7}\selectfont(0.017)} & \textbf{$-$0.070}\,{\fontsize{6}{7}\selectfont(0.019)}\\
Shrinkage 0 (default 16) & $-$0.047\,{\fontsize{6}{7}\selectfont(0.041)} & \textbf{$+$1.08}\,{\fontsize{6}{7}\selectfont(0.04)} & $+$0.409\,{\fontsize{6}{7}\selectfont(0.160)}\\
Shrinkage 64 & \textbf{$-$0.315}\,{\fontsize{6}{7}\selectfont(0.056)} & $-$0.458\,{\fontsize{6}{7}\selectfont(0.198)} & \textbf{$-$0.242}\,{\fontsize{6}{7}\selectfont(0.061)}\\
Minimum age 1 (default 5) & $+$0.000\,{\fontsize{6}{7}\selectfont(0.000)} & $+$0.000\,{\fontsize{6}{7}\selectfont(0.000)} & $+$0.000\,{\fontsize{6}{7}\selectfont(0.000)}\\
Minimum age 20 & \textbf{$-$0.849}\,{\fontsize{6}{7}\selectfont(0.072)} & $-$0.055\,{\fontsize{6}{7}\selectfont(0.105)} & \textbf{$-$0.662}\,{\fontsize{6}{7}\selectfont(0.085)}\\
Minimum half 2 (default 8) & $-$0.001\,{\fontsize{6}{7}\selectfont(0.001)} & $+$0.035\,{\fontsize{6}{7}\selectfont(0.088)} & $+$0.132\,{\fontsize{6}{7}\selectfont(0.051)}\\
Minimum half 32 & $-$0.020\,{\fontsize{6}{7}\selectfont(0.015)} & $-$0.103\,{\fontsize{6}{7}\selectfont(0.156)} & \textbf{$-$0.194}\,{\fontsize{6}{7}\selectfont(0.061)}\\
Check period 1 (default 5) & $-$0.031\,{\fontsize{6}{7}\selectfont(0.026)} & $-$0.207\,{\fontsize{6}{7}\selectfont(0.127)} & $+$0.174\,{\fontsize{6}{7}\selectfont(0.077)}\\
Check period 2 & $-$0.025\,{\fontsize{6}{7}\selectfont(0.027)} & $-$0.042\,{\fontsize{6}{7}\selectfont(0.139)} & \textbf{$+$0.264}\,{\fontsize{6}{7}\selectfont(0.093)}\\
Check period 10 & \textbf{$-$0.114}\,{\fontsize{6}{7}\selectfont(0.033)} & $-$0.059\,{\fontsize{6}{7}\selectfont(0.102)} & \textbf{$-$0.321}\,{\fontsize{6}{7}\selectfont(0.061)}\\
Check period 20 & \textbf{$-$0.883}\,{\fontsize{6}{7}\selectfont(0.069)} & $-$0.278\,{\fontsize{6}{7}\selectfont(0.175)} & \textbf{$-$0.668}\,{\fontsize{6}{7}\selectfont(0.087)}\\
Freed mass merged & $-$0.000\,{\fontsize{6}{7}\selectfont(0.002)} & $-$0.021\,{\fontsize{6}{7}\selectfont(0.062)} & \textbf{$+$0.002}\,{\fontsize{6}{7}\selectfont(0.001)}\\
Freed mass shared & $+$0.002\,{\fontsize{6}{7}\selectfont(0.007)} & $-$0.187\,{\fontsize{6}{7}\selectfont(0.089)} & $+$0.091\,{\fontsize{6}{7}\selectfont(0.076)}\\
Batch $\div4$ & \textbf{$+$0.056}\,{\fontsize{6}{7}\selectfont(0.014)} & $+$0.012\,{\fontsize{6}{7}\selectfont(0.187)} & \textbf{$+$0.948}\,{\fontsize{6}{7}\selectfont(0.073)}\\
Batch $\times4$ & \textbf{$-$0.928}\,{\fontsize{6}{7}\selectfont(0.113)} & \textbf{$-$0.472}\,{\fontsize{6}{7}\selectfont(0.133)} & \textbf{$-$0.294}\,{\fontsize{6}{7}\selectfont(0.100)}\\
Peak step $\div2$ & $-$0.057\,{\fontsize{6}{7}\selectfont(0.029)} & \textbf{$-$0.529}\,{\fontsize{6}{7}\selectfont(0.121)} & \textbf{$+$0.897}\,{\fontsize{6}{7}\selectfont(0.076)}\\
Peak step $\div4$ & \textbf{$-$0.190}\,{\fontsize{6}{7}\selectfont(0.032)} & -- & \textbf{$+$0.947}\,{\fontsize{6}{7}\selectfont(0.086)}\\
Peak step $\times2$ & -- & \textbf{$+$0.643}\,{\fontsize{6}{7}\selectfont(0.225)} & --\\
No closing step & \textbf{$+$0.027}\,{\fontsize{6}{7}\selectfont(0.009)} & \textbf{$+$0.049}\,{\fontsize{6}{7}\selectfont(0.004)} & $+$0.145\,{\fontsize{6}{7}\selectfont(0.058)}\\
Size rule & $-$271.0\,{\fontsize{6}{7}\selectfont(270.1)} & $-$0.096\,{\fontsize{6}{7}\selectfont(0.167)} & \textbf{$-$1.14}\,{\fontsize{6}{7}\selectfont(0.14)}\\
No revival & \textbf{$-$3.23}\,{\fontsize{6}{7}\selectfont(0.25)} & $-$0.698\,{\fontsize{6}{7}\selectfont(0.272)} & \textbf{$-$1.26}\,{\fontsize{6}{7}\selectfont(0.13)}\\
k-means++ initialization & $-$0.012\,{\fontsize{6}{7}\selectfont(0.031)} & $+$0.172\,{\fontsize{6}{7}\selectfont(0.099)} & \textbf{$+$0.558}\,{\fontsize{6}{7}\selectfont(0.139)}\\
\bottomrule\end{tabular}
\caption{Ablations at $T=2$ on development data: variant minus default, held-out rows (training subsample for the dataset marked $\dagger$), nats per row; mean over five seeds, standard error in brackets; bold: paired $t$-test, $p<0.05$, unadjusted. Columns are dataset and $K$, in two panels. A dash marks a variant that was not run: the peak step was divided by four where it is at least $0.5$ and doubled where it is below. The k-means++ initialization costs $2+\lfloor\ln K\rfloor$ additional passes, which are not charged here.}\label{tab:abl2}
\end{table}

%% file: tables/ablations_T10.tex
\begin{table}[tp]\centering\footnotesize\setlength{\tabcolsep}{7pt}
\begin{tabular}{lrrr}\toprule
Variant & SIFT 1M, 1024 & SIFT, PCA-16, 1024 & MSD, 256\\\midrule
No warm-up correction & $+$0.000\,{\fontsize{6}{7}\selectfont(0.001)} & $+$0.000\,{\fontsize{6}{7}\selectfont(0.000)} & $+$0.000\,{\fontsize{6}{7}\selectfont(0.000)}\\
No moves in the last pass & $+$0.000\,{\fontsize{6}{7}\selectfont(0.000)} & $+$0.000\,{\fontsize{6}{7}\selectfont(0.000)} & $+$0.000\,{\fontsize{6}{7}\selectfont(0.000)}\\
Shrinkage 0 (default 16) & $-$0.006\,{\fontsize{6}{7}\selectfont(0.010)} & $+$0.003\,{\fontsize{6}{7}\selectfont(0.001)} & $-$0.004\,{\fontsize{6}{7}\selectfont(0.009)}\\
Shrinkage 64 & $-$0.026\,{\fontsize{6}{7}\selectfont(0.020)} & \textbf{$-$0.004}\,{\fontsize{6}{7}\selectfont(0.000)} & $+$0.002\,{\fontsize{6}{7}\selectfont(0.009)}\\
Minimum age 1 (default 5) & $+$0.000\,{\fontsize{6}{7}\selectfont(0.000)} & $+$0.000\,{\fontsize{6}{7}\selectfont(0.000)} & $+$0.000\,{\fontsize{6}{7}\selectfont(0.000)}\\
Minimum age 20 & $+$0.005\,{\fontsize{6}{7}\selectfont(0.021)} & $-$0.000\,{\fontsize{6}{7}\selectfont(0.000)} & $+$0.006\,{\fontsize{6}{7}\selectfont(0.018)}\\
Minimum half 2 (default 8) & $+$0.000\,{\fontsize{6}{7}\selectfont(0.000)} & $+$0.000\,{\fontsize{6}{7}\selectfont(0.000)} & $+$0.000\,{\fontsize{6}{7}\selectfont(0.000)}\\
Minimum half 32 & $-$0.008\,{\fontsize{6}{7}\selectfont(0.008)} & $+$0.000\,{\fontsize{6}{7}\selectfont(0.000)} & $+$0.000\,{\fontsize{6}{7}\selectfont(0.000)}\\
Check period 1 (default 5) & $+$0.014\,{\fontsize{6}{7}\selectfont(0.022)} & $-$0.001\,{\fontsize{6}{7}\selectfont(0.001)} & $+$0.002\,{\fontsize{6}{7}\selectfont(0.008)}\\
Check period 2 & $-$0.017\,{\fontsize{6}{7}\selectfont(0.031)} & $-$0.000\,{\fontsize{6}{7}\selectfont(0.001)} & $+$0.014\,{\fontsize{6}{7}\selectfont(0.018)}\\
Check period 10 & $-$0.031\,{\fontsize{6}{7}\selectfont(0.023)} & $-$0.000\,{\fontsize{6}{7}\selectfont(0.001)} & $-$0.001\,{\fontsize{6}{7}\selectfont(0.012)}\\
Check period 20 & $-$0.001\,{\fontsize{6}{7}\selectfont(0.020)} & \textbf{$-$0.001}\,{\fontsize{6}{7}\selectfont(0.000)} & $+$0.003\,{\fontsize{6}{7}\selectfont(0.018)}\\
Freed mass merged & $-$0.013\,{\fontsize{6}{7}\selectfont(0.013)} & $-$0.000\,{\fontsize{6}{7}\selectfont(0.001)} & $+$0.006\,{\fontsize{6}{7}\selectfont(0.003)}\\
Freed mass shared & $+$0.000\,{\fontsize{6}{7}\selectfont(0.017)} & $-$0.000\,{\fontsize{6}{7}\selectfont(0.000)} & $+$0.001\,{\fontsize{6}{7}\selectfont(0.003)}\\
Batch $\div4$ & $+$0.038\,{\fontsize{6}{7}\selectfont(0.028)} & $+$0.002\,{\fontsize{6}{7}\selectfont(0.002)} & $+$0.052\,{\fontsize{6}{7}\selectfont(0.020)}\\
Batch $\times4$ & \textbf{$-$1.46}\,{\fontsize{6}{7}\selectfont(0.04)} & \textbf{$-$0.009}\,{\fontsize{6}{7}\selectfont(0.002)} & \textbf{$-$0.208}\,{\fontsize{6}{7}\selectfont(0.013)}\\
Peak step $\div2$ & \textbf{$-$0.354}\,{\fontsize{6}{7}\selectfont(0.040)} & \textbf{$-$0.017}\,{\fontsize{6}{7}\selectfont(0.002)} & \textbf{$-$0.061}\,{\fontsize{6}{7}\selectfont(0.015)}\\
Peak step $\div4$ & \textbf{$-$1.15}\,{\fontsize{6}{7}\selectfont(0.04)} & -- & \textbf{$-$0.159}\,{\fontsize{6}{7}\selectfont(0.021)}\\
Peak step $\times2$ & -- & \textbf{$-$0.143}\,{\fontsize{6}{7}\selectfont(0.004)} & --\\
No closing step & \textbf{$-$0.007}\,{\fontsize{6}{7}\selectfont(0.000)} & \textbf{$-$0.001}\,{\fontsize{6}{7}\selectfont(0.000)} & $-$0.000\,{\fontsize{6}{7}\selectfont(0.000)}\\
Size rule & $-$0.021\,{\fontsize{6}{7}\selectfont(0.026)} & \textbf{$-$0.006}\,{\fontsize{6}{7}\selectfont(0.001)} & $-$0.007\,{\fontsize{6}{7}\selectfont(0.017)}\\
No revival & \textbf{$-$0.223}\,{\fontsize{6}{7}\selectfont(0.030)} & \textbf{$-$0.008}\,{\fontsize{6}{7}\selectfont(0.000)} & \textbf{$-$0.125}\,{\fontsize{6}{7}\selectfont(0.022)}\\
k-means++ initialization & $+$0.007\,{\fontsize{6}{7}\selectfont(0.012)} & $-$0.001\,{\fontsize{6}{7}\selectfont(0.002)} & $+$0.005\,{\fontsize{6}{7}\selectfont(0.012)}\\
\bottomrule\addlinespace[8pt]\toprule
Variant & Covertype$^\dagger$, 256 & Shuttle, 64 & Synthetic uneven, 256\\\midrule
No warm-up correction & $+$0.003\,{\fontsize{6}{7}\selectfont(0.002)} & $-$0.066\,{\fontsize{6}{7}\selectfont(0.093)} & $+$0.002\,{\fontsize{6}{7}\selectfont(0.002)}\\
No moves in the last pass & $+$0.001\,{\fontsize{6}{7}\selectfont(0.001)} & $+$0.004\,{\fontsize{6}{7}\selectfont(0.004)} & $+$0.001\,{\fontsize{6}{7}\selectfont(0.001)}\\
Shrinkage 0 (default 16) & $+$0.041\,{\fontsize{6}{7}\selectfont(0.020)} & \textbf{$+$0.617}\,{\fontsize{6}{7}\selectfont(0.148)} & $+$0.004\,{\fontsize{6}{7}\selectfont(0.005)}\\
Shrinkage 64 & $+$0.014\,{\fontsize{6}{7}\selectfont(0.007)} & $-$0.121\,{\fontsize{6}{7}\selectfont(0.077)} & \textbf{$-$0.019}\,{\fontsize{6}{7}\selectfont(0.002)}\\
Minimum age 1 (default 5) & $+$0.000\,{\fontsize{6}{7}\selectfont(0.000)} & $+$0.000\,{\fontsize{6}{7}\selectfont(0.000)} & $+$0.000\,{\fontsize{6}{7}\selectfont(0.000)}\\
Minimum age 20 & \textbf{$-$0.051}\,{\fontsize{6}{7}\selectfont(0.017)} & $-$0.023\,{\fontsize{6}{7}\selectfont(0.172)} & \textbf{$-$1.23}\,{\fontsize{6}{7}\selectfont(0.02)}\\
Minimum half 2 (default 8) & $+$0.000\,{\fontsize{6}{7}\selectfont(0.000)} & $-$0.026\,{\fontsize{6}{7}\selectfont(0.126)} & $-$0.002\,{\fontsize{6}{7}\selectfont(0.004)}\\
Minimum half 32 & $-$0.011\,{\fontsize{6}{7}\selectfont(0.006)} & $+$0.205\,{\fontsize{6}{7}\selectfont(0.151)} & $+$0.006\,{\fontsize{6}{7}\selectfont(0.005)}\\
Check period 1 (default 5) & $+$0.004\,{\fontsize{6}{7}\selectfont(0.010)} & $+$0.116\,{\fontsize{6}{7}\selectfont(0.262)} & $+$0.003\,{\fontsize{6}{7}\selectfont(0.004)}\\
Check period 2 & \textbf{$-$0.015}\,{\fontsize{6}{7}\selectfont(0.004)} & $-$0.174\,{\fontsize{6}{7}\selectfont(0.161)} & $-$0.006\,{\fontsize{6}{7}\selectfont(0.004)}\\
Check period 10 & $-$0.029\,{\fontsize{6}{7}\selectfont(0.011)} & $+$0.183\,{\fontsize{6}{7}\selectfont(0.113)} & \textbf{$-$0.424}\,{\fontsize{6}{7}\selectfont(0.032)}\\
Check period 20 & $-$0.129\,{\fontsize{6}{7}\selectfont(0.069)} & $+$0.010\,{\fontsize{6}{7}\selectfont(0.174)} & \textbf{$-$1.23}\,{\fontsize{6}{7}\selectfont(0.02)}\\
Freed mass merged & $+$0.011\,{\fontsize{6}{7}\selectfont(0.006)} & $-$0.080\,{\fontsize{6}{7}\selectfont(0.101)} & \textbf{$+$0.040}\,{\fontsize{6}{7}\selectfont(0.004)}\\
Freed mass shared & $-$0.000\,{\fontsize{6}{7}\selectfont(0.005)} & $-$0.217\,{\fontsize{6}{7}\selectfont(0.149)} & $+$0.003\,{\fontsize{6}{7}\selectfont(0.003)}\\
Batch $\div4$ & \textbf{$+$0.123}\,{\fontsize{6}{7}\selectfont(0.007)} & $+$0.183\,{\fontsize{6}{7}\selectfont(0.144)} & $-$0.205\,{\fontsize{6}{7}\selectfont(0.200)}\\
Batch $\times4$ & \textbf{$-$0.155}\,{\fontsize{6}{7}\selectfont(0.029)} & $+$0.201\,{\fontsize{6}{7}\selectfont(0.144)} & \textbf{$-$0.889}\,{\fontsize{6}{7}\selectfont(0.051)}\\
Peak step $\div2$ & \textbf{$-$0.021}\,{\fontsize{6}{7}\selectfont(0.003)} & $-$0.235\,{\fontsize{6}{7}\selectfont(0.145)} & $-$0.000\,{\fontsize{6}{7}\selectfont(0.004)}\\
Peak step $\div4$ & \textbf{$-$0.086}\,{\fontsize{6}{7}\selectfont(0.010)} & -- & $-$0.002\,{\fontsize{6}{7}\selectfont(0.002)}\\
Peak step $\times2$ & -- & \textbf{$+$0.804}\,{\fontsize{6}{7}\selectfont(0.101)} & --\\
No closing step & $+$0.002\,{\fontsize{6}{7}\selectfont(0.002)} & $+$0.002\,{\fontsize{6}{7}\selectfont(0.009)} & $+$0.001\,{\fontsize{6}{7}\selectfont(0.001)}\\
Size rule & \textbf{$-$0.725}\,{\fontsize{6}{7}\selectfont(0.062)} & $+$0.285\,{\fontsize{6}{7}\selectfont(0.234)} & \textbf{$-$2.16}\,{\fontsize{6}{7}\selectfont(0.10)}\\
No revival & \textbf{$-$1.88}\,{\fontsize{6}{7}\selectfont(0.13)} & $-$0.217\,{\fontsize{6}{7}\selectfont(0.147)} & \textbf{$-$2.20}\,{\fontsize{6}{7}\selectfont(0.11)}\\
k-means++ initialization & \textbf{$+$0.064}\,{\fontsize{6}{7}\selectfont(0.008)} & $-$0.032\,{\fontsize{6}{7}\selectfont(0.073)} & $-$0.002\,{\fontsize{6}{7}\selectfont(0.006)}\\
\bottomrule\end{tabular}
\caption{Ablations at $T=10$ on development data: variant minus default, held-out rows (training subsample for the dataset marked $\dagger$), nats per row; mean over five seeds, standard error in brackets; bold: paired $t$-test, $p<0.05$, unadjusted. Columns are dataset and $K$, in two panels. A dash marks a variant that was not run: the peak step was divided by four where it is at least $0.5$ and doubled where it is below. The k-means++ initialization costs $2+\lfloor\ln K\rfloor$ additional passes, which are not charged here.}\label{tab:abl10}
\end{table}

%% file: tables/timing.tex
\begin{table}[tp]\centering\footnotesize\setlength{\tabcolsep}{2.5pt}
\begin{tabular}{lrrrrrrrrrr}\toprule
 & & \multicolumn{2}{c}{EM to its stop} & \multicolumn{3}{c}{\ours{}, seconds} & Seconds per pass, & \multicolumn{2}{c}{Budget that reaches EM} & Host\\\cmidrule(lr){3-4}\cmidrule(lr){5-7}\cmidrule(lr){9-10}
Dataset & $K$ & passes & seconds & $T=2$ & $T=5$ & $T=10$ & ours / EM & $T$ & time saving & load\\\midrule
GloVe-100 & 1024 & 77 & 195 & 7.7 & 18 & 33 & 1.30 & 5 & 10.9$\times$ & 41\\
DEEP 1M & 1024 & 86 & 139 & 4.8 & 11 & 21 & 1.27 & 2 & 29.1$\times$ & 41\\
DEEP 10M & 1024 & 86 & 2050 & 46 & 117 & 256 & 1.07 & 2 & 44.7$\times$ & 16\\
SIFT 1M & 1024 & 110 & 174 & 5.1 & 11 & 21 & 1.34 & $>$10 & -- & 41\\
SIFT, PCA-16 & 1024 & 52 & 31 & 2.4 & 5.5 & 9.7 & 1.62 & 5 & 5.7$\times$ & 41\\
MSD & 256 & 100 & 25 & 0.78 & 1.7 & 3.1 & 1.23 & $>$10 & -- & 41\\
Corel & 64 & 47 & 0.17 & 0.15 & 0.22 & 0.34 & 9.45 & 5 & 0.8$\times$ & 41\\
Covertype$^\dagger$ & 256 & 59 & 8.5 & 0.49 & 0.97 & 1.7 & 1.21 & 2 & 17.3$\times$ & 40\\
\bottomrule\end{tabular}
\caption{Wall-clock time in the timing experiment: one process at a time, 8 threads, medians over three seeds (one for DEEP 10M); fit seconds without evaluation. EM: ten k-means passes and EM iterations to scikit-learn's stopping rule. \emph{Budget that reaches EM}: the smallest timed budget not below the per-seed median of \cref{tab:main}, and EM's seconds divided by the method's at that budget. The ratio of seconds per pass is taken at $T=10$. \emph{Host load}: load average of the shared host when the run started, from other users' jobs (64 cores, 128 hardware threads). The dataset marked $\dagger$ uses the training subsample to decide which budget reaches EM.}\label{tab:time}
\end{table}

%% file: tables/timing_alt.tex
\begin{table}[tp]\centering\footnotesize\setlength{\tabcolsep}{2.5pt}
\begin{tabular}{lr r rr rr rr rr rr}\toprule
 & & EM & \multicolumn{2}{c}{\shortstack{\ours{}\\$T=2$}} & \multicolumn{2}{c}{\shortstack{\ours{}\\$T=5$}} & \multicolumn{2}{c}{\shortstack{Size rule\\$T=5$}} & \multicolumn{2}{c}{\shortstack{Online EM\\5 passes}} & \multicolumn{2}{c}{\shortstack{e-means + EM\\7 passes}}\\\cmidrule(lr){4-5}\cmidrule(lr){6-7}\cmidrule(lr){8-9}\cmidrule(lr){10-11}\cmidrule(lr){12-13}
Dataset & $K$ & s & s & vs EM & s & vs EM & s & vs EM & s & vs EM & s & vs EM\\\midrule
GloVe-100 & 1024 & 195 & 7.7 & $-$0.159 & 18 & $+$0.094 & 15 & $-$0.112 & 16 & $-$0.423 & 17 & $-$0.168\\
DEEP 1M & 1024 & 139 & 4.8 & $+$0.111 & 11 & $+$0.226 & 8.8 & $-$0.040 & 9.5 & $-$0.470 & 12 & $-$0.279\\
DEEP 10M & 1024 & 2050 & 46 & $+$0.187 & 117 & $+$0.217 & 117 & $-$0.024 & 153 & $-$0.292 & 222 & $-$0.171\\
SIFT 1M & 1024 & 174 & 5.1 & $-$0.758 & 11 & $-$0.194 & 8.9 & $-$0.406 & 10.0 & $-$1.39 & 14 & $-$4.33\\
SIFT, PCA-16 & 1024 & 31 & 2.4 & $-$0.020 & 5.5 & $+$0.015 & 3.2 & $+$0.011 & 3.0 & $-$0.071 & 4.1 & $-$0.067\\
MSD & 256 & 25 & 0.78 & $-$0.105 & 1.7 & $-$0.036 & 1.3 & $-$0.039 & 1.5 & $-$1.09 & 2.7 & $-$0.562\\
Corel & 64 & 0.17 & 0.15 & $-$0.032 & 0.22 & $+$0.001 & 0.10 & $-$0.042 & 0.04 & $-$0.138 & 0.08 & $-$0.222\\
Covertype & 256 & 8.5 & 0.49 & $+$0.511 & 0.97 & $+$0.534 & 0.74 & $-$0.238 & 0.86 & $-$3.72 & 1.7 & $-$0.501\\
\bottomrule\end{tabular}
\caption{The alternatives in the timing run of \cref{tab:time}: fit seconds (median over seeds) and held-out log-likelihood minus that of EM at its conventional stop in the same seed (mean over seeds; three seeds, one for DEEP 10M, so no test is made). Held-out rows are used for every dataset in this table.}\label{tab:timealt}
\end{table}